\documentclass{article}
\usepackage[T1]{fontenc}

\usepackage[margin=1in]{geometry}
\usepackage{amsmath,amssymb,amsthm,mathtools}
\usepackage[cal=euler]{mathalpha}
\usepackage{cochineal}
\usepackage{bm}
\usepackage{microtype}
\usepackage{hyperref}
\usepackage[numbers,sort&compress]{natbib}
\usepackage{enumitem}
\usepackage{xcolor}
\usepackage{booktabs}
\usepackage{graphicx}
\usepackage{tikz}
\usepackage{url}

\newtheorem{theorem}{Theorem}[section]
\newtheorem{proposition}[theorem]{Proposition}

\newtheorem{corollary}[theorem]{Corollary}
\theoremstyle{definition}

\providecommand{\R}{\mathbb{R}}
\providecommand{\E}{\mathbb{E}}
\providecommand{\KL}{\operatorname{KL}}

\providecommand{\Var}{\operatorname{Var}}
\providecommand{\Tau}{\mathcal{T}}
\providecommand{\one}{\mathbf{1}}

\providecommand{\wikiref}[1]{}
\providecommand{\paperref}[1]{}

\providecommand{\akshay}[1]{}
\providecommand{\vac}[1]{}
\providecommand{\dd}{\mathrm{d}}

\makeatletter
\@ifundefined{argmax}{\DeclareMathOperator*{\argmax}{arg\,max}}{}
\@ifundefined{argmin}{}{}
\@ifundefined{diam}{}{}
\@ifundefined{conjecture}{}{}
\@ifundefined{problem}{}{}
\makeatother

\providecommand{\cF}{\mathcal{F}}

\providecommand{\cL}{\mathcal{L}}
\providecommand{\cM}{\mathcal{M}}

\providecommand{\cP}{\mathcal{P}}

\providecommand{\cY}{\mathcal{Y}}
\providecommand{\cZ}{\mathcal{Z}}

\title{Judging chains of thought before they end}

\author{Akshay Balsubramani \\ {\small \texttt{akshay@vac.bio}}}
\date{}

\makeatletter
\def\bvapx@title{}
\AtBeginDocument{\providecommand{\phantomsection}{}}
\let\bvapx@maketitle\maketitle
\def\maketitle{\global\let\bvapx@title\@title\bvapx@maketitle}
\newcommand{\appendixtitle}{%
  \clearpage
  \suppressfloats[t]%
  \phantomsection
  \begin{center}
    {\LARGE\bfseries Appendices\ifx\bvapx@title\@empty\else\space to ``\bvapx@title''\fi\par}%
  \end{center}
  \vspace{1.5\baselineskip}%
}
\makeatother

\makeatletter
\newcommand{\appendixletterskipI}{\renewcommand{\thesection}{\ifnum\value{section}>8 \@Alph{\numexpr\value{section}+1\relax}\else\@Alph{\value{section}}\fi}}
\makeatother

\providecommand{\akshay}[1]{}\renewcommand{\akshay}[1]{}\providecommand{\vac}[1]{}\renewcommand{\vac}[1]{}
\begin{document}
\maketitle

\begin{abstract}
A reasoning model works through a chain of thought before it answers, and every step it writes costs computation.
Serving or training one means deciding when a chain's answer is settled enough to stop, how to split a budget across problems, and how to reward steps.
A process reward model, a second model that grades each step, turns a chain into a running tally of evidence on whether its final answer will be right.
When the grades are calibrated and, given whether the chain is correct, independent and equally informative, a correct chain needs on average about $\log((1-\delta)/\delta)/K$ steps to call its outcome with confidence $1-\delta$, where $K$ is the evidence one grade adds.
So more confidence costs only logarithmically more steps, while a scorer half as sharp doubles them.
The paper proves this law, extends it to grades whose sharpness drifts along the chain, and uses it to build a stopping rule, a recalibration fitted on held-out labels, a meter that ranks problems by difficulty from their first steps, and a rule for splitting one budget.
It also builds a per-step training reward whose total over a chain is the outcome reward plus a bonus on the scorer's final confidence.
A chain's length is the time its evidence takes to become decisive, so a scorer twice as sharp roughly halves the reasoning needed for a confident verdict.
\end{abstract}

\section{Introduction}\label{sec:intro}

A reasoning model writes a chain of thought before it answers.
Every step of the chain costs compute.
A chain that runs too long wastes the budget, while one cut too short ends on a wrong answer.
Serving or training such a model requires four decisions: when a chain's answer is settled enough to stop reading it, how far a chain should be allowed to run, how to split one budget across many problems of uneven difficulty, and how to reward step-by-step reasoning in training.
The paper bases all four decisions on a single quantity: the evidence that a step scorer's scores accumulate along a chain.
A chain then runs until its evidence is decisive, so no length needs fixing in advance.
In deployment the first three are usually settled by tuning against a held-out set and revisited when the workload changes.

A process-reward model (PRM) is a second model that grades each step of a chain.
Take one real chain: a $1.5$B model works a grade-school problem in $15$ steps, and a public PRM grades its first step $0.847$ and its second $0.910$.
Each grade $p$ counts as evidence through its log-odds $\log\!\big(p/(1-p)\big)$, here $1.71$ and $2.31$ nats.
After two steps their running sum, the chain's evidence ledger (\S\ref{sec:ledger}), stands at $4.02$ nats.
That already clears the boundary $\log 19 = 2.94$ that a $95\%$ confidence target sets, so the chain is called correct at step $2$.
A correct chain's tally tends to rise and a wrong one's to fall.
The verdict is settled once the tally is decisive in either direction, so chain length behaves like the time a sequential test takes to reach a confident verdict.
The verdict is not the answer.
Forced to answer at step $2$, the model says ``$11$''; it writes its correct answer, ``$52$'', only at step $14$.

Suppose a calibrated PRM's per-step log-likelihood ratios are i.i.d.\ given whether the chain is correct and have finite variance.
Then the expected number of steps for a correct chain's evidence to reach the boundary of confidence $1-\delta$ in either direction is
\begin{equation}\label{eq:headline}
\E[T^\star] \;=\; \frac{\log\bigl((1-\delta)/\delta\bigr)}{K} \;+\; O(1) \qquad (\delta \to 0)
\end{equation}
Here $K$ is the per-step relative entropy between the scores of correct and incorrect chains, a measure of how sharply each step's score separates correct chains from incorrect ones.\footnote{For binary step labels, positive with probability $p_c = 1/2 + \Delta$ on a correct chain and $1/2$ on an incorrect one, $\E[T^\star] = (1-2\delta)\log((1-\delta)/\delta)/(2\Delta^2) + O(\Delta^{-1})$ as $\Delta \to 0$ at a fixed $\delta$ (Theorem~\ref{thm:binary-prm}(iv)). By Pinsker's inequality $2\Delta^2$ is a lower bound on $K$ at every gap.}
The numerator depends only on the confidence asked for, and the denominator on the scorer and the chains it grades.
Raising the confidence target lengthens a chain only logarithmically, and a scorer half as sharp doubles the length.
The stop is Wald's sequential probability ratio test (SPRT) \cite{wald1947sequential}.
A chain's length under the stop is the chain's evidence time.

Other scorers make the same chain a harder case.
Three more public PRMs score this chain.
Under two of them the first step alone clears the boundary ($7.66$ and $5.50$ nats), so the chain is called at step $1$; under the third the evidence never leaves the band.
The same chain is thus settled at step $1$, at step $2$, or never, depending only on the scorer.
A stop can be trusted only as far as its scorer, so the first check is whether a scorer's confidence is calibrated (\S\ref{sec:exp-calibration}).

\begin{figure}[t]
\centering
\includegraphics[width=\linewidth]{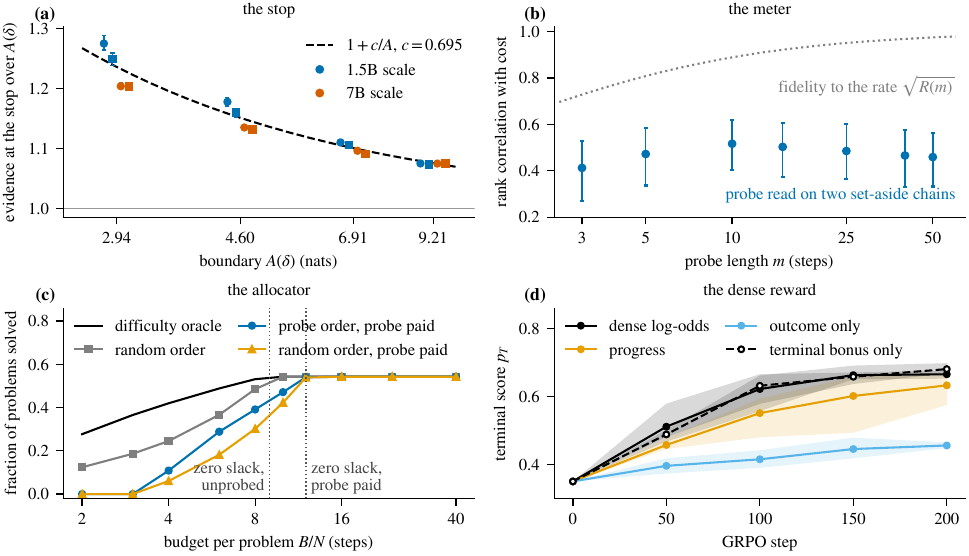}
\caption{\textbf{On real chains, the evidence at the stop passes the upper boundary by a nearly constant overshoot.} A short read ranks problems by cost nearly as well as the full chain. The allocator and the dense reward agree with the evidence ledger's predictions. (a) The stop: evidence at the stop over the boundary $A(\delta)$, against $A(\delta)$, averaged over the upward crossings among the chains uncensored at every target, by scale (a generator and a reward model of one family; color) and seed (marker shape). The panel also plots the reference curve $1 + c/A$, with $c$ a statistic of the positive score increments. The ratio is at least one by construction, and its excess over one measures the overshoot. (b) The meter: magnitude of the rank correlation with realized cost of a probe read on two set-aside chains, against probe length $m$, beside the probe's label-free fidelity to the rate, $\sqrt{R(m)}$ \eqref{eq:reliability}. (c) The allocator: fraction of the panel's $350$ problems solved against the budget per problem at a three-step probe; dotted lines mark the budgets at which the slack \eqref{eq:slack} reaches zero for the unprobed orders and for the orders that pay for the probe. (d) The dense reward: the training scorer's terminal score $p_T$ under four rewards, seed means with the seed range as a band. Panels (b) and (c) read raw scores, with cost counting the steps read by the stop until it accepts a chain whose final answer is correct. Bars are bootstrap intervals, over chains in (a) and over problems in (b).}
\label{fig:instruments}
\end{figure}

Figure~\ref{fig:instruments} measures the instruments on real chains from open models.
Each answer below gives an instrument's gain together with its limit.

\paragraph{The stop.} A stop ends a chain once its evidence crosses the boundary $\log((1-\delta)/\delta)$ of a confidence target $1-\delta$ (\S\ref{sec:stop}). Two cautions come first. A scorer's raw scores overstate their evidence, so the summed score becomes trustworthy only after a recalibration fitted on held-out labels (\S\ref{sec:exp-calibration}). Even then the stopping times track the evidence rate over the first few steps read by the stop. The identity matches their level for at most half of the scorer pairs. Second, the stop certifies the chain's final outcome. Forced to answer where the stop fires, a chain is right far less often than at its natural end. As a controller over the chains that supply its answers, the stop spends about $6\%$ more steps than a fixed length; simpler rules match its results. Its saving is therefore on the scorer's side, in the steps read (\S\ref{sec:allocator}).

\paragraph{The budget.} To split one budget across problems, a meter reads each problem's difficulty from a short probe of its first steps and an allocator funds the problems cheapest first (\S\ref{sec:metering}, \S\ref{sec:allocator}). A $10$-step probe, $5.6\%$ of a problem's output, orders problems by cost about as well as reading every chain (rank correlations $-0.516$ and $-0.545$ at a $5\%$ target, on raw scores), and the scorer's own scores say how faithful that order is before any problem is solved. A computable slack says when the order can matter at all: where the budget is loose, every funding order, a random one included, solves the same problems. The probe ranks difficulty without pricing it in steps.
Its use is also narrow. Under a held-out recalibration with each whole chain charged, neither the probe nor the full rate orders the pooled problems by cost (rank correlation about $+0.01$), and in a replay where the order does matter, a random order at equal spend, nothing paid for probing, solves more. A meter earns its place only where the budget binds, the workload shift is one its statistic explains, and the probe is a small share of the budget (\S\ref{sec:discussion}).

\paragraph{The training reward.} A per-step training reward pays the model the change in the scorer's score at each step. Summed over a chain it comes to the outcome reward plus a bonus on the scorer's final confidence (\S\ref{sec:dense-shaping}). A model trained on this reward writes chains that end on a higher scorer score. Its first-choice answers are no more accurate than under the outcome reward alone. It also spends more tokens per answer. Accuracy comes from rewarding the answer; the per-step bonus raises only the scorer's confidence. For whoever trains a scorer, the identity names the objective to maximize: the evidence rate over the prefix that a stop will read, under the hypothesis of a calibrated scorer.

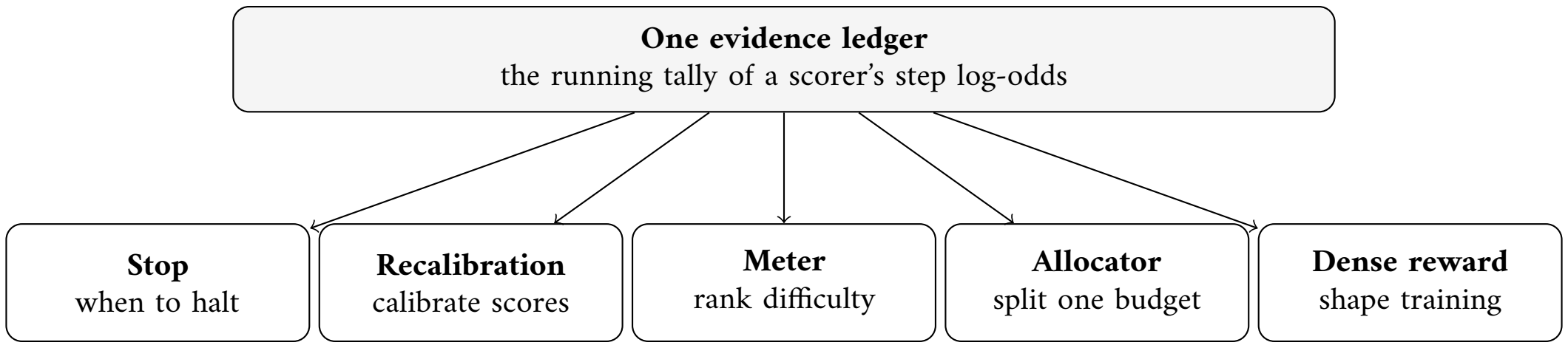
\begin{figure}[t]
\centering
\begin{tikzpicture}[font=\footnotesize,
  ledger/.style={draw, rounded corners, fill=black!4, align=center, text width=9.5cm, inner sep=5pt},
  inst/.style={draw, rounded corners, align=center, text width=2.5cm, minimum height=1.05cm, inner sep=3pt}]
\node[ledger] (L) at (0,2) {\textbf{One evidence ledger}\\ the running tally of a scorer's step log-odds};
\node[inst] (s) at (-5.6,0) {\textbf{Stop}\\ when to halt};
\node[inst] (r) at (-2.8,0) {\textbf{Recalibration}\\ calibrate scores};
\node[inst] (m) at (0,0) {\textbf{Meter}\\ rank difficulty};
\node[inst] (a) at (2.8,0) {\textbf{Allocator}\\ split one budget};
\node[inst] (d) at (5.6,0) {\textbf{Dense reward}\\ shape training};
\foreach \n in {s,r,m,a,d}{\draw[->] (L) -- (\n);}
\end{tikzpicture}
\caption{\textbf{Each instrument uses the chain's evidence ledger.} A scorer grades each step of a chain; the grades accumulate into the chain's evidence ledger. Each instrument settles one deployment decision, and \S\S\ref{sec:stop}--\ref{sec:dense-shaping} give the limits of each.}
\label{fig:instruments-glance}
\end{figure}

\S\ref{sec:ledger} sets up the ledger, \S\S\ref{sec:stop}--\ref{sec:dense-shaping} take the instruments in turn, and \S\ref{sec:theory-summary} collects the supporting theory.
The statements and proofs follow the empirical supplement in the appendix.

\paragraph{Scope.}
The framework is not a new reinforcement-learning algorithm or a benchmark.
It claims no new lower bound (\S\ref{sec:theory-summary}).
The identity predicts a slope of $-2$ for chain length against the gap $\Delta$ in the small-gap regime; that slope is the framework's largest untested consequence.
Its production-scale benchmark (a $70$B-plus base model with a PRM co-trained on the current reasoning models) is not run here and has no published counterpart in the predicted form.
The real-model evidence is at open $1.5$--$7$B scale.
The metering results hold for one process-reward model on one workload.
The training result is one generator at $1.5$B on one workload, read by the scorer that shaped the reward, its larger sibling and two scorers of other families (\S\ref{sec:dense-shaping}).
The framework quantifies the cost of solving a problem conditional on its being solvable, which leaves the fraction that fails at any budget outside its reach (\S\ref{sec:discussion}).

\section{The evidence ledger}\label{sec:ledger}

A language-model policy writes a reasoning chain one step at a time.
A process-reward model scores each step.
The two hypotheses concern the answer that the chain writes when it ends, on its own or at the generation cap.
Under $H_{\rm corr}$ that answer is graded correct against the reference answer; under $H_{\rm wr}$ it is not.
Each score is one observation, with log-likelihood ratio $\xi_t$ between the hypotheses.
The chain's \emph{evidence} after $t$ steps is the cumulative log-likelihood ratio $\Lambda_t = \sum_{s \le t}\xi_s$.\footnote{On raw scores the studies form $\xi_t$ from a step score $p_t$ in one of two ways. The scorer comparisons and the confidence-target sweep sum the step log-odds, $\xi_t = \log(p_t/(1-p_t))$; the ledger stop on the $350$-problem cached panel and in the live loop adds $\log 2p_t$ for a step scored $p_t$ (Appendix~\ref{sec:supp-overview}).}
Under the correct hypothesis it is a random walk whose drift $K$ per step, the relative entropy between the step scores of correct and incorrect chains, is the \emph{evidence rate}.
The stop halts the chain at the first step $T^\star$ at which $|\Lambda_t|$ reaches the Wald boundary $A_\delta := \log((1-\delta)/\delta)$ of a confidence target $1-\delta$.
Its verdict is the sign of the evidence.

The ledger at the stop is exact.
At either boundary the evidence passes $A_\delta$ by an overshoot $R_\pm \ge 0$ smaller than the last increment.
Wald's identity uses no calibration: for any score with integrable increments, $\E[\Lambda_{\tau}]$ equals the expected sum of the conditional drifts at every bounded stopping time $\tau$.
Calibration makes that drift the relative entropy between the step's two class-conditional laws.
When the steps are i.i.d.\ given each hypothesis, the drift on a correct chain is the constant $K$, so the expected evidence at the stop is $K$ times the expected chain length.
With $a'$ the probability that a correct chain stops at the wrong boundary,
\begin{equation}\label{eq:wald-ledger}
K\,\E[T^\star \mid H_{\rm corr}] \;=\; \E[\Lambda_{T^\star} \mid H_{\rm corr}] \;=\; (1-2a')\,A_\delta \;+\; (1-a')\,\E[R_+ \mid \Lambda_{T^\star} \ge A_\delta] \;-\; a'\,\E[R_- \mid \Lambda_{T^\star} \le -A_\delta]
\end{equation}
(Theorem~\ref{thm:binary-prm}(i)), and $a' \le \delta/(1-\delta)$ by part~(ii).
As $\delta \to 0$ the terms in $a'$ vanish, which gives \eqref{eq:headline}.

\paragraph{Data.}
\texttt{Qwen2.5-1.5B} and \texttt{Qwen2.5-7B-Instruct} generate chain-of-thought on GSM8K and MATH, sampled at temperature $0.8$ and top-$p$ $0.95$, with every step scored by a public process-reward model.
Most allocation and metering studies run on a cached panel of these generations: $350$ problems, $250$ from GSM8K and $100$ from MATH, with eight chains each.
A second corpus of $6{,}400$ chains from the smaller model, scored by four public reward models of three families, carries the scorer comparisons.
Its two sampling seeds share $29$ problems, so its chains cover $400$ problem draws of $371$ distinct problems.
A chain's correctness label is \emph{undecided} when the stored data cannot grade the chain or when two grading routes disagree on its answer.
Every real-chain value comes from persisted generations and scores; Appendix~\ref{sec:eval-supplement} gives the setup, baselines and metrics, and Appendices~\ref{sec:supp-identity}--\ref{sec:supp-training} give the detailed readings behind \S\S\ref{sec:stop}--\ref{sec:dense-shaping}.

\section{The stop}\label{sec:exp-rate}\label{sec:stop}

The stop halts a chain once $|\Lambda_t|$ reaches $A_\delta$; on the cached panel the experiments call it the ledger stop, or InfoSat (Appendix~\ref{sec:algorithm}).
A single confidence target sets the rule across all problems; the scorer's calibration tunes the rule at deployment without retraining the base model.
By \eqref{eq:wald-ledger} the evidence at the stop is the boundary plus an overshoot.
On real chains the overshoot is nearly constant across confidence targets.
On a separate cache of $5{,}600$ chains per scale and seed, at two scales over two seeds, with the stop summing the step log-odds, the ratio of the evidence at the stop to the boundary falls toward one as the boundary grows.
On the smaller scale at one seed the ratio falls from $1.23$ at $\delta = 0.05$ to $1.075$ at $\delta = 10^{-4}$ (Figure~\ref{fig:delta-sweep}).
Figure~\ref{fig:instruments}a shows the same decline for the upward crossings among the chains uncensored at every target.
Averaging the implied overshoot $(\text{ratio} - 1)\,A(\delta)$ over the $16$ combinations of scale, seed and target, with the ratio taken over the uncensored chains that stop at the upper boundary, gives $0.650$ nats, with a standard deviation of $0.042$.\footnote{The rate is estimated on the stopped prefix, so the ratio is at least one by construction. The censored share rises from $0.19$ to $0.51$ on the smaller scale as $\delta$ shrinks. The censored set is the slow tail. On the chains uncensored at every target the implied overshoot averages $0.690$ nats, with a standard deviation of $0.070$. The overshoot's proximity to $\log 2$ is a coincidence of the score distribution (Appendix~\ref{sec:exp-delta-sweep}).}

\begin{figure}[t]
\centering
\includegraphics[width=\linewidth]{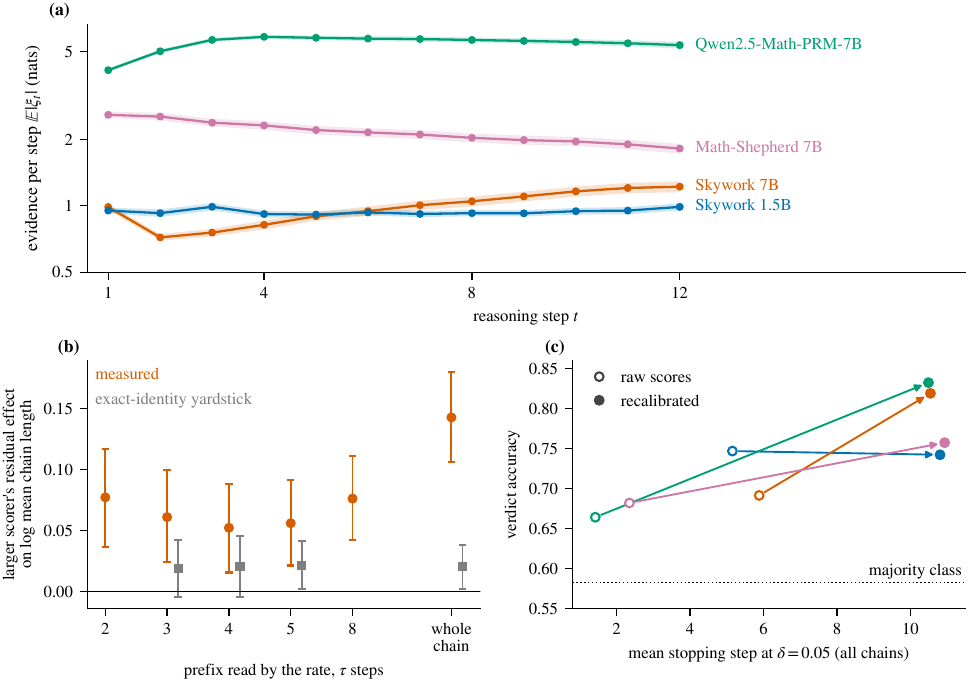}
\caption{\textbf{The certificate given by a reward model's scores on real chains depends on the prefix that the stop reads and on the scorer's calibration.} (a) Evidence per step $\E|\xi_t|$ against depth for four public reward models scoring the same chains. (b) Residual effect of the larger of two scorers of one family on log mean chain length, against the prefix length $\tau$ on which the rate is read, beside a simulated yardstick on which the identity holds exactly. (c) Verdict accuracy against mean stopping step at $\delta = 0.05$, from raw scores (open) to recalibrated scores (filled); the dotted line is the majority class. Bars and bands are bootstrap intervals over problems, except the yardstick's, which span $\pm 2$ standard deviations across its six simulated worlds.}
\label{fig:scorers-certify}
\end{figure}

Once a scorer's evidence changes with depth, which rate the stop converts is an empirical question.
Two Skywork process-reward models of one family, at $1.5$B and $7$B parameters, score the same $6{,}400$ chains, so the two sets of scores differ only in the scorer.
The larger scorer's chain-average rate is higher, $1.006$ against $0.807$ nats per step, yet its chains stop later, by $27\%$ on the mean per-problem ratio.
Its evidence per step ramps with depth while the stop fires at a median of four to five steps, where that evidence is still below its chain average (Figure~\ref{fig:scorers-certify}a).
At the chain-average rate the identity fails: the residual effect of the larger scorer on log chain length is $+0.143$ $[0.106, 0.180]$, against $+0.020$ on simulated chains that satisfy the identity exactly.
A post hoc reading on a prefix of four steps brings the residual to $+0.052$ $[0.016, 0.088]$, an interval that contains the exact-identity value (Figure~\ref{fig:scorers-certify}b and Appendix~\ref{sec:exp-two-prm}).
The rate converted by the stop is the running average through the stop, the rate of Theorem~\ref{thm:non-iid}.
On raw scores at $\delta = 0.05$, across four scorers of three families on the same chains, mean stopping times order per problem draw by four-step prefix rate with a Kendall concordance of $0.79$ $[0.76, 0.82]$.
The identity matches the level of the stopping times for at most half of the six scorer pairs (Appendix~\ref{sec:exp-scorer-families}).

\paragraph{The certificate and the answer.}\label{sec:exp-certificate}
The stop certifies that a chain will end on a correct answer before the chain has written that answer.
On the $6{,}400$ chains scored by the two Skywork scorers, the generator is asked for its answer where the stop fires on raw scores at $\delta = 0.05$: the chain so far is followed by the answer marker, and the generator answers greedily.
A chain on which the stop never fires keeps its own answer.
Each answer is scored by a number match against the reference answer.
The answer at the stop is right on $0.153$ of the chains under the smaller scorer and on $0.248$ under the larger, against $0.487$ for the chain's own answer at its natural end.
The stop therefore says how long a chain must be read for its evidence to reach the boundary; where the chain's answer may be cut off is a separate question.

\section{Calibrating the scorer}\label{sec:exp-calibration}

The stop converts the scorer's claimed rate, which is evidence only if the scorer is calibrated: the log-odds of each step's score must be that step's log-likelihood ratio.
Every public scorer measured here is over-confident on these chains.
Two families score in a regime where step scores sit near zero or one.
On raw scores at $\delta = 0.05$ their chains stop after $1.4$ and $2.3$ steps on average.
Their verdict accuracy sits $0.08$ and $0.10$ above the majority class (Figure~\ref{fig:scorers-certify}c).\footnote{Verdict accuracy is the share of chains whose stop verdict, correct or incorrect, matches the final answer's correctness. A censored chain, one that ends before its evidence reaches the boundary, counts at its length in the mean stopping step and takes the sign of its final evidence as its verdict.}
The recalibration is a three-parameter map of each scorer's summed step log-odds, fit on the chain-level labels of each of two folds of problems, with every chain of a problem in one fold, and applied to the chains of the other.
At $\delta = 0.05$ it lifts the stop's verdict accuracy for the two families to $0.83$ and $0.76$, mostly by running the chain out.
The stop then takes $10.5$ and $10.9$ steps on average, with $84\%$ and $90\%$ of chains censored (Appendix~\ref{sec:exp-calibrated-stop}).
On recalibrated scores at $\delta = 0.2$ the stop meets its stated confidence under all four scorers: of the decided chains that stop, the share at the wrong boundary has an interval wholly below $\delta$.
At $\delta = 0.1$ every share is below $\delta$, but its interval contains $\delta$ under all but the Qwen scorer.
At $\delta = 0.05$ on recalibrated scores, of the decided chains that stop, the share at the wrong boundary exceeds $\delta$, the error that Proposition~\ref{prop:stop-calibration}(i) allows a verdict at either boundary, under all four scorers.
The share is $0.090$ and $0.067$ under the $1.5$B and $7$B Skywork scorers, and $0.059$ and $0.061$ under the Qwen and Math-Shepherd scorers, whose intervals contain $\delta$.
The excess is resolved under the $1.5$B scorer and sits at the margin of resolution under the $7$B scorer.
Over all decided chains of one label, censored ones included, the probability of crossing the other label's boundary is $0.003$ to $0.010$, below the bound $\delta/(1-\delta) \approx 0.053$ that Theorem~\ref{thm:binary-prm}(ii) gives it, because the stop crosses a boundary on only $8\%$ to $15\%$ of the decided chains.
At equal mean steps two simpler rules match or beat the stop: a fixed length on the stop's posterior, with its threshold fitted on the other fold's labels, and, at $\delta = 0.2$ on both first-family scorers, a running minimum (Appendix~\ref{sec:exp-stop-rules}).
One map with a slope for each of the four scorers' summed log-odds, fitted on one fold of problems and applied to the other in the same way, reads them all at once.
Against the best single scorer it gives the recalibrated walk $1.11$ times the per-step separation between correct and incorrect chains and raises the stop's verdict accuracy by $0.0137$ and $0.0185$ at $\delta = 0.05$ and $0.2$ (Appendix~\ref{sec:exp-scorer-families}).

The stated confidence is a property of the verdict at a stopping time.
A score calibrated only at each fixed step does not supply that property.

\begin{proposition}[Calibration at a stop]\label{prop:stop-calibration}
Let the hypothesis $H \in \{H_{\rm corr}, H_{\rm wr}\}$ and a sequence of scores be defined on one probability space, let $\cF_t$ be generated by the first $t$ scores, and let $\bar\pi_t := P(H = H_{\rm corr} \mid \cF_t)$.
\begin{enumerate}[label=(\roman*)]
\item For every stopping time $\tau$, $P(H = H_{\rm corr} \mid \cF_\tau) = \bar\pi_\tau$ on $\{\tau < \infty\}$.
Hence $V := \{\tau < \infty,\ \bar\pi_\tau \ge 1-\delta\}$ has $P(H = H_{\rm wr},\ V) \le \delta\,P(V)$, and $V' := \{\tau < \infty,\ \bar\pi_\tau \le \delta\}$ has $P(H = H_{\rm corr},\ V') \le \delta\,P(V')$.
\item At $\delta = 0.05$ there is a sequence of scores $p_t$, each with $P(H = H_{\rm corr} \mid p_t) = p_t$, whose stop $\tau := \inf\{t : p_t \notin (\delta, 1-\delta)\}$ has $P(H = H_{\rm wr},\ V) > \delta\,P(V)$ for $V := \{\tau < \infty,\ p_\tau \ge 1-\delta\}$.
\end{enumerate}
\end{proposition}

The proof is in Appendix~\ref{app:proofs-calibration-at-a-stop}.
Part~(i) assumes nothing about how the scores depend on one another, so a verdict computed from the posterior on the chain's history keeps its bound at the stop.
In the instance of part~(ii) the scores read the binary model's evidence with independent Gaussian noise.
At $p_c = 0.65$, a verdict for $H_{\rm corr}$ at the first step with $p_t \notin (\delta, 1-\delta)$ is wrong with probability $0.0825$.
The noiseless stop's verdict for $H_{\rm corr}$ is wrong with probability $0.0446$.
In this instance, the steps at which a stop fires are selected for large noise.

\section{The meter}\label{sec:metering-reliability}\label{sec:metering}\label{sec:metering-attenuation}

Read backwards, \eqref{eq:headline} prices a problem before its chains are run.
A probe of $m$ steps reads $\widehat K$, the mean over a chain's first $m$ scored steps of each score's relative entropy to a coin flip, $\KL(\mathrm{Bern}(p_t)\|\mathrm{Bern}(1/2))$. It prices the chain at about $A_\delta/\widehat K$ steps, the leading term of \eqref{eq:headline} when each score is read as the probability $p_c$ of \eqref{eq:prm-binary}.
Problem $i$'s rate $K_i$ is the expected value of that relative entropy at a scored step of its chains. Write $\sigma_b^2$ for the variance of $K_i$ across a workload, and $\sigma_w^2$ for the per-step variance of the realized relative-entropy contributions within a problem.
When the contributions are conditionally unbiased for $K_i$ and uncorrelated across steps given $K_i$, the probe's fidelity to the rate is exactly
\begin{equation}\label{eq:reliability}
\operatorname{corr}\bigl(\widehat K_i,\, K_i\bigr) \;=\; \sqrt{R(m)},
\qquad
R(m) \;=\; \frac{\sigma_b^2}{\sigma_b^2 + \sigma_w^2/m}
\end{equation}
the Spearman--Brown relation of classical test theory \cite{spearman1910correlation,brown1910experimental}; $R(m)$ is an intraclass correlation \cite{shrout1979intraclass}.
Neither the relation nor its use here is new; the identity supplies the fidelity of a difficulty meter, denominated in probe steps.
Both variance components are a decomposition of the process-reward model's own scores over an unlabeled workload, so an operator can compute the fidelity of a probe of any length before any problem has been solved.
Inverting \eqref{eq:reliability} gives the probe length required for a target fidelity $\rho = \operatorname{corr}(\widehat K, K)$:
\begin{equation}\label{eq:probe-length}
m \;\ge\; \frac{\sigma_w^2}{\sigma_b^2}\cdot\frac{\rho^2}{1-\rho^2}
\end{equation}
For the quantity an operator wants to predict, a problem's realized cost $Y$, the same factor attenuates the probe's Pearson correlation when the probe noise is independent of $Y$ given $K$ \cite{spearman1904proof}:
\begin{equation}\label{eq:attenuation}
\rho\bigl(\widehat K, Y\bigr) \;=\; \sqrt{R(m)}\;\cdot\;\rho\bigl(K, Y\bigr)
\end{equation}
The correlations below measure the other factor in \eqref{eq:attenuation}, $\rho(K,Y)$: whether the rate itself tracks realized cost, which unlike $R(m)$ needs labels.

On raw scores at $\delta = 0.05$, cost counts the steps read by the stop until it accepts a chain whose final answer is correct, and each problem counts once.
The probe is read on two set-aside chains; cost is measured on the remaining chains.
Figure~\ref{fig:instruments}b shows, against probe length, the probe's label-free fidelity to $K$, $\sqrt{R(m)}$ read from the scorer's own scores over all $350$ problems, and the magnitude of its rank correlation with realized cost, measured on the $180$ problems solved by the stop.
A $10$-step probe, $5.6\%$ of a problem's generated output, reaches a rank correlation of $-0.516$ with realized cost, against $-0.545$ for the rate over all of a problem's chains; the paired interval on the difference in magnitude, probe minus that rate, is $[-0.13, 0.08]$.
On the cached panel a held-out recalibration is fitted separately for each pair of generator and dataset, on one half of its problems, and applied to the other half; the fits divide the panel into six groups of problems.
In that reading, each chain whose answer the stop takes (a \emph{committed} chain) is counted in full.
Under that recalibration at $\delta = 0.2$ the probe and the rate over all chains both fail to rank the pooled problems by cost.
Within the six groups the rate ranks cost; the probe ranks cost mostly through one of them (Appendix~\ref{sec:supp-meter-readings}).
So \eqref{eq:reliability} bounds the probe's fidelity to $K$ without bounding its fidelity to realized cost.

\paragraph{A shifted workload.}\label{sec:metering-shift}
A meter competes with reusing the mean cost of a completed workload, and that mean is biased once the target workload differs from the calibration workload; the share of the shift that a meter's fitted forecast removes depends on the kind of shift.
Write $\rho$ for the linear correlation of the meter's statistic with cost on the calibration workload.
Under a shift in cost that leaves the statistic's distribution given cost unchanged, with the statistic's mean given cost affine in cost, the least-squares line of cost on the statistic fitted on that workload leaves a share $1-\rho^2$ of the shift in its forecast.
An allocator consumes only a ranking.
For an allocator that ranks by the probe's point estimate, refitting a decreasing map from rate to cost after a shift leaves the funded set unchanged, so re-metering then sizes a total budget without dividing it differently.
The allocator of \S\ref{sec:allocator} ranks by a lower confidence bound, whose width can differ between problems, so the statement does not cover that allocator (Appendix~\ref{sec:supp-meter-readings}).

\section{The allocator}\label{sec:allocator}

Across a population of problems each problem's price is the leading term of its expected evidence time \eqref{eq:headline}: a problem whose information arrives at rate $K_i$ is priced at $T_i^\star = \log((1-\delta)/\delta)/K_i$ steps.
With $N$ problems and a global test-time-compute (TTC) budget $B$, each problem carries the weight $T_i^\star$ and unit value, so the allocation at these prices is a knapsack.

\begin{proposition}[Greedy is optimal for TTC allocation at deterministic prices]\label{prop:ttc-knapsack}
Consider $N$ problems with PRM gaps $\{\Delta_i\}$ (equivalently per-step KLs $\{K_i\}$) and a global TTC budget $B$. Then the maximum of
\[
\max_{T_1,\dots,T_N \ge 0}
  \sum_{i=1}^N \one\{T_i \ge T_i^\star\}
  \quad\text{s.t.}\quad
  \sum_i T_i \le B,
\quad
T_i^\star = \log\big((1-\delta)/\delta\big)/K_i
\]
is achieved by sorting problems in descending $K_i$ and greedily spending until $B$ is exhausted.
\end{proposition}

The proof is in Appendix~\ref{app:proofs-online-ttc-budget-allocation}.
Allocation at the prices $T_i^\star$ needs no bilevel optimization and no learned controller.
In deployment the meter supplies estimated rates; the allocator ranks problems by a lower confidence bound on each estimate.
Appendix~\ref{sec:online-ttc} bounds that two-phase strategy's spend above each problem's oracle price $T_i^\star$.

A greedy allocator funds each problem's full cost in priority order, while uniform allocation caps every problem at $B/N$, so comparing the two measures the effects of the order and of the cap at once.
Let $\mathcal{S}$ be the set of problems solvable at any budget and $c_i$ their costs. If
\begin{equation}\label{eq:slack}
B \;-\; \text{(exploration cost)} \;-\; \sum_{i \in \mathcal{S}} c_i \;\ge\; 0
\end{equation}
and a problem outside $\mathcal{S}$ draws nothing beyond the exploration cost already subtracted, the greedy allocator funds every solvable problem in \emph{any} priority order.
Every priority order, a random one included, then funds the identical set and ties the \emph{difficulty oracle}, which orders problems by their cost to solve.\footnote{The measurements spend exploration on every problem. They then abandon every problem outside $\mathcal{S}$, as \eqref{eq:slack} assumes.}
Uniform allocation, which is not a priority order, can still fall short.
A budget \emph{binds} when \eqref{eq:slack} fails.
Only a binding budget leaves room for an ordering to change the funded set.
Charging the probe splits the budget at which the slack reaches zero in two, because \eqref{eq:slack} for the unprobed orders omits the exploration term.
On raw scores at $\delta = 0.05$ over the panel's $350$ problems, at a three-step probe, the slack reaches zero at $B/N = 8.97$ for the unprobed orders and at $12.03$ for the orders that pay for the probe.
Above the first, every unprobed order meets the difficulty oracle's $0.543$ exactly; above the second, the orders that pay for the probe also meet that value.
Between the two, the unprobed orders fund every solvable problem while the metered order cannot afford to fund all of them (Figure~\ref{fig:instruments}c).
A claim that an allocator's ordering does work therefore needs the budget's slack reported and a random order as its baseline.

At a binding budget the probe has to pay for itself.
On this workload the probe's cost exceeds the savings from its ordering.
In a replay of the allocation each problem's solvability and cost are known in advance.
The panel is read under the held-out recalibration at $\delta = 0.2$, with each committed chain counted in full and undecided chains read as wrong.
There the order metered by a three-step probe loses at equal total spend to an unprobed random order at every budget tested, $B/N = 4$ to $12$, all of which bind, with intervals excluding zero (Appendix~\ref{sec:supp-allocator-readings}).
At solved fractions of $0.1$, $0.2$ and $0.4$ the probe costs at least $3.9$ times the steps its ordering saves over a random order.
Re-probing at a change-point shows no detectable benefit either.
The cached panel divides into $250$ GSM8K and $100$ MATH problems at a boundary that a deployment would experience as a shift.
On raw scores over its $350$ problems, full re-probing of the post-change segment sits below funding that segment unprobed in a random order at every binding budget, in both directions of the shift, apart from three ties forced by the bills (Appendix~\ref{sec:exp-changepoint}).

\paragraph{The stop as a controller.}\label{sec:controller}
A live loop generates one chain per problem and halts the chain at the stop, read on a score of each step given the prompt and that step alone.
The ledger-adaptive policy spends $69\%$ fewer tokens than fixed-length generation on the smaller open model, $203.8$ tokens per problem against $658.2$.
The fixed-length baseline is charged the longest of eight chains generated in one batch at a $6{,}144$-token cap, at least the length of its own chain, so the $69\%$ bounds the saving from above (Appendix~\ref{sec:eval-ledger-controllers-live-loop}).
The saving counts the tokens generated up to the stop.
A chain halted there need not have written its answer (\S\ref{sec:exp-certificate}).
On the cached panel, on recalibrated scores at $\delta = 0.2$ with undecided labels counted wrong, the stop solves $0.580$ of the $350$ problems at matched budget, against $0.554$ for fixed-length generation.
The difference is $+0.026$ $[0.006, 0.046]$; with those labels counted right the two are level.
Each policy is credited with its chain's final answer and charged the steps read up to the stop or the truncation.
Charged for every step of the chains that supply its answers, the stop takes a median of $5.7\%$ more steps than fixed length (Appendix~\ref{sec:eval-infosat-controller-vs-fixed-length}).

\section{The dense reward}\label{sec:exp-training}\label{sec:dense-shaping}

The ledger names a dense reward for training the generator: the increment of the scorer's log-odds at each step, in units of the confidence boundary $A_\delta$.
Every reward of that shape is a difference of potentials along the chain, so its sum over the chain telescopes.

\begin{proposition}[Telescoping of per-step scorer rewards]\label{prop:shaping}
Let a chain of $T \ge 1$ steps have scorer probabilities $p_0 = 1/2$ and $p_1, \dots, p_T \in (0,1)$, let $\phi : (0,1) \to \mathbb{R}$, and let the reward at step $t \in \{1, \dots, T\}$ be $r_t = \phi(p_t) - \phi(p_{t-1})$, with an outcome reward $R \in \mathbb{R}$ added at step $T$.
Then
\[
\sum_{t=1}^{T} r_t \;=\; R + \phi(p_T) - \phi(1/2)
\]
\end{proposition}

The proof is in Appendix~\ref{app:proofs-training-on-the-rate-per-step-rewards-as}.
The chain ends at a step where the potential $\phi(p_T)$ varies from chain to chain, so the boundary term stays in the return.
Training on the per-step reward is therefore training on the outcome reward plus a bonus in the scorer's terminal confidence.
The invariance of potential-based shaping fails for a chain of this kind (Appendix~\ref{app:shaping}).
The dense reward is the case $\phi = \mathrm{logit}/A_\delta$; a step-score progress reward is the case $\phi(p) = p$.
A terminal bonus that pays the dense reward's return at the last step alone earns the same return; only the placement of the credit along the chain differs.

Four arms fine-tune a $1.5$B generator with GRPO: the dense reward, the step-score progress reward, the outcome reward alone, and the terminal bonus (Figure~\ref{fig:instruments}d).
Against the outcome arm, the terminal-bonus arm lengthens the chains and raises the terminal score as the dense arm does, with no resolved gain in greedy accuracy, the accuracy of the model's first-choice answers.
So the return drives the dense arm's longer chains and its higher terminal confidence.
Greedy accuracy rises from $0.659$ to $0.791$ under the dense reward and to $0.766$ under the outcome reward alone.
The dense arm's margin over the outcome arm covers zero in every seed.
The outcome reward alone shortens the chains, from $227$ to $184$ tokens, while the dense and progress rewards lengthen them, to $278$ and $268$ tokens.
The training scorer's terminal score rises to $0.67$ and $0.63$ under those two rewards against $0.46$ under the outcome reward.
The held-out $7$B scorer's terminal score rises with the training scorer's.
Scorers of two other families rate the dense and progress arms' chains above the outcome arm's, at a quarter of the training family's separation.
With each scorer recalibrated on each trained policy's chains, they read no prefix-rate gain for the dense arm that holds across seeds (Appendix~\ref{sec:exp-dense-reward}).

\section{The theory behind the instruments}\label{sec:theory-summary}

Table~\ref{tab:theory} lists the results behind the instruments.
Each is stated in full in the appendix, after the empirical supplement, and proved there.
In most of them information about the answer arrives at some rate, and the evidence time converts that rate into the length of the chain.

\begin{table}[t]
\centering
\caption{\textbf{Most results behind the instruments convert a rate of information into a stopping length or a guarantee.} Each row gives a setting, its rate and the result. $A = \log((1-\delta)/\delta)$; $\widetilde O$ hides logarithmic factors.}
\label{tab:theory}
\small
\begin{tabular}{p{0.24\linewidth}p{0.18\linewidth}p{0.32\linewidth}p{0.14\linewidth}}
\toprule
Setting & Rate & Stopping length or guarantee & Statement \\
\midrule
Binary scorer, independent steps & $K = \KL(p_c \,\|\, 1/2)$ & $\E[T^\star \mid H_{\rm corr}] = A/K + O(1)$; error at most $\delta/(1-\delta)$ & Thm.~\ref{thm:binary-prm} \\
\midrule
$N$ candidate answers, independent steps & gap $K_{\min}$ to the nearest alternative & at most $(\log N + \log\delta^{-1})/K_{\min}$ to leading order; error at most $(N-1)\delta/(1-\delta)$ & Thm.~\ref{thm:multi-class} \\
\midrule
Rate that changes with depth & running average $\bar K_{T^\star}$ & $\E[T^\star \mid H_{\rm corr}]\,\E[\bar K_{T^\star}] + \mathrm{Cov} = A + O(1)$ & Thm.~\ref{thm:non-iid} \\
\midrule
Rate that decays to zero & cumulative rate $S_T$ & stop where $S_T$ crosses a level near $A$ & Cor.~\ref{cor:level-cross} \\
\midrule
Adversarial rewards in a Wasserstein ball of radius $\varepsilon$ & at least $K^\circ - 2L\varepsilon$ & worst-case length; the error bound is kept & Thm.~\ref{thm:adversarial-prm}, Prop.~\ref{prop:lf-stop} \\
\midrule
Score tempered by an exponent $\theta$ & --- & error at most $(\delta/(1-\delta))^\theta$ & Cor.~\ref{cor:tempering} \\
\midrule
Gap known through a calibration posterior & uncertain $K$ & posterior mean of the known-gap chain length & Thm.~\ref{thm:pac-bayes} \\
\midrule
Small gap & Brownian limit & first-passage time with a closed-form mean & Thm.~\ref{thm:diffusive}, Prop.~\ref{prop:asym-bachelier} \\
\midrule
One budget over $N$ problems & $K_i$ per problem & greedy by rate is optimal at the prices $A/K_i$ & Prop.~\ref{prop:ttc-knapsack} \\
\midrule
Rates estimated online & $K_i$ estimated & excess spend $\widetilde O(\sqrt{NB\,\E[\Delta_i^{-2}]})$ beyond an exploration spend $O(NT_{\rm exp})$ & Thms.~\ref{thm:online-ttc-loose}, \ref{thm:online-ttc-tight} \\
\midrule
$S$ segments & per segment & excess spend $\widetilde O(\sqrt{NB\mu_{\rm avg}}\sqrt{S}) + O(SNT_{\rm exp})$ & Thm.~\ref{thm:nonstationary} \\
\midrule
Per-step reward $\phi(p_t) - \phi(p_{t-1})$ & --- & return $R + \phi(p_T) - \phi(1/2)$ & Prop.~\ref{prop:shaping} \\
\midrule
Verdict at a stopping time & --- & wrong with probability at most $\delta$ when read from the history posterior & Prop.~\ref{prop:stop-calibration} \\
\bottomrule
\end{tabular}
\end{table}

A one-step transport identity for the exponential-weights update underlies the accounting.
It splits the excess loss of each Bayesian update into a cost of the current uncertainty and a gain in description length (Theorem~\ref{thm:one-step}).
The transport identity specializes the adaptive-Bayes information accounting of \cite{balsubramani2026adaptive} to reasoning chains.
In its leading $\log\delta^{-1}$ term the multi-class result matches the classical fixed-confidence lower bounds \citep{chernoff1959sequential,kaufmann2016journal} as $\delta \to 0$, and the binary case matches Wald \citep{wald1947sequential}.
The inverse-square compute constant of the small-gap expansion is not new either.
\cite{chen2025provable} reach it from Hoeffding's inequality on a pairwise-comparison gap, on a different compute axis.
The expected stopping time of the majority-vote certificate of \cite{corderoencinar2025certified} scales approximately as the inverse square of the vote margin, with a clock that counts sampled answers.
For a binary PRM in the small-gap regime the expansion predicts a slope of $-2$ for chain length against the gap $\Delta$ on log-log axes.
The published test-time-compute scaling laws \cite{snell2024arxiv240803314,wu2024arxiv240800724,setlur2024arxiv241008146} measure accuracy against a budget and fit no such regression.
A reasoning evaluation can announce its target slope against the gap before the data are in; an accuracy-versus-budget curve fixes no prediction in advance.

\section{Related work}\label{sec:related-work}

Test-time-compute scaling laws measure accuracy against a budget \cite{snell2024arxiv240803314,wu2024arxiv240800724,setlur2024arxiv241008146}.
The best way to spend that budget depends on the difficulty of the prompt \cite{snell2024arxiv240803314}.
The compute-optimal allocation of \cite{snell2024arxiv240803314} fixes each prompt's budget in advance, where the allocator here divides one pooled budget among problems of differing difficulty.
\cite{wu2025whenmore} prove, for a model of accumulated per-step error, that the optimal chain length rises with task difficulty and falls with model capability, the signs that \eqref{eq:headline} predicts through $K$.
Budget forcing \cite{muennighoff2025s1} and length-controlled policy optimization \cite{aggarwal2025l1} fix a chain's length before the chain is read; the stop reads the length off the evidence.

Process-reward models score each step of a solution \cite{lightman2024international,uesato2022arxiv}, from human labels or from Monte Carlo estimates of each step's label \cite{wang2024arxiv231208935,luo2024arxiv240606592}.
The instruments here apply to any such source once the scorer is calibrated.
The progress bonus of meta reinforcement fine-tuning \cite{qu2025mrt}, built on the notion of progress of \cite{setlur2024arxiv241008146}, has the telescoping form of the dense reward in its own potential.
Budgeted inference across tasks has been cast as a knapsack whose costs come from a trained estimate \cite{zhao2026roi}.
Additional computation has been routed to the inputs where it is predicted to help most \cite{damani2024learning}.
The price here is a closed-form statistic of the scorer's own scores.
Allocation quality matters only when the budget binds \cite{hamri2026zebra}, and a greedy allocator's lead over uniform budgeting changes sign as the budget relaxes \cite{brown2026predictive}; condition \eqref{eq:slack} turns those observations into a check a reader can run.

The SPRT's expected stopping time goes back to \cite{wald1947sequential}, and the fixed-confidence theory of its multi-arm analogue to \cite{garivier2016optimal,kaufmann2016journal}.
Sequential stops for language-model compute mostly count samples or rounds: an SPRT-style stop over self-consistency samples \cite{lee2025consol}, an anytime-valid certificate for a majority vote \cite{corderoencinar2025certified}, and Wald's SPRT on a judge's per-round consensus scores in a multi-agent debate \cite{morandi2026sequential}. A margin-adversarial rule halts parallel self-consistency once the vote leader is safe under a bound on future vote movement \cite{chen2026mars}.
A sequential test on a process-reward model's per-step scores along one reasoning trace \cite{evaluator2025} counts the same steps as the stop here.
The reliability relations of \S\ref{sec:metering} are a century old \cite{spearman1904proof,spearman1910correlation,brown1910experimental}.
A between-query and within-query split of scored correctness sets a resampling budget for agentic evaluations \cite{mustahsan2025stochasticity}; the split here runs over the scorer's own scores and needs no labels.
Appendix~\ref{app:related-work} gives each comparison in full, with the routing, budgeting and probing literatures.

\section{Limits and outlook}\label{sec:discussion}\label{sec:conclusion}

The framework quantifies the cost of solving a problem conditional on its being solvable, which leaves the fraction of a workload that fails at any budget outside its reach (Appendix~\ref{sec:metering-limits}).
The reliability identity \eqref{eq:reliability} is a statement about a fixed process-reward model on a fixed workload.
On the data measured, a larger reward model raises or lowers the probe's reliability, and a wider spread of difficulty moves $\sigma_b^2$ either way, so a probe length is an operating point, measured anew for each workload (Appendix~\ref{sec:metering-limits}).
The live loop is measured on the $1.5$B generator on GSM8K only.

PRM training acquires an information-theoretic objective: the evidence rate over the prefix that a stopping rule will see, under the identity's hypothesis of a calibrated scorer.
A difficulty meter is worth building where the budget binds, where the workload shifts in a direction that its statistic explains, and where the probe takes a small share of the budget and supplies an ordering strong enough for that share.
Where those fail, the identity still prices a chain and, on raw scores, induces an ordering that ranks problems by cost; in a replay of the workload studied, measuring that ordering is not worth its cost.

\appendix
\appendixletterskipI
\appendixtitle

\def\evalmainpaper{}
\providecommand{\ifsupplement}{\iftrue}
\ifsupplement

\section{Empirical evaluation supplement}\label{sec:eval-supplement}

The sections below give the setup, the detailed readings behind the body's sections on the instruments, and the evaluations grouped by the instrument each supports: the stop, calibration, the meter, the allocator and the dense reward.
\ifdefined\evalmainpaper
\subsection{The real-chain substrate}\label{sec:eval-substrate}

We generate chain-of-thought on GSM8K and MATH with open base models (\texttt{Qwen2.5-1.5B} and \texttt{Qwen2.5-7B-Instruct}, eight chains per problem) and score every reasoning step with a public process-reward model (\texttt{Skywork-o1-Open-PRM-\allowbreak Qwen-2.5-1.5B}).
This caches a panel of ${\sim}62{,}000$ per-step rows over which the downstream ledger and controller studies run on CPU with no further model inference.
The panel is an open-model substrate on which the ledger's identities and their operational consequences can be measured directly.
A chain's correctness label is undecided when the stored data cannot grade the chain or when two grading routes disagree on its answer.
The panel stores each chain's extracted answer: the last number after the chain's last answer marker \texttt{\#\#\#\#}, or the last number of the chain when it has no marker.
On the cached panel $100$ of the $1{,}200$ GSM8K chains of \texttt{Qwen2.5-7B-Instruct} and $67$ of the $800$ chains of \texttt{Qwen2.5-1.5B} are undecided, each for an empty extracted answer.
Of the $800$ MATH chains $273$ are undecided, $103$ for an empty extracted answer and $170$ for a reference answer that is not a plain number.
Against such a reference the extracted number can be a fragment of the chain's answer, such as the denominator of a fraction.
Values on raw scores use the labels stored with the panel, which count all $440$ undecided chains wrong and mark wrong $16$ MATH chains that the labels defined here mark right.
On recalibrated scores, verdict accuracies, base rates and the recalibration itself use only the chains with a decided label.

Table~\ref{tab:empirical-definitions} collects the definitions of the quantities the real-chain experiments use, each in the words of the section named in its row.

\begin{table}[t]
\centering
\small
\caption{\textbf{Definitions of the quantities the real-chain experiments read.} Each entry repeats the defining sentences of the sections in the last column.}
\label{tab:empirical-definitions}
\begin{tabular}{p{0.15\linewidth}p{0.62\linewidth}p{0.15\linewidth}}
\toprule
Quantity & Definition & Section \\
\midrule
Step score & A process-reward model (PRM) is a function $r_{\rm PRM} : \cZ^{\le T} \to \R$ that emits $Y_t = r_{\rm PRM}(z_{\le t})$ at every step. In the loop the process-reward model scores each step on the prompt and that step's text alone. The stop converts the scorer's claimed rate, which is evidence only if the scorer is calibrated: the log-odds of each step's score must be that step's log-likelihood ratio. & \S\ref{sec:notation}, \S\ref{sec:exp-realm}, \S\ref{sec:exp-calibration} \\
\midrule
Increment $\xi_t$ & On raw scores the studies form $\xi_t$ from a step score $p_t$ in one of two ways. The scorer comparisons and the confidence-target sweep sum the step log-odds, $\xi_t = \log(p_t/(1-p_t))$; the ledger stop on the $350$-problem cached panel and in the live loop adds $\log 2p_t$ for a step scored $p_t$. The recalibration is a three-parameter map of each scorer's summed step log-odds, fit on the chain-level labels of each of two folds of problems, with every chain of a problem in one fold, and applied to the chains of the other. On the cached panel a held-out recalibration is fitted separately for each pair of generator and dataset, on one half of its problems, and applied to the other half. & \S\ref{sec:ledger}, \S\ref{sec:exp-calibration}, \S\ref{sec:metering} \\
\midrule
Initial odds & Let $\cM = \{H_{\rm corr}, H_{\rm wr}\}$ with prior $\pi_0 = (1/2, 1/2)$. The chain's evidence after $t$ steps is the cumulative log-likelihood ratio $\Lambda_t = \sum_{s \le t}\xi_s$. & \S\ref{sec:binary-prm}, \S\ref{sec:ledger} \\
\midrule
Evidence rate and its estimators & $K$ is the reward model's feedback strength per step, the rate at which its scores separate the two hypotheses; we call it the evidence rate. A probe of $m$ steps reads $\widehat K$, the mean over a chain's first $m$ scored steps of each score's relative entropy to a coin flip, $\KL(\mathrm{Bern}(p_t)\|\mathrm{Bern}(1/2))$. It prices the chain at about $A_\delta/\widehat K$ steps, the leading term of \eqref{eq:headline} when each score is read as the probability $p_c$ of \eqref{eq:prm-binary}. In the confidence-target sweep the rate is estimated on the stopped prefix itself, so the information a chain holds when it stops is its evidence, which is $A(\delta)$ plus an overshoot by construction; the quantity measured is that overshoot. & \S\ref{sec:notation}, \S\ref{sec:metering}, \S\ref{sec:exp-delta-sweep} \\
\midrule
Stopping rule & The stop halts the chain at the first step $T^\star$ at which $|\Lambda_t|$ reaches the Wald boundary $A_\delta := \log((1-\delta)/\delta)$ of a confidence target $1-\delta$. Its verdict is the sign of the evidence. A censored chain, one that ends before its evidence reaches the boundary, counts at its length in the mean stopping step and takes the sign of its final evidence as its verdict. & \S\ref{sec:ledger}, \S\ref{sec:exp-calibration} \\
\midrule
Target event & The two hypotheses concern the answer that the chain writes when it ends, on its own or at the generation cap. Under $H_{\rm corr}$ that answer is graded correct against the reference answer; under $H_{\rm wr}$ it is not. Verdict accuracy is the share of chains whose stop verdict, correct or incorrect, matches the final answer's correctness. Where only the steps read up to the stop are counted, cost counts the steps read by the stop until it accepts a chain whose final answer is correct. A chain's correctness label is undecided when the stored data cannot grade the chain or when two grading routes disagree on its answer. & \S\ref{sec:ledger}, \S\ref{sec:exp-calibration}, \S\ref{sec:supp-metering}, \S\ref{sec:eval-substrate} \\
\midrule
Compute unit & A reasoning trajectory $z_{1:T} = (z_1, \dots, z_T) \in \cZ^T$ is a sequence of reasoning steps produced by a language-model policy $\pi_\theta(z_t \mid q, z_{<t})$. Each chain whose answer the stop takes is a \emph{committed} chain, and a reading counts it either in full or up to the stop. & \S\ref{sec:notation}, \S\ref{sec:metering} \\
\bottomrule
\end{tabular}
\end{table}

\subsection{Baselines and metrics}\label{sec:eval-baselines}

\paragraph{Baselines.}
\emph{Outcome-reward only} uses no mid-chain PRM and fixes the chain length at $T = T_{\max}$, with the terminal-correctness label as payoff,
so $\E[T^\star]_{\rm outcome} = T_{\max}$ at budget cost $N \cdot T_{\max}$.
\emph{Best-of-$N$} generates $N$ chains of fixed length $T_{\rm bn}$ and takes the highest-PRM-scoring one, at total cost $N T_{\rm bn}$.
\emph{Fixed-length CoT} runs a single chain of fixed length $T_{\rm fl}$ per problem, scored on its terminal classification;
it is predicted \emph{worse} than greedy-SPRT under heavy-tailed $\Delta_i$.
\emph{Fixed-budget uniform} allocates $B/N$ tokens uniformly with no PRM signal, and is the lower bound on outcome-reward TTC.
\emph{Greedy-SPRT}, the two-phase strategy of \S\ref{sec:online-ttc},
estimates the rates that are given in advance to the greedy oracle of Proposition~\ref{prop:ttc-knapsack}; Theorem~\ref{thm:online-ttc-tight} bounds the strategy's spend above each problem's oracle price $T_i^\star$.

\paragraph{Metrics.}
The mean chain length $\E[T^\star]$, broken down by PRM gap $\Delta$ and number of classes $N$, is compared against the Wald prediction $A/K$.
The binary-PRM table of \S\ref{sec:exp-d1} also lists $A/(2\Delta^2)$, which by Pinsker's inequality is an upper bound on $A/K$ at every gap.
The regression slopes $\hat s_\Delta := \mathrm{slope}(\log\E T^\star, \log\Delta)$ and $\hat s_K := \mathrm{slope}(\log\E T^\star, \log K)$ are predicted $-2$ and $-1$ respectively.
The stopping-time error rate $P(\text{wrong} \mid H_{\rm corr})$ across the $\Delta$-grid is predicted to sit below $\delta/(1-\delta) = 0.05/0.95 \approx 0.0526$.
Solved-fraction-vs-budget curves give, for each strategy across budgets $B$, the fraction of problems solved at the $1-\delta$ confidence target.
Theorem~\ref{thm:online-ttc-tight} bounds the two-phase strategy's excess token spend \eqref{eq:online-excess} by $\widetilde O(\sqrt{NB})$.
The allocation stage records only the realized solved-count regret (the oracle's realized solved count minus the policy's), which no result of the paper predicts.
The population-shape stage (\S\ref{sec:exp-d9}) regresses that regret on the bound's rate expression; its slope is not a rate between the two denominations.

\subsection{A summary of the real-chain findings}\label{sec:eval-real-summary}

On open base models (Qwen2.5-1.5B/7B) scored by a public PRM, the intrinsic-time profile is front-loaded ($34$--$53\%$ of intrinsic time in the first tenth of steps).
The one-step ledger is an algebraic identity that holds on every input.
Its reproduction on these chains checks the code; it does not test the chain-length identity.
The allocation values below come from the cached panel of $350$ problems, read as in \S\ref{sec:metering-bindingness}: undecided chains, which have no correctness label, are read as wrong, and values with them read as right follow in parentheses.
On that reading, allocating a fixed compute budget by the ledger's information rate beats uniform allocation at every budget tested, from $B/N = 4$ to $40$.
Its lead over an equally-probed uniformly random priority order can be positive only where the budget binds.
At $B/N \in \{4,6,8\}$ its lead over that order, taken against the order's mean over $10{,}000$ permutations, is $+0.006$, $+0.017$ and $+0.017$ ($+0.008$, $+0.034$ and $+0.018$ with undecided chains read right), with an interval excluding zero only at $B/N = 6$ with undecided chains read right.
At $B/N = 12$ the lead is $+0.003$ ($+0.017$ with undecided chains read right), and by $B/N = 24$ ($40$) every priority order, random included, funds every solvable problem and reaches the oracle's $0.454$ ($0.526$), while uniform allocation reaches $0.240$ ($0.363$).
At a budget with non-negative slack \eqref{eq:slack}, an allocation comparison measures only the scheduling discipline, so a comparison run at a single budget must report that budget's slack.
Against an unprobed random order at equal total spend the ledger's order loses at every binding budget tested (\S\ref{sec:allocator}).
A live generate-score-stop loop spends $69\%$ fewer tokens on 1.5B/GSM8K than a fixed-length baseline charged the longest of eight chains generated in one batch (\S\ref{sec:exp-realm}).
Two reward models of one family scoring the same chains fix which rate the identity means: the larger scorer's evidence per step is higher and its chains stop later, and the identity transports across scorers only on the prefix rate the rule sees (\S\ref{sec:exp-two-prm}).
On raw scores at $\delta = 0.05$ two further families stop after $1.4$ and $2.3$ steps on average, $0.08$ and $0.10$ above the majority class, with $0.06$ and $0.11$ of their chains censored.
A three-parameter recalibration of their summed step log-odds on the chain-level labels of the other fold's problems lifts the stop's verdict accuracy, mostly by running the chain out (\S\ref{sec:exp-scorer-families}, \S\ref{sec:exp-stop-rules}, \S\ref{sec:exp-calibrated-stop}).
Fine-tuning the generator on the identity's dense reward raises the terminal scores of scorers from three families with half again as many tokens and no resolved gain in greedy accuracy over outcome-only training, while the outcome reward alone shortens the chains. The token-efficiency gain reported for progress-shaped training does not appear for the step-score progress reward trained here (\S\ref{sec:dense-shaping}, \S\ref{sec:exp-dense-reward}).
Like the dense reward, a terminal bonus alone lengthens the chains and raises the training scorer's terminal score, with no resolved gain in greedy accuracy over outcome-only training.
The return drives the longer chains.

\subsection{The experiments in brief}\label{sec:experiments}\label{sec:supp-overview}

The experiments measure the rate at which public process-reward models find evidence on real reasoning chains and test what the evidence time built on that rate predicts.
\texttt{Qwen2.5-1.5B} and \texttt{Qwen2.5-7B-Instruct} generate chain-of-thought on GSM8K and MATH, with every step scored by a public process-reward model.
Most allocation studies run on a cached panel of these generations: $350$ problems, $250$ from GSM8K and $100$ from MATH, with eight chains each.
A second corpus of $6{,}400$ chains from the smaller model, scored by four public reward models, carries the scorer comparisons.
The probe of \S\ref{sec:metering} reads $\widehat K$, the mean relative entropy of the step scores to a coin flip over a chain's first few scored steps, so the chain can be priced at about $\log((1-\delta)/\delta)/\widehat K$ steps before it is run in full.
A label-free bound on the probe's fidelity to $K$ sets a floor on the probe length for a target fidelity.
On raw scores at $\delta = 0.05$ a $10$-step probe and the rate over all of a problem's chains both rank problems by cost (\S\ref{sec:metering-reliability}).
Under the held-out recalibration of \S\ref{sec:exp-calibration} at $\delta = 0.2$, counting each committed chain in full, neither ranks the pooled problems by cost, though both do among problems that share a recalibration fit (\S\ref{sec:metering-reliability}).
The one-step intrinsic-time identity holds on every chain of the cached real-LM panel: the implementation-correctness check that licenses the accounting.
The realized intrinsic-time profile is \emph{front-loaded}: the first tenth of reasoning steps accounts for $35\%$ of the cumulative intrinsic time on the grade-school set and $53\%$ on the competition set.
The front-loading comes from the posterior saturating.
The scorer's per-step signal is nearly flat along the chain (Appendix~\ref{sec:eval-levelcross-vs-meanrate-meter}).
Mean emitted chain length, the number of steps written by the generator, grows with difficulty ($17.7$ steps on GSM8K, pooled across the two generator configurations, against $33.8$ for 7B on MATH).
By generator, the mean emitted GSM8K chain length is $21.9$ steps for 7B ($1{,}200$ chains) and $11.4$ for 1.5B ($800$ chains).
The ledger stop, the InfoSat stop of \S\ref{sec:algorithm}, halts a chain once its evidence $|\Lambda_t|$ reaches $A_\delta$.
On the cached panel the rule is applied to the prefix scores $r_{\rm PRM}(z_{\le t})$ of \S\ref{sec:notation}.
In the live loop of \S\ref{sec:exp-realm} it is applied to a score of each step given the prompt and that step's text alone.
On raw scores, a step scored $p_t$ adds $\log 2p_t$ to the evidence in both settings, while the scorer comparisons and the confidence-target sweep sum the step log-odds $\log(p_t/(1-p_t))$.
Appendix~\ref{sec:synthetic-checks} gives the checks of the theorems on simulated data.
\S\ref{sec:eval-substrate} and \S\ref{sec:eval-baselines} give the setup, the baselines and the metrics.

\fi

\section{The stop on real chains}\label{sec:supp-identity}

These evaluations measure the evidence that real chains gather and the stops that the evidence time assigns them.

\ifdefined\evalmainpaper

\subsection{The stop: detailed readings}\label{sec:supp-stop-readings}

\begin{figure}[t]
\centering
\includegraphics[width=\linewidth]{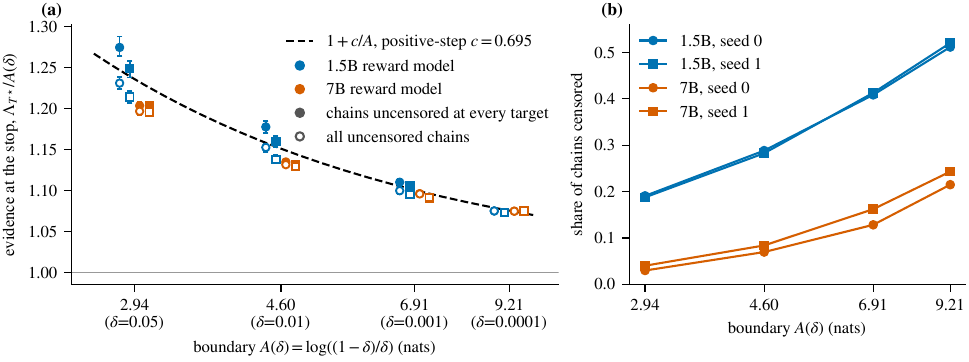}
\caption{\textbf{On real chains the ratio of the evidence at the stop to the confidence boundary falls toward one as the target tightens.} (a) The evidence at the stop over the boundary, $\Lambda_{T^\star}/A(\delta)$, against $A(\delta)$ at four values of $\delta$ from $0.05$ to $10^{-4}$, for the $1.5$B and $7$B reward models and each seed. The ratio is a mean over the uncensored chains that stop at the upper boundary. It is at least one by construction. Its excess over one measures the overshoot. Filled markers average the upward crossings among the chains uncensored at every target. The dashed curve is $1 + c/A$ at $c = 0.695$, a statistic of the positive score increments. (b) Share of chains censored at each boundary. Bars are bootstrap intervals.}
\label{fig:delta-sweep}
\end{figure}

\paragraph{The confidence target on real chains.}
Checks of \eqref{eq:headline} on real chains usually fix $\delta$ and vary the problem.
Sweeping $\delta$ from $0.05$ to $10^{-4}$ instead measures the overshoot, the amount by which the evidence at the stop passes the boundary $A(\delta) = \log((1-\delta)/\delta)$ (Figure~\ref{fig:delta-sweep}).
The rate in this check is estimated on the stopped prefix itself, so the realized information at the stop is the evidence $\Lambda_{T^\star}$, whose ratio to the boundary is at least one by construction.
The ratio is averaged over the uncensored chains that stop at the upper boundary; chains that stop at the lower boundary are excluded (Appendix~\ref{sec:exp-delta-sweep}).
On a cached panel of $5{,}600$ chains per scale and seed, at two scales over two seeds, the ratio falls toward one as the boundary grows, from $1.23$ at $\delta = 0.05$ to $1.075$ at $\delta = 10^{-4}$ on the smaller scale at one seed.
Each scale pairs a generator with a reward model of its family, \texttt{Qwen2.5-1.5B} with the Skywork $1.5$B process-reward model and \texttt{Qwen2.5-Math-7B-Instruct} with the Skywork $7$B one, so the generator changes with the reward model.
Averaging the implied overshoot $(\text{ratio} - 1)\,A(\delta)$ over the $16$ combinations of scale, seed and target gives $0.650$ nats, with a standard deviation of $0.042$.
The censored share rises from $0.19$ to $0.51$ on the smaller scale as $\delta$ shrinks.
The censored set is the slow tail, so the analysis also restricts to the chains uncensored at every target and averages their upward crossings.
The decline survives that restriction.
On those crossings the implied overshoot averages $0.690$ nats, with a standard deviation of $0.070$.
The overshoot is a property of the scores on these chains.
Its proximity to $\log 2$ is a coincidence of that distribution (Appendix~\ref{sec:exp-delta-sweep}).

\paragraph{The exact-identity yardstick.}
The simulated chains of Figure~\ref{fig:scorers-certify}b, on which the identity holds exactly, have i.i.d.\ Gaussian increments with each real chain's spread and its mean shrunk toward the mean of the problem's chains that drift the same way.

\paragraph{The certificate and the answer.}
The accuracies of \S\ref{sec:exp-certificate} are taken over all $6{,}400$ chains, with an answer that does not match the reference counted wrong.
Under the decided correctness label of Appendix~\ref{sec:exp-stop-rules}, the answer at the natural end is right on $0.583$ of the $6{,}271$ decided chains.

\fi

\subsection{Intrinsic-time profiles and the stopping rule}\label{sec:supp-ledger}

\paragraph{The intrinsic-time profile of real reasoning chains against difficulty.}
\label{sec:eval-intrinsic-time-ledger-real-reasoning-at-scale}
We generate chain-of-thought on GSM8K and MATH with \texttt{Qwen2.5-1.5B} and \texttt{Qwen2.5-7B-Instruct}
(temperature $0.8$, top-$p$ $0.95$, eight chains per problem) and score every reasoning step with a real process-reward model,
\texttt{Skywork-o1-Open-PRM-Qwen-2.5-1.5B}, loaded through its documented value-head interface.
Sampling also uses each model's default decoding settings in the Hugging Face \texttt{transformers} library.
These add a top-$50$ truncation for \texttt{Qwen2.5-1.5B} and a top-$20$ truncation with a repetition penalty of $1.05$ for \texttt{Qwen2.5-7B-Instruct}.
The exact one-step intrinsic-time identity \eqref{eq:one-step-id}--\eqref{eq:Qt} holds on every chain of the cached panel: the implementation-correctness gate that licenses the accounting.
The realized intrinsic-time profile $\{Q_t^{\mathrm{CoT}}\}$ is \emph{front-loaded}: the first decile of reasoning steps accounts for $35\%$ of the cumulative intrinsic time on GSM8K and $53\%$ on MATH.
Accrual concentrates in the early deciles and declines over the chain with local departures. The ninth decile exceeds the eighth on both panels. On MATH the sixth decile also exceeds the fifth.
Mean emitted chain length, the number of steps written by the generator, grows with problem difficulty, $17.7$ steps on GSM8K against $33.8$ on MATH, so the intrinsic-time accounting is not a degenerate short-chain artifact at scale.
The GSM8K value is pooled over the two generators.
By generator, mean emitted chain length is $21.9$ steps for \texttt{Qwen2.5-7B-Instruct} ($1{,}200$ chains) and $11.4$ for \texttt{Qwen2.5-1.5B} ($800$ chains), as shown in Table~\ref{tab:eval-intrinsic-time-ledger-real-reasoning-at-scale}.

\begin{table}[t]
\centering
\small
\caption{\textbf{On the cached real-LM panel the intrinsic-time profile is front-loaded and mean emitted chain length grows with difficulty.} Real-LM intrinsic-time panel, generated by three real-LM configurations with every reasoning step scored by a real PRM. The columns $\overline{\mathrm{len}}$ and $\overline{\Tau}$ are the mean emitted chain length and the mean over chains of the total intrinsic time $\Tau_T^{\rm CoT}$. The pooled GSM8K row is split by generator in the two indented rows, for chain count, mean length and first-decile share. The one-step ledger, an algebraic identity, reproduces on every chain, a check of the code. No chains were censored or fell back to a surrogate scorer.}
\label{tab:eval-intrinsic-time-ledger-real-reasoning-at-scale}
\begin{tabular}{llccccc}
\toprule
Base LM & Data & Chains & $\overline{\mathrm{len}}$ & $\overline{\Tau}$ & 1st-decile $Q$ share & positivity \\
\midrule
Both generators (pooled) & GSM8K & $2000$ & $17.7$ & $0.168$ & $0.350$ & $0.988$ \\
\quad Qwen2.5-7B-Instruct & GSM8K & $150\times8$ & $21.9$ & -- & $0.339$ & -- \\
\quad Qwen2.5-1.5B & GSM8K & $100\times8$ & $11.4$ & -- & $0.361$ & -- \\
Qwen2.5-7B-Instruct & MATH & $100\times8$ & $33.8$ & $0.143$ & $0.526$ & $0.971$ \\
\bottomrule
\end{tabular}

\end{table}

%
%
%

\subsection{The confidence target on real chains}\label{sec:exp-delta-sweep}

The other real-data checks on the chain-length identity compare stopping times with evidence rates at a fixed confidence target, so they test the denominator: whether chain length tracks $1/K$. The numerator $A(\delta) =
\log((1-\delta)/\delta)$ has been exercised only on synthetic chains. Sweeping $\delta$ from $0.05$ to $10^{-4}$ instead measures the overshoot at the stop.
The substrate is a cached panel of $5{,}600$ chains per scale-seed combination, at two scales over two seeds, $22{,}400$ chains in total.
Each scale pairs a generator with a process-reward model of its family, Qwen2.5-1.5B with the Skywork $1.5$B model and Qwen2.5-Math-7B-Instruct with the Skywork $7$B model, so the generator changes with the reward model.
The rate here is estimated on the stopped prefix itself, so the information a chain holds when it stops is its evidence, which is $A(\delta)$ plus an overshoot by construction; the quantity measured is that overshoot.

Table~\ref{tab:delta-sweep} reports the ratio $\Lambda_{T^\star}/A(\delta)$ of the evidence at the stop to the boundary, averaged over the uncensored chains that stop at the upper boundary.
The ratio is at least one by construction.
It falls monotonically toward one as $\delta$ shrinks and the boundary grows.
Averaging the implied overshoot $(\text{ratio} - 1)\,A(\delta)$ over the $16$ combinations of scale, seed and target gives $0.690$ nats on the lower block, with a standard deviation of $0.070$.
Over all uncensored chains the average is $0.650$, with a standard deviation of $0.042$.

The censored share rises from $0.19$ to $0.51$ on the smaller rung as $\delta$ shrinks, and the censored set is the slow tail, so the per-target cohorts are not the same chains and a declining ratio could be composition drift.
Restricting to the chains uncensored at every target removes the slow tail from every target; the decline survives, and the implied constant moves from $0.650$ to $0.690$, which is the direction dropping a slow tail predicts.
Beyond the censoring, the analysis also drops every chain whose estimated drift over the stopped prefix is nonpositive: $50.6$--$61.6\%$ of uncensored chains per target on the 1.5B rung and $12.6$--$17.0\%$ on 7B, so the certified population is the upward-crossing chains.
Which chains cross upward changes with the target, so the averaged set of the lower block still changes from target to target.

A reference value for the constant comes from the score increments alone, without the stopping times or the boundaries.
It is the positive-step statistic $\E[\xi^2\mid\xi>0]/(2\E[\xi\mid\xi>0])$ over the cached scores' positive log-likelihood-ratio steps.
That restriction discards $55.7$--$57.2\%$ of increments on the 1.5B rung, whose overall mean drift is negative, and $21.7$--$23.3\%$ on 7B.
The statistic is $0.6949$, with a standard deviation of $0.0320$ across the four cells.
It is not the renewal-theory limit of the overshoot, since the steps take both signs.
The overshoot is a property of the score distribution on these chains.
Its proximity to $\log 2 = 0.6931$ is a coincidence of that distribution and is no constant of the framework.

\begin{table}[t]
\centering
\caption{\textbf{On real chains the ratio of the evidence at the stop to the boundary falls toward one as $\delta$ goes from $0.05$ to $10^{-4}$.} Ratio $\Lambda_{T^\star}/A(\delta)$ of the evidence at the stop to the boundary, averaged over the uncensored chains that stop at the upper boundary. The ratio is at least one by construction. A ratio of one would mean no overshoot. Parenthesized values are the censored share dropped at that target; the lower block restricts to the chains uncensored at every target.}
\label{tab:delta-sweep}
\small
\begin{tabular}{lcccc}
\toprule
Cell & $\delta=0.05$ & $0.01$ & $0.001$ & $0.0001$ \\
\midrule
\multicolumn{5}{l}{\emph{All uncensored chains (censored share dropped in parentheses)}} \\
1.5B, seed 0 & 1.231 (0.19) & 1.153 (0.29) & 1.100 (0.41) & 1.075 (0.51) \\
1.5B, seed 1 & 1.215 (0.19) & 1.138 (0.28) & 1.095 (0.41) & 1.073 (0.52) \\
7B, seed 0 & 1.197 (0.03) & 1.132 (0.07) & 1.096 (0.13) & 1.075 (0.21) \\
7B, seed 1 & 1.196 (0.04) & 1.130 (0.08) & 1.092 (0.16) & 1.075 (0.24) \\
\midrule
\multicolumn{5}{l}{\emph{Chains uncensored at every target}} \\
1.5B, seed 0 & 1.275 & 1.178 & 1.110 & 1.075 \\
1.5B, seed 1 & 1.249 & 1.160 & 1.105 & 1.073 \\
7B, seed 0 & 1.204 & 1.135 & 1.096 & 1.075 \\
7B, seed 1 & 1.203 & 1.131 & 1.091 & 1.075 \\
\bottomrule
\end{tabular}

\end{table}

One measurement hazard inverts the reading.
The cache carries a per-chain field named for a per-step relative entropy.
It holds the relative entropy of the score to a coin flip, where the stopping rule accumulates the gap between the correct and incorrect hypotheses.
Using it puts the ratio near $0.17$ and reads as a 6-fold failure of the identity.
The drift that belongs in the denominator is the mean of the log-likelihood-ratio increments the stopping rule itself sums.

\subsection{Two scorers on the same chains}\label{sec:exp-two-prm}

The identity prices a chain by the evidence rate of the model scoring it, and the discussion draws the corollary that a process-reward model should be trained to raise that rate.
Every real-chain check so far pairs one scorer with one generator, so a comparison across scorers is confounded by the chains being scored.
Here $200$ GSM8K problems with $16$ sampled chains each are generated once on a $1.5$B base model per seed, over two seeds, and every reasoning step is scored by two process-reward models of one family, at $1.5$B and at $7$B parameters, on the same $6{,}400$ chains.
The chains are sampled at temperature $0.8$ and top-$p$ $0.95$, with the default top-$50$ truncation of the Hugging Face \texttt{transformers} library.
The only thing that changes between the two legs is the scorer.
The prediction is that the two stopping times differ in inverse proportion to the two evidence rates, and that after conditioning on the rate the identity of the scorer adds nothing.

Both readings use disjoint chains, so the rate is never estimated on the steps consumed by the stopping rule: the rate comes from the even-indexed chains of a problem and the stopping time from the odd-indexed ones.
A regression across problems of the log-ratio of stopping times on the log-ratio of the stopping times predicted from the rates has slope one under the identity, and a pooled regression of the log stopping time on the rate's prediction with an indicator for the larger scorer has indicator zero.
Both estimators read off their nominal values on finite chains, the slope below one and the indicator above zero.
Each reading is therefore judged against a yardstick: an exact-identity world with independent Gaussian increments matched chain by chain to the observed increment spread and length, run through the identical estimator.
Each chain's increment mean enters shrunk toward the mean of the problem's chains that drift the same way, so that the spread of drifts across the yardstick's chains is not widened by the sampling noise of a short chain's mean.
On a synthetic world where the identity holds by construction, the yardstick reproduces the world's own slope to within $0.02$ at these chain lengths.

Pooled over both seeds and read on the raw scores, the $1.5$B scorer stops at a mean of $5.15$ steps (median $4$) with $0.235$ of chains censored, and the $7$B scorer at $5.88$ (median $5$) with $0.287$ censored.
Their chain-average rates are $0.807$ and $1.006$ nats per step and their evidence per step $1.00$ and $1.13$ nats; over the stopped prefix the rates are $0.897$ and $0.864$.
The late-to-early evidence ratio is $1.08$ for the smaller scorer and $1.51$ for the larger, and their verdict accuracies on stopped chains are $0.663$ and $0.740$.
The larger scorer's chain-average rate is higher, yet its chains stop later, by $27\%$ on the mean per-problem ratio.
At the chain-average rate the identity fails on two of the three counts.
The transport slope is $0.549$ (BCa $95\%$ interval $[0.48, 0.62]$) against the yardstick's $0.686$.
The share of problems on which the scorer predicted to stop faster is also the faster-stopping one is $0.733$ $[0.687, 0.774]$ against $0.764$; the interval contains the yardstick, so this count does not fail.
And the residual effect of the larger scorer is $+0.143$ $[0.106, 0.180]$ in $\log T^\star$ against the yardstick's $+0.020$, so its chains run $13\%$ longer than an exact identity with its own measured increments would produce.

Figure~\ref{fig:two-prm-profile}(a) shows the cause.
The smaller scorer's evidence per step is flat in chain depth, at $0.93$ nats.
The larger scorer's rises from $0.72$ nats at the second step to $1.22$ at the twelfth, while the rule stops at a median of four to five steps, where that scorer's evidence is still below its chain average.
The chain-average rate is the wrong quantity for a rule that stops early; the right one is the running average through the stopping time, the rate of Theorem~\ref{thm:non-iid}.
Reading the rate on a prefix of $\tau$ steps instead, a post hoc analysis, moves the estimators toward the yardstick (panel (c)).
At $\tau = 4$ the transport slope is $0.605$ $[0.530, 0.671]$ against a yardstick of $0.649$, the ordering agreement $0.746$ $[0.701, 0.786]$ against $0.729$, and the residual scorer effect $+0.052$ $[0.016, 0.088]$ against $+0.020$.
The residual grows back monotonically as the horizon lengthens toward the chain average.

\begin{figure}[t]
\centering
\includegraphics[width=\linewidth]{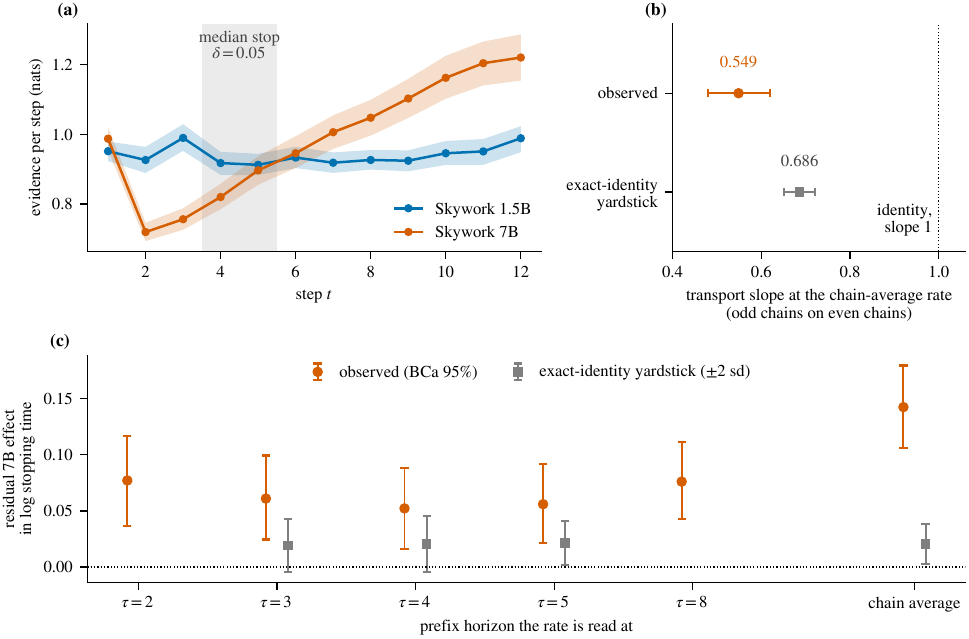}
\caption{\textbf{The larger scorer's evidence ramps with chain depth, so the chain-average rate overstates the evidence seen by the stopping rule.} Reading the rate on the prefix used by the rule restores the identity across scorers. (a) Evidence per step $\E|\xi_t|$ by depth for the two scorers, with bootstrap intervals over problems; the band marks the median stopping time. (b) Paired transport on disjoint chains at the chain-average rate: the slope across problems of the log-ratio of stopping times on odd chains against the log-ratio of the stopping times predicted from the rates on even chains, with its BCa interval. Beside it are the exact-identity yardstick (mean and two standard deviations) and the identity slope $1$. (c) Residual effect of the larger scorer in $\log T^\star$ against the prefix horizon the rate is read at, with BCa intervals over $400$ problem draws and the yardstick's value at $\tau = 3$, $4$ and $5$ and at the chain average.}
\label{fig:two-prm-profile}
\end{figure}

The corollary survives with its rate redefined.
The quantity a process-reward model should be trained to raise is the evidence rate over the prefix a stopping rule will see, and a scorer whose evidence sharpens with depth stops later than its chain-average rate promises, however accurate its verdicts.
The two scorers stop on opposite sides of the boundary on $26\%$ of the chains both stop, so a larger rate makes a scorer faster and does nothing to make two scorers agree.
And the scope is two sizes of one reward-model family on one generator at $1.5$B scale.

\subsection{The front-loaded increment and the flat relative entropy to a coin flip}\label{sec:supp-levelcross}

\paragraph{The front-loaded posterior increment against the flat relative entropy to a coin flip.}
\label{sec:eval-levelcross-vs-meanrate-meter}
Of two per-step profiles of a reasoning chain, one is front-loaded and one is nearly flat.
The posterior increment $Q_t$ of \eqref{eq:Qt} delivers $39.5\%$ of a chain's total in the first decile of its steps against a uniform $10\%$.
Its per-problem ratio of first-third to last-third mass, averaged over problems, is $1.6 \times 10^{4}$.
That mean is carried by a few problems whose posterior saturates and leaves almost no mass in the last third, so the decile shares of Table~\ref{tab:eval-levelcross-profile} describe the profile better.
The relative entropy of each step's score to a coin flip, $K_t = \KL(\mathrm{Bern}(p_t)\|\mathrm{Bern}(1/2))$, is nearly flat.
Its decile shares depart from uniform by at most $0.028$.
The same averaged ratio is $1.13$ for it, with an interval of $[1.06, 1.21]$.
Its slope against normalized chain position is $-0.0017$, with an interval of $[-0.013, +0.010]$ covering zero.
Table~\ref{tab:eval-levelcross-profile} gives both profiles.

The two behave differently because they measure different things.
With a uniform prior over the two hypotheses the posterior after $t$ steps is $\pi_{t+1} = \sigma(\Lambda_t)$,
so evidence accumulating in either direction drives $\pi_t$ toward a boundary.
$Q_t$ is the posterior's mixability gap and must vanish as $\pi_t$ saturates,
however much information the step supplies; $K_t$ has no such dependence.
Stratifying every step by the saturation $|\pi_t - 1/2|$ of the posterior it acted on separates the predictions cleanly.
Across saturation terciles the mean $Q_t$ falls from $0.0182$ to $0.0035$ to $0.00003$, a collapse by a factor of $586$ with non-overlapping intervals.
The mean $K_t$ over the same terciles does not fall at all: it runs $0.099$, $0.127$, $0.186$.
The apparent exhaustion of information late in a chain is the posterior saturating; the reward model does not go quiet.

Corollary~\ref{cor:level-cross} replaces the $A/\bar K$ reading of \eqref{eq:Tstar} with the level-crossing time of the cumulative process. That time is the sharper object precisely when the per-step gap is not a clean constant.
The prediction here is that a crossing statistic read off a short probe will not beat the mean of $K_t$ read off the same probe.
Table~\ref{tab:eval-levelcross-headtohead} tests it at matched probe cost, with every meter computed from the same probe steps and every problem scored on chains withheld from the probe.

\begin{table}[t]
\centering
\small
\caption{\textbf{The posterior increment is strongly front-loaded across position deciles while the scores' relative entropy to a coin flip is nearly flat.} Share of a chain's total paid in each position decile, averaged over problems, against a uniform reference of $0.100$.}
\label{tab:eval-levelcross-profile}
\begin{tabular}{lcccccccccc}
\toprule
decile & $1$ & $2$ & $3$ & $4$ & $5$ & $6$ & $7$ & $8$ & $9$ & $10$ \\
\midrule
$Q_t$ & $0.395$ & $0.179$ & $0.121$ & $0.079$ & $0.055$ & $0.048$ & $0.034$ & $0.027$ & $0.030$ & $0.032$ \\
$K_t$ & $0.128$ & $0.101$ & $0.100$ & $0.096$ & $0.090$ & $0.104$ & $0.099$ & $0.092$ & $0.099$ & $0.090$ \\
\bottomrule
\end{tabular}

\end{table}

On the cached panel's $350$ problems, with each committed chain counted in full, the comparison depends on the reading. On raw scores at $\delta = 0.05$ every paired interval on cost contains zero, but the signed cumulative statistic $S_m/A$ ranks solvability better than the mean rate, with a paired interval that excludes zero, in three of the four combinations of probe depth (five or $10$ steps) and treatment of undecided chains. Under the held-out recalibration at $\delta = 0.2$, at the same two probe depths, the crossing indicator and $S_m/A$, both read on a walk that starts at the recalibration's intercept, rank cost better than the mean rate by $0.38$ to $0.49$ in absolute rank correlation, pooled across the three model-and-subject groups. That gain separates the three groups, since one intercept is fitted for each group and fold. Without the intercept $S_m/A$ is level with the mean rate. The cached panel's $350$ problems of Table~\ref{tab:eval-levelcross-headtohead} are read on raw scores at $\delta = 0.05$, with cost counted as the steps spent by the stop on the withheld chains.
There, no crossing statistic beats the mean rate on cost at the probe depths tabulated, while the signed cumulative statistic $S_m/A$ ranks solvability better than the mean rate at $10$ and $40$ steps, with paired intervals that exclude zero.
Against the cost to accept a chain whose final answer is correct, the signed cumulative statistic $S_m/A$ is nominally ahead at the two shorter probe depths: $-0.480$ against $-0.457$ at a five-step probe, and $-0.536$ against $-0.492$ at ten.
The paired interval on the difference covers zero in both cases, at $[-0.068, 0.140]$ and $[-0.066, 0.157]$.
On those problems the cumulative statistic $\sum_{t \le m} K_t$ is indistinguishable from the mean rate at a five-step probe, at $-0.489$ against $-0.457$ with an interval of $[-0.022, 0.116]$.
That indistinguishability is structural: on a probe of fixed length the sum is the mean times the step count, so the two induce the same ranking wherever the probe is not truncated.
The cheapest crossing proxy, whether the probe chain crossed the boundary within the probe, is worse than the mean rate by $0.383$ with an interval of $[-0.536, -0.235]$; at a five-step probe almost no chain has crossed, so the indicator is nearly constant and induces no ordering.

On the solvability channel, on raw scores, most problems unsolvable on their withheld chains are ones in which a wrong chain is driven past $+A$ first by the process reward, so the walk commits to that chain's wrong answer.
On the cached panel's $350$ problems under the held-out recalibration at $\delta = 0.2$, most of those unsolvable on their withheld chains never reach $+A$ on any of those chains.
On the cached panel's raw scores every meter is weakest on this channel, except the crossing indicator at the five-step probe, which is nearly constant there.
At the five-step probe, the mean rate ranks solvability at $0.161$ with an area under the curve of $0.593$. Against the mean rate, every paired interval of a cumulative or crossing variant at that probe contains $0$ on the $350$ problems of Table~\ref{tab:eval-levelcross-headtohead}, and the paired difference largest in magnitude is $-0.066$. On the same problems, at the same probe on raw scores, $S_m/A$ ranks solvability above the mean rate with undecided chains counted correct, at an area under the curve of $0.723$ against $0.634$, and its paired interval excludes zero; with them counted wrong the paired interval contains zero.
Predicting the unrecoverable share is easy.
Identifying the unrecoverable problems from the process-reward model's scores is weak but not absent.
On the cached panel's $350$ problems a leave-one-out fit of each meter recovers a total unrecoverable share of $0.440$ against a realized $0.440$, which is the base rate reproduced through the intercept and not discrimination earned by the meter.
The cached panel's $350$ problems fall into three model-and-subject groups.
Under the held-out recalibration at $\delta = 0.2$, at probes of five and $10$ steps and with undecided chains counted wrong, statistics free of the recalibration's intercept rank the problems unsolvable on their withheld chains at an area under the curve of $0.65$ to $0.66$ pooled over those groups.
At those probes, with that intercept, the signed cumulative statistic reaches $0.80$ to $0.85$ pooled, with undecided chains counted either way, a gain that separates the three groups, since one intercept is fitted for each group and fold.
Right-censoring accounts for part of the unrecoverable mass.
Each chain was capped at $512$ new tokens.
The cached panel did not record which chains reached that cap.
In a separate run with the same generators, grade-school prompt and cap, $145$ of the larger generator's $800$ grade-school chains reached the cap, and none of those that ended on their own ran past $44$ steps.
On raw scores at $\delta = 0.05$, $14$ of the $154$ problems unsolvable on their withheld chains hold a grade-school withheld chain from that generator longer than $44$ steps, so cut at the cap and censored, and on $6$ of them the walk commits to such a chain.
Both counts are floors, since $91$ of the $145$ capped chains in that run had at most $44$ steps.

On raw scores the refinement is therefore not needed to rank cost on this workload, which is a statement about the workload and not about the corollary.
Its regime is the one where the per-step gap drifts.
Table~\ref{tab:eval-levelcross-profile} reconciles the front-loading observation with the mean rate read off a short probe: the profile that front-loads is not the profile of $K_t$.

\begin{table}[t]
\centering
\small
\caption{\textbf{On the cached panel's $350$ problems, on raw scores at $\delta = 0.05$, no crossing statistic improves on the mean-rate meter's ranking of cost at the deployable probe lengths tabulated.} Meters read off the same probe steps of one chain and scored on withheld chains, at matched probe cost. The cost correlation is taken against the steps read by the stop on the withheld chains until it accepts one whose final answer is correct, on the solvable subset. $\Delta|\rho|$ is the paired difference against the mean-rate meter, with a bias-corrected and accelerated interval resampled over problems; a positive value favors the crossing statistic. No interval excludes zero in the favorable direction. On the same problems, at probes of five and $10$ steps on raw scores at $\delta = 0.05$, the signed cumulative statistic's paired interval on solvability excludes zero in its favor in three of the four combinations of probe depth and treatment of undecided chains. On the same problems and probes under the held-out recalibration at $\delta = 0.2$, with each committed chain counted in full, the crossing indicator and the signed cumulative statistic, both read on a walk that starts at the recalibration's intercept, rank cost better, pooled across the three model-and-subject groups. That gain separates the three groups, since one intercept is fitted for each group and fold. Probe cost is the realized mean number of probe steps as a share of the mean number of steps generated per problem, and it falls below the nominal share wherever a chain is shorter than the probe.}
\label{tab:eval-levelcross-headtohead}
\begin{tabular}{llcccc}
\toprule
probe & meter & $\rho$ (cost) & $\Delta|\rho|$ & $\rho$ (solvable) & area \\
\midrule
$5$ steps & mean rate & $-0.457$ & --- & $+0.161$ & $0.593$ \\
$2.6\%$ & cumulative $\sum K_t$ & $-0.489$ & $+0.032$ {\scriptsize $[-0.02,0.12]$} & $+0.163$ & $0.595$ \\
 & signed cumulative & $-0.480$ & $+0.023$ {\scriptsize $[-0.07,0.14]$} & $+0.225$ & $0.631$ \\
 & crossed within probe & $-0.074$ & $-0.383$ {\scriptsize $[-0.54,-0.24]$} & $-0.094$ & $0.480$ \\
\midrule
$10$ steps & mean rate & $-0.492$ & --- & $+0.131$ & $0.576$ \\
$5.0\%$ & cumulative $\sum K_t$ & $-0.523$ & $+0.032$ {\scriptsize $[-0.04,0.13]$} & $+0.132$ & $0.577$ \\
 & signed cumulative & $-0.536$ & $+0.045$ {\scriptsize $[-0.07,0.16]$} & $+0.240$ & $0.639$ \\
 & crossed within probe & $-0.385$ & $-0.106$ {\scriptsize $[-0.22,0.03]$} & $+0.042$ & $0.521$ \\
\midrule
$40$ steps & mean rate & $-0.454$ & --- & $+0.093$ & $0.554$ \\
$11.8\%$ & cumulative $\sum K_t$ & $-0.419$ & $-0.035$ {\scriptsize $[-0.15,0.10]$} & $+0.026$ & $0.515$ \\
 & signed cumulative & $-0.465$ & $+0.011$ {\scriptsize $[-0.13,0.16]$} & $+0.228$ & $0.632$ \\
 & crossed within probe & $-0.339$ & $-0.115$ {\scriptsize $[-0.26,0.03]$} & $-0.007$ & $0.497$ \\
\bottomrule
\end{tabular}

\end{table}

\section{Scorers, stop rules and calibration}\label{sec:supp-scorers}

These evaluations compare four scorers' claimed rates, the stop rules that practitioners use, and the recalibrated stop on the same chains.

\ifdefined\evalmainpaper

\subsection{Calibration: detailed readings}\label{sec:supp-calibration-readings}

Two further families score the same chains in a different regime: their step scores sit near zero or one, so on raw scores at $\delta = 0.05$ their chains stop after $1.4$ and $2.3$ steps on average, with verdict accuracy $0.08$ and $0.10$ above the majority class (Figure~\ref{fig:scorers-certify}c).
Of their chains, $0.06$ and $0.11$ are censored, ending before their evidence reaches the boundary.
A censored chain counts at its length in the mean stopping step and takes the sign of its final evidence as its verdict.
A rejection rule that waits for a confident negative extracts more from their scores than the cumulative stop.
On the two scorers of one family a fixed length and a last-step threshold on raw scores stay below the accuracy of the cumulative stop on recalibrated scores (Appendix~\ref{sec:exp-stop-rules}).
At equal mean steps two simpler rules match or beat the stop. A fixed length on the stop's posterior, with its threshold fitted on the other fold's labels, leads the stop by $0.0334$ and $0.0231$ at $\delta = 0.05$. At $\delta = 0.2$ a running minimum leads the stop by $0.018$ $[0.004, 0.032]$ on the smaller scorer and by $0.015$ $[0.001, 0.028]$ on the larger (Appendix~\ref{sec:exp-stop-rules}).
The identity prices a chain by the scorer's claimed evidence rate, so its hypothesis of a calibrated scorer does work.
Recalibrating each scorer's summed step log-odds with three parameters, fit on the chain-level labels of the other fold's problems, lifts the stop's verdict accuracy for the two families at $\delta = 0.05$, mostly by running the chain out.
They reach $0.83$ and $0.76$ of verdict accuracy at $10.5$ and $10.9$ steps, with $84\%$ and $90\%$ of chains censored (Appendix~\ref{sec:exp-calibrated-stop}).
The recalibration shrinks every scorer's claimed evidence.
At $\delta = 0.05$ a verdict at the stop is stated to be wrong with probability at most $\delta$, at either boundary (Proposition~\ref{prop:stop-calibration}(i)).
After recalibration, of the decided chains that stop under the 1.5B and 7B Skywork scorers, $0.090$ and $0.067$ stop at the wrong boundary, above $\delta$.
The excess is resolved under the 1.5B scorer and sits at the margin of resolution under the 7B scorer.
Under the two further families the shares are $0.059$ and $0.061$, but the interval of each contains $\delta$.
Over all decided chains of one label, censored ones included, a chain crosses the other label's boundary with probability $0.003$ to $0.010$, below the bound $\delta/(1-\delta) \approx 0.053$ of Theorem~\ref{thm:binary-prm}(ii).
The stop crosses a boundary on $8\%$ to $15\%$ of the decided chains.
Of the chains that end without crossing, $1.4\%$ to $2.0\%$ are cut at the generation cap and the rest end on their own.
At this target the stop's verdict accuracy is $0.66$ to $0.75$ on raw scores and $0.74$ to $0.83$ after recalibration.
Verdict accuracy over all chains does not test the stated confidence.
On recalibrated scores at $\delta = 0.2$ the stop meets its stated confidence under all four scorers: the interval of each wrong-boundary share lies wholly below $\delta$.
At $\delta = 0.1$ every share is below $\delta$, but its interval contains $\delta$ under all but the Qwen scorer.
The proofs of the error guarantees in Theorems~\ref{thm:binary-prm}(ii), \ref{thm:multi-class} and~\ref{thm:adversarial-prm} use only that each step's log-likelihood ratio is computed from its class-conditional laws given the chain's history.
They use no independence between steps.
In Corollary~\ref{cor:tempering} the likelihood ratio is replaced by a supermartingale condition.
The chain-length results add hypotheses of their own.
The proofs of Theorems~\ref{thm:binary-prm}, \ref{thm:multi-class}, \ref{thm:adversarial-prm}, \ref{thm:pac-bayes} and~\ref{thm:diffusive} assume independent, identically distributed increments.
Theorem~\ref{thm:non-iid} states bounded predictable rates with sub-Gaussian increments.
Real step scores violate the hypothesis of the error guarantees.
A verdict issued when the posterior on the chain's history reaches $1-\delta$ is wrong with probability at most $\delta$, at any stopping time (Proposition~\ref{prop:stop-calibration}).
A score calibrated only at each fixed step can be wrong more often than $\delta$ at its stop.
Part~(i) of Proposition~\ref{prop:stop-calibration} assumes nothing about how the scores depend on one another.
In the binary model $\bar\pi_t = \pi_{t+1}$, so part~(i) covers the verdict of the stop \eqref{eq:sprt-stop}.
In the instance of part~(ii) the evidence of the binary model is read with fresh noise: the score at step $t$ is $p_t = P(H_{\rm corr} \mid z_t)$, with $z_t = \Lambda_t + N_t$ and independent standard normal $N_t$.
At $p_c = 0.65$ and $\delta = 0.05$, under the prior $(1/2, 1/2)$, a verdict for $H_{\rm corr}$ at the first step with $p_t \notin (\delta, 1-\delta)$ is wrong with probability $0.0825$, against $0.0446$ for the stop~\eqref{eq:sprt-stop} on the same evidence without the noise.
In this instance calibration at a fixed step averages over the noise, while the steps at which the stop fires are selected for large noise.

\fi

\subsection{Two further scorer families on the same chains}\label{sec:exp-scorer-families}

The two-scorer comparison of \S\ref{sec:exp-two-prm} is two sizes of one reward-model family.
The chains it generated are persisted with their text, so two further families score the same $6{,}400$ chains under their own documented contracts, a $7$B Qwen2.5-Math process-reward model and the Mistral-based Math-Shepherd, each validated before scoring on the correct and flawed solutions its own model card supplies.
Every chain now carries four scorers. The identity's transport across scorers is read at the prefix rate of \S\ref{sec:exp-two-prm} for all six pairs, each against its matched exact-identity yardstick.

Figure~\ref{fig:scorer-families}(a) shows the evidence per step on the recalibrated walk of \S\ref{sec:exp-calibrated-stop}.
On raw scores the two new families score in a different regime, with step scores near zero or one.
After the held-out recalibration of \S\ref{sec:exp-calibrated-stop} their chain-average rates are $0.188$ and $0.137$ nats per step, against $0.118$ and $0.149$ for the first family.
At $\delta = 0.2$ the Qwen scorer's chains stop at a mean of $7.77$ steps and Math-Shepherd's at $9.01$.
The first family's chains stop at $8.83$ and $8.39$.
The Qwen scorer's evidence per step is largest at the first step.
From step $2$ to step $10$ it rises, with a ramp of $1.34$ $[1.28, 1.40]$.
Math-Shepherd's decays from the first step, from $0.174$ nats to $0.127$ at the 12th, the one profile among the four that decays from the start.
Its ramp is $0.89$, with an interval of $[0.85, 0.93]$.

The accounting transports in the sign of its ordering and, for at most half the pairs, in its level.
Per problem draw, the four scorers' mean stopping times order by their prefix rates with a Kendall concordance of $0.365$ $[0.317, 0.408]$ at $\delta = 0.2$.
The concordance falls to $0.261$ at $\delta = 0.1$ and $0.150$ at $0.05$.
For the first family's pair the $\tau = 4$ reading of \S\ref{sec:exp-two-prm} replicates in its slope at every $\delta$ and in its residual at $\delta = 0.05$ alone.
At $\delta = 0.2$ the exact-identity yardstick reproduces the residual second-scorer effect within its interval for two of the five pairs involving a new family.
Both pair the larger first-family scorer with a new family.
With the Qwen scorer the residual is $-0.082$ $[-0.102, -0.064]$ against a yardstick of $-0.080$.
With Math-Shepherd the residual is $+0.031$ $[+0.011, +0.050]$ against $+0.029$.
The pair of the smaller first-family scorer and the Qwen scorer is reproduced at $\delta = 0.1$ and $0.05$.
The yardstick misses the two new families against each other at every $\delta$; at $\delta = 0.2$ it lies $0.001$ outside the interval, within the Monte Carlo error of its six simulated worlds.
The other three pairs involving a new family sit $0.023$ to $0.041$ from the yardstick at $\delta = 0.2$ in $\log \bar T^\star$ (panel (b)).
At $\delta = 0.1$ and $0.05$ the misses do not reduce to a flat-against-changing profile split: both profile mixtures appear among the hits and among the misses.
At $\delta = 0.2$ both hits set two changing profiles against each other.

The two new families claim evidence they do not have.
After the held-out recalibration of \S\ref{sec:exp-calibrated-stop}, their verdicts at the stop are correct on $0.941$ and $0.939$ of the decided chains that stop at $\delta = 0.05$; the two agree with each other on $99\%$ of the $334$ chains stopped by both.
Under the two scorers $84.6\%$ and $90.7\%$ of the decided chains are censored at that target, ending before their evidence reaches the boundary.
Both were trained on their own families' solutions and score a base model's chains here. On those chains their step scores are confident in the first step in either direction.
The identity prices a chain by the scorer's claimed evidence rate, so the hypothesis it carries, a calibrated scorer, is doing work.
An over-confident scorer whose step scores sit near zero or one stops within about two steps, $0.08$ to $0.10$ above the majority class; on the same scores a rejection rule that waits for a confident negative reaches $0.79$ (\S\ref{sec:exp-stop-rules}).
The corollary is a training target with that hypothesis attached.
A reward model can raise its measured rate without adding evidence. A stop condition consumes the rate supplied by the reward model.

\paragraph{The four scorers pooled.}
One recalibration can read all four scorers at once: the map of \S\ref{sec:exp-calibrated-stop} with a slope for each scorer's summed step log-odds, fitted on one fold of problems and applied to the other, on the folds of the single-scorer maps.
The per-step separation of a recalibrated walk is its mean increment on correct chains less its mean increment on incorrect chains.
The pooled walk's per-step separation is $0.2830$.
The best single scorer, the Qwen scorer, reaches $0.2555$, so pooling multiplies the separation by $1.108$ $[1.089, 1.126]$, with percentile intervals over problems.
At $\delta = 0.05$ the pooled stop's verdict accuracy is $0.8464$, against $0.8327$ for the Qwen scorer alone: a gain of $0.0137$ $[0.0068, 0.0204]$, with $0.14$ fewer steps on average.
At $\delta = 0.2$ the two accuracies are $0.8345$ and $0.8160$: a gain of $0.0185$ $[0.0114, 0.0254]$.
Once recalibrated, the smaller scorer of the first family adds almost no evidence to the larger: pooled, their per-step separation is $1.014$ $[1.000, 1.029]$ times the larger scorer's alone.

\begin{figure}[t]
\centering
\includegraphics[width=\linewidth]{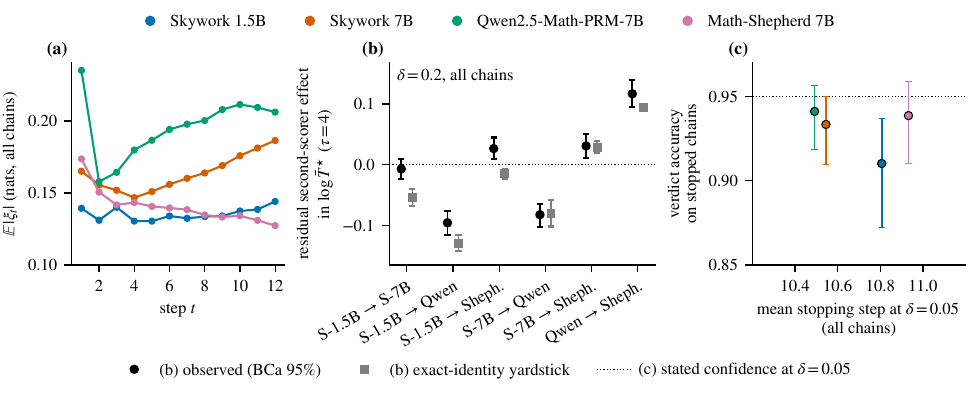}
\caption{\textbf{Across four scorers stopping times follow the order of claimed evidence in sign.} After recalibration the two new families' verdicts are correct on $0.94$ of the decided chains that stop at $\delta = 0.05$. All three panels are on the recalibrated walk of \S\ref{sec:exp-calibrated-stop}. (a) Evidence per step by depth for the four scorers on the same $6{,}400$ chains. (b) The residual second-scorer effect in $\log \bar T^\star$ at the $\tau = 4$ prefix rate and $\delta = 0.2$ for the six scorer pairs, observed with BCa intervals over problems, against the exact-identity yardstick with bars of $\pm 2$ standard deviations across its six simulated worlds. (c) Each scorer's verdict accuracy on stopped chains against its mean stopping step at $\delta = 0.05$, with each chain that ends before crossing counted at its length; the dotted line is the stated confidence $1 - \delta = 0.95$. Of each scorer's decided chains, $0.85$ to $0.92$ end before crossing.}
\label{fig:scorer-families}
\end{figure}

\subsection{The stop rule against the aggregations practitioners use}\label{sec:exp-stop-rules}

The first operational consequence of the identity is a stop condition whose threshold is set by the confidence target alone: accumulate the per-step log-likelihood ratios and stop when the sum crosses $A(\delta)$.
On every scorer the per-step ratios are the step log-odds after the held-out recalibration of \S\ref{sec:exp-calibrated-stop}, so the stop reads the recalibrated walk; the aggregations below read the raw step scores.
A deployed process-reward model is consumed through an aggregation of its step scores instead, the minimum over steps, the last step's score, or their product, and a threshold makes each aggregation a stopping rule.
A last-score rule stops when the latest step is confident in either direction. A running-minimum rule stops on a confident rejection and otherwise runs the chain out; a running-product rule does the same on the product. A fixed length stops at step $m$.
On the $6{,}271$ chains of \S\ref{sec:exp-two-prm} with a decided correctness label, under each of the four scorers of \S\ref{sec:exp-scorer-families}, every rule's threshold is swept finely and its verdict scored against the reference answer, giving a curve of accuracy against mean stopping step.
Each rule's swept peak, except the running minimum's on the first family's two scorers, is then set against the accuracy attained by the cumulative-evidence stop at $\delta = 0.05$, on the same chains.

Figure~\ref{fig:stop-rules} shows the curves; the first family's two scorers come first.
Under the smaller scorer the cumulative-evidence stop reaches $0.742$ at $10.63$ steps on the chains with a decided correctness label.
Of these, $92.0\%$ are censored, ending before their evidence reaches the boundary.
A censored chain counts at its length in the mean stopping step and takes the sign of its final evidence as its verdict.
On raw scores the last-step rule's accuracy peaks at $0.702$ and the fixed length's at $0.725$, so neither reaches it at any threshold, and the product rule peaks at $0.685$.
Under the larger scorer the stop reaches $0.819$ at $10.37$ steps, with $86.4\%$ of those chains censored.
The last-step rule peaks at $0.648$, the fixed length at $0.676$ and the product rule at $0.706$.
The running minimum is compared with the stop at $\delta = 0.2$ instead, at the stop's own mean step, with the stop's two held-out fits held fixed and the running minimum's threshold matched to that step within each fold, without labels.
On the smaller scorer, at $8.74$ steps, the running minimum is more accurate than the stop by $0.018$ $[0.004, 0.032]$ (accuracy at matched steps, problem-cluster BCa interval), so it reaches the stop's accuracy in fewer steps there.
On the larger scorer, at $8.30$ steps and with the same per-fold matching, the difference is $+0.015$ $[+0.001, +0.028]$, so the running minimum is more accurate there too.
At $\delta = 0.05$, a fixed length is compared with the stop at equal mean steps over the decided chains.
Each rule's cost includes only steps actually read: a censored chain, or a chain shorter than the fixed length, counts at its own length.
A fixed length on the stop's own posterior, thresholded at $1/2$, trails the stop at equal mean steps by $0.0012$ and $0.0027$.
With its threshold fitted on the other fold's labels, the same fixed length leads at equal mean steps by $0.0334$ and $0.0231$.
Its accuracy peaks at $0.7428$ and $0.8196$ with the threshold $1/2$, level with the stop, and at $0.7768$ and $0.8456$ with the fitted threshold.

\begin{figure}[t]
\centering
\includegraphics[width=\linewidth]{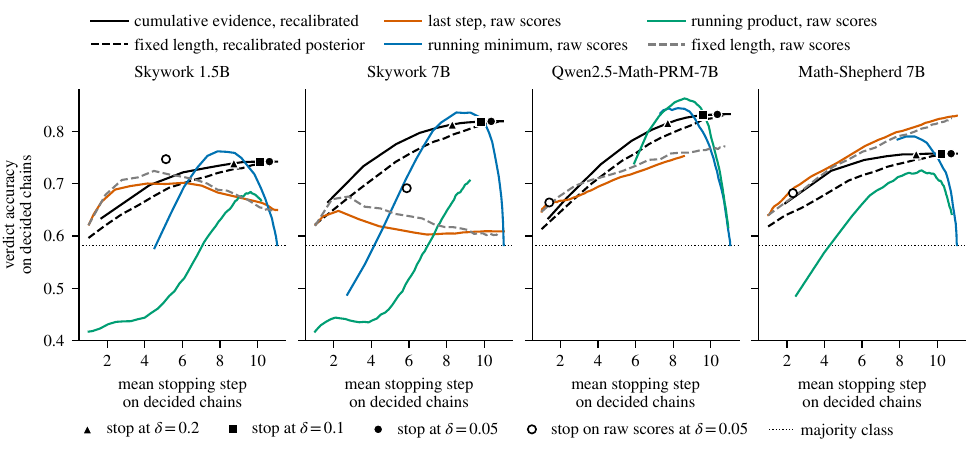}
\caption{\textbf{On raw scores neither a fixed length nor the last-step rule reaches the recalibrated stop's accuracy on the first family's two scorers, and on the Qwen scorer the running product, which waits for a confident negative, has the highest peak.} Verdict accuracy against mean stopping step as each rule's threshold is swept, on the $6{,}271$ chains with a decided label under each of the four scorers of \S\ref{sec:exp-scorer-families}; each curve's peak is chosen against the reference answers of the same chains. The cumulative-evidence stop and a fixed length on its posterior read the recalibrated walk of \S\ref{sec:exp-calibrated-stop}; the stop is marked at $\delta = 0.2$, $0.1$ and $0.05$, and an open marker shows the same stop on raw scores at $\delta = 0.05$. The last-step, running-minimum, running-product and fixed-length rules read the raw step scores. The dotted line is the majority class $0.583$, the accuracy of accepting every chain; the running minimum reaches that line as its threshold goes to zero.}
\label{fig:stop-rules}
\end{figure}

On raw scores neither a fixed length nor the last-step rule reaches the stop condition's accuracy on either first-family scorer.
Against a fixed length on the same posterior thresholded at $1/2$ the stop never trails in point: its margin is $0.0008$ to $0.0222$ over the four scorers and three confidence targets.
At $\delta = 0.05$ the intervals of the Skywork 1.5B and Math-Shepherd margins include zero.
With its threshold fitted on the other fold's labels, the same fixed length ties or beats the stop at equal mean steps on every scorer and confidence target.
The stop's threshold is set by the confidence target alone, but the walk it reads is recalibrated by three parameters fitted on the chain labels of the other fold's problems; the peaks of the raw-score rules were found by sweeping their thresholds against the gold answers of the same chains.
At $\delta = 0.05$ the stop does not reach its stated confidence on these chains: of the decided chains that cross a boundary, $0.910$ and $0.933$ cross the correct one, below the stated $0.95$.
The two right panels of Figure~\ref{fig:stop-rules} show the two further families of \S\ref{sec:exp-scorer-families}, whose step scores are saturated.
On their raw log-odds the stop at $\delta = 0.05$ fires early, at a mean of $1.41$ and $2.32$ steps ($84\%$ and $68\%$ of the chains on step $1$ or $2$).
Its verdict accuracies are $0.664$ and $0.682$, with $5.5\%$ and $11.0\%$ of the chains censored.
The recalibration of \S\ref{sec:exp-calibrated-stop} scales each step's log-odds down (slopes $0.07$ to $0.09$) and shifts them.
On the recalibrated walk the stop reaches $0.833$ at $10.35$ steps and $0.758$ at $10.73$.
On that walk $84.6\%$ and $90.7\%$ of the chains are censored.
Both exceed the majority class of $0.583$, the accuracy of accepting every chain.
The running-minimum rule's accuracy peaks at $0.84$ on the Qwen scorer and $0.79$ on Math-Shepherd, and the running product's at $0.86$ and $0.73$.
On the Qwen scorer a rule that waits for a confident negative reaches the highest accuracy.
Its peak, $0.863$, is $0.030$ above the stop at $\delta = 0.05$, and $0.028$ of that margin comes from the $84.6\%$ of chains the stop censors, whose verdict is the sign of their final evidence.
The stop condition is only as good as the calibration of the evidence it sums.
The comparison is on chains from one generator; the verdict of a rejection-only rule is scored as it stands, so its accuracy ceiling is the share of chains it correctly lets run.

\subsection{The stop on recalibrated scores}\label{sec:exp-calibrated-stop}

The identity prices a chain by a calibrated scorer's evidence rate, and \S\ref{sec:exp-scorer-families} found two public scorers whose claimed rate is not evidence on this generator's chains.
The calibration uses only chain-level labels.
The map is a logistic regression of chain correctness on the summed step log-odds and the step index, $\mathrm{logit}\,\pi_t = b_0 + b_1 \sum_{s \le t} \mathrm{logit}(p_s) + b_2\,t$, fit at every step of the decided chains of one fold of problems.
In this fit a chain truncated at its generation cap keeps its correctness label, so a capped chain labeled wrong counts as wrong.
Each step then adds $b_1\,\mathrm{logit}(p_t) + b_2$, an affine map of its log-odds, to a walk that starts at $b_0$.
The problems are split into two folds, with every chain of a problem in one fold, and the map fit on one fold is applied to the chains of the other.
The stopping rule is then the same rule at the same confidence target, on the recalibrated scores.
A censored chain, one that ends before its evidence reaches the boundary, counts at its length in the mean stopping time and takes the sign of its final evidence as its verdict.
In the verdict accuracy a chain cut off at its generation cap keeps its label; of the $159$ such chains, $17$ are labeled wrong, $13$ are labeled correct and $129$ have no decided label.
The verdict accuracy leaves out the $129$ chains without a decided label.

Table~\ref{tab:calibrated-stop} reports the maps and the stop.
Every scorer's raw log-odds overstate its evidence on these chains.
The fitted slopes on the summed log-odds are $0.16$ and $0.14$ for the smaller first-family scorer and $0.18$ and $0.16$ for the larger.
They are $0.07$ to $0.08$ for the Qwen scorer and $0.08$ to $0.09$ for Math-Shepherd; the per-step offsets are negative for all but the larger first-family scorer.
For the first family the recalibration leaves the smaller scorer's verdict accuracy within $0.005$ of its raw value and lifts the larger's by $0.13$, and it lengthens both scorers' chains.
For the two saturated scorers it lifts the stop's verdict accuracy, mostly by running the chain out.
The Qwen scorer's stopping time moves from $1.42$ steps to $10.49$ and its verdict accuracy reaches $0.83$, with $0.84$ of its chains censored.
Math-Shepherd's stopping time moves from $2.35$ to $10.93$ steps and its accuracy reaches $0.76$, with $0.90$ of its chains censored.
Both land $0.03$ below the accuracy extracted by the best rejection rule from their raw scores in \S\ref{sec:exp-stop-rules}.
On the Qwen scorer, at equal mean steps over the decided chains, a fixed length on the same posterior thresholded at $1/2$ trails the stop by $0.0054$ $[0.0031, 0.0080]$.
Each rule's cost includes only steps actually read: a censored chain, or a chain shorter than the fixed length, counts at its own length.
With its threshold fitted on the other fold's labels the fixed length leads the stop by $0.0110$ $[0.0039, 0.0183]$ at the same steps.

\begin{table}[t]
\centering
\caption{\textbf{A three-parameter recalibration of the summed step log-odds on chain-level labels lifts the verdict accuracy of the identity's stop for the two over-confident scorers, mostly by running their chains out.} The recalibration also shrinks every scorer's claimed evidence. SPRT at $\delta = 0.05$ on the same $6{,}400$ chains under raw and recalibrated scores; the map is fit on one fold of problems and applied to the other, and the two fitted slopes are shown. Mean $T^\star$ and the censored share count every chain, and verdict accuracy counts the chains with a decided correctness label. Intervals are BCa over problems.}
\label{tab:calibrated-stop}
\small
\setlength{\tabcolsep}{3pt}
\begin{tabular}{lcccccccc}
\toprule
 & \multicolumn{2}{c}{Slope $b_1$} & \multicolumn{2}{c}{Mean $T^\star$} & \multicolumn{2}{c}{Verdict accuracy} & \multicolumn{2}{c}{Censored} \\
Scorer & fit on fold 0 & fit on fold 1 & raw & calibrated & raw & calibrated & raw & calibrated \\
\midrule
Skywork $1.5$B & $0.16$ & $0.14$ & $5.15$ & $10.81$ $[10.49, 11.13]$ & $0.747$ & $0.742$ $[0.724, 0.759]$ & $0.24$ & $0.91$ \\
Skywork $7$B & $0.18$ & $0.16$ & $5.88$ & $10.54$ $[10.25, 10.85]$ & $0.692$ & $0.819$ $[0.804, 0.833]$ & $0.29$ & $0.86$ \\
Qwen2.5-Math-PRM $7$B & $0.08$ & $0.07$ & $1.42$ & $10.49$ $[10.21, 10.78]$ & $0.664$ & $0.833$ $[0.818, 0.845]$ & $0.06$ & $0.84$ \\
Math-Shepherd $7$B & $0.09$ & $0.08$ & $2.35$ & $10.93$ $[10.61, 11.27]$ & $0.682$ & $0.758$ $[0.739, 0.775]$ & $0.11$ & $0.90$ \\
\bottomrule
\end{tabular}

\end{table}

The recalibration costs a few thousand labeled chains and three parameters per scorer.
For the two over-confident scorers on this generator's chains it lifts the stop's verdict accuracy, mostly by running the chain out.
It rescales the evidence but preserves its order, so a scorer whose ordering of steps is wrong is not repaired by the map; that the two saturated scorers gain accuracy under the map says their ordering was informative and their scale was not.
After the recalibration $0.84$ to $0.91$ of chains are censored at this confidence target, up from $0.06$ and $0.11$ for the two saturated scorers, which cross the boundary less often once their scores claim less evidence per step.
The stop crosses a boundary on $8\%$ to $15\%$ of the decided chains; of the chains that end without crossing, $1.4\%$ to $2.0\%$ are cut at the generation cap and the rest end on their own.

\section{Metering}\label{sec:supp-metering}

These evaluations measure how well a short probe predicts a problem's evidence time and cost, and what the probe costs.

\ifdefined\evalmainpaper

\subsection{The meter: detailed readings}\label{sec:supp-meter-readings}

An instrument earns its place only if the measurement is low-cost and faithful and the budget binds tightly enough for an ordering to change the funded set.
Where it orders problems, it must also cost less than the ordering is worth.

Of the two conditions behind \eqref{eq:reliability}, the second can fail on a reasoning chain,
whose consecutive steps need not be uncorrelated.
Positive correlation makes $\Var(\widehat K_i \mid K_i)$ exceed $\sigma_w^2/m$, in which case $R(m)$ is an upper estimate of the reliability a probe of that length actually attains.
The condition is testable without labels, since two probes taken from disjoint runs of consecutive steps correlate at $R(m)$ under the same model.
The split-half check of \S\ref{sec:eval-metering-reliability-and-attenuation-ceiling} draws its halves from randomly chosen steps, so it cannot test the condition.

A few-step probe ranks problems by realized cost, at a few percent of the generated output, on raw scores at $\delta = 0.05$ with each problem counted once (Appendix~\ref{sec:eval-metering-reliability-and-attenuation-ceiling}).
On that reading cost counts the steps read by the stop until it accepts a chain whose final answer is correct.
With the first two chains withheld from the cost measurement and the probe read from them, a $10$-step probe, $5.6\%$ of a problem's generated output, reaches a rank correlation of $-0.516$ with realized cost (Figure~\ref{fig:instruments}b).
The rate over all of a problem's chains reaches $-0.545$; the paired interval on the difference in magnitude, probe minus that rate, is $[-0.13, 0.08]$ (Appendix~\ref{sec:eval-metering-reliability-and-attenuation-ceiling}).
That rate also reads the chains on which cost is measured.
With one, two or four chains set aside, the rate over all of a problem's chains ranks cost better than the probe at every probe length.
With one chain set aside, at $m = 15$, the difference in magnitude, probe minus the rate over all chains, is $-0.048$ $[-0.156, 0.066]$.
With four set aside, also at $m = 15$, it is $-0.060$ $[-0.155, 0.034]$.
The three lengths were chosen on the data.
No interval is adjusted for that choice.
At each split's best length the probe comes within $0.06$ of the rate over all chains.
Under the held-out recalibration of \S\ref{sec:exp-calibration}, fitted on one half of the problems and applied to the other, at $\delta = 0.2$ and counting each committed chain in full, neither the probe nor that rate ranks the pooled problems by cost.
At $m = 10$ the probe's rank correlation with cost is $+0.014$ $[-0.142, 0.166]$ on $152$ problems when undecided chains, which have no correctness label, are counted wrong; counted correct, it is $+0.014$ on $179$.
The rate over all of a problem's chains reaches $+0.049$ and $+0.038$, with every interval covering zero.
The recalibration is fitted separately for each of the panel's three pairs of generator and dataset, so these values pool six groups of problems, each read through one applied fit.
In one group, half of the $7$B generator's GSM8K problems, the evidence walk starts beyond the stopping boundary under its fit, so every chain commits at its first step and a problem's cost is the length of its first measured chain.
Within the groups the rate ranks cost: weighted by group size, its rank correlation with cost is $-0.287$ with undecided chains counted wrong and $-0.258$ with them counted correct, each with an interval that excludes zero.
The $10$-step probe reaches $-0.191$ and $-0.183$, with intervals that also exclude zero, mostly through the other half of those GSM8K problems.
Without that half the probe reaches $-0.107$ whichever way undecided chains are counted, with intervals that cover zero.

The ratio of the probe's Pearson correlation to $\sqrt{R(m)}$ in \eqref{eq:attenuation} also audits a result that looks too good.
A Pearson correlation whose disattenuated value exceeds what any statistic could plausibly reach is evidence that probe and target were not measured independently.
\cite{vul2009puzzling} ran that argument against a body of reported brain-behavior correlations, showed they exceeded the ceiling the instruments' reliability allowed, and traced the excess to selecting and scoring on the same data: the error \cite{kriegeskorte2009circular} named double dipping.
\S\ref{sec:eval-metering-reliability-and-attenuation-ceiling} makes that circularity visible with a same-chain control: reading the probe and the cost on a problem's own chains inflates the $10$-step rank correlation with cost to $-0.828$, an excess of $+0.22$ over the full-chain rate.

\paragraph{The removable share of a workload shift.}
Metering also has to beat the alternative already open to an operator, which is to reuse the mean cost of a completed workload.
On a suite drawn from the same distribution as the calibration set, that sample mean is unbiased.
A meter whose correlation with realized cost is $\rho$ can still lower the error of a forecast of the suite's realized bill, by up to about a factor $(1-\rho^2)$ on the suite's own sampling term, once $\rho^2$ clearly exceeds the inverse of the calibration set's size.
Where the target workload differs from the calibration workload, the reused mean is biased.
The share of the shift that a meter's fitted forecast removes depends on the kind of shift.
Consider a shift in cost that leaves the distribution of the meter's statistic given cost unchanged, with the statistic's mean given cost affine in cost.
Under such a shift, the least-squares line of cost on the statistic fitted on the calibration workload leaves a share $1-\rho^2$ of the shift in its forecast, with $\rho$ read on that workload.
Under a shift in the statistic that leaves cost's dependence on it unchanged, with cost's mean given the statistic affine in the statistic, the same line leaves almost none.

The statement is about forecasting a bill, but it does not carry over to allocating one.
An allocator consumes only a ranking, and the map from measured rate to predicted cost is monotone, so recalibrating that map after a shift leaves the ranking, and therefore the funded set, untouched, provided the refit map, like the stale one, decreases in the rate.
For an allocator that ranks by the probe's point estimate, re-metering after a shift therefore has value only for sizing a total budget; it cannot change the division of that budget.
The meter ranks by a lower confidence bound instead, whose width differs between problems when the probe reads past a first chain shorter than the probe's depth.

The accuracy-side counterpart of this statement is already established.
\cite{garg2022leveraging} predict a classifier's target-domain accuracy from labeled source data and unlabeled target data. They prove that identifying the accuracy is in general as hard as identifying the optimal predictor, so that any such method's efficacy rests on assumptions about the nature of the shift.
The same limit binds here with cost in place of accuracy.
The assumption this section makes explicit is a quantitative one.
It concerns the shift in cost considered above, which leaves the statistic's distribution given cost unchanged and its mean given cost affine in cost.
Under such a shift the fitted line removes a share $\rho^2$ of the shift.

\subsection{Limits on the reading}\label{sec:metering-limits}

First, the framework quantifies the cost of solving a problem, conditional on its being solvable.
On the real-LM panel studied here the stop, run on raw scores at $\delta = 0.05$, accepts no chain, or a chain whose final answer is wrong, on a large minority of problems.
For a workload with that structure the operator's decision-relevant quantity is not a mean cost but the fraction that will fail at budget $B$.
The identity does not reach that question, and the machinery for it lies elsewhere.
\cite{davidov2025calibrated} treat a per-prompt event that a finite sampling budget may never reveal as a survival problem, and construct a conformal lower bound on the number of generations it takes, with distribution-free coverage.
Their event is an unsafe sample; the event here is a solution.

Second, the reliability identity \eqref{eq:reliability} is a statement about a fixed process-reward model on a fixed workload.
Whether $\sigma_b^2$, and with it the fidelity of a mean-based meter, grows with a stronger process-reward model or a wider spread of problem difficulty is not settled by the identity, and on the data measured the answer depends on the chains and on what each step contributes.
On the same grade-school chains from a $1.5$B generator, a reward model $4.7$ times larger raises $\sigma_b^2$ from $0.0018$ to $0.0054$ when each step contributes its relative entropy.
Under the same change the $10$-step reliability rises from $0.573$ to $0.694$.
When each step contributes its log-odds, $\sigma_b^2$ is unchanged and the $10$-step reliability falls from $0.788$ to $0.763$.
On MATH problems from the same generator, and on grade-school and MATH problems from a $7$B generator, the larger model lowers the log-odds reliability on each set, and lowers the relative-entropy reliability on both sets from the $7$B generator.
With either reward model fixed, on the $7$B generator's chains adding grade-school problems to MATH problems lowers $\sigma_b^2$ and adding MATH problems to grade-school ones raises it, so a wider spread of difficulty moves $\sigma_b^2$ either way.
Each comparison of sizes is within one reward-model family.
A probe length is an operating point, so a reader wanting one for new conditions has to measure it there.

\fi

\subsection{Reliability, attenuation and the probe length}\label{sec:supp-reliability}

\paragraph{Metering cost of the information rate and the attenuation ceiling on downstream Pearson correlation.}
\label{sec:eval-metering-reliability-and-attenuation-ceiling}
Metering difficulty is estimating $K$, the mean relative entropy of a problem's step scores to a coin flip.
The first question an operator asks is therefore how much of the observed variation in $K$ lies \emph{between} problems (the signal a meter can exploit) and how much lies \emph{within} a problem, the noise it must average down.
Every number below is computed on the reward model's raw scores over the cached panel's $350$ problems (\S\ref{sec:eval-substrate}).
Over the scored chains the between-problem variance is $0.00386$ and the within-problem variance $0.01025$, a ratio of $2.66$ with a bias-corrected and accelerated interval of $[2.21, 3.17]$ resampled over problems.
Because problems contribute unequal numbers of steps, the same decomposition is also computed with the degrees-of-freedom weighting, which gives a ratio of $2.03$, $23.5\%$ below the unweighted one.
The unweighted estimator is reported, so every reliability below is the lower of the two.

The reliability curve follows from that ratio.
Writing $R(m)$ for the reliability of a mean taken over $m$ probe steps, $R(m) = \sigma^2_b/(\sigma^2_b +
\sigma^2_w/m)$, and every quantity in
Table~\ref{tab:eval-metering-reliability-and-attenuation-ceiling} follows from $R(m)$.
A probe of $10$ steps ($5.6\%$ of the steps generated for a problem) reaches $R = 0.790$.
A probe of $25$ steps reaches $0.904$.
Reliability bounds any downstream Pearson correlation: under classical attenuation $\rho(\widehat K_m, Y) = \sqrt{R(m)}\,\rho(K, Y)$, so $\sqrt{R(m)}$ is a \emph{ceiling} no Pearson correlation against a target uncorrelated with the probe's measurement error can exceed.
At a $10$-step probe that ceiling is $0.889$.
A weak Pearson correlation measured downstream cannot be blamed on measurement noise, and must instead be a property of the statistic or of the target.

Two checks qualify the pooled number.
First, the pooled decomposition inherits a shift between the two suites, and the shift is large: within the $250$ grade-school problems alone the ratio is $4.82$ and $R(10)$ falls to $0.675$, while within the $100$ competition problems it is $1.52$ and $R(10)$ rises to $0.868$.
A deployment on a single workload should read the within-suite figure instead of the pooled one.
Second, $K$ computed over all of a problem's steps includes the probe steps, so a correlation between the probe and that quantity would be biased upward.
The split-half correlation over disjoint step sets avoids this and gives $0.954$ at a mean of $89$ steps per half, below the $0.971$ predicted by the variance components at that length.
Its halves are drawn from randomly chosen steps, so the check is blind to the order of the steps.
It therefore says nothing about correlation between consecutive steps given $K$.

\begin{table}[t]
\centering
\small
\caption{\textbf{A $10$-step probe, $5.6\%$ of a problem's generated output, already puts the attenuation ceiling at $0.89$.} Reliability of an $m$-step probe on raw scores over the cached panel's $350$ problems, the attenuation ceiling it implies,
and the probe cost as a share of the generated output.
Intervals are bias-corrected and accelerated, resampled over problems.
The rightmost column inverts the curve: the probe length required to reach a given reliability.}
\label{tab:eval-metering-reliability-and-attenuation-ceiling}
\begin{tabular}{rccc@{\hskip 2em}rr}
\toprule
$m$ & probe cost & $R(m)$ & ceiling $\sqrt{R(m)}$ & target $R$ & $m$ required \\
\midrule
$1$ & $0.6\%$ & $0.274$ {\scriptsize $[0.241,0.313]$} & $0.523$ & $0.50$ & $2.7$ \\
$2$ & $1.1\%$ & $0.430$ {\scriptsize $[0.389,0.476]$} & $0.655$ & $0.70$ & $6.2$ \\
$5$ & $2.8\%$ & $0.653$ {\scriptsize $[0.611,0.692]$} & $0.808$ & $0.80$ & $10.6$ \\
$10$ & $5.6\%$ & $0.790$ {\scriptsize $[0.758,0.819]$} & $0.889$ & $0.90$ & $23.9$ \\
$25$ & $14.0\%$ & $0.904$ {\scriptsize $[0.887,0.920]$} & $0.951$ & $0.95$ & $50.5$ \\
$50$ & $28.1\%$ & $0.950$ {\scriptsize $[0.940,0.958]$} & $0.974$ &  &  \\
\bottomrule
\end{tabular}

\end{table}

Reliability rises monotonically in $m$, so optimizing a meter for reliability recommends probing as long as the budget allows.
The right objective is a question about the operator's realized cost.
Table~\ref{tab:eval-metering-probe-length} reports the rank correlation between the probe estimate and the realized cost to accept a chain whose final answer is correct, on raw scores at $\delta = 0.05$.
That cost counts only the steps read up to the stop.
The columns that support the claim are the disjoint ones, in which the probe is taken from chains that are then withheld from the cost measurement, so that no step contributes to both sides of the probe's correlation.
The full-chain rate is computed over all of a problem's chains, the cost-bearing ones included.
With two chains withheld for the probe and cost measured on the remainder, the correlation is $-0.516$ for a $10$-step probe ($5.6\%$ of a problem's generated output), against $-0.545$ for the full-chain rate, the probe's estimand.
In magnitude the probe's correlation is $0.412$ at $m = 3$ and $0.459$ at $m = 50$.
With two chains withheld, every paired interval on the change in magnitude between adjacent probe lengths covers zero.
The paired interval on the difference in magnitude, probe minus full-chain rate, is $[-0.13, 0.08]$ and covers zero.

Reading the same chains the cost accrues over inflates the correlation.
Along a problem's own chains the $10$-step rank correlation rises to $-0.828$, an excess over the full-chain rate of $+0.22$ with an interval of $[0.14, 0.33]$ excluding zero.
The same-chain column is the control that measures this coupling; it is not a result.

A practitioner can obtain the reliability, the ceiling, the probe cost and the crossing counts before any ground truth exists, since they are computed from the reward model's own score stream; the correlations with realized cost need the answers.
At a $10$-step probe the label-free summary reads: reliability $0.790$, ceiling $0.889$, probe cost $5.6\%$ of generated output, no saturation of the per-step scores, and $14.3\%$ of problems on which no chain reaches a confident verdict.
A separate chain-level count (chains crossing neither boundary, in either direction) gives $26.6\%$.
Both count crossings instead of correct answers,
which is why the score stream alone can supply them; the larger share of problems on which no chain commits \emph{correctly} is a different quantity and needs the answers (\S\ref{sec:eval-levelcross-vs-meanrate-meter}).

\begin{table}[t]
\centering
\small
\caption{\textbf{The short-prefix advantage over the full-chain rate holds only in the column where probe and cost share a prefix.} Rank correlation between the probe estimate of the information rate and the realized cost to accept a chain whose final answer is correct, against probe length, on raw scores at $\delta = 0.05$ with cost counted only up to the stop. Each correlation is over those of the cached panel's $350$ problems where the stop, reading the cost-bearing chains, accepts a chain whose final answer is correct ($180$ to $196$, depending on the column). The disjoint columns withhold the first $k$ chains from the cost measurement and read the probe's $m$ steps from them in order, so probe and cost share no step; the final column probes the steps where the cost accrues and is a control instead of a result. The last rows give the full-chain rate, computed over all chains with the cost-bearing ones included, and the excess of the best probe length over the full-chain rate. That length is chosen on the data, and its interval is not adjusted for the choice.}
\label{tab:eval-metering-probe-length}
\begin{tabular}{rccc@{\hskip 2em}c}
\toprule
& \multicolumn{3}{c}{disjoint, $k$ chains withheld} & control \\
\cmidrule(lr){2-4}\cmidrule(lr){5-5}
$m$ & $k=1$ & $k=2$ & $k=4$ & same-chain \\
\midrule
$3$ & $-0.425$ & $-0.412$ & $-0.431$ & $-0.699$ \\
$5$ & $-0.457$ & $-0.472$ & $-0.475$ & $-0.793$ \\
$10$ & $-0.492$ & $\mathbf{-0.516}$ & $-0.477$ & $\mathbf{-0.828}$ \\
$15$ & $\mathbf{-0.503}$ & $-0.503$ & $\mathbf{-0.482}$ & $-0.784$ \\
$25$ & $-0.476$ & $-0.485$ & $-0.437$ & $-0.701$ \\
$40$ & $-0.454$ & $-0.466$ & $-0.398$ & $-0.626$ \\
$50$ & $-0.446$ & $-0.459$ & $-0.412$ & $-0.618$ \\
\midrule
full chain & $-0.552$ & $-0.545$ & $-0.542$ & $-0.606$ \\
\midrule
excess at best $m$ & $-0.05$ & $-0.03$ & $-0.06$ & $+0.22$ \\
 & {\scriptsize $[-0.16,0.07]$} & {\scriptsize $[-0.13,0.08]$} & {\scriptsize $[-0.16,0.03]$} & {\scriptsize $[0.14,0.33]$} \\
\bottomrule
\end{tabular}

\end{table}

\section{Adaptive allocation under a budget}\label{sec:supp-allocation}

These evaluations run the allocator and the stop as controllers on real chains and place a real change-point in the workload.

\ifdefined\evalmainpaper

\subsection{The allocator: detailed readings}\label{sec:supp-allocator-readings}\label{sec:metering-bindingness}

The conclusion that every priority order funds the same set rests on the condition stated beside \eqref{eq:slack}.
On a workload where many problems lie outside $\mathcal{S}$ the condition is not a formality: a problem in the complement of $\mathcal{S}$ must draw nothing beyond the exploration cost already subtracted.
An allocator that spends a solve attempt on a problem it will never solve consumes budget in an order-dependent way, and then the order matters above the slack too.
The measurements below spend exploration on every problem and abandon the rest, which is the reading \eqref{eq:slack} states.
The left-hand side of \eqref{eq:slack} is the budget's \emph{slack}, and when it is non-negative the comparison is uninformative about the meter: a reported gain over uniform allocation is then entirely the full-funding-versus-capping contrast, and would survive deleting the meter.
Any claim that an allocator's ordering does work must therefore report its slack and must be measured against a random-order null.
\S\ref{sec:eval-ledgeralloc-ttc-allocation} reports both.
Wherever the slack is non-negative, the ordering's margin over that null is zero.

Charging the probe splits the bindingness point in two, because the unprobed arms face \eqref{eq:slack} without the exploration term and the metered arm faces it with that term.
Between the two zero crossings the unprobed arms fund every solvable problem while the metered arm cannot fund all of them.
On the panel's $350$ problems, on raw scores at $\delta = 0.05$ with cost counting the steps read by the stop until it accepts a chain whose final answer is correct, the crossings sit at $B/N = 8.97$ and $12.03$ (Figure~\ref{fig:instruments}c).
The body's comparison at equal total spend reads the same $350$ problems with each committed chain counted in full.
Scores are read through the recalibration map of \S\ref{sec:exp-calibrated-stop}, fitted on one half of the problems and applied to the other, with the stop at $\delta = 0.2$.
Chains with no correctness label, called undecided, are read as wrong, and values with them read as right follow in parentheses.
On that reading the crossings sit at $B/N = 17.5$ and $20.6$ ($21.9$ and $25.0$).

\begin{figure}[t]
\centering
\includegraphics[width=\linewidth]{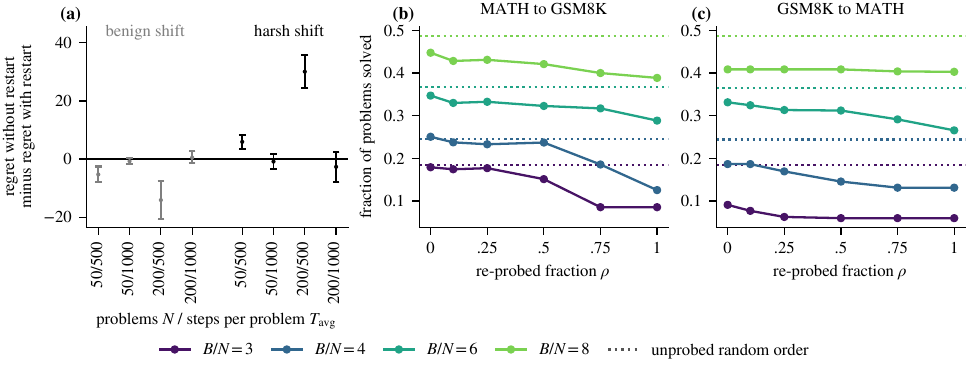}
\caption{\textbf{At a real change-point re-probing shows no detectable benefit under a binding budget.} On synthetic populations, where both arms probe every problem, the value of restarting the allocator at a change-point with the budget split in half follows the direction of the shift at the tighter budget. (a) Regret of the drift-blind strategy minus that of the drift-aware strategy on synthetic populations under a benign and a harsh shift, for each problem count $N$ and budget per problem $T_{\rm avg}$, averaged over random orders of the tied problems; bars are $95\%$ bootstrap intervals over population draws. (b, c) Solved fraction on raw scores over the $350$ problems of the cached panel against the fraction $\rho$ of the post-change segment re-probed at the boundary, at budgets per problem $B/N \in \{3, 4, 6, 8\}$, for the shift from MATH to GSM8K (b) and from GSM8K to MATH (c). On these scores the panel's censored share is $0.266$. At $\rho = 0$ the post-change segment is funded in a fixed random order without a probe. Every arm pays for its own probes. Dotted lines mark an unprobed random order at equal total spend.}
\label{fig:drift-split-dial}
\end{figure}

\paragraph{Re-probing at a real change-point.}
A cached panel of $350$ problems scored by a public $1.5$B PRM divides into $250$ GSM8K and $100$ MATH problems at a boundary that a deployment would experience as a shift.
On recalibrated scores at $\delta = 0.2$, counting every step of each chain whose answer the stop takes (a committed chain), MATH is the harder segment by every standard reading.
A chain's correctness label is undecided when the stored data cannot grade the chain or when two grading routes disagree on its answer.
With undecided labels counted wrong, $0.580$ of the GSM8K problems are solvable against $0.140$ of the MATH problems, at a conditional cost of $31.2$ steps per solved problem against $114.5$.
With them counted right the shares are $0.640$ and $0.240$, at $33.2$ and $98.1$ steps.
At this $\delta$, $0.486$ of the panel's chains are censored, ending before their evidence reaches the boundary.
Solves per funded step, $0.0320$ for GSM8K against $0.0087$ for MATH with undecided labels counted wrong, is the reciprocal of that conditional cost, so it always names the same segment as that cost.
The readings agree at $\delta = 0.2$, $0.1$ and $0.05$ with undecided labels counted either way.
Each direction of the shift is named below by its source and its target.

Let the re-calibration dial $\rho$ be the fraction of the post-change segment that is re-probed at the boundary. On raw scores over the $350$ problems, as $\rho$ is swept, full re-probing sits below funding that segment unprobed in a random order at every binding budget in both directions, apart from three ties from GSM8K to MATH, all forced by the bills.
The arm at $\rho = 0$ differs from the synthetic drift-blind strategy, which explores once across all problems.
On these scores no interior value of the dial rises more than a hundredth above $\rho = 0$ (Figure~\ref{fig:drift-split-dial}b, c).
From MATH to GSM8K at eight steps per problem, the solved fraction with full re-probing minus the fraction with the segment unprobed, its funding order averaged over uniformly random orders, is $-0.056$, with a BCa interval of $[-0.098,-0.020]$ from resampling the problems.
From GSM8K to MATH the difference is $-0.006$, with an interval of $[-0.023,0.000]$.
The cost of re-probing is not recovered in either direction (Appendix~\ref{sec:exp-changepoint}).

On raw scores over the $350$ problems the unprobed random order of Table~\ref{tab:changepoint-alloc} sits at or above every metered arm at every binding budget, so the decisive comparison is between either arm and measuring nothing.
All arms meet the oracle once the budget stops binding, at $0.543$ on raw scores over the $350$ problems. On recalibrated scores at $\delta = 0.2$ they meet the oracle at $0.454$ with undecided labels counted wrong and at $0.526$ with them counted right.
At this $\delta$, $0.486$ of the panel's chains are censored.
In a replay of this workload an ordering obtained at a change-point is worth less than its probe, as an ordering obtained once is.

\fi

\subsection{Allocation value}\label{sec:supp-value}

\paragraph{LedgerAlloc's allocation by information rate, and the budget regime where the ordering can matter.}
\label{sec:eval-ledgeralloc-ttc-allocation}
The LedgerAlloc allocator greedily spends the next unit of compute on the problem with the highest ledger information rate, the knapsack allocation of Proposition~\ref{prop:ttc-knapsack} and Theorem~\ref{thm:online-ttc-tight} as replayed on the cached chains.
Because a greedy allocator funds each problem's full solve cost in priority order while uniform allocation caps every problem at $B/N$, a comparison against uniform alone conflates two distinct effects: the \emph{ordering} supplied by the information rate, and the \emph{scheduling} discipline of sequential full funding.
We therefore report a random-order control (identical to LedgerAlloc in every respect except that the priority order is drawn uniformly at random) alongside every budget. We also report each budget's \emph{slack}, the difference between the budget available after exploration and the cost of funding every solvable problem.
When a problem that no budget solves draws nothing beyond its exploration cost, a budget with non-negative slack cannot discriminate between priority orders: every one of them funds the identical set, so all of them tie the oracle by construction.
Uniform allocation is not a priority order and can still fall short.

On the cached panel of $350$ problems, read as in \S\ref{sec:metering-bindingness}, the information-rate ordering does a little work where the budget binds.
It beats the random-order null by $+0.006$, $+0.017$ and $+0.017$ at $B/N = 4$, $6$ and $8$ ($+0.008$, $+0.034$ and $+0.018$ with undecided chains read right).
Of these margins, only the one at $B/N = 6$ with undecided chains read right has an interval excluding zero.
Each interval comes from a two-level resample, over problems and then over the order of each problem's chains.
The null runs the same exploration probe as LedgerAlloc, so this margin measures the ordering alone; the comparison against an unprobed order at equal total spend runs the other way (\S\ref{sec:allocator}).
Where the budget does not bind for any arm ($B/N \ge 20.6$; $25.0$ with undecided chains read right), every priority order, LedgerAlloc, the random order and the oracle among them, funds every solvable problem and scores $0.454$ ($0.526$).
The margin over uniform at the first such budget tested, $+0.214$ at $B/N = 24$ ($+0.163$ at $B/N = 40$ with undecided chains read right), is therefore the full-funding-versus-capping contrast alone, and would survive deleting the ledger.

The transition from binding to non-binding budgets is swept in Table~\ref{tab:eval-ledgeralloc-ttc-allocation} on raw scores at $\delta = 0.05$ over the panel's $350$ problems, where the ordering's margin over the random order falls to zero in the first row with non-negative slack.
On those scores the estimated-versus-true difficulty correlation is $0.67$, and the estimated rate ranks problems by realized solve cost at Spearman $-0.412$ over the solvable set on steps disjoint from the stopping rule's; the same-chain value, $-0.699$, is a control.
There the ordering is informative.
The non-binding budget cannot resolve the difference.

\begin{table}[t]
\centering
\small
\caption{\textbf{The information-rate ordering separates from the random-order null only in the rows where the budget binds.} LedgerAlloc against a random-order null at fixed total budget,
solved-fraction on the panel's $350$ problems, averaged over $12$ seed subsets. Scores are raw at $\delta = 0.05$, with cost counting the steps read by the stop until it accepts a chain whose final answer is correct; the random-order column is a mean over permutations with $2.5$/$97.5$ percentiles.
\emph{Slack} is the budget remaining once exploration is spent and every solvable problem funded,
taken as the smallest over the 12 subsets, so non-negative slack means no draw binds and no priority order can be distinguished from any other in any of them.
Uniform allocation caps each problem at $B/N$, so it can still fall short of the oracle.
Uniform and the Oracle pay no exploration.
The Oracle orders by the true rate, so it differs from the true-rate column only by the probe charge.
Its own slack is the tabulated slack plus the exploration cost, so at $B/N = 12$ the Oracle is unbound.
The null runs the same probe as LedgerAlloc, so the margin measures the ordering alone; the information-rate ordering beats it only in the binding rows.}
\label{tab:eval-ledgeralloc-ttc-allocation}
\begin{tabular}{rrccccc}
\toprule
$B/N$ & slack & Uniform & LedgerAlloc & Random order & True-rate order & Oracle \\
\midrule
$4$ & $-2510$ & $0.000$ & $0.113$ & $0.063$ {\scriptsize $[0.055,0.071]$} & $0.126$ & $0.329$ \\
$6$ & $-1950$ & $0.102$ & $0.289$ & $0.182$ {\scriptsize $[0.168,0.195]$} & $0.268$ & $0.449$ \\
$8$ & $-1390$ & $0.240$ & $0.394$ & $0.301$ {\scriptsize $[0.288,0.312]$} & $0.385$ & $0.522$ \\
$12$ & $-270$ & $0.342$ & $0.537$ & $0.532$ {\scriptsize $[0.529,0.535]$} & $0.538$ & $0.540$ \\
$18$ & $+1410$ & $0.398$ & $0.540$ & $0.540$ {\scriptsize $[0.540,0.540]$} & $0.540$ & $0.540$ \\
\bottomrule
\end{tabular}

\end{table}

The per-stratum view on the same scores shows the same lesson.
The GSM8K stratum is the one whose own budget binds (slack $-566$): there LedgerAlloc reaches $0.541$ against $0.495$ for the random order and $0.343$ for uniform, with an oracle of $0.615$.
The MATH stratum does not bind (slack $+350$), and LedgerAlloc, the random order and the oracle all score $0.398$ against uniform's $0.377$.
The slack accounting places the global run at $B/N = 12$ just inside the binding region (slack $-270$). There the ledger's margin over the random order is $+0.002$ $[0.000, 0.058]$ by the BCa estimate and $+0.005$ as the difference of the two arms' unrounded means, so almost none of its margin over uniform is reallocation.

The table's only interval, on the random-order column, is the $2.5$/$97.5$ percentile band of $200$ permutations of the random order over the table's twelve fixed subsets of the $350$ problems, so it measures the spread of random orders and not problem-level uncertainty.
Its narrowness follows from that design and is not a problem-level guarantee.
The comparison of interest is against the random-order null in the binding rows.

\subsection{The stop as a controller}\label{sec:supp-controller}

\paragraph{The InfoSat controller against fixed-length chains at matched budget.}
\label{sec:eval-infosat-controller-vs-fixed-length}
The InfoSat adaptive chain-length controller halts when the chain's evidence $|\Lambda_t|$ reaches the boundary $A_\delta$.
Evaluated on raw scores over the $350$ problems of the cached real-PRM panel (Section~\ref{sec:eval-intrinsic-time-ledger-real-reasoning-at-scale};
$175$ evaluation problems, $127$ GSM8K and $48$ MATH), it reaches solved-fraction $0.589$ versus fixed-length $0.543$ at matched budget (difference $+0.046$, percentile bootstrap $95\%$ CI $[0.017, 0.080]$).
It is charged $1.5\%$ more reasoning steps ($7.46$ vs $7.35$).
Run on the MATH problems alone, with their own $50$-problem evaluation half, it is charged $15\%$ fewer.
On the raw scores used here, $0.266$ of the panel's chains are censored, ending before their evidence reaches the boundary.
A censored chain, whether it reached its generation cap or ended earlier, takes the sign of its final evidence as its verdict and counts at its length.
The stop is charged only for the steps before it fires but is credited with the final answer of the full chain, so these step counts understate the cost of its answers.
With the chains that supply its answers counted at full length, the stop takes $3.7\%$ more steps than fixed length on this split ($24.11$ against $23.25$ per problem).
Against best-of-$N$ self-consistency the verdict depends on the budget.
At best-of-$N$'s smallest feasible budget of $28$ steps, where best-of-$N$ draws a single chain, InfoSat solves $0.629$ ($0.266$ of the panel's chains censored) against best-of-$N$'s $0.543$.
The difference is $+0.086$, with percentile bootstrap $95\%$ CI $[0.040, 0.131]$.
Best-of-$N$ reaches $0.697$ only at a budget of $100$ steps, where InfoSat reads $0.629$.
Charged for the full chains whose answers it is credited with, the stop costs $28.04$ steps per problem at $28$ steps, against best-of-$N$'s $23.25$, so the comparison at that budget favors InfoSat.
Charged in that way at $100$ steps, the stop stays within the budget on $172$ of the $175$ problems and still solves $0.629$.
Best-of-$N$'s number of chains is set from the mean chain length, so best-of-$N$ is charged more than the budget on $52$ problems at $28$ steps and on $60$ at $100$ steps, where its mean charge is $86.9$ steps per problem.
On raw scores over the $350$ problems the ledger-adaptive stop is ahead of fixed-length accuracy at the matched budget.
At $28$ steps it solves $0.629$ ($0.266$ of the panel's chains censored) against fixed length's $0.543$, with $17$ problems gained and $2$ lost (exact McNemar $p = 0.0007$).
At every budget of the sweep, from $4$ to $100$ steps, the interval excludes zero.
With the scores recalibrated at $\delta = 0.2$, the stop solves $0.580$ of the $350$ problems against fixed length's $0.554$ at matched budget, with undecided labels counted wrong.
The difference is $+0.026$, with interval $[0.006, 0.046]$.
With them counted right the stop solves $0.740$ against $0.729$.
The difference is $+0.011$, with interval $[-0.009, 0.031]$, which contains zero.
At this $\delta$, $0.486$ of the panel's chains are censored.
When the chains that supply its answers count at full length, the stop takes a median of $5.7\%$ more steps than fixed length on recalibrated scores, and the median increase is $8.8\%$ on raw scores, over $100$ random tuning and evaluation splits of the $350$ problems.
%

\paragraph{The ledger-adaptive stop in a live generate-score-stop loop.}
\label{sec:eval-ledger-controllers-live-loop}\label{sec:exp-realm}
The cached-consumer studies (Section~\ref{sec:eval-infosat-controller-vs-fixed-length},
Section~\ref{sec:eval-ledgeralloc-ttc-allocation}) evaluate the InfoSat stop and LedgerAlloc allocator over a \emph{fixed} cached panel, which cannot simulate the behavior a deployed controller produces: adaptive stopping changes \emph{which} tokens get generated.
Here the InfoSat stop drives a live generate-score-stop loop on \texttt{Qwen2.5-1.5B} with a real process-reward model, on GSM8K.
In the loop the process-reward model scores each step on the prompt and that step's text alone.
The loop's own fixed-length chains, and the chains of the cached panel, are scored on the prompt and every earlier step.
The InfoSat stop reads the step-alone scores.
The ledger-adaptive policy spends $203.8$ tokens per problem against $658.2$ for fixed-length generation, $69\%$ fewer, with a mean InfoSat stop at step $3.3$.
The fixed-length baseline is the first of eight baseline chains generated for each problem in one batch at a $6{,}144$-token cap.
It is charged the padded width of that batch, the length of the longest of the eight chains.
The reading on the cached panel in Section~\ref{sec:eval-infosat-controller-vs-fixed-length}, $1.5\%$ more steps than fixed length pooled and $15\%$ fewer on MATH, is measured against a different baseline: the first chain truncated at the step budget nearest the stop's rounded mean spend, counted in steps.
Its saving is an upper bound (\S\ref{sec:eval-infosat-controller-vs-fixed-length}).
On GSM8K, the dataset of this loop, that budget falls below the stop's rounded mean spend.
A live step spans about three cached steps, so the live stop at step $3.3$ does not come earlier than the cached stop.

%
%
%

\subsection{Re-probing at a real change-point}\label{sec:exp-changepoint}

On simulated Beta-family populations with one known change-point, both arms probe every problem.
There, restarting the allocator at the change with the budget split in half pays at the tighter of the two budgets tested when the post-change segment is harder.
When the shift is benign, the restart costs more than it returns at that budget (\S\ref{sec:exp-d7}).
Theorem~\ref{thm:nonstationary} bounds the drift-aware strategy alone and makes no prediction about this split.
The cached panel supplies a change-point that was not drawn: its $350$ problems divide into $250$ GSM8K and $100$ MATH. The boundary between them is a workload shift a deployment would experience.

On recalibrated scores at $\delta = 0.2$, with every step of each committed chain counted, MATH is the harder segment by every standard reading.
With undecided labels counted wrong, $0.580$ of the GSM8K problems are solved at some budget against $0.140$ of the MATH problems, at a conditional cost of $31.2$ steps per solved problem against $114.5$.
With them counted right the shares are $0.640$ and $0.240$, at $33.2$ and $98.1$ steps.
At this $\delta$, $0.486$ of the panel's chains are censored, ending before their evidence reaches the boundary.
Solves per funded step, $0.0320$ for GSM8K against $0.0087$ for MATH with undecided labels counted wrong, is the reciprocal of that conditional cost, so it always names the same segment as that cost.
The readings agree at $\delta = 0.2$, $0.1$ and $0.05$ with undecided labels counted either way.
Each direction of the shift is named here by its source and its target.

On raw scores over the $350$ problems, Table~\ref{tab:changepoint-alloc} sweeps the re-calibration dial $\rho$, the fraction of the post-change segment that is re-probed at the boundary.
At $\rho=0$ the allocator funds the post-change segment in a fixed random order without probing any of its problems; at $\rho=1$ it re-probes the whole segment.
The arm at $\rho = 0$ is therefore not the drift-blind strategy of \S\ref{sec:exp-d7}, which explores once across all problems.
Every arm pays for its own probes. The comparator is an unprobed uniformly random priority order at equal total spend.
Every arm and the comparator are replayed with each problem's solvability and cost known in advance.

On these scores full re-probing sits below the unprobed arm at every budget at which the metered arms are bound, in both directions, except three ties from GSM8K to MATH.
The ties fall at $B/N = 10$, both $0.471$, at $B/N = 12$, a budget omitted from the table, and at $B/N = 2$, where no metered arm funds any problem; all three are forced by the bills, so the dial cannot matter there.
An interior value of the dial never rises more than a hundredth above $\rho = 0$.
Every interior value of the dial fails to recover a benefit, so charging a full re-probe does not produce the result.
The contrast is the solved fraction with full re-probing minus the fraction with the segment unprobed.
At eight steps per problem from MATH to GSM8K, with the unprobed segment's funding order averaged over uniformly random orders, the contrast is, by the BCa estimate, $-0.056$ with interval $[-0.098,-0.020]$.
The interval comes from resampling the problems and excludes zero, on the side of a loss.
Full re-probing loses in the table, with a signed arm-mean difference of $-0.059$.
From GSM8K to MATH, averaged the same way, the difference is $-0.006$ with an interval of $[-0.023, 0.000]$.
Re-probing therefore shows no detectable benefit in either direction.

On raw scores over the $350$ problems the random-order comparator sits at or above every metered arm at every binding budget.
All arms meet at the oracle's $0.543$ once the budget stops binding.
On recalibrated scores at $\delta = 0.2$ all arms meet the oracle at $0.454$ with undecided labels counted wrong and at $0.526$ with them counted right.
The standing negative extends: in a replay of this workload an ordering obtained at a change-point is worth less than the probe that yields it, exactly as an ordering obtained once is.

\begin{table}[t]
\centering
\caption{\textbf{At a real change-point re-probing shows no detectable benefit under a binding budget, in either direction of the shift.} Solved fraction on raw scores over the panel's $350$ problems, where the panel's censored share is $0.266$, as the re-probe fraction $\rho$ is swept, at probe depth $m=3$, over the binding budgets up to $B/N = 10$. $\rho=0$ funds the post-change segment in a fixed random order without probing it, and $\rho=1$ re-probes the whole segment; every arm is charged for its own probes. \emph{rand} is an unprobed uniformly random priority order at equal total spend and \emph{oracle} is the cheapest-solve-first knapsack optimum. Budgets are quoted as a multiple of the problem count.}
\label{tab:changepoint-alloc}
\small
\begin{tabular}{llcccccccc}
\toprule
Direction & $B/N$ & $\rho{=}0$ & $0.10$ & $0.25$ & $0.50$ & $0.75$ & $1.00$ & rand & oracle \\
\midrule
MATH$\to$GSM8K & 2 & 0.102 & 0.103 & 0.097 & 0.051 & 0.051 & 0.051 & 0.132 & 0.277 \\
 & 3 & 0.179 & 0.175 & 0.177 & 0.151 & 0.086 & 0.086 & 0.195 & 0.366 \\
 & 4 & 0.251 & 0.238 & 0.233 & 0.237 & 0.186 & 0.126 & 0.251 & 0.420 \\
 & 6 & 0.347 & 0.330 & 0.333 & 0.323 & 0.317 & 0.289 & 0.373 & 0.489 \\
 & 8 & 0.448 & 0.428 & 0.431 & 0.421 & 0.400 & 0.389 & 0.489 & 0.531 \\
 & 10 & 0.543 & 0.539 & 0.528 & 0.502 & 0.477 & 0.480 & 0.543 & 0.543 \\
\midrule
GSM8K$\to$MATH & 2 & 0.000 & 0.000 & 0.000 & 0.000 & 0.000 & 0.000 & 0.129 & 0.277 \\
 & 3 & 0.091 & 0.077 & 0.063 & 0.060 & 0.060 & 0.060 & 0.191 & 0.366 \\
 & 4 & 0.187 & 0.187 & 0.170 & 0.146 & 0.131 & 0.131 & 0.254 & 0.420 \\
 & 6 & 0.331 & 0.325 & 0.313 & 0.312 & 0.291 & 0.266 & 0.368 & 0.489 \\
 & 8 & 0.409 & 0.409 & 0.409 & 0.409 & 0.404 & 0.403 & 0.490 & 0.531 \\
 & 10 & 0.471 & 0.471 & 0.471 & 0.471 & 0.471 & 0.471 & 0.543 & 0.543 \\
\bottomrule
\end{tabular}

\end{table}

The reading has limits. The comparison charges re-calibration a probe at the same per-problem depth as the pre-change phase, so a re-calibration that reused the pre-change sample more cleverly is untested.
And the forward commitment is pro rata on segment size; an allocator that reserved budget for the post-change segment by some other rule would spend differently, though it would still face the ordering priced by the table.

\section{Training on the rate}\label{sec:supp-training}

This evaluation fine-tunes the generator on the identity's dense reward and reads the evidence rate of its chains.

\ifdefined\evalmainpaper

\subsection{The dense reward: detailed readings}\label{sec:supp-training-readings}

\begin{figure}[t]
\centering
\includegraphics[width=\linewidth]{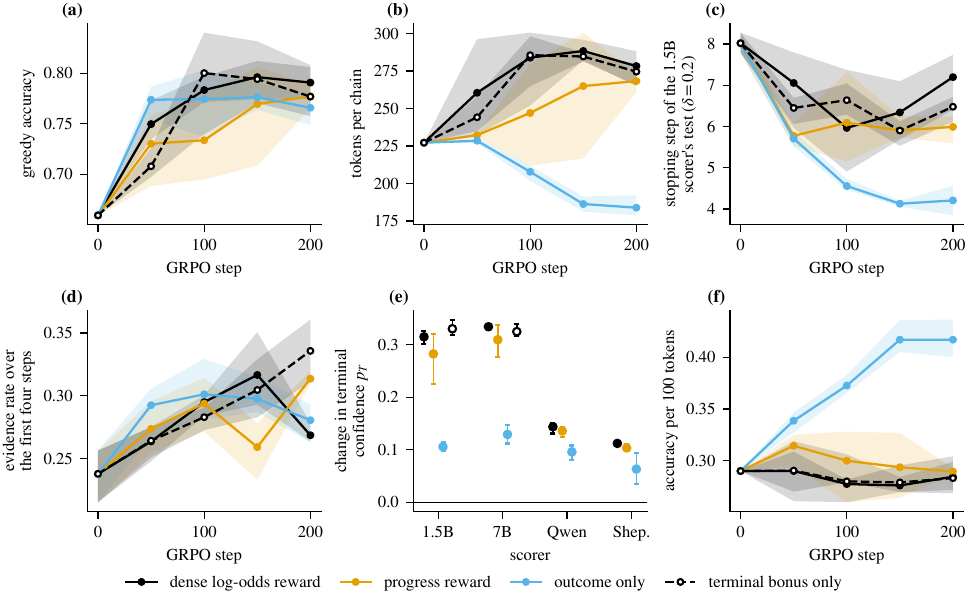}
\caption{\textbf{Training on the identity's dense reward raises the scorer's terminal score with more tokens and no resolved gain in greedy accuracy over outcome-only training.} Panels (a)--(d) and (f) show greedy accuracy, tokens per chain, the stopping step of the training scorer's test, the evidence rate over the first four steps and accuracy per $100$ tokens against the training step. Lines are seed means for the dense log-odds reward, the step-score progress reward, the outcome reward alone and the terminal bonus alone; bands span the seeds. (e) Change in terminal confidence $p_T$ from the first to the last checkpoint under the training scorer, its larger sibling and scorers of two other families.}
\label{fig:dense-reward-body}
\end{figure}

Fine-tuning the generator on the identity's dense reward raises the terminal scores of the training scorer and its held-out $7$B sibling at half again as many tokens as outcome-only training, with no resolved gain in greedy accuracy (Figure~\ref{fig:dense-reward-body}).
Greedy accuracy rises from $0.659$ to $0.791$ under the dense reward and to $0.766$ under the outcome reward alone.
The dense arm's margin over the outcome arm covers zero in every seed.
The outcome reward alone shortens the chains, from $227$ to $184$ tokens, while both shaped rewards lengthen them, to $278$ and $268$ tokens.
The token-efficiency gain reported for progress-shaped training \cite{qu2025mrt} does not appear for the step-score progress reward trained here, whose potential differs from theirs.
The training scorer's terminal score rises to $0.67$ and $0.63$ under the two shaped rewards against $0.46$ under the outcome reward.
The held-out $7$B scorer's terminal score rises with the training scorer's.
With the scorer recalibrated on the first four steps of each policy's chains, the dense and outcome arms show no resolved difference in prefix evidence rate.
That reading detects a difference with probability $0.8$ only above about $0.10$ per step.
It removes any rise common to the log-odds of a policy's prefix scores.
With one calibration shared by both arms, the dense arm's margin over the outcome arm is $+0.013$ $[+0.003, +0.023]$ with the base policy's map and $+0.005$ $[-0.004, +0.014]$ with the map fitted at the last checkpoint, pooled over seeds.
A fourth arm credits the dense arm's return at the last step alone.
Against the outcome arm it lengthens the chains and raises the terminal score as the dense arm does, with no resolved gain in greedy accuracy.
The return drives the longer chains and the confidence.
Part of the confidence that the shaped rewards earn belongs to the chains: scorers of two other families rate the shaped arms' chains above the outcome arm's, at a quarter of the training family's separation (Figure~\ref{fig:dense-reward-body}e).
With each scorer recalibrated on each trained policy's chains, the two other families read no prefix-rate gain for the dense arm that holds across seeds (Appendix~\ref{sec:exp-dense-reward}).

\fi

\subsection{Training on the evidence rate}\label{sec:exp-dense-reward}

The identity names a dense reward: the per-step log-odds increment of a calibrated scorer, one unit of reward per confidence boundary crossed.
Meta reinforcement fine-tuning trains on a related progress bonus, the change in the likelihood of eventual success after each block, and reports gains in token efficiency over outcome-reward training \cite{qu2025mrt}.
The same generator, Qwen2.5-1.5B, is fine-tuned under four rewards for the same number of updates and samples on GSM8K training prompts, with the Skywork 1.5B process-reward model scoring every sampled chain step by step.
The dense arm's reward at step $t$ is $(\mathrm{logit}\, p_t - \mathrm{logit}\, p_{t-1})/A$ with $A = \log(0.95/0.05)$, the progress arm's is $p_t - p_{t-1}$, and the outcome arm has no reward along the chain.
All three add the outcome reward at the last step.
By Proposition~\ref{prop:shaping} the two shaped returns are the outcome reward plus a terminal-confidence bonus, $\mathrm{logit}\, p_T / A$ in the dense arm and $p_T - 1/2$ in the progress arm, so a shaped arm differs from a terminal bonus only in where along the chain the credit lands.
A fourth arm holds the dense arm's return and moves all of it to the last step: no reward along the chain, and $\mathrm{logit}\, p_T / A$ with the outcome reward at step $T$, so that every token of the chain is credited alike.
Credit is assigned by reward-to-go: every token of step $t$ is credited with the reward from $t$ onward, baselined by the group mean of the total return over the eight samples of the prompt and scaled by its standard deviation. The outcome arm's advantage is therefore the outcome-supervised advantage of group-relative policy optimization \cite{shao2024arxiv240203300b}, the group-normalized outcome reward on every token; its loss is a mean over all tokens of the batch, where the cited objective first averages within each chain.
Training runs $200$ steps of eight prompts and eight samples each, over three seeds per arm.
Each step samples from the current policy at temperature $1$ with the default top-$50$ truncation of the Hugging Face \texttt{transformers} library.
It then makes one update on those samples, with a small relative-entropy penalty to the initial policy.
The held-out $200$ problems of \S\ref{sec:exp-two-prm} are evaluated every 50 steps: greedy accuracy, tokens and reasoning steps, four sampled chains, and under the training scorer the stopping time of the cumulative rule, the prefix evidence rate over the first four steps and the verdict accuracy.
Those chains use the corpus settings of \S\ref{sec:exp-two-prm}, temperature $0.8$ and top-$p$ $0.95$ with the default top-$50$ truncation.
The terminal score under the held-out Skywork 7B scorer at the first and last checkpoint is the check against reward hacking.

\begin{figure}[t]
\centering
\includegraphics[width=\linewidth]{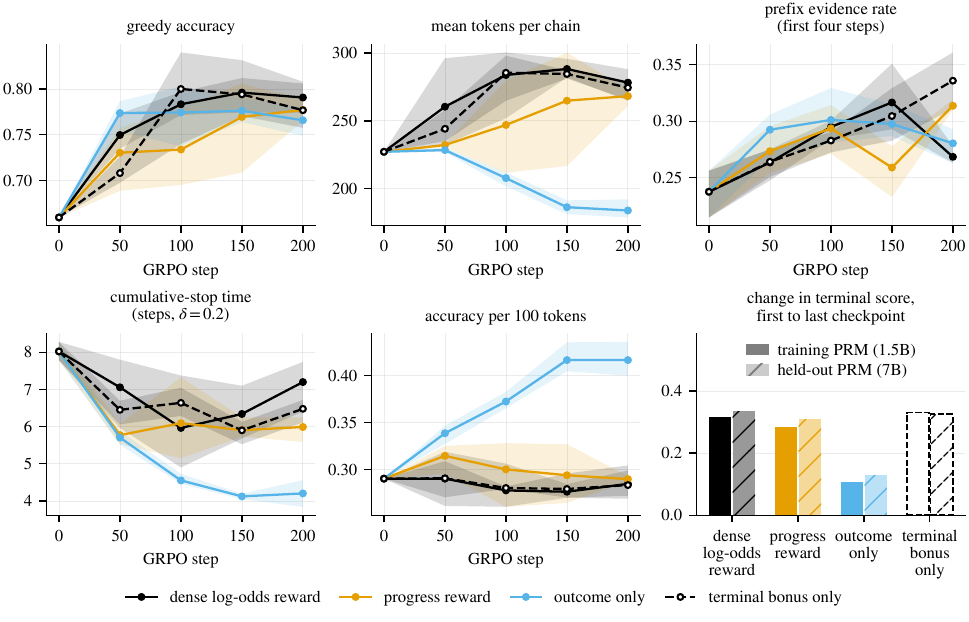}
\caption{\textbf{Training on the identity's dense reward raises both scorers' terminal scores at half again as many tokens as outcome-only training, with no resolved gain in greedy accuracy; a terminal-confidence bonus alone also lengthens the chains and raises both scorers' terminal scores, while the outcome reward alone shortens the chains.} Held-out greedy accuracy, tokens per chain, prefix evidence rate, cumulative-stop time and accuracy per hundred tokens against the training step for the four rewards, as seed means with bands over the seeds. Last panel: the change in terminal score under the training scorer and under the held-out 7B scorer from the first to the last checkpoint.}
\label{fig:dense-reward}
\end{figure}

Every arm learns, but the arms learn different things.
On the held-out problems, with undecided labels set aside, greedy accuracy rises from $0.659$ to $0.791$ under the dense reward, $0.777$ under the step-score progress bonus and $0.766$ under the outcome reward alone, with the seed ranges drawn as bands in Figure~\ref{fig:dense-reward}.
At the last checkpoint the dense arm's margin over the outcome arm is $+0.031$, $+0.021$ and $0.000$ across seeds.
The progress arm's margin averages $+0.008$ over the seeds, with every interval of either arm covering zero.
Token efficiency separates them.
The outcome arm shortens its chains from $227$ to $184$ tokens and from $11.2$ to $8.5$ steps.
With undecided labels set aside, the shortening is not a selection of shorter correct samples.
At the first checkpoint the base policy's correct sampled chains are longer than its incorrect ones, $223$ against $215$ tokens and $11.3$ against $10.3$ steps.
Within a problem an incorrect chain is shorter than a correct one by $35$, $42$ and $36$ tokens across seeds, with every interval excluding zero.
The order reverses when the undecided chains are counted as correct.
The incorrect chains are then longer by $8$ tokens on average within a problem.
Both shaped arms lengthen theirs, to $278$ and $268$ tokens and $18.9$ and $16.3$ steps.
So accuracy per hundred tokens rises from $0.290$ to $0.417$ under the outcome reward and stays near its start under the shaped ones, at $0.285$ and $0.290$ (Figure~\ref{fig:dense-reward}).
The dense arm's token excess over the outcome arm is $+89$ $[+81, +98]$, $+107$ $[+97, +116]$ and $+86$ $[+78, +95]$ across seeds.
The progress reward here uses the scorer's step score in place of the success probability of a forced answer.
The token-efficiency gain reported for meta reinforcement fine-tuning over outcome-reward training does not appear here for either shaped reward: the outcome-reward arm has the highest accuracy per hundred tokens of the three.

The shaped rewards raise the scorer's terminal score.
The terminal score of the training scorer rises from $0.35$ to $0.67$ and $0.63$ under the two shaped arms, against $0.46$ under the outcome arm.
The held-out 7B scorer moves with it, from $0.27$ to $0.61$ and $0.58$ against $0.40$, so the confidence the shaped rewards earn carries to a scorer that never entered training.
With the scorer recalibrated on each trained policy's whole chains, the dense arm's margin over the outcome arm in terminal confidence resolves in one seed of three.
With the scorer recalibrated on the first four steps of each policy's chains, where the prefix rate is read, the dense arm's margin over the outcome arm is $+0.001$, $-0.007$ and $-0.030$ across seeds, every interval covering zero.
That reading detects a margin with probability $0.8$ only above $0.11$, $0.13$ and $0.16$ per step in the three seeds and $0.10$ pooled.
A rise of $0.70$ in the log-odds of each of the dense arm's first four step scores, which the base policy's map reads as $+0.10$ per step, leaves this margin unchanged.
With one map shared by both arms, the dense arm's margin is $+0.021$, $+0.017$ and $+0.002$ under the base policy's calibration ($+0.013$ $[+0.003, +0.023]$ pooled) and $+0.014$, $+0.005$ and $-0.004$ under the calibration fitted at the last checkpoint ($+0.005$ $[-0.004, +0.014]$ pooled).
For the cumulative stop the scorer is recalibrated on each policy's whole chains.
At $\delta = 0.2$ the stop fires on $0.81$ of the dense arm's chains, against $0.70$ of the outcome arm's.
The stop comes at $7.2$ steps on average in the dense arm and at $4.2$ in the outcome arm.
The outcome arm's shorter chains end before the boundary more often.
At $\delta = 0.05$ the stop fires on $0.33$ of the dense arm's chains and $0.19$ of the outcome arm's.
Across the three values of $\delta$ the stop's verdict is right on $0.89$ to $0.90$ of the dense arm's chains and $0.83$ to $0.84$ of the outcome arm's.
A policy trained on the per-step log-odds increment produces longer chains that both scorers rate higher.
The reward raises the scorer family's terminal scores with half again as many tokens and no resolved gain in greedy accuracy over the outcome reward.

The fourth arm settles where the longer chains come from.
Its greedy accuracy is $0.777$, between $0.758$ and $0.808$ across seeds, at $275$ tokens and $21.1$ steps.
Its terminal score is $0.68$ under the training scorer and $0.60$ under the held-out one.
Against the dense arm its token count differs by $-3$ $[-11, +5]$, $-9$ $[-16, -2]$ and $+1$ $[-6, +8]$ across seeds and its terminal score under either scorer by at most $0.03$.
Under either per-policy recalibration, on whole chains or on the first four steps, its prefix rate exceeds the dense arm's in every seed, by a margin that resolves in at most one seed of three.
Against the outcome arm it shows the dense arm's profile: greedy accuracy within $0.03$ with every interval covering zero, at $+86$ to $+99$ tokens.
Its terminal score is higher by $0.21$ to $0.23$ under the training scorer and by $0.17$ to $0.23$ under the held-out one.
So the return drives the longer chains and the confidence: a bonus in the scorer's terminal confidence lengthens the chains by itself.

\begin{figure}[t]
\centering
\includegraphics[width=0.96\linewidth]{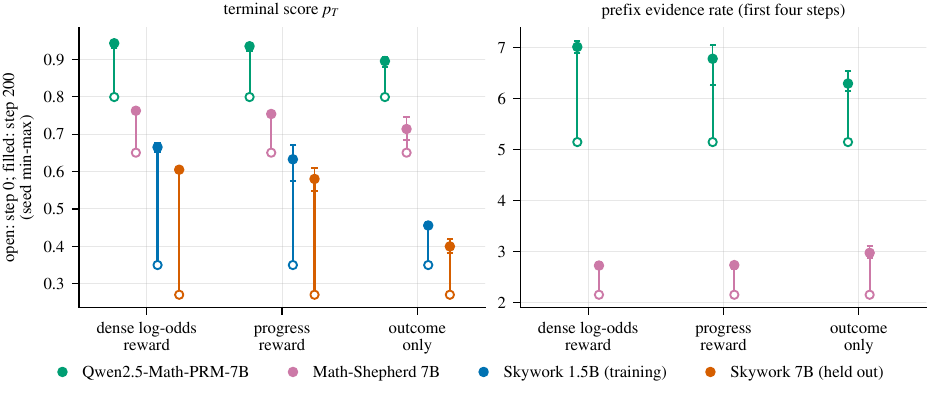}
\caption{\textbf{Scorers of two other families rate the shaped arms' chains more confidently than the outcome arm's, at a quarter of the training family's separation, so part of the confidence earned by the shaped rewards belongs to the chains.} Terminal score (left) and prefix evidence rate (right) of the greedy held-out chains under Qwen2.5-Math-PRM-7B and Math-Shepherd at the first checkpoint (open) and the last (filled, with the seed range), beside the terminal score under the two Skywork scorers. The prefix rate is read on raw scores; the recalibrated rates in the text are not in the figure.}
\label{fig:cross-family-scoring}
\end{figure}

The same chains re-scored by scorers of two other families, which never entered training, say whether that confidence belongs to the chains or to the family (Figure~\ref{fig:cross-family-scoring}).
Qwen2.5-Math-PRM-7B shares the Qwen2.5-Math base with the Skywork scorers, and Math-Shepherd is built on a Mistral base.
Under Qwen2.5-Math-PRM-7B the terminal score of the greedy held-out chains rises from $0.799$ to $0.943$ and $0.935$ under the shaped rewards, against $0.895$ under the outcome reward.
The dense arm's margin over the outcome arm is $+0.052$ $[+0.015, +0.090]$, $+0.050$ $[+0.010, +0.091]$ and $+0.042$ $[+0.008, +0.081]$ across seeds, $+1.8$ to $+2.7$ in log-odds.
Under Math-Shepherd it rises from $0.650$ to $0.763$ and $0.754$ against $0.714$, with margins of $+0.052$ $[+0.015, +0.092]$, $+0.082$ $[+0.041, +0.122]$ and $+0.013$ $[-0.021, +0.051]$.
The arms keep the order the training scorer reads, at a quarter of its separation: the Skywork scorers set the dense arm $0.21$ of terminal score above the outcome arm, the two other families $0.05$.
With each scorer recalibrated on each trained policy's chains, the two families read no prefix-rate gain for the dense arm that holds across seeds.
With the same recalibration, the verdict accuracy of either family exceeds each arm's accuracy by $0.04$ to $0.16$.
So graders that never entered training rate the chains produced by a shaped reward more confidently.
Most of the gain stays with the family that shaped the reward.

On sampled chains at the corpus settings the shaped arms lead the outcome arm by $+0.03$ to $+0.05$ of accuracy at $+84$ to $+91$ tokens. The intervals of these leads exclude zero in one seed of three for the dense arm and in two of three for the progress arm.
The terminal-bonus arm leads the outcome arm by $+0.05$ to $+0.07$, with intervals excluding zero, at $+82$ to $+98$ tokens.
The training curves show the same split, the shaped arms' chains growing from $167$ to about $250$ tokens over the $200$ updates while the outcome arm's stay near $170$, at a relative entropy to the initial policy of about $0.04$ nats per token at the end for every arm.
Several limits bound the reading.
The generator is a 1.5B base model on GSM8K, trained for $200$ updates of $64$ samples over three seeds, so the ordering of the arms is the claim and the seed ranges are its resolution.
The cross-family reading uses the greedy chains alone.
And the two shaped rewards are scaled in confidence-boundary and probability units, matched to the outcome arm on the outcome term alone.

\ifdefined\evalmainpaper

\section{Synthetic checks of the theorems}\label{sec:synthetic-checks}

The binary, multi-class, depth-decay, calibration and small-gap predictions are checked on simulated data, where the rate at which information arrives is known and the evidence time it predicts can be compared with the realized stop.
The allocation, drift and population-shape stages record realized solved-count regret, which no result of the paper predicts.

\subsection{Summary of the synthetic stages}\label{sec:synthetic-summary}

Each stage except the allocation and population-shape stages states a falsifiable prediction; for the drift stage it is a criterion stated before the run (\S\ref{sec:exp-d7}).
The partial and negative outcomes are collected in \S\ref{sec:synthetic-negatives}.
Figure~\ref{fig:synthetic-summary} plots each stage's measurement.
Panels (a)--(e) set it against the stage's prediction.
The drift stage is shown in Figure~\ref{fig:drift-split-dial}a.

\begin{figure}[t]
\centering
\includegraphics[width=\linewidth]{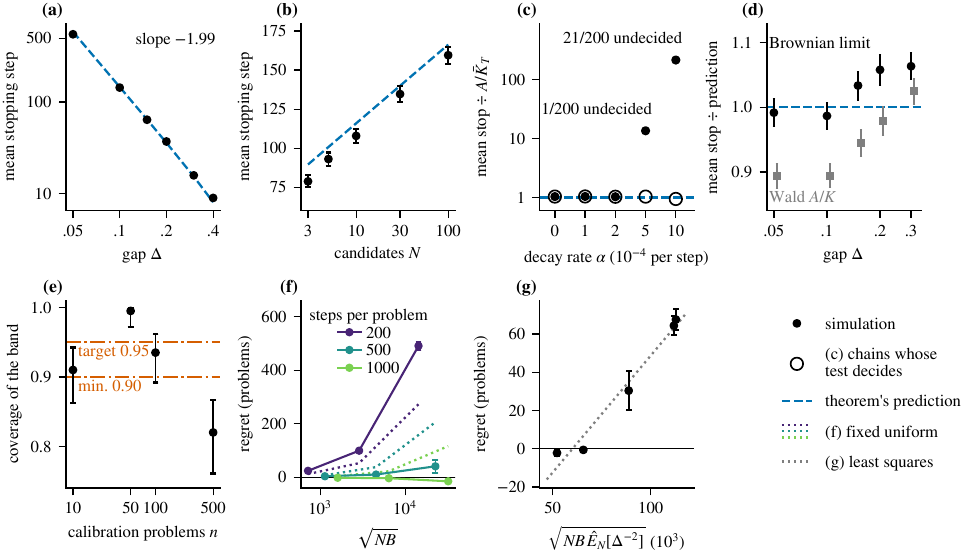}
\caption{\textbf{Each theorem's prediction is met on data drawn from its own model, except at fast depth decay (c); no theorem predicts the coverage plotted in (e) or the realized solved-count regret in (f) and (g).} (a) Binary reward model: mean stopping step against the gap $\Delta$, with Wald's $A/K$. (b) Multi-class reward model: mean stopping step against the number of candidates $N$, with the bound $(\log N + \log\delta^{-1})/K_{\min}$. (c) Depth decay: mean stopping step over $A/\bar K_T$ for all chains (filled) and for the chains whose test decides (open), with the count of chains still undecided at the step cap; these chains set the mean at the two fastest rates. (d) Diffusive limit: mean stopping step over the Brownian first-passage mean $(A/2)\tanh(A/2)/\Delta^2$ (circles) and over Wald's $A/K$ (squares, drawn at $1.04\Delta$). (e) Coverage of an ad hoc band $T_{\rm band}$ around the calibration plug-in against the calibration size $n$, with the $0.95$ target and the $0.90$ minimum. (f) Online allocation: realized solved-count regret of the two-phase allocator against $\sqrt{NB}$, one line per budget per problem, with fixed-uniform allocation dotted in the same color. (g) Population shape: realized solved-count regret against $\sqrt{NB\cdot\widehat\E_N[\Delta_i^{-2}]}$, with the affine least-squares line. Panels (f) and (g) use one order of the tied problems, the default of numpy's sort (\S\ref{sec:exp-d5}). Bars are one standard error over chains in (a), (b) and (d), Wilson $95\%$ intervals in (e) and one standard error over population seeds in (f) and (g).}
\label{fig:synthetic-summary}
\end{figure}

\begin{itemize}[leftmargin=*]
\item \textbf{Binary.} Empirical chain length matches the Wald prediction $A/K$ to within a factor $[0.94, 1.11]$ across the $\Delta$-grid.
At the two smallest gaps the exact means fall below $0.95$ of $A/K$, to $0.918$ at $\Delta = 0.05$: stops at the wrong boundary lower the mean at small gaps (Theorem~\ref{thm:binary-prm}(i)).
The band $[0.90, 1.15]$, recorded after the run, contains the sampled range.
It also contains the exact mean ratio at every gap, which runs from $0.918$ at $\Delta = 0.05$ to $1.073$ at $\Delta = 0.40$.
The exact ratio is below one at $\Delta \le 0.20$, where $4.0$ to $4.8\%$ of chains stop at the wrong boundary.

\item \textbf{Multi-class.} Empirical $\bar T$ tracks the bound $(\log N + \log\delta^{-1})/K_{\min}\cdot(1+o(1))$ at ratio $0.88$--$0.96$ across $N \in \{3, 5, 10, 30, 100\}$, rising with $N$ up to $N = 30$.

\item \textbf{Non-i.i.d.} The Wald approximation $\bar T \approx A/\bar K_T$ holds within $5\%$ at the decay rates $\alpha \le 2 \cdot 10^{-4}$ (ratios $1.03$--$1.05$), inside the band $[0.95, 1.10]$, which was recorded after the run.
At $\alpha \ge 5 \cdot 10^{-4}$ the mean is set by the chains still undecided when the gap closes near $t = 0.2/\alpha$, which run to the step cap, so the $13.6\times$ and $214.5\times$ ratios depend on that cap.

\item \textbf{Online TTC.} The two-phase strategy attains the oracle at large $B$ ($T_\text{avg} = 1000$; mean regret at most $0.2$ at $T_\text{exp} = 30$).
At moderate $B$ ($T_\text{avg} = 500$) it solves more problems than fixed-uniform in all nine configurations, on average over random orders of the tied problems.
On the stage's grid, with $N$ and $T_\text{avg}$ varied separately, the realized solved-count regret does not follow the $\sqrt{NB}$ form of the excess-token bound (\S\ref{sec:exp-d5}).
At tight $B$ ($T_\text{avg} = 200$) the strategy is worse than fixed-uniform at every $N$ and every $T_\text{exp} \in \{10, 30, 100\}$, including $T_\text{avg} = 20\,T_\text{exp}$.
The crossover is set by $T_\text{avg}$ and is not a multiple of $T_\text{exp}$.
For $T_\text{exp} \le 30$ the loss persists when exploration is not charged (\S\ref{sec:exp-d5}).
The stage's probe reads label counts; with a probe that reads one increment the strategy is better than fixed-uniform at $T_\text{avg} = 200$ in all nine configurations.

\item \textbf{Calibration posterior.} The prediction was coverage $\ge 0.90$ across $n \in \{10, 50, 100, 500\}$, with the band's inflation factor contracting to $1 + O(1/n)$ at the tail of $n$ values.
It was recorded with the stage's results.
The band $T_{\rm band}$, an ad hoc inflation of the plug-in, covers empirical chain length with probability $0.91, 0.99, 0.94$ at $n \in \{10, 50, 100\}$ under the stage's $\mathrm{Beta}(2,8)$ prior.
The inflation contracts as predicted.
Coverage drops to $0.82$ at $n = 500$, below $0.90$.
An additive inflation of the plug-in covers less still (\S\ref{sec:eval-bernstein-pac-bayes-band}).
Neither inflation follows from a bound in the paper.
The plug-in surrogate median contracts toward the oracle as $n$ grows (median $T_{\rm post}$ from $134.7$ at $n=50$ to $72.2$ at $n=500$; oracle $64.4$).

\item \textbf{Non-stationary populations.} With the tied problems funded in random order, the drift-aware policy has the lower regret in both harsh configurations at $T_{\rm avg} = 500$ and the higher regret in both benign ones (\S\ref{sec:exp-d7}).
In the harsh regime drift-blind's regret is $1.50$, $0.89$, $1.69$ and $0.92$ times drift-aware's at $N/T_{\rm avg} = 50/500$, $50/1000$, $200/500$ and $200/1000$.
All four are below the factor of $2$ asked for in advance.
In the default order of numpy's sort the four ratios are $1.74$, $1.36$, $2.19$ and $2.25$, and the two at $N = 200$ meet that factor.
The harsh results change with the order of the tied problems (\S\ref{sec:exp-d7}).
The harsh-benign split is measured at one known change-point; Theorem~\ref{thm:nonstationary} bounds the drift-aware strategy alone and makes no prediction about this split.
On the real cached workload re-probing at a real change-point shows no detectable benefit under a binding budget (\S\ref{sec:exp-changepoint}).

\item \textbf{Diffusive limit.} Empirical $\bar T$ tracks the Brownian first-passage prediction $(A_\delta/2)\tanh(A_\delta/2)/\Delta^2$ at ratio $0.99$--$1.06$ across the whole grid, closest to $1$ at the smallest $\Delta$.
The ratios lie inside the relative-error bands of $\le 5\%$ at $\Delta \le 0.10$ and $\le 15\%$ at $\Delta \le 0.30$, which were recorded with the stage's results.
The leading-order Brownian mean and the discrete-LLR refinement coincide to within $1\%$ at $\Delta \le 0.20$.
Neither has the discrete walk's boundary overshoot, and at the grid's four gaps up to $0.20$ the discrete walk's exact mean stopping time exceeds both by $1.8\%$ to $4.3\%$.
The refinement is Wald's approximation of the expected sample size, $(A_\delta/K)\tanh(A_\delta K/\sigma^2)$ for a normal walk with the drift $K$ and the variance $\sigma^2$ of the discrete increments \cite[Ch.~3]{wald1947sequential}.

\item \textbf{Population-shape sensitivity.} On five Beta-family populations at $N = 200$ and $T_\text{avg} = 500$, realized solved-count regret rises with the realized finite-sample $\sqrt{NB\cdot\widehat\E_N[\Delta_i^{-2}]}$ along a single affine fit ($R^2 = 0.940$, slope $0.001190$, with the tied problems funded in random order).
No result of the paper predicts this relation.
With $N$ and $B$ fixed the fit varies only the inverse second moment, so this fit does not test the $\sqrt{NB}$ dependence.
On the online-TTC grid, which varies $N$ and $T_\text{avg}$ separately, the regret does not follow the $\sqrt{NB}$ form (\S\ref{sec:exp-d5}).
The shapes also vary the population mean, which the sweep does not separate from the moment.
A second sweep holds the gap mean at $0.10$ and separates the two: the regret still rises with the moment, through the mean chain cost and the budget's slack (\S\ref{sec:synthetic-negatives}).
The sampled gaps are clipped to $[0.02, 0.49]$, so every shape has a finite population moment, as Theorem~\ref{thm:online-ttc-tight} assumes.
Without the clip four of the five, the canonical $\mathrm{Beta}(2, 8)$ among them, would have an infinite one.

\item \textbf{Strategy ordering: stated in advance and partly falsified.} The ordering fixed before the run placed the greedy-SPRT controller at or above best-of-$N$, which in turn was to beat fixed-length chain-of-thought, then fixed-budget uniform, then outcome-reward only.
One of its links does not hold; a ranking implied by it is contradicted with the stage's label-count probe. On the cached real-PRM panel the order of the ledger stop and best-of-$N$ depends on the budget (\S\ref{sec:eval-infosat-controller-vs-fixed-length}),
so the first link does not hold at every budget.
At tight budgets the two-phase strategy with the label-count probe of \S\ref{sec:exp-d5} loses to fixed-uniform, the fourth strategy.
That loss contradicts the ranking of the first over the fourth implied by the ordering.
With the label-count probe, the links the data support at every budget are the ones separating any information-directed policy from outcome-reward only.
The ordering was a conjecture about how five strategies rank at every budget.
The experiments show the ranking is budget-dependent: with the label-count probe, two-phase overtakes fixed-uniform between $T_\text{avg} = 200$ and $500$, at budgets where the constraint still binds (\S\ref{sec:exp-d5}).
With a probe that reads one increment the ranking of the first over the fourth holds at $T_\text{avg} = 200$ in all nine configurations.
\end{itemize}

\subsection{Partial and negative synthetic outcomes}\label{sec:synthetic-negatives}

\begin{enumerate}[leftmargin=*]
\item \textbf{Tight-budget two-phase with the label-count probe loses to fixed-uniform.}
At $T_\text{avg} = 200$, the two-phase strategy is worse than fixed-uniform on solved-fraction at every $N$, with the regret robust to $T_\text{exp}\in\{10,30,100\}$.
The loss occurs even at $T_\text{exp} = 10$, where $T_\text{avg} = 20\,T_\text{exp}$.
On average over random orders of the tied problems, the crossover lies between $T_\text{avg} = 200$ and $500$ in all nine configurations, so it is not a multiple of $T_\text{exp}$.
For $T_\text{exp} \le 30$ the loss persists when exploration is not charged, so it is not explained by the additive exploration spend (\S\ref{sec:exp-d5}).
With a probe that reads one increment two-phase beats fixed-uniform at $T_\text{avg} = 200$ in all nine configurations.
With the mean of the observed increments as its rate estimate, two-phase trails fixed-uniform at $T_\text{exp} = 10$ and is within about $21$ problems of it in every configuration.
Both of these readings of the increment-mean estimate come from the stage's restart of each SPRT after the probe.
With each chain continued from its probe, two-phase with this estimate has no interval below zero in any configuration (\S\ref{sec:exp-d5}).
The label-count loss is reported as a partial-negative result about the strategy with the label-count probe.
The bound itself is untouched, since the stage measures solved counts while the bound controls excess spend.
In the stage's restart, at a binding budget the solved count is a knapsack count over the realized stopping times $\tau$.
With the funding order unresolved and no per-problem cap, Wald's identity gives about $N(T_\text{avg} - T_\text{exp})/\E[\tau]$ funded problems, and $\E[\tau] = 505$ steps on this population.
At $T_\text{avg} = 200$ and $T_\text{exp} = 10$ a deficit to fixed-uniform of $0.203N$ is then predicted, inside the measured interval at every $N$.
A cap at $T_\text{avg}$ keeps the mean spend per problem at $\E[\min(\tau, T_\text{avg})] = 128$ steps, within the budget, so the capped order funds every problem and solves the fixed-uniform count.
\item \textbf{Large-$n$ coverage of the calibration band drops below target.}
At $n=500$, coverage of the empirical chain length by the band $T_{\rm band}$ is $0.82$, below the target $0.95$.
The follow-up experiment in \S\ref{sec:eval-bernstein-pac-bayes-band} ran an additive inflation of the plug-in in parallel with $T_{\rm band}$ on an extended $n\in\{10,\ldots,2000\}$ grid across three priors.
Neither inflation follows from a bound in the paper.
The additive form has worse coverage than $T_{\rm band}$ on this Bernoulli-PRM setup at every tested $n$ and prior.
Over the range $T_{\rm post}\in[32,174]$ met in that experiment, it is uniformly narrower than $T_{\rm band}$.
The band $T_{\rm band}$ approximates the penalized surrogate \eqref{eq:pac-Tstar} only where $\KL/(2n\E_{\nu_n}[\Delta^2]) \ll 1$, the condition named in \S\ref{rem:pacbayes-validity}.
Under the stage's $\mathrm{Beta}(2,8)$ prior its coverage is at least $0.90$ at $n \le 100$.
\item \textbf{Fast decay leaves chains undecided at the step cap.}
At decay rate $\alpha\ge 5\cdot 10^{-4}$, the empirical chain length is $13.6$--$214.5\times$ the Wald prediction $A/\bar K_T$.
The mean is set by the chains still undecided when the gap closes near $t = 0.2/\alpha$ ($1$ and $21$ of $200$), which run to the step cap, so both ratios depend on that cap.
Production PRMs that exhibit this kind of degradation are operationally outside the SPRT framework as written; the Proposition~\ref{prop:plugin-levelcross} plug-in stopping rule is the operational consequence.
\item \textbf{With the smallest admissible $L$, the worst case realizes $98.5\%$ of the adversarial bound's first-order loss of drift, and the bound loosens with the radius.} On the synthetic Bernoulli model (\S\ref{sec:eval-adversarial-prm-wasserstein-ball}) the worst case of Theorem~\ref{thm:adversarial-prm} is the two-sided translation of \S\ref{sec:adversarial}.
Under that translation the exact mean chain length of the theorem's walk is $0.94$ to $0.95$ of the leading term $A_\delta/(K^\circ - 2L\varepsilon)$ at every swept radius, with $L = 0.619$, the smallest constant admitted by the theorem's two sensitivity hypotheses.
At larger radii the bound loosens, because the exact drift of that translation is convex in $\varepsilon$; the leading term diverges at $\varepsilon = 0.0369$, while the drift vanishes only at $\varepsilon = 0.075$.
A saddle point of the game between the adversary and the stopping rule is not computed.
\item \textbf{Diffusive-limit residual.}
The diffusive-limit theorem (Theorem~\ref{thm:diffusive}) is verified by the diffusive-limit stage (\S\ref{sec:exp-d8}) on the canonical binary-PRM regime,
with empirical $\bar T$ below both the Brownian-limit and the discrete-LLR predictions at the two smallest gaps and above both at the larger ones.
The exact mean lies above both predictions at every gap.
It exceeds the Brownian prediction by $9.6$ steps at $\Delta = 0.05$ and by $1.1$ at $\Delta = 0.30$.
It exceeds the discrete-LLR prediction by slightly more, since that prediction sits below the Brownian one by at most $0.19$ steps.
\item \textbf{Theorem-vs-experiment scope mismatch.} Most synthetic stages use a single tractable population, $\Delta_i = 0.5u$ with $u\sim\mathrm{Beta}(2,8)$, each gap then clipped to $[0.02, 0.49]$, while the theorems hold for any population with bounded inverse-second moment.
The clip keeps that moment finite; without it the population would sit at the boundary $\alpha = 2$, where the moment is infinite.
The population-shape sweep (\S\ref{sec:exp-d9}) widens this to five $\mathrm{Beta}$ shapes whose $\widehat\E_N[\Delta_i^{-2}]$ ranges from $136.3$ to $636.6$.
At one population size and budget its realized solved-count regret tracks the finite-sample inverse-second moment along a single affine fit.
The sweep's five shapes vary the mean over $[0.072, 0.142]$, so it does not isolate the shape at fixed mean.
A second sweep, at the same $N$, $T_\text{avg}$ and $T_\text{exp}$, on the other $15$ seeds with the tied problems funded in random order, holds the gap mean at $0.10$ across five $\mathrm{Beta}$ shapes, whose $\widehat\E_N[\Delta_i^{-2}]$ runs from $139$ to $476$. The sweep also adds a uniform and a two-point law at the same mean.
The regret still rises with the moment, from $-3.3$ to $37.1$.
The moment sets the mean chain cost, and with it the budget's slack.
The three shapes and the two non-$\mathrm{Beta}$ laws whose mean slack is positive have regret within $3.4$ of zero.
The non-stationary stage runs on one pre-shift population and one known change-point.
\end{enumerate}

\subsection{Binary Bernoulli PRM}\label{sec:exp-d1}

We sweep $p_c \in \{0.55, 0.60, 0.65, 0.70, 0.80, 0.90\}$ with $p_w = 0.5$, $\delta = 0.05$, $300$ chains per setting,
$T_{\max} = 50{,}000$. Confidence threshold $A = \log(0.95/0.05) \approx 2.94$.
Empirical chain length matches the Wald prediction $A/K(p_c\| p_w)$ to within a factor $0.94$--$1.11$ across $\Delta$ from $0.05$ to $0.40$.

\begin{center}
\small
\begin{tabular}{cccccc}
\toprule
$\Delta$ & $K(p_c\|p_w)$ & $\bar T$ (emp.) & Wald $A/K$ & Pinsker bound $A/(2\Delta^2)$ & ratio \\
\midrule
$0.05$ & $0.00501$ & $552.0$ & $587.9$ & $588.9$ & $0.94$ \\
$0.10$ & $0.02014$ & $143.9$ & $146.2$ & $147.2$ & $0.98$ \\
$0.15$ & $0.04570$ & $\phantom{1}64.0$ & $\phantom{1}64.4$ & $\phantom{1}65.4$ & $0.99$ \\
$0.20$ & $0.08228$ & $\phantom{1}37.0$ & $\phantom{1}35.8$ & $\phantom{1}36.8$ & $1.03$ \\
$0.30$ & $0.19274$ & $\phantom{1}15.7$ & $\phantom{1}15.3$ & $\phantom{1}16.4$ & $1.03$ \\
$0.40$ & $0.36806$ & $\phantom{11}8.9$ & $\phantom{11}8.0$ & $\phantom{11}9.2$ & $1.11$ \\
\bottomrule
\end{tabular}

\end{center}

Linear regression of $\log\bar T$ on $\log\Delta$ gives slope $\hat s_\Delta = -1.987$ (theory: $-2.0$);
regression on $\log K$ gives $\hat s_K = -0.965$ (theory: $-1.0$).
A re-run at $500$ chains per setting gives slope $-1.970$, within Monte-Carlo noise of the first.
Failure rate ($\hat\theta_T \neq \theta^\star$ or timeout) was $\le 6.3\%$ for all $\Delta \ge 0.05$.
This sits inside $2\delta/(1-\delta) \approx 0.105$,
a valid but loose bound on the posterior-collapse event at uniform prior $\pi_0 = 1/2$.
Ville's inequality bounds that event by $2\delta = 0.10$ through the wealth process $\pi_0/\pi_t$ and by $\delta/(1-\delta) = 0.0526$ through the likelihood-ratio process.
The $6.3\%$ figure also counts max-length timeouts, which are not covered by any likelihood-ratio bound; at $T_{\max} = 50{,}000$ against mean lengths below $600$ their contribution is negligible.
The excess over the wrong-boundary-only Wald bound $\delta/(1-\delta) = 0.0526$ is within the Monte Carlo error of $300$ chains per setting.
See Figure~\ref{fig:synthetic-summary}a.
On real chains, sweeping the confidence target from $0.05$ to $10^{-4}$ measures the boundary overshoot (\S\ref{sec:exp-delta-sweep}).

\subsection{Multi-class PRM}\label{sec:exp-d2}

Each problem has one planted optimal class.
The PRM emits one bit per step: a Bernoulli($p_c$) draw under the planted class and a Bernoulli($p_w$) draw under every other class.
We fix $p_c = 0.65$, $p_w = 0.50$ (so the binding-alternative gap to the planted class is $K_{\min} = K(0.65\|0.50) = 0.04570$), and sweep $N \in \{3, 5, 10, 30, 100\}$ candidate classes with $200$ chains per setting and $\delta = 0.05$.
The bound to test is $\E T^\star \le (\log N + \log\delta^{-1})/K_{\min}\,(1+o_\delta(1))$, read at its flat leading terms.

\begin{center}
\small
\begin{tabular}{cccccc}
\toprule
$N$ & $K_{\min}$ & $(\log N + \log\delta^{-1})/K_{\min}$ & $\bar T$ (emp.) & ratio & accuracy \\
\midrule
$3$ & $0.0457$ & $\phantom{1}89.6$ & $\phantom{1}78.8$ & $0.879$ & $1.00$ \\
$5$ & $0.0457$ & $100.8$ & $\phantom{1}93.1$ & $0.924$ & $1.00$ \\
$10$ & $0.0457$ & $115.9$ & $107.9$ & $0.931$ & $1.00$ \\
$30$ & $0.0457$ & $140.0$ & $134.7$ & $0.962$ & $1.00$ \\
$100$ & $0.0457$ & $166.3$ & $159.6$ & $0.959$ & $1.00$ \\
\bottomrule
\end{tabular}

\end{center}

In this model every wrong class assigns the PRM's bit the same Bernoulli($p_w$) law, so the $N-1$ wrong classes share one evidence walk.
The rule stops when that walk reaches $\log(N-1) + \log 19$, below the flat level $\log N + \log 20$.
At $N = 3$, $5$ and $10$ the exact expected chain length is $0.918$, $0.967$ and $0.993$ of the flat bound.
At $N = 30$ and $100$ it is $1.005$ and $1.008$, above the flat terms, as permitted by the remainder of Theorem~\ref{thm:multi-class}.
The sampled ratios in the table, $0.88$ to $0.96$, are below one at every $N$.
The exact ratio rises with $N$ mainly because the boundary deficit $\log(N/(N-1)) + \log(20/19)$ shrinks; the overshoot is about $0.12$ nats at every $N$.
The exact slope of the expected chain length on $\log N$ is $24.11$, $10\%$ above $1/K_{\min} = 21.88$.
It matches the slope of $\log(N-1)/K_{\min}$ to within $0.01$; a regression on the sampled means gives $\hat \mu_N = 22.95$.
Accuracy at the threshold is $100\%$ across all $N$ by construction.
The wrong classes share one posterior value, which stays below $1-\delta$, so the rule always declares the planted class.
The stage therefore checks chain length only.
Figure~\ref{fig:synthetic-summary}b shows the chain lengths.
When the PRM emits one bit for each candidate class, Bernoulli($p_c$) for the planted class and Bernoulli($p_w$) for every other class, each wrong class has its own walk, so the rule can declare a wrong class.
Exact enumeration of that model at $N = 3$ gives a wrong-declaration probability of $0.0437$, below the bound $2\delta/(1-\delta) = 0.105$ of Theorem~\ref{thm:multi-class}.

\subsection{Non-i.i.d.\ PRM with depth decay}\label{sec:exp-d3}

We model PRM degradation by $p_c(t) = \max(p_w + 10^{-3}, p_c(0) -
\alpha t)$ with $p_c(0) = 0.70$, $p_w = 0.50$, sweeping decay rate
$\alpha \in \{0, 0.0001, 0.0002, 0.0005, 0.001\}$.
Each setting runs $200$ chains; we report empirical $\bar T$ vs the realized-$\bar K_T$ prediction $A/\bar K_T$ from Theorem~\ref{thm:non-iid}.

\begin{center}
\small
\begin{tabular}{cccccc}
\toprule
$\alpha$ & $\bar T$ (emp.) & $\bar K_T$ (real.) & $A/\bar K_T$ & ratio & $S_{\rm ramp}$ \\
\midrule
$0.0000$ & $\phantom{1}\phantom{1}37.3$ & $0.0823$ & $\phantom{1}\phantom{1}35.8$ & $1.04$ & $\infty$ \\
$0.0001$ & $\phantom{1}\phantom{1}38.2$ & $0.0807$ & $\phantom{1}\phantom{1}36.5$ & $1.05$ & $54.3$ \\
$0.0002$ & $\phantom{1}\phantom{1}38.5$ & $0.0792$ & $\phantom{1}\phantom{1}37.2$ & $1.03$ & $27.2$ \\
$0.0005$ & $\phantom{1}541.1$ & $0.0739$ & $\phantom{1}\phantom{1}39.9$ & $13.6$ & $10.9$ \\
$0.0010$ & $10537.4$ & $0.0599$ & $\phantom{1}\phantom{1}49.1$ & $214.5$ & $\phantom{1}5.5$ \\
\bottomrule
\end{tabular}

\end{center}

The last column is the information over the ramp, $S_{\rm ramp} := \sum_t K(p_c(t)\,\|\,p_w)$ over the steps with $p_c(t) = 0.70 - \alpha t$, ignoring the floor.

\paragraph{Wald regime ($\alpha \in \{0, 10^{-4}, 2 \cdot 10^{-4}\}$).}
The empirical chain length tracks $A/\bar K_T$ to within $5\%$
(ratios $1.03$--$1.05$), confirming Theorem~\ref{thm:non-iid}'s prediction.

\paragraph{Fast decay ($\alpha \ge 5 \cdot 10^{-4}$).}
Empirical $\bar T$ is $13.6\times$ the Wald prediction at $\alpha = 5\cdot 10^{-4}$ and $214.5\times$ at $\alpha = 10^{-3}$.
The mean is set by the chains still undecided when the gap closes near $t = 0.2/\alpha$ ($1$ and $21$ of $200$), which run to the step cap of $10^5$ steps.
Both ratios therefore depend on that cap.
See Figure~\ref{fig:synthetic-summary}c.

\subsection{The moment condition on the synthetic gap laws}\label{sec:synthetic-moments}

Theorem~\ref{thm:online-ttc-tight} assumes a finite inverse second moment $\E_\cP[\Delta_i^{-2}]<\infty$, which requires the gap density to vanish faster than linearly at $\Delta=0$ (for $2\Delta\sim\mathrm{Beta}(\alpha,\beta)$ this is $\alpha>2$, the integrand of the inverse second moment behaving as $\Delta^{\alpha-3}$ near zero). The Beta laws swept in the online-TTC and population-shape stages (\S\ref{sec:exp-d5},~\S\ref{sec:exp-d9}) mostly sit \emph{at or below} this boundary before clipping: the canonical $2\Delta\sim\mathrm{Beta}(2,8)$ used there is exactly the $\alpha=2$ divergence boundary.
Both stages clip every sampled gap to $[0.02, 0.49]$, so every swept population has a finite inverse second moment, as the theorem assumes.
The realized finite-sample moment $\widehat\E_N[\Delta_i^{-2}]=\tfrac1N\sum_i\Delta_i^{-2}$ estimates that moment.
Without the clip only the $\mathrm{Beta}(3,8)$ shape would have a finite population moment.
Under the support hypothesis of Theorem~\ref{thm:online-ttc-loose}, $\E_\cP[\Delta_i^{-2}] \le \Delta_{\min}^{-2}$, so the population-averaged bound is never weaker than the worst-case one.
With $\Delta_{\min} = 0$ the worst-case bound is vacuous, while the population-averaged one stays finite whenever $\E_\cP[\Delta_i^{-2}]$ is.
When that moment is infinite as well, the relevant quantity is the realized moment, finite for every draw and at most the realized $\Delta_{\min}^{-2}$.
The worst-case and population-averaged bounds both reduce to $\widetilde O(\sqrt{NB})$ in the ``well-conditioned'' regime where $\Delta_{\min}$ is bounded away from zero.

\subsection{Online TTC budget allocation}\label{sec:exp-d5}

We sample $N \in \{50, 200, 1000\}$ problems with PRM gaps $\Delta_i = 0.5u$, $u \sim \mathrm{Beta}(2, 8)$, each clipped to $[0.02, 0.49]$ (so $\E[\Delta_i] = 0.10$ and $\E[\Delta_i^{-2}] = 375.7$).
Without the clip this law would sit at the $\alpha=2$ boundary at which the \emph{population} $\E[\Delta_i^{-2}]$ diverges; with it the inverse second moment is finite (\S\ref{sec:synthetic-moments}).
Budget $B = N \cdot T_\text{avg}$ for $T_\text{avg} \in \{200, 500, 1000\}$.
Two-phase explore/LCB-greedy, with $T_\text{exp} \in \{10, 30, 100\}$ tokens per problem, is compared with oracle-static, which knows $\{\Delta_i\}$ and funds greedily in ascending $T_i^\star$, and with fixed-uniform, which sets $T_i = B/N$ and reads no PRM signal.
The two-phase strategy estimates each rate from the label counts of its probe.
It runs each problem's SPRT at that problem's true gap.
Under the observation model of \S\ref{sec:online-ttc} one increment of this binary model reveals the gap, so this is a valid policy that uses less than the information in the increments.
A probe that reads one increment fixes the funding order exactly.
Every chain is drawn as correct.
Each SPRT starts from zero on a separately seeded chain, so the test does not count the probe's increments.
The strategy of \S\ref{sec:online-ttc} continues each problem's chain from its probe; that variant is reported at the end of this section.
A problem counts as solved when its SPRT stops at the upper boundary within the remaining budget.
Under fixed-uniform the stop must come before the problem's last funded step, step $B/N$.
The non-stationary and population-shape stages use the same allocator and scope (\S\ref{sec:exp-d7}, \S\ref{sec:exp-d9}).
The allocator funds problems in decreasing order of the lower confidence bound on each rate.
Most problems tie at that bound's floor.
The order among tied problems is drawn uniformly at random, $40$ times per population seed.
Two fixed orders serve as checks: index order, and the default order of the sort in numpy 2.1.3 on arm64.
Each configuration runs on $20$ population seeds.
The table below averages over $15$ of them, the sample chosen in advance.
It gives two-phase solved count minus fixed-uniform solved count at a budget that binds ($T_\text{avg} = 200$) and one near the binding point ($T_\text{avg} = 500$), averaged over tie orders and then over seeds, with $95\%$ percentile bootstrap intervals over seeds.

\begin{center}
\small
\begin{tabular}{cccc}
\toprule
$N$ & $T_\text{exp}$ & $T_\text{avg} = 200$ & $T_\text{avg} = 500$ \\
\midrule
$50$ & $10$ & $-10.2$ $[-12.8, -7.4]$ & $+3.9$ $[+0.02, +7.6]$ \\
$50$ & $30$ & $-10.5$ $[-12.9, -8.1]$ & $+3.2$ $[-0.9, +7.2]$ \\
$50$ & $100$ & $-10.8$ $[-12.5, -9.1]$ & $+1.6$ $[-0.7, +3.9]$ \\
$200$ & $10$ & $-39.2$ $[-44.1, -34.4]$ & $+26.9$ $[+19.1, +34.4]$ \\
$200$ & $30$ & $-40.8$ $[-46.4, -35.1]$ & $+26.2$ $[+16.6, +35.1]$ \\
$200$ & $100$ & $-46.3$ $[-48.8, -43.8]$ & $+10.7$ $[+4.0, +17.6]$ \\
$1000$ & $10$ & $-205.9$ $[-216.4, -195.9]$ & $+162.7$ $[+146.3, +177.3]$ \\
$1000$ & $30$ & $-229.0$ $[-240.7, -217.8]$ & $+159.5$ $[+134.5, +182.8]$ \\
$1000$ & $100$ & $-295.6$ $[-300.7, -290.8]$ & $+20.5$ $[+1.0, +39.7]$ \\
\bottomrule
\end{tabular}

\end{center}

The table prints the run's own interval ends, from $20{,}000$ bootstrap resamples.
With unlimited resamples some last digits move.
No interval changes whether it includes zero.
Student-$t$ intervals over the same seeds include zero at $T_\text{avg} = 500$ for $N = 50$, $T_\text{exp} = 10$ and for $N = 1000$, $T_\text{exp} = 100$, where the table's intervals exclude zero.
At every other entry of the table, the two kinds of interval agree on whether they include zero.
Both kinds treat the $15$ seeds as independent, while the populations draw their chains from overlapping seed streams, so both can understate the chain noise.
In exact expectation, computed from the first-passage law of the SPRT, every entry has the sign the table prints.
(a) At sufficient budget ($T_\text{avg} = 1000$), on the other five seeds at $T_\text{exp} = 30$ the two-phase strategy solves more problems than the oracle allocation at every $N$: regret runs from $-15.0$ to $-1.8$.
On those five seeds the oracle and the two-phase strategy both fund every problem at that budget, and the oracle also runs realized chains on its own draws.
The regret is then the difference between the two strategies' counts of chains that stop at the wrong boundary, with expectation zero.
The same seeds' other exploration lengths give mean regrets of $+1.6$ and $+2.2$ at $N = 200$ ($T_\text{exp} = 10$ and $100$).
On the table's $15$ seeds, in one draw of the tie order, the mean regret at $T_\text{exp} = 30$ runs from $-8.3$ to $+0.2$.
(b) At moderate budget ($T_\text{avg} = 500$) two-phase leads fixed-uniform in all nine configurations, on average over the tie orders.
At $N = 50$ two of the three intervals include zero.
The third has lower end $+0.02$.
On the other five seeds, in the default order, its regret to the oracle at $T_\text{exp} \le 30$ is small and positive.
There it grows linearly in $\sqrt{NB}$ across the three $T_\text{avg} = 500$ configurations at $T_\text{exp} = 10$ (slope $1.43 \cdot 10^{-3}$, intercept $2.8$, $R^2 = 1.00$).
At a fixed $T_\text{avg}$, $\sqrt{NB}$ is proportional to $N$, so this fit alone does not separate the $\sqrt{NB}$ rate from linear growth in $N$.
On a grid with $N \in \{50, 200, 1000\}$ and $T_\text{avg}$ from $200$ to $1500$, varied separately at $T_\text{exp} \in \{10, 30\}$, on the table's $15$ seeds and averaged over random orders of the tied problems, the regret falls as $T_\text{avg}$ grows at every $N$ until the budget funds every problem.
Where the budget covers the exploration and every chain's cost, including the chains that stop at the wrong boundary, every order funds every problem, so there its expectation is zero.
The regret therefore does not follow the $\sqrt{NB}$ form.
(c) \emph{Negative result.} At tight budget ($T_\text{avg} = 200$),
the two-phase strategy with the label-count probe is \emph{worse} than fixed-uniform in every configuration, with every interval below zero.

\paragraph{Sensitivity sweep on $T_\text{exp}$.}
Reducing the exploration overhead over $T_\text{exp} \in \{10, 30, 100\}$ does not rescue the tight-budget regime.
At $T_\text{avg} = 200$ two-phase is below fixed-uniform at every $N$ and every $T_\text{exp}$ in each of the $40$ tie-order draws.
That includes $T_\text{exp} = 10$, where $T_\text{avg} = 20\,T_\text{exp}$ and exploration takes $5\%$ of the budget: at $N = 1000$ two-phase solves $205.9$ fewer problems than fixed-uniform.
At $T_\text{avg} = 1000$ two-phase is above fixed-uniform in every configuration and on every seed, by at least $2$.
At $T_\text{avg} = 500$ it is above in all nine configurations in $35$ of the $40$ tie-order draws, in eight in $4$ and in seven in $1$.
Index order gives eight of the nine.
The default order gives all nine.
The crossover is set by $T_\text{avg}$ and is not a multiple of $T_\text{exp}$.

On the other five population seeds, in the default order, re-running the $T_\text{avg} = 200$ configurations on the same phase-2 chain seeds locates the loss.
For $T_\text{exp} \le 30$ the loss is not caused by the exploration spend: with exploration not charged, two-phase stays below fixed-uniform at every $N$.
At these $T_\text{exp}$ the lower confidence bound sits at its floor for $94$--$100\%$ of problems, averaged over the five seeds, so the funding order is left unresolved by the probe.
At these $T_\text{exp}$, funding in the oracle's order with the same exploration charge beats fixed-uniform in every seed.
The exploitation phase caps a problem's spend only at the remaining budget, where fixed-uniform caps each problem at $T_\text{avg}$ and counts it solved only when its SPRT stops before that cap.
At $T_\text{exp} = 10$ the problems that need more than $T_\text{avg}$ tokens absorb $86$--$87\%$ of the budget.
A diagnostic variant that caps the same order at $T_\text{avg}$ solves $566.2$ problems at $N = 1000$ and $T_\text{exp} = 10$, against $564.8$ for fixed-uniform.
At $T_\text{exp} = 100$, where $T_\text{avg} = 2\,T_\text{exp}$, the exploration charge is a large share of the deficit.
Without that charge two-phase still loses on average.

The additive $N T_\text{exp}$ term of Theorem~\ref{thm:online-ttc-loose} is a property of the bound.
At $T_\text{exp} \le 30$ the measured loss is not accounted for by that term.
Figure~\ref{fig:synthetic-summary}f shows the regret against $\sqrt{NB}$ on the other five seeds in the default order at $T_\text{exp} = 30$, one line per budget per problem, with fixed-uniform allocation dotted.

On the table's $15$ seeds, averaged over the tie orders, with a probe that reads one increment in place of the label counts the two-phase strategy beats fixed-uniform at $T_\text{avg} = 200$ in all nine configurations, at the same exploration charge, by $6.1$ to $261.1$ problems.
With the mean of the observed increments as the rate estimate, the estimator of \S\ref{sec:online-ttc}, two-phase is within about $21$ problems of fixed-uniform in every configuration, with the sign depending on the configuration and the draw.
At $T_\text{exp} = 10$ it trails fixed-uniform at every $N$.

A second run continues each problem's chain from its probe, as in \S\ref{sec:online-ttc}, with the table's $15$ seeds, statistic and intervals and the same probes, chain seeds and tie orders.
In that run a problem whose test stops at the upper boundary within its probe counts as solved.
At $T_\text{avg} = 200$ the label-count probe is still worse than fixed-uniform in every configuration, with every interval below zero.
At $N = 50$ and $T_\text{exp} = 100$ the loss is $2.3$ problems.
In that configuration two-phase trails at $11$ of the $15$ seeds.
At $N = 1000$ its loss shrinks from $189.9$ to $45.8$ problems as $T_\text{exp}$ grows from $10$ to $100$.
At $T_\text{avg} = 200$, with the mean of the observed increments, two-phase has no interval below zero in any of the nine configurations and leads fixed-uniform by up to $118.0$ problems, at $N = 1000$ and $T_\text{exp} = 100$.

\subsection{Chain length under a calibration posterior}\label{sec:exp-d6}

We apply the plug-in of Theorem~\ref{thm:pac-bayes} to calibration posteriors on the canonical Bernoulli-PRM model.
Those posteriors are supported on $\Delta \in (-1/2, 1/2)$.
The stage does not test the theorem: its statistic, the chance that one fresh chain at the true gap stops within an ad hoc band, is not a quantity the theorem bounds, and on these posteriors the theorem's mean chain length is infinite.
At $n = 10$ the calibration posterior puts most of its mass on $\Delta < 0$ with probability $0.738$.
Fix true $p_c = 0.65$ ($\Delta = 0.15$),
$p_w = 0.5$, $\delta = 0.05$ (so $T^\star_{\rm oracle} = 64.4$);
the prior on $p_c$ is $\mathrm{Beta}(2, 8)$, a deliberately pessimistic prior placing most of its mass below one half (the same $(2,8)$ shape parameterizes the online-TTC gap population, in the gap variable there).
Sweep calibration-set sizes $n \in \{10, 50, 100, 500\}$ and at each $n$, draw $200$ calibration samples to form the conjugate posterior $\nu_n = \mathrm{Beta}(\alpha_0 + \sum y, \beta_0 + n - \sum
y)$, compute (i) the plug-in
$T_{\rm post} = A_\delta/(2\E_{\nu_n}[\Delta^2])$ and (ii) the band $T_{\rm band} =
T_{\rm post}(1 + \KL(\nu_n\|\nu_0)/(n \cdot 2\E_{\nu_n}[\Delta^2]))$,
and run a fresh chain at the true $\Delta$ to compare.
The plug-in is the surrogate \eqref{eq:pac-Tstar} with its $\KL$ term dropped.
The band is an ad hoc inflation of the plug-in.
No theorem assigns it a coverage level.
Note that $T_{\rm post}$ contains no $\KL$ term, so \eqref{eq:pac-ordering} applies at $\KL = 0$ and the surrogate (i) sits below $(A_\delta/2)\,\E_{\nu_n}[\Delta^{-2}]$ by the Cauchy--Schwarz inequality alone.
That term, and with it the posterior-mean chain length, is infinite under every posterior here, since the $p_c$-posterior keeps positive density at $\Delta = 0$; the reported quantity is therefore always the surrogate.

\begin{center}
\small
\begin{tabular}{ccccccc}
\toprule
$n$ & $\KL/n$ & $T_{\rm post}$ med. & $T_{\rm band}$ med. & $T_{\rm band}$ p90 & $T_{\rm emp}$ med. & coverage \\
\midrule
$10$ & $0.150$ & $\phantom{1}68.7$ & $465.6$ & $1303.7$ & $49.0$ & $0.910$ \\
$50$ & $0.075$ & $134.7$ & $606.0$ & $2551.0$ & $52.0$ & $0.995$ \\
$100$ & $0.046$ & $104.8$ & $272.8$ & $1277.1$ & $49.0$ & $0.935$ \\
$500$ & $0.012$ & $\phantom{1}72.2$ & $\phantom{1}92.8$ & $\phantom{1}141.6$ & $52.0$ & $0.820$ \\
\bottomrule
\end{tabular}

\end{center}

(a) The plug-in surrogate median $T_{\rm post}$ contracts toward the oracle $T^\star = 64.4$ as $n$ grows: from $134.7$ at $n=50$ to $72.2$ at $n=500$, with a non-monotone bump at intermediate $n$ because the surrogate's ordinary-second-moment denominator is driven by the lower tail of the Beta posterior.
That is the same lower tail that makes the true posterior mean diverge, against which $T_{\rm post}$ is the well-conditioned summary. (b) The band $T_{\rm band}$ inflates $T_{\rm post}$ by a factor $1 + \KL/(n\cdot 2\E_{\nu_n}[\Delta^2])$ that shrinks toward $1$ as $n$ grows: from a $6.8{\times}$ inflation at $n=10$ to a $1.3{\times}$ inflation at $n=500$. (c) Coverage of the empirical chain length by the band is $\ge 0.91$ at $n \le 100$ under this prior.
Coverage here is the chance that one fresh chain stops within the band.
At $n=500$ it drops to $0.82$ because the band contracts toward the plug-in's limit $A_\delta/(2\Delta^2)$, which a single chain's stopping time often exceeds, so any band converging to that limit would show the same drop.
That limit is $65.4$ steps, just above the exact mean chain length of $61.3$.
One chain stops by step $65$ with probability $0.653$.
At the $n = 500$ band median of $92.8$ that probability is $0.823$, against the measured $0.82$.
At the five gaps of the diffusive-limit stage, $\Delta \in \{0.05, 0.10, 0.15, 0.20, 0.30\}$ (\S\ref{sec:exp-d8}), the limit coverage is $0.652$ to $0.674$.
An additive inflation of the plug-in does not restore coverage in this regime (\S\ref{sec:eval-bernstein-pac-bayes-band}).
Over the range $T_{\rm post}\in[32,174]$ met in that experiment, it is uniformly narrower than $T_{\rm band}$.
See Figure~\ref{fig:synthetic-summary}e.

\subsection{Non-stationary populations}\label{sec:exp-d7}

We compare the drift-aware strategy of Theorem~\ref{thm:nonstationary} with a drift-blind one on a single-jump piecewise-stationary regime.
The stage records realized solved-count regret, which the theorem does not bound.
The first $N/2$ problems draw $\Delta_i = 0.5u$ with $u \sim \mathrm{Beta}(2,8)$, clipped to $[0.02, 0.49]$ (mean $\Delta = 0.10$);
the second $N/2$ draw from a shifted law, clipped the same way. We test two shift regimes:
\begin{itemize}[leftmargin=*]
\item \textbf{Benign} (post: $\mathrm{Beta}(3,5)$, mean $\Delta = 0.19$):
post-shift problems are easier.
\item \textbf{Harsh} (post: $\mathrm{Beta}(2,30)$, mean $\Delta = 0.034$):
post-shift problems are much harder.
\end{itemize}
Strategies: oracle (knows $\{\Delta_i\}$), drift-blind two-phase (the two-phase allocator run once on all $N$ problems) and drift-aware two-phase (the same allocator run separately on the two halves, with the budget split in half).
Both arms spend $T_\text{exp} = 30$ on every problem and estimate each rate from that problem's own draws.
The allocator and its scope are those of \S\ref{sec:exp-d5}: label-count rate estimates, each SPRT at the true gap, and every chain drawn as correct.
The two arms differ in how the problems and the budget are partitioned at the change point, in their random seeds and in the problem count that sets the confidence radius.
Tied problems are funded in random order, as in \S\ref{sec:exp-d5}, with $40$ tie-order draws on each of $15$ population seeds.
The table gives drift-blind regret minus drift-aware regret, averaged over tie orders and then over seeds, with intervals as in \S\ref{sec:exp-d5}.
Under the harsh shift, where both mean regrets are positive, it also gives their ratio.

\begin{center}
\small
\begin{tabular}{ccccc}
\toprule
regime & $N$ & $T_{\rm avg}$ & regret$_\text{blind}$ $-$ regret$_\text{aware}$ & regret$_\text{blind}$ / regret$_\text{aware}$ \\
\midrule
benign & $50$ & $500$ & $-5.3$ $[-8.0, -2.6]$ &  \\
benign & $50$ & $1000$ & $-0.7$ $[-1.8, +0.3]$ &  \\
benign & $200$ & $500$ & $-14.1$ $[-20.6, -7.4]$ &  \\
benign & $200$ & $1000$ & $+0.5$ $[-1.3, +2.7]$ &  \\
\midrule
harsh & $50$ & $500$ & $+5.9$ $[+3.5, +8.4]$ & $1.50$ \\
harsh & $50$ & $1000$ & $-0.9$ $[-3.4, +1.9]$ & $0.89$ \\
harsh & $200$ & $500$ & $+30.0$ $[+24.4, +35.7]$ & $1.69$ \\
harsh & $200$ & $1000$ & $-2.7$ $[-8.0, +2.3]$ & $0.92$ \\
\bottomrule
\end{tabular}

\end{center}

At $T_{\rm avg} = 500$ every interval excludes zero.
There the sign of each difference follows the direction of the shift.
The criterion stated before this run asked for drift-aware regret at most half the drift-blind regret under the harsh shift.
It also asked for drift-blind regret at most drift-aware regret under the benign shift, and for the same pattern in every configuration.
The harsh ratios are $1.50$, $0.89$, $1.69$ and $0.92$, all below $2$.
Drift-aware's even split of the budget costs regret even with no shift.
With that excess removed from drift-aware's regret, on $200$ further population seeds each paired with a no-shift population, the four ratios are $1.77$, $0.89$, $1.96$ and $0.82$.
Three of the $95\%$ intervals lie below $2$, and the one at $200/500$, $[1.86, 2.07]$, contains $2$.
The benign condition holds in three of the four configurations.
On $200$ further population seeds, each paired with a no-shift population, the benign cost at $T_{\rm avg} = 500$ is $3.6$ and $11.4$ problems at $N = 50$ and $200$.
Of these, $1.1$ and $3.3$ are paid with no shift, and the excess, $2.5$ and $8.1$, has a $95\%$ interval above zero at both $N$.
The even split strands budget in the easier post-change half, while drift-blind spends its budget from a single pool.

These results depend on the order of the tied problems.
With index order drift-blind has the lower regret in all four harsh configurations.
The sign then follows the shift in three of the eight configurations.
With the default order of numpy's sort the harsh differences are $+9.9$, $+3.1$, $+54.1$ and $+42.3$.
The harsh ratios are then $1.74$, $1.36$, $2.19$ and $2.25$, so the harsh condition holds at $N = 200$ and fails at $N = 50$.
The sign then follows the shift in seven of the eight.

The split is measured at one known change-point (two segments). Theorem~\ref{thm:nonstationary} bounds the drift-aware strategy alone and makes no prediction about this split. See Figure~\ref{fig:drift-split-dial}a.
On the real cached workload re-probing at a real change-point shows no detectable benefit under a binding budget in either direction of the shift (\S\ref{sec:exp-changepoint}).

\subsection{Diffusive-limit verification}\label{sec:exp-d8}

We test Theorem~\ref{thm:diffusive} on a finite-$\Delta$ refinement grid $\Delta \in \{0.05, 0.10, 0.15, 0.20, 0.30\}$ with $1{,}000$ chains per $\Delta$.
Unrescaling the first-passage mean \eqref{eq:fpt-mean} ($\E[\tau^\mu_a]=(a/\mu)\tanh(\mu a/\sigma^2)$ with $\mu=2$, $\sigma^2=4$, $a=A_\delta$) by $1/\Delta^2$ at the leading order $K \sim 2\Delta^2$ of the small-gap expansion, the Brownian first-passage limit predicts $\E[T^\star] = (A_\delta/(2\Delta^2))\tanh(A_\delta/2)$
(equivalently $(A_\delta/K)\tanh(A_\delta/2)$ at $K=2\Delta^2$).

\begin{center}
\small
\begin{tabular}{cccccc}
\toprule
$\Delta$ & $\bar T$ (emp.) & Wald $A/K$ & discrete-LLR & Brownian limit & ratio$_{\mathrm{Brown}}$ \\
\midrule
$0.05$ & $525.58$ & $587.90$ & $529.94$ & $530.00$ & $0.992$ \\
$0.10$ & $130.74$ & $146.23$ & $132.43$ & $132.50$ & $0.987$ \\
$0.15$ & $\phantom{1}60.87$ & $\phantom{1}64.43$ & $\phantom{1}58.80$ & $\phantom{1}58.89$ & $1.034$ \\
$0.20$ & $\phantom{1}35.05$ & $\phantom{1}35.78$ & $\phantom{1}33.02$ & $\phantom{1}33.12$ & $1.058$ \\
$0.30$ & $\phantom{1}15.66$ & $\phantom{1}15.28$ & $\phantom{1}14.53$ & $\phantom{1}14.72$ & $1.063$ \\
\bottomrule
\end{tabular}

\end{center}

The $\bar T / T_{\mathrm{Brown}}$ ratio is in $[0.987, 1.063]$ across $\Delta$ from $0.05$ to $0.30$ and is closest to $1$ at the smallest $\Delta$, where the Donsker approximation is sharpest.
The exact mean lies above the Brownian prediction at every gap, at a ratio from $1.018$ at $\Delta = 0.05$ to $1.072$ at $\Delta = 0.30$.
The two sampled ratios below one are Monte Carlo fluctuations, $1.1$ and $1.9$ standard errors low.
The leading-order Brownian first-passage mean $(A_\delta/2)\tanh(A_\delta/2)/\Delta^2$ and the discrete-LLR finite-variance refinement nearly coincide here (they differ by at most $0.32\%$ at $\Delta \le 0.20$ and by $1.3\%$ at $\Delta = 0.30$).
Both track the empirical chain length within $8\%$ across the entire grid.
The small residual is the discrete-LLR boundary overshoot,
which the continuous-time limit does not exhibit and which makes the chains slightly longer than the prediction at larger $\Delta$.
See Figure~\ref{fig:synthetic-summary}d.

\subsection{Population-shape sensitivity}\label{sec:exp-d9}

We re-run the online-TTC allocation across five Beta-population shapes $(\alpha, \beta) \in \{(1.5, 8), (2, 8), (3, 8), (2, 5), (2, 12)\}$ at fixed $N = 200$, $T_\mathrm{avg} = 500$, $T_\mathrm{exp} = 30$,
on $20$ population seeds at each shape. Each gap is $\Delta_i = 0.5u$ with $u\sim\mathrm{Beta}(\alpha,\beta)$, clipped to $[0.02, 0.49]$, so every shape has a finite \emph{population} inverse-second-moment $\E_\cP[\Delta_i^{-2}]$.
Without the clip four of the five shapes, those with $\alpha\le 2$, would have an infinite one (density $\propto\Delta^{\alpha-1}$ near $\Delta=0$ makes $\int_0\Delta^{-2}\Delta^{\alpha-1}\dd\Delta$ diverge at $\alpha\le 2$).
A column of the table below reports the \emph{realized finite-sample} inverse-second-moment $\widehat\E_N[\Delta_i^{-2}]=\tfrac1N\sum_{i=1}^N\Delta_i^{-2}$ at $N=200$ (seed-averaged), an estimate of the population moment.
Beside that column the table gives the population moment of each clipped law.
The table's five seeds are run both in the default order of \S\ref{sec:exp-d5} and with the tied problems funded in random order.
Fixed-uniform regret does not depend on the order.
The other $15$ seeds, the sample chosen in advance, give a second fit under random orders.
The stage regresses realized solved-count regret on the bound's rate expression $\sqrt{NB\cdot\widehat\E_N[\Delta_i^{-2}]}$.
No result of the paper predicts this relation: Theorem~\ref{thm:online-ttc-tight} bounds the excess token expenditure from above and says nothing about the form of the realized solved-count regret.
The allocator and its scope are those of \S\ref{sec:exp-d5}.

\begin{center}
\small
\begin{tabular}{cccccccc}
\toprule
 & & & & & \multicolumn{2}{c}{two-phase regret} & \\
\cmidrule(lr){6-7}
Population & $\widehat\E_N[\Delta_i]$ & $\E_\cP[\Delta_i^{-2}]$ & $\widehat\E_N[\Delta_i^{-2}]$ & $\sqrt{NB\cdot\widehat\E_N[\Delta^{-2}]}$ & default order & random order & fixed regret \\
\midrule
$\mathrm{Beta}(1.5, 8)$ & $0.081$ & $637.1$ & $636.6$ & $112837$ & $\phantom{-}67.6$ & $\phantom{-}66.6$ & $46.8$ \\
$\mathrm{Beta}(2, 8)$ & $0.100$ & $375.7$ & $394.0$ & $\phantom{1}88772$ & $\phantom{-}30.4$ & $\phantom{-}30.5$ & $44.2$ \\
$\mathrm{Beta}(3, 8)$ & $0.137$ & $145.4$ & $136.3$ & $\phantom{1}52220$ & $-\phantom{0}2.2$ & $-\phantom{0}2.2$ & $14.4$ \\
$\mathrm{Beta}(2, 5)$ & $0.142$ & $208.8$ & $215.4$ & $\phantom{1}65636$ & $-\phantom{0}0.6$ & $-\phantom{0}0.6$ & $26.6$ \\
$\mathrm{Beta}(2, 12)$ & $0.072$ & $606.3$ & $625.0$ & $111805$ & $\phantom{-}64.4$ & $\phantom{-}63.5$ & $46.4$ \\
\bottomrule
\end{tabular}

\end{center}
The finite-sample column entries are the realized $N=200$ values, averaged over seeds, that produced the regret in the same row.

In the default order the linear-fit slope in regret-vs-$\sqrt{NB\cdot\widehat\E_N[\Delta^{-2}]}$ units is $\hat\mu_\mathrm{shape} = 0.001223$ with intercept $-73.55$ and $R^2 = 0.969$.
On these seeds each of the three lies inside its range over the $40$ tie-order draws.
On the other $15$ seeds the line through the regrets averaged over tie orders has slope $0.001190$ $[0.001091, 0.001296]$.
Its intercept is $-75.6$ $[-83.0, -68.6]$.
Its $R^2$ is $0.940$ $[0.905, 0.961]$, with intervals as in \S\ref{sec:exp-d5}.
Across the $40$ tie-order draws $R^2$ runs from $0.925$ to $0.953$, the 5th and 95th percentiles.
Both intercepts are larger in magnitude than every regret, so both lines are far from the proportional form of the rate.
The slack \eqref{eq:slack} predicts that departure: at this budget $\mathrm{Beta}(3, 8)$ and $\mathrm{Beta}(2, 5)$ cost about $231$ and $322$ tokens per problem, exploration included, against $T_\text{avg} = 500$.
Every funding order then funds all their problems, so their expected regret is zero while their regressor is far from zero.
No line through the origin fits them together with the shapes that exhaust the budget.
The regressor is the bound's rate expression, which does not contain the realized excess.
The slope is therefore not a rate between the two denominations (Appendix~\ref{app:denomination}).
In the default order the affine fit captures $97\%$ of substantial cross-population variation: mean regret across populations is $31.9$ with std $30.2$ (CoV $94.5\%$).
The regret rises with the realized inverse second moment.
Across these shapes the population mean moves against the moment: $\mathrm{Beta}(2, 12)$ and $\mathrm{Beta}(1.5, 8)$ have small $\E[\Delta]$ but large $\widehat\E_N[\Delta^{-2}]$ and the largest regrets, while $\mathrm{Beta}(3, 8)$ and $\mathrm{Beta}(2, 5)$ have larger $\E[\Delta]$ but small $\widehat\E_N[\Delta^{-2}]$ and regret near zero.
The sweep therefore does not separate the moment from the mean.
In the default order a proportional fit of the two-phase regret on $\sqrt{NB\cdot\widehat\E_N[\Delta^{-2}]}$, the form of the rate, has $R^2 = 0.53$, measured about the mean regret.
Affine fits of the same regrets on the table's mean gap and on $\widehat\E_N[\Delta^{-2}]$ itself have $R^2 = 0.958$ and $0.989$.
On the table's seeds the regrets fall in the order of $\sqrt{NB\cdot\widehat\E_N[\Delta^{-2}]}$ in both columns, and in $25$ of the $40$ tie-order draws.
On the other $15$ seeds they fall in that order in none of the $40$ draws.
There the regret of $\mathrm{Beta}(2, 12)$ exceeds that of $\mathrm{Beta}(1.5, 8)$, $61.3$ against $59.4$, though its regressor is smaller.
The regret of $\mathrm{Beta}(3, 8)$ likewise exceeds that of $\mathrm{Beta}(2, 5)$, $-3.5$ against $-4.1$.
On $\mathrm{Beta}(1.5, 8)$ and $\mathrm{Beta}(2, 12)$ the two-phase regret exceeds the fixed-uniform regret in every tie-order draw on both sets of seeds.
In the table the two regrets are $66.6$ against $46.8$ on the first and $63.5$ against $46.4$ on the second, averaged over tie orders.
With $N$ and $B$ fixed the fit varies only the realized inverse second moment, so it does not test the $\sqrt{NB}$ dependence.
Figure~\ref{fig:synthetic-summary}g plots the default-order regrets with their affine line.

\fi

\section{Extensions}\label{sec:supp-extensions}

These evaluations test the extensions of the theorems, ordered by the theorem each extends.

\subsection{TTC-knapsack greedy optimality and the greedy-vs-fixed separation; adjudicating the $\Theta(N)$ vs $\Theta(N\log N)$ rate}\label{sec:eval-ttc-knapsack-greedy-optimality}\label{eval:ttc-knapsack-greedy-optimality}

We verify Proposition~\ref{prop:ttc-knapsack} (greedy is optimal for TTC allocation at deterministic prices) and its corollary, the greedy-PRM-vs-fixed-length separation, on four regimes with Pareto prices and on a fifth with $2\Delta \sim \mathrm{Beta}(2,8)$ for each gap $\Delta$, clipped as in the online-TTC stage (\S\ref{sec:exp-d5}).
It covers the offline combinatorial optimality of greedy, which the other stages do not test, and the growth of the separation in $N$.
It also adjudicates the two candidate scaling rates, $\Theta(N\log N)$ and $\Theta(N)$, for the brute-force cost.

\begin{center}
\small
\begin{tabular}{cccccc}
\toprule
tail & slope ($\log G$-vs-$\log N$) & $c_1$ ($N$ fit) &
$c_2$ ($N\log N$ fit) & residual $N$ & residual $N\log N$ \\
\midrule
Beta(2,8) (light) & $1.01$ & $0.331$ & $0.051$ & $3.3$ & $395.3$ \\
Pareto $\beta=1.2$ & $1.01$ & $0.186$ & $0.029$ & $9.3$ & $162.9$ \\
Pareto $\beta=1.5$ & $1.00$ & $0.124$ & $0.019$ & $3.2$ & $69.7$ \\
Pareto $\beta=2.0$ & $1.00$ & $0.061$ & $0.0095$ & $0.34$ & $12.8$ \\
Pareto $\beta=3.0$ & $1.08$ & $0.014$ & $0.0022$ & $1.15$ & $1.24$ \\
\bottomrule
\end{tabular}

\end{center}

\paragraph{Greedy optimality (i).} On small-$N$ populations ($N\le 20$) from the $\mathrm{Beta}(2,8)$ gap sampler, greedy descending-$K_i$ allocation matches the optimum at $360/360$ population-budget pairs, by construction, since the optimum is computed as the same sorted prefix.
On larger $N\in\{50, 100, 200\}$, greedy never falls below the best of $1{,}000$ random funding orders per population ($\text{greedy} \ge \text{best\_random}$ uniformly).
On all four Pareto regimes greedy \emph{equals} the best random envelope on $20/20$ populations at every tested $N$ (mean gap $0.00$).
At $B/N = 200$ greedy funds every problem in these regimes, or all but a few.
Strict dominance appears only on the Beta(2,8) regime: $20/20$ populations at $N=100$ and $N=200$ with mean gaps $15.75$ and $52.05$, and $11/20$ at $N=50$ with mean gap $0.95$.
There greedy funds $84$ to $86\%$ of the problems on average, so the funded set depends on the order.

\paragraph{Separation and rate adjudication.}
Across $N\in\{50, 100, 200, 400, 800\}$ and the four Pareto regimes plus the Beta(2,8) regime,
the gap $G(N, B)$, averaged over the $20$ populations at each $N$, is positive everywhere and strictly monotone in $N$.
The $\log G$-vs-$\log N$ slope sits at $1.00$ to $1.01$ on four of the five regimes, with standard errors of $0.01$ to $0.04$ over the $20$ populations at each $N$; the fifth (Pareto $\beta = 3.0$) sits at $1.08$, with a standard error of $0.10$.
The least-squares residual of the $c_1 N$ fit is between $18\times$ and $119\times$ smaller than the $c_2 N\log N$ fit on four of the five regimes; on Beta(2,8) the residuals are $3.3$ vs $395.3$, a $119{\times}$ preference for $\Theta(N)$.
On Pareto $\beta=3.0$ the two residuals are $1.15$ and $1.24$, and the fit comparison is uninformative there.
The data-supported rate is $\Theta(N)$ on every tested tail regime.

\paragraph{Resolution of the rate comparison over the tested $N$-range.}
At the tested $N\in[50, 800]$, a $\log N$ factor changes by ${\sim}1.7{\times}$ across the range and by ${\sim}1.26{\times}$ across its upper half, $N \in [200, 800]$, so the model-selection comparison is resolution-limited.
The slope estimates sit within $0.09$ of $1.0$ on every regime,
but a $\log N$ residual at the constant level cannot be ruled out by the present data.
The rate is therefore reported as $\Theta(N)$ only over the tested range.

Beta(2,8) also shows slope $\approx 1.0$, differing only in the constant: $c_1 = 0.33$ against $0.014{-}0.19$ on the Pareto regimes, the largest of the five.
%

\subsection{Plug-in level-crossing stopping rule}\label{sec:eval-plugin-level-crossing-stopping}\label{eval:plugin-level-crossing-stopping}

Proposition~\ref{prop:plugin-levelcross} is checked on the same depth-decaying binary-Bernoulli PRM generator used in the non-i.i.d.\ stage (\S\ref{sec:exp-d3}).
The emission probability falls linearly with depth to a floor, $p_c(t) = \max(0.501,\ 0.70 - \alpha(t-1))$ against $p_w = 0.50$, with $\alpha \in \{10^{-4}, 3\cdot 10^{-4}, 8\cdot 10^{-4}\}$.
On this binary model one increment fixes $p_c(t)$ and $K_t$, so the check exercises the trailing-window estimator without an unknown rate to estimate.
No run uses a power law $K_t = c/t^{\gamma}$.
Over the first $58$, $62$ and $78$ steps, which the summed rate $\sum_{s\le t} K_s$ needs to reach the boundary $A$ at $\delta = 0.01$, the least-squares log-log decay exponents of $K_t$ are $0.018$, $0.058$ and $0.213$.
The harness reuses the depth-decay generator with the trailing-window estimator $\widehat K_t$, but it does not implement \eqref{eq:plugin-stop}.
It ends every chain at the step where the posterior first leaves $(0.05, 0.95)$, whatever $\delta$ the grid sets, or at a length cap of $\lfloor 5A/K_0\rfloor$ steps if that comes first, with $K_0$ the rate at the first step.
It fires at the first earlier step with $\widehat S_t \ge A$, with no posterior condition.

\paragraph{The measured rule.}
The measured stop is at or before the end of the chain, the $\delta = 0.05$ exit or the cap, in all $75$ configurations, and strictly before it in $57$.
At $\delta = 0.05$ it is strictly before it in $9$ of the $15$ configurations, on up to $389$ of $500$ chains.
Under \eqref{eq:plugin-stop} the stop is never before the SPRT stop.
At $\delta \le 0.02$ and $w \ge 300$ the measured rule never fires before the cut, so the recorded regret there is set by the cut, the posterior exit or the cap.
No chain exceeds $279$ steps, so at $w \in \{300, 1000\}$ the window holds the whole history, and $\widehat S_t$ equals the realized walk $\Lambda_t$.
The two windows give identical stopping times, mean regrets and coverages in all $15$ configurations; only their bootstrap intervals differ, through a window-dependent resampling seed.
The reported regret-minimizing window $w = 300$ at $\alpha \in \{10^{-4}, 3\cdot 10^{-4}\}$ is this full-history estimator.
On the same seeded chains, continued to $20{,}000$ steps, a faithful implementation of \eqref{eq:plugin-stop} never stops before the SPRT.
Counting a chain that has not stopped by then at step $20{,}000$, the rule's mean regret is smallest in magnitude at the smallest window tested, $w = 10$, in every $(\delta, \alpha)$ configuration, with no interior optimum; at $\alpha = 10^{-4}$ and $\delta \le 0.02$ the windows differ by less than $1.3$ steps.
The bound on the noise term in Proposition~\ref{prop:plugin-levelcross} shrinks as the window grows.
On a decreasing schedule $|B_t|$ shrinks too, so the bound on the deviation offers no interior window either.
Early in the chain the smallest window stops chains whose posterior has crossed the wrong boundary, which a window holding the whole history stops only at the correct one.
Where chains have not stopped by step $20{,}000$, up to $18\%$ of them at $\alpha = 8\cdot 10^{-4}$, the order of the windows depends on that cap.

\paragraph{Deviation-envelope coverage.}
The harness also reports the fraction of chains on which $|\widehat S_t - \Lambda_t|$ stays within the envelope $\sigma\sqrt{2t\log(2/\delta)/w}$ at every $t$, with $\Lambda_t$ the realized walk.
It does not measure the coverage of $|\widehat S_t - S_t|$.
Proposition~\ref{prop:plugin-levelcross} states no simultaneous radius; it bounds the noise term at each fixed pair $(w, t)$.
The check therefore tests no bound stated in the paper.
That fraction falls short of $1-\delta$ in $36$ of the $75$ configurations: every configuration at $w \in \{10, 30\}$, plus $6$ of $15$ at $w = 100$, the latter concentrated at $\alpha = 8\cdot 10^{-4}$ and tight $\delta$ ($0.932$ at $\alpha = 8\cdot 10^{-4}$ and $\delta = 0.05$, against $0.95$).
Wherever the window covers the whole chain, $\widehat S_t$ equals $\Lambda_t$ and the fraction is $1$ by construction.
%

\subsection{Adversarial-PRM Wasserstein-ball under deterministic translation}\label{sec:eval-adversarial-prm-wasserstein-ball}

Theorem~\ref{thm:adversarial-prm} states an upper bound with leading term $A_\delta/(K^\circ - 2L\varepsilon)$ on the worst-case chain length under a Wasserstein-1 perturbation of radius $\varepsilon$ of the nominal binary PRM.
The bound is derived via a first-order Lipschitz expansion of the per-step relative-entropy drift, with slope coefficient $2L$ where $L$ is the Lipschitz constant of the nominal LLR map.
In the proof, the constant $2$ counts one sensitivity payment through each class-conditional.
A one-sided translation of the correct-emission probability is swept here.
The two-sided translation of \S\ref{sec:adversarial}, which moves the two class-conditionals in opposite directions along the score, is evaluated exactly at the end of the interpretation below.

\paragraph{Setup.}
Binary Bernoulli PRM with $p_{c,\rm nom} = 0.65$, $p_{w,\rm nom} = 0.50$,
giving $K^\circ \approx 0.0457$, $L = 1/(p_{c,\rm nom}(1 - p_{c,\rm nom})) \approx 4.40$,
and critical radius $K^\circ/(2L) \approx 0.0052$.
The deterministic adversarial realization translates the correct-emission probability down by $\varepsilon$: observations are drawn from $\mathrm{Bern}(p_{c,\rm nom} - \varepsilon)$, while the SPRT update uses the unperturbed nominal pair $(p_{c,\rm nom}, p_{w,\rm nom})$.
We sweep $\varepsilon \in \{0, 0.001, 0.002, 0.003, 0.004, 0.005\}$
(equivalently $\varepsilon/(K^\circ/(2L)) \in \{0, 0.19, 0.38, 0.58,
0.77, 0.96\}$), with $500$ chains at each radius, $\delta = 0.05$, and
$T_{\max} = 5\cdot 10^4$. Confidence intervals on $\bar T$ are percentile bootstrap ($n_{\rm boot} = 1000$). Total runtime 0.6\,s.

\paragraph{Result: validity and tightness of the bound.}
Across the swept range of $\varepsilon$ the mean stopping step is essentially flat, $\bar T = 62.3$ to $64.8$ steps, against an exact no-adversary mean of $61.3$ steps.
The mean follows the realized per-step relative-entropy drift $K^r$, which falls far more slowly than the first-order prediction $K^\circ - 2L\varepsilon$:

\begin{center}
\begin{tabular}{r r r r r r}
\toprule
$\varepsilon$ & $\varepsilon/(K^\circ/(2L))$ & $K^r$ & $A_\delta/(K^\circ - 2L\varepsilon)$ & $\bar T$ ($\pm$ 95\% CI) & $\bar T / \text{leading term}$ \\
\midrule
$0.000$ & $0.00$ & $0.0457$ & $64.4$ & $62.8 \pm 3.7$ & $0.97$ \\
$0.001$ & $0.19$ & $0.0451$ & $79.8$ & $62.3 \pm 3.5$ & $0.78$ \\
$0.002$ & $0.38$ & $0.0445$ & $104.7$ & $63.6 \pm 3.7$ & $0.61$ \\
$0.003$ & $0.58$ & $0.0438$ & $152.3$ & $62.3 \pm 3.9$ & $0.41$ \\
$0.004$ & $0.77$ & $0.0432$ & $279.5$ & $62.9 \pm 4.2$ & $0.23$ \\
$0.005$ & $0.96$ & $0.0426$ & $1687.8$ & $64.8 \pm 4.3$ & $0.04$ \\
\bottomrule
\end{tabular}

\end{center}

\noindent The linear fit of $1/\bar T$ against $\varepsilon$ across the six grid points has slope $\widehat{s}_{1/\bar T} = -0.077$, with a standard error of about $0.12$, so it is dominated by Monte Carlo noise.
The exact slope of $1/\E[T]$ over the same six radii is $-0.153$.
The first-order slope of the leading term, $-2L/A_\delta \approx -2.99$, is about $19.5$ times steeper.
A factor $14.2$ of that ratio is the sensitivity gap $2L/|dK^r/d\varepsilon| = 8.79/0.619$, where $|dK^r/d\varepsilon| = |\log(p_c/p_w) - \log((1-p_c)/(1-p_w))|$ for this translation.
The remaining factor $1.37$ comes from the walk's mean value at the stop, $\E[\Lambda_T]$, which sits below $A_\delta = 2.944$ and falls from $2.80$ to $2.74$ across the sweep.

\paragraph{Interpretation.}
At each of the six radii the mean chain length over $500$ chains lies below the leading term $A_\delta/(K^\circ - 2L\varepsilon)$ of the bound of Theorem~\ref{thm:adversarial-prm} (Figure~\ref{fig:eval-adversarial-prm-wasserstein-ball}).
The bound is on a mean: individually, $425$ of the $3000$ chains exceed the leading term at their radius, against $395$ expected.
At $\varepsilon = 0$ the sample mean $62.75$ sits $0.90$ standard errors ($1.87$) below $64.43$.
The exact mean there is $61.29$.
The chain run here draws its observations from $\mathrm{Bern}(p_{c,\rm nom} - \varepsilon)$ and scores them with the nominal pair.
For this chain the swept translation is the element of the ball that minimizes the per-step drift, and it maximizes $\E[T]$.
Its slope $|dK^r/d\varepsilon| = 0.619$ is $7.0\%$ of $2L = 8.79$, for two reasons.
The constant $L = 1/(p_{c,\rm nom}(1 - p_{c,\rm nom}))$ is $7.1$ times the exact Wasserstein-1 sensitivity of the nominal log-likelihood ratio on $\{0, 1\}$, which is $0.619$.
This chain also pays only the correct-emission side of the ball.
The chain of Theorem~\ref{thm:adversarial-prm} scores with the realized model.
Its worst case is the two-sided translation, with first-order slope $1.219$, or $13.9\%$ of $2L$ and $98.5\%$ of $2 \times 0.619$.
Under that translation, forward recursion over the walk's lattice gives the theorem's chain an exact mean length of $61.3$ steps at $\varepsilon = 0$ and $70.0$ at $\varepsilon = 0.005$.
With $L$ replaced by the exact sensitivity $0.619$, that mean is $0.94$ to $0.95$ of $A_\delta/(K^\circ - 2L\varepsilon)$ at every swept radius.
The slope of its inverse is $97.5\%$ of the leading term's.
Its probability of a wrong stop stays between $0.0432$ and $0.0438$, below $\delta/(1-\delta)$.

\begin{figure}[ht]
\centering
\IfFileExists{figures/adversarial_wasserstein_ball.pdf}{%
  \includegraphics[width=0.96\textwidth]{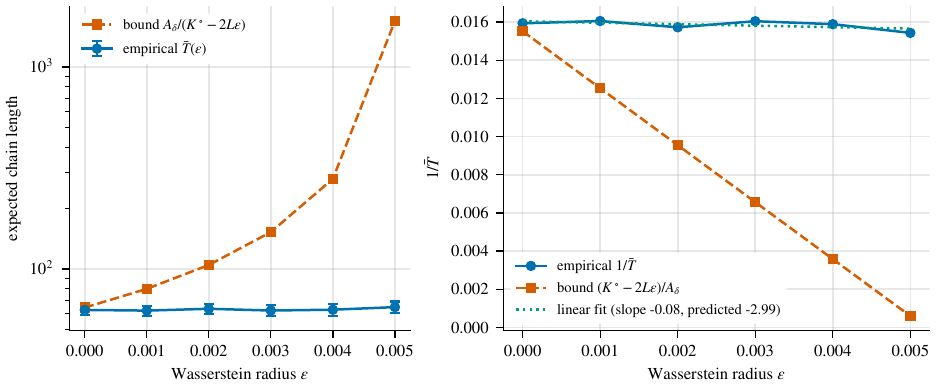}%
}{\fbox{\parbox{0.9\textwidth}{\centering adversarial figure not found.}}}
\caption{\textbf{The adversarial bound holds with room to spare: empirical chain length stays flat while the worst-case bound grows.} Expected chain length $\bar T(\varepsilon)$
(left, log-$y$) and inverse chain length $1/\bar T$ (right) as a function of the Wasserstein radius $\varepsilon$.
The leading term $A_\delta / (K^\circ - 2L\varepsilon)$ of the bound rises by $\sim 26\times$ across the swept range while empirical $\bar T$ stays near the no-adversary Wald value $A_\delta/K^\circ = 64.4$ steps.
The bound holds throughout but loosens monotonically.
The fitted slope of $1/\bar T$, $-0.077$, has a standard error of about $0.12$ and is dominated by noise; the exact slope of $1/\E[T]$ is $-0.153$, against $-2.99$ for the leading term.}
\label{fig:eval-adversarial-prm-wasserstein-ball}
\end{figure}

The result is subject to the following caveats.
\begin{itemize}
\item \emph{With the smallest admissible $L$ the worst case realizes $98.5\%$ of the bound's first-order loss of drift, and the bound loosens with the radius.} The $14.2\times$ gap between $|dK^r/d\varepsilon| = 0.619$ and $2L = 8.79$ is a factor $7.1$ from the choice of $L$ times a factor $2$, because this chain pays only one side of the ball.
With $L$ replaced by the exact sensitivity $0.619$, the two-sided translation reaches $0.94$ to $0.95$ of the leading term at the swept radii.
The bound loosens at larger radii, because the exact drift of the two-sided translation is convex in $\varepsilon$; at $\varepsilon = 0.03$ the exact mean, $166$ steps, is $0.48$ of the leading term with that $L$.
\item \emph{Error rate stays near $\delta$.} The empirical wrong-decision rate is in $[0.032, 0.060]$ across the swept radii, consistent with the $\delta = 0.05$ target and the standard Wald overshoot.
The chain length holding constant is not an error-rate trade-off artifact.
\end{itemize}
%

\subsection{Additive and multiplicative inflations of the calibration plug-in}\label{sec:eval-bernstein-pac-bayes-band}\label{eval:bernstein-pac-bayes-band}

We revisit the coverage caveat of \S\ref{sec:exp-d6} by running an additive inflation of the plug-in, $T_{\rm add} = T_{\rm post} + \sqrt{2T_{\rm post}\KL/n} + 2\KL/n$,
in parallel with the multiplicative band $T_{\rm band} = T_{\rm post}(1+r)$ on an extended $n$-grid $\{10, 25, 50, 100, 250, 500, 1000, 2000\}$ across three priors ($\mathrm{Beta}(2,8)$, $\mathrm{Beta}(5,5)$,
$\mathrm{Beta}(1,1)$). The harness is the calibration-stage harness with a parallel column for $T_{\rm add}$.
Neither band is derived from a bound in the paper; in particular, $T_{\rm add}$ does not follow from \eqref{eq:pacbayes-Maurer}.

\paragraph{Finding.} The hypothesis under test was that $T_{\rm add}$ restores coverage to $\ge 0.95$ at every $n$, including $n=500$, where the calibration stage had measured a coverage of $0.82$ for $T_{\rm band}$ and this re-run measures $0.79$.
\emph{The hypothesis is refuted.} The additive form has worse coverage than $T_{\rm band}$ at every tested $n$ and prior on this Bernoulli-PRM setup.

\begin{center}
\small
\begin{tabular}{ccccc}
\toprule
prior & $n$ & cov.\ $T_{\rm band}$ & cov.\ $T_{\rm add}$ & $T_{\rm post}$ (med.) \\
\midrule
$\mathrm{Beta}(2,8)$ & $10$ & $0.93$ & $0.68$ & $68.7$ \\
$\mathrm{Beta}(2,8)$ & $50$ & $0.99$ & $0.89$ & $173.8$ \\
$\mathrm{Beta}(2,8)$ & $100$ & $0.95$ & $0.77$ & — \\
$\mathrm{Beta}(2,8)$ & $250$ & $0.88$ & $0.74$ & — \\
$\mathrm{Beta}(2,8)$ & $500$ & $0.79$ & $0.69$ & — \\
$\mathrm{Beta}(2,8)$ & $1000$ & $0.72$ & $0.66$ & — \\
$\mathrm{Beta}(2,8)$ & $2000$ & $0.64$ & $0.62$ & — \\
$\mathrm{Beta}(5,5)$ & $500$ & $0.67$ & $0.62$ & — \\
$\mathrm{Beta}(1,1)$ & $500$ & $0.77$ & $0.72$ & — \\
\bottomrule
\end{tabular}

\end{center}

\paragraph{Source of the additive form's narrower envelope.} The additive form adds $\sqrt{2 T_{\rm post}\KL/n} +
2\KL/n$ to $T_{\rm post}$. The multiplicative band is
$T_{\rm band} = T_{\rm post}(1 + r)$ with $r = \KL/(2n\E_\nu[\Delta^2])$.
At the $T_{\rm post}$ medians in $[32, 174]$ encountered here, the factor $1+r$ inflates $T_{\rm post}$ more than the additive term $\sqrt{2T_{\rm post}\cdot \KL/n}$ does.
Numerically: at the Beta(2,8) $n=50$ configuration the mean of $r$ is $4.10$ (so $T_{\rm band}$ is $5{\times}T_{\rm post}$) while the inflation factor of $T_{\rm add}$ is only $1.03$.
The multiplicative band covers more in this regime because it inflates more.

\paragraph{Cross-prior validation.} The pattern is uniform across the three tested priors.
On Beta(2,8) at every tested $n\in\{10, 25, 50, 100, 250, 500, 1000, 2000\}$, the coverage of $T_{\rm add}$ is below that of $T_{\rm band}$ by $\{0.26, 0.08,
0.11, 0.18, 0.14, 0.11, 0.07, 0.02\}$ respectively. On
Beta(5,5) and Beta(1,1) the additive form also covers less.

The shortfall of the additive form holds across the $n$-grid and all three priors.
Under the $\mathrm{Beta}(2,8)$ prior, $T_{\rm band}$ covers at least $0.90$ at $n \le 100$, where its inflation is large: mean $r$ runs from $1.9$ to $5.4$ on the rows that reach $0.90$.
Under the $\mathrm{Beta}(5,5)$ and $\mathrm{Beta}(1,1)$ priors its coverage stays below $0.90$ at every $n$, at most $0.875$ and $0.77$.
The $\mathrm{Beta}(2,8)$ prior has mean $p_c = 0.2$ against a true $p_c = 0.65$.
This conflict between prior and data inflates $r$.
At large $n$ the inflation collapses and the band contracts toward the plug-in's limit $A_\delta/(2\Delta^2)$, a level often exceeded by one chain's stopping time.

\paragraph{Scientific reading.}
The multiplicative band is not a truncation of the additive form.
Its inflation $rT_{\rm post}$ grows like $T_{\rm post}^2\KL/(nA_\delta)$, while that of $T_{\rm add}$ grows like $\sqrt{2T_{\rm post}\KL/n}$.
Over the range $T_{\rm post}\in[32,174]$ met in this stage, $T_{\rm band}$ is the wider of the two.
%

\subsection{Asymmetric / cost-sensitive diffusive limit: asymmetric-boundary Bachelier formula and the cost-optimal boundary difference}\label{sec:eval-asymmetric-diffusive-bachelier}\label{eval:asymmetric-diffusive-bachelier}

We check the three closed-form asymmetric-boundary predictions stated in Proposition~\ref{prop:asym-bachelier} and \eqref{eq:cost-foc}: (i) the first-passage mean $\E_\mu[T_{\rm asy}]$ on the strip $[-a_-, a_+]$; (ii) the two boundary error probabilities $P_{\rm fa}$ and $P_{\rm fr}$; and (iii) the split of a fixed total $a_+ + a_- = 2A$ predicted by the cost condition \eqref{eq:cost-foc}.
The chain machinery is the diffusive-limit harness, reused with the SPRT stopping rule swapped to an asymmetric LLR-walk rule on $[-a_-, a_+]$.
The symmetric configuration $a_+/a_- = 1$ recovers the diffusive-limit stage (\S\ref{sec:exp-d8}) as a consistency anchor.

\paragraph{Finding.} The mean prediction and the error-split prediction hold on most of the grid, with departures at strong $a_+ < a_-$ asymmetry that grow with $\Delta$.
On the run's fixed total, with time charged under $H_c$ only, the cost-minimizing split matches the condition's split at every drift $\Delta \ge 0.10$.

\begin{itemize}[leftmargin=*]
\item \textbf{First-passage mean (i).} The empirical ratio $\bar T_{\rm asy}/\E_\mu[T_{\rm asy}]$ lies in $[0.90, 1.10]$ on $20$ of $25$ configurations across the $(\Delta, a_+/a_-)$ grid ($\Delta \in \{0.05, 0.10, 0.15, 0.20, 0.30\}$,
$a_+/a_- \in \{0.25, 0.5, 1.0, 2.0, 4.0\}$).
The $5$ configurations outside the band all sit at $a_+/a_- \in \{0.25, 0.5\}$.
Their departure grows with $\Delta$, to a worst ratio of $1.255$ at $\Delta = 0.30$ and $a_+/a_- = 0.25$.
\item \textbf{Boundary error split (ii).} Empirical $P_{\rm fa}$ is within $\pm 0.02$ (or Wilson half-width) of the closed form on $24$ of $25$ configurations; $P_{\rm fr}$ is within tolerance on $22$ of $25$.
The error-split qualitatively tracks the asymmetry as predicted (large $a_+$ suppresses false acceptance; large $a_-$ suppresses false rejection).
Each configuration measures $P_{\rm fr}$ on $2000$ chains and $P_{\rm fa}$ on $1000$, so the false-acceptance arm runs at half the false-rejection arm's sample size.
\item \textbf{Cost-optimal split (iii).} The run fixes the total $a_+ + a_- = 2A$ and searches the split.
On a fixed total, the difference predicted by \eqref{eq:cost-foc}, $d = \log(c_{\rm fa}/c_{\rm fr})/\theta$, gives the ratio $a_+/a_- = (2A + d)/(2A - d)$.
The persisted rows were re-scored with the paper's error labels (false acceptance under $H_{\rm wr}$, false rejection under $H_c$) and with time charged under $H_c$ only, as in the run.
The cost-minimizing grid ratio then lies within $[0.7, 1.4]$ times that target on $22$ of $25$ configurations; exact enumeration of the discrete walk gives $21$ of $25$.
Every miss is at $\Delta = 0.05$.
There a chain under $H_c$ takes about $1/\mu = 200$ steps for each nat of $a_+$.
At the condition's split the time cost then changes with $a_+$ faster than either error cost at equal costs and at $c_{\rm fa}/c_{\rm fr} = 1/5$ and $1/10$.
At those three settings the exact cost-minimizing ratio, searched on a continuous scale, lies at $0.37$, $0.54$ and $0.60$ times the target, outside the band.
The Brownian risk with the same time cost puts it within $4\%$ of each.
At $c_{\rm fa}/c_{\rm fr} = 5$ the exact optimum lies at $0.70$ times the target, inside the band.
That miss comes from the grid's resolution.
All $20$ configurations with $\Delta \ge 0.10$ match in both.
With time charged under both hypotheses, exact enumeration gives $20$ of $25$, every miss at $\Delta = 0.05$.
The re-score of the persisted rows gives $19$ of $25$ there.
With no time cost all $25$ match.
The band resolves one grid point, so a match certifies the side and the rough size of the split.
A match says nothing about the choice of the total.
\item \textbf{Symmetric anchor.} All $5$ symmetric configurations $a_+/a_- = 1$ pass the mean and error-split checks (ratios $0.99{-}1.07$, errors within Wilson half-width), reproducing the diffusive-limit stage (\S\ref{sec:exp-d8}) as a hard consistency check.
The asymmetric harness does not break the symmetric baseline.
\end{itemize}

\begin{center}
\small
\begin{tabular}{ccccccc}
\toprule
$\Delta$ & $a_+/a_-$ & $\bar T_{\rm asy}$ & $\E_\mu[T_{\rm asy}]$ &
ratio & in $[0.90,1.10]$ & $P_{\rm fr}$ ok \\
\midrule
$0.05$ & $1.0$ & $523.6$ & $529.9$ & $0.99$ & yes & yes \\
$0.10$ & $1.0$ & $140.9$ & $132.4$ & $1.06$ & yes & yes \\
$0.15$ & $1.0$ & $60.8$ & $58.8$ & $1.03$ & yes & yes \\
$0.20$ & $1.0$ & $34.6$ & $33.0$ & $1.05$ & yes & yes \\
$0.30$ & $1.0$ & $15.6$ & $14.5$ & $1.07$ & yes & yes \\
\bottomrule
\end{tabular}

\end{center}

The departures come from the discrete walk's overshoot past the near boundary.
A step toward $a_+$ is $\log(1 + 2\Delta)$ nats, $0.47$ at $\Delta = 0.30$.
There, at $a_+/a_- = 0.25$, a chain under $H_c$ ends past $a_+ = 1.18$ by $0.26$ on average, $22\%$ of $a_+$.
Exact enumeration of the discrete walk puts $22$ of the $25$ configurations inside $[0.90, 1.10]$.
The three outside are the two largest drifts at $a_+/a_- = 0.25$ and the largest at $a_+/a_- = 0.5$, with ratios up to $1.21$; at the other two sampled departures the exact ratio lies inside the band.
With each boundary of the closed form moved outward by half the step that crosses it, and $\theta$ set to $1$, its value in the diffusive limit, the exact mean lies between $0.94$ and $1.04$ times the corrected closed form at every configuration.

\paragraph{Operational reading.}
These checks run on simulated walks, so the formulas' use in deployment is untested, and the run does not test the choice of the total.

\fi

\section{The chain-length identity}\label{sec:framework}

A reasoning chain gathers evidence about its own correctness one scored step at a time; the evidence time converts the rate of that gathering into the chain's length.
The accounting beneath it specializes the adaptive-Bayes information accounting of \cite{balsubramani2026adaptive} to reasoning chains.

\subsection{Reasoning chains and their evidence}\label{sec:notation}

Fix a question $q$ with unknown correct answer $y^\star \in \cY$.
A \emph{reasoning trajectory} $z_{1:T} = (z_1, \dots, z_T) \in \cZ^T$ is a sequence of reasoning steps produced by a language-model policy $\pi_\theta(z_t \mid q, z_{<t})$.
A \emph{process-reward model} (PRM) is a function $r_{\rm PRM} : \cZ^{\le T} \to \R$ that emits $Y_t = r_{\rm PRM}(z_{\le t})$ at every step. A \emph{stopping policy}
$\sigma$ maps $Y_{\le t}$ to either ``continue'' or ``stop'', with a verdict on the hypotheses below.

Let $H_{\rm corr}$ be the event that the answer written at the end of the trajectory equals $y^\star$, with the trajectory sampled from $\pi_\theta$ until it ends on its own or at the generation cap, and let $H_{\rm wr}$ be its complement.
The quantity tracked is the probability of $H_{\rm corr}$, updated step by step from the PRM's scores.
Under the two hypotheses $H_{\rm corr}$ and $H_{\rm wr}$, each observation is one Bayesian update on the posterior over correctness.
The cumulative log-likelihood ratio $\Lambda_T = \sum_{t\le T}\xi_t$ of the observations is the chain's \emph{evidence}.
Under the correct hypothesis it is a random walk with drift $K$.
$K$ is the reward model's feedback strength per step, the rate at which its scores separate the two hypotheses; we call it the \emph{evidence rate}.
The sequential probability ratio test stops when $|\Lambda_T|$ first reaches $A_\delta := \log((1-\delta)/\delta)$, the Wald boundary at confidence target $1-\delta$.
The step at which it stops is the chain's \emph{evidence time}.
Where a local boundary differs it is written $A$ and defined in place.

The one-step identity of \S\ref{sec:one-step} is stated on a general hypothesis space.
Let $\cM$ be a measurable space of candidate completion classes (a finite set $[N]$ in our running setting).
Let $\pi_0 \in \Delta(\cM)$ be a prior.
At round $t$, the learner holds a posterior $\pi_t \in \Delta(\cM)$ and observes a score function $c_t : \cM \to \R$ with composite-loss interpretation (in the PRM setting, $c_t(\theta) = -\log p(Y_t \mid \theta, Y_{<t})$).
The exponential-weights update is
\begin{equation}\label{eq:exp-update}
\pi_{t+1}(\theta)
\;=\;
\frac{\pi_t(\theta)\, e^{-\eta_t c_t(\theta)}}
     {\int \pi_t(\theta')\, e^{-\eta_t c_t(\theta')}\, \dd\theta'}
\end{equation}
with predictable temperatures $\eta_t > 0$. We work at $\eta_t \equiv
1$ throughout (the Bayesian / Thompson regime), invoking the more
general statement only where the unified identity's drift term is needed.
We write $\KL$ for the relative entropy (in nats) and $\bm{Y}_{\le t} = (Y_1, \dots, Y_t)$ for the PRM observation prefix.

\subsection{The one-step transport identity}\label{sec:one-step}\label{sec:reasoning-trajectories}

\begin{theorem}[One-step relative-entropy transport identity]
\label{thm:one-step}
Let $\pi_t$ be a distribution on $\cM$, $c_t : \cM \to \R$ measurable with $\int \pi_t e^{-\eta_t c_t} < \infty$, and $\pi_{t+1}$ given by \eqref{eq:exp-update}.
Define $m_t := -\eta_t^{-1}\log\int \pi_t
e^{-\eta_t c_t}$ and the mixability gap
$\delta_t(c) := \langle \pi_t, c_t\rangle - m_t \ge 0$.
Then for every $\rho \ll \pi_t$ with $\KL(\rho\|\pi_t) < \infty$ and $c_t \in L^1(\rho) \cap L^1(\pi_t)$,
\begin{equation}\label{eq:one-step-id}
\langle \pi_t, c_t\rangle - \langle \rho, c_t\rangle
\;=\; \delta_t(c) + \frac{\KL(\rho \| \pi_t) - \KL(\rho \| \pi_{t+1})}{\eta_t}
\end{equation}
The intrinsic-time increment is
\begin{equation}\label{eq:Qt}
Q_t(c) := \delta_t(c)/\eta_t \;\ge\; 0,
\qquad
\Tau_T := \sum_{t=1}^T \eta_t Q_t(c)
\end{equation}
\end{theorem}

The proof is in Appendix~\ref{app:proofs-preliminaries-the-per-step-relative-entr}.
The quantities $m_t$ and $\delta_t$ are the mix loss and the mixability gap of \cite{derooij2014adahedge}, so $\Tau_T$ is their cumulative mixability gap.
\cite{the2012safebayesian} uses the same gap to learn the learning rate.

At $\eta_t \equiv 1$, with $m_t = -\log\int \pi_t e^{-c_t}$ the mix loss, the identity reads
\[
\langle \pi_t, c_t\rangle - \langle \rho, c_t\rangle
\;=\;
\underbrace{\langle \pi_t, c_t\rangle - m_t}_{\text{intrinsic-time increment } Q_t \,\ge\, 0}
\;+\;
\underbrace{\KL(\rho \| \pi_t) - \KL(\rho \| \pi_{t+1})}_{\text{information converted into progress}}
\]
The excess loss over a comparator splits exactly into what uncertainty costs now and what the step gains in description length.

The \emph{reasoning-trajectory intrinsic time} is
\begin{equation}\label{eq:rti-definition}
\Tau_T^{\rm CoT}
\;:=\;
\sum_{t=1}^T \eta_t Q_t^{\rm CoT}
\;=\;
\sum_{t=1}^T \big[\langle \pi_t, c_t\rangle - m_t\big]
\end{equation}
with per-step cost $c_t(\theta) = -\eta_t^{-1}\log p(Y_t \mid \theta, Y_{<t})$. At natural temperature $\eta_t \equiv 1$ this is the cumulative Bayesian information cost of the chain, evaluated on its posterior over completion classes.
The chain stops on a different clock, its evidence $\Lambda_T$ (\S\ref{sec:notation}).

The increment $Q_t^{\rm CoT}$ is the local Jensen gap between posterior-mean log-loss and log-marginal-likelihood (the same quantity governing the anytime bound \eqref{eq:anytime-bound}).
The PRM provides a dense signal because every step yields a strictly positive $Q_t^{\rm CoT}$ when the posterior is non-degenerate and the step's score is informative.
Outcome-reward training has $Q_t^{\rm CoT} = 0$ for $t < T$ and a single large terminal increment.
When the same evidence is delivered in one terminal observation, $\Lambda_T$ and the terminal posterior are unchanged.
If the prior $\pi_0$ on $\cM = \{H_{\rm corr}, H_{\rm wr}\}$ has $0 < \pi_0(H_{\rm corr}) < 1$ and the PRM's scores $Y_t$ are i.i.d.\ given each hypothesis with evidence rate $K > 0$, then terminal delivery has the larger expected intrinsic time under $H_{\rm corr}$ for every $T \ge 2$.
On every chain the terminal increment minus the per-step total $\Tau_T^{\rm CoT}$ is $\sum_{t=2}^{T}\big(\pi_t(H_{\rm corr}) - \pi_0(H_{\rm corr})\big)\,\xi_t$, with mean $K\sum_{t=2}^{T}\big(\E[\pi_t(H_{\rm corr}) \mid H_{\rm corr}] - \pi_0(H_{\rm corr})\big)$ under $H_{\rm corr}$.
The mean is positive because the posterior on $H_{\rm corr}$ rises in expectation under $H_{\rm corr}$.

Under outcome-reward scoring a chain's evidence arrives at its end; under a process reward it arrives step by step, so a stopping rule can reach its verdict before the end of the chain. Training the generator on the per-step reward is a different matter: the reward telescopes to a terminal-confidence bonus (\S\ref{sec:dense-shaping}).
A generator trained on it produces longer chains that its scorer rates higher, with no resolved gain in greedy accuracy over outcome-only training (\S\ref{sec:exp-training}).

\subsection{Chain length as Wald's stopping time}\label{sec:binary-prm}

Wald's identity, on which part~(i) of Theorem~\ref{thm:binary-prm} rests, uses no calibration: for any score with integrable increments $\xi_t$, adapted to a filtration $(\cF_t)$, and conditional drift $K_t := \E[\xi_t \mid \cF_{t-1}]$ under the law of the chain, $\E[\Lambda_{\tau \wedge n}] = \E\big[\sum_{t \le \tau \wedge n} K_t\big]$ at every stopping time $\tau$ and every cap $n$.
On a correct chain, calibration makes $K_t$ the relative entropy between the step's two class-conditional laws.
When each emission is scored with the log-likelihood ratio of a nominal pair $(Q_c, Q_w)$ and the emissions are i.i.d.\ with law $P^\ast$, the drift given the earlier emissions is $\KL(P^\ast \| Q_w) - \KL(P^\ast \| Q_c)$, provided both relative entropies are finite.

In the binary case information arrives at the per-step relative-entropy gap between the two hypotheses, a rate that the evidence time converts into the chain length.
Let $\cM = \{H_{\rm corr}, H_{\rm wr}\}$ with prior $\pi_0 = (1/2, 1/2)$.
Assume the PRM emits binary labels $Y_t \in \{0,1\}$, i.i.d.\ given each hypothesis, with
\begin{equation}\label{eq:prm-binary}
P(Y_t = 1 \mid H_{\rm corr}) = p_c, \qquad
P(Y_t = 1 \mid H_{\rm wr}) = p_w = 1/2,
\qquad
\Delta := p_c - p_w
\end{equation}
$\Delta$ is the \emph{PRM gap}. The Bayesian posterior $\pi_{t+1} = P(H_{\rm corr}
\mid Y_{\le t})$, held after round $t$, follows \eqref{eq:exp-update} at $\eta = 1$ from $\pi_1 = \pi_0$. Pick a
confidence threshold $1-\delta \in (0,1)$ (e.g.\ $0.95$).
The canonical \emph{symmetric SPRT stopping rule} is
\begin{equation}\label{eq:sprt-stop}
T^\star \;=\; \inf\{t : \pi_{t+1} \notin (\delta, 1-\delta)\}
\end{equation}

For a binary PRM with gap $\Delta = p_c - 1/2$ and labels i.i.d.\ given each hypothesis, the drift on a correct chain is the constant $K = \KL(p_c\|p_w)$.
For such a PRM, the chain length needed to reach $1-\delta$ confidence on the correct answer is the SPRT's expected stopping time.
It grows logarithmically in $1/\delta$, inversely in the per-step relative-entropy gap $K$, and inversely in $\Delta^2$ in the small-gap regime, where $K = 2\Delta^2 + O(\Delta^4)$.
The error probability is bounded by $\delta/(1-\delta)$.
The evidence is the bookkeeping that makes the chain length and the confidence threshold dimensionally compatible.

\begin{theorem}[Chain length is Wald's stopping time, binary PRM]
\label{thm:binary-prm}
Under \eqref{eq:prm-binary}, with $Y_1, Y_2, \dots$ i.i.d.\ given each hypothesis, and with stopping rule \eqref{eq:sprt-stop},
$0 < \delta < 1/2$, $p_c \in (1/2, 1)$, write $A = \log((1-\delta)/\delta)$ and $K = \KL\big(\mathrm{Bern}(p_c) \| \mathrm{Bern}(p_w)\big)$.
\begin{enumerate}[label=(\roman*)]
\item Expected chain length under $H_{\rm corr}$:
with $a' := P(\Lambda_{T^\star} \le -A \mid H_{\rm corr})$ the probability of stopping at the wrong boundary, and $R_+, R_- \ge 0$ the overshoots of the evidence past the upper and the lower boundary,
\begin{equation}\label{eq:Tstar}
K\,\E[T^\star \mid H_{\rm corr}]
\;=\;
\E[\Lambda_{T^\star} \mid H_{\rm corr}]
\;=\;
(1-2a')\,A \;+\; (1-a')\,\E[R_+ \mid \Lambda_{T^\star} \ge A] \;-\; a'\,\E[R_- \mid \Lambda_{T^\star} \le -A]
\end{equation}
where $R_+ < \log(p_c/p_w)$ and $R_- < |\log((1-p_c)/(1-p_w))|$. Hence
\[
\frac{\big(1 - \tfrac{2\delta}{1-\delta}\big)A - \tfrac{\delta}{1-\delta}\,\big|\log\tfrac{1-p_c}{1-p_w}\big|}{K}
\;\le\;
\E[T^\star \mid H_{\rm corr}]
\;\le\;
\frac{A + \log(p_c/p_w)}{K}
\]
and at a fixed gap $\E[T^\star \mid H_{\rm corr}] = A/K + O(1)$ as $\delta \to 0$.

\item Error probability:
$P(\text{wrong}\mid H_{\rm corr}) \le \delta/(1-\delta)$.

\item Intrinsic-time identity (from \eqref{eq:one-step-id}):
\begin{equation}\label{eq:tau-id}
\Tau_{T^\star}^{\rm CoT}
\;=\;
\sum_{t=1}^{T^\star}\big[\langle \pi_t, c_t\rangle - c_t(H_{\rm corr})\big]
- \big[\log\pi_{T^\star+1}(H_{\rm corr}) - \log\pi_0(H_{\rm corr})\big]
\end{equation}

\item Small-gap expansion: for $p_w = 1/2$ and $\Delta = p_c - 1/2 \to 0$ at a fixed $\delta$,
\begin{equation}\label{eq:Tstar-pinsker}
\E[T^\star \mid H_{\rm corr}]
\;=\;
(1-2\delta)\,\frac{A}{2\Delta^2} \;+\; O(\Delta^{-1})
\;=\;
\tanh(A/2)\,\frac{A}{2\Delta^2} \;+\; O(\Delta^{-1}),
\qquad
T^\star \;\propto\; \Delta^{-2}
\end{equation}
The leading form $A/(2\Delta^2)$ needs $\delta \to 0$ as well.
\end{enumerate}
\end{theorem}

The proof is in Appendix~\ref{app:proofs-the-binary-prm-baseline-chain-length-as-}.
Read backwards, part~(i) prices a chain from a probe: a rate $\widehat K$ read on the chain's first few scored steps implies the leading term $A/\widehat K$ of its expected length.
Without labels, the scorer's own scores bound the probe's fidelity (\S\ref{sec:metering-reliability}), and \S\ref{sec:allocator} measures the probe's cost.

Parts (i) and (ii) rest on Wald's analysis of the SPRT \cite[Ch.~3]{wald1947sequential}.
Part (i) keeps the overshoots past the boundaries, which are neglected in his approximation of the expected sample size.
Part (ii) follows from his inequalities between the boundaries and the error probabilities.
The type-I slack in Theorem~\ref{thm:binary-prm}(ii) is made exact by the crossing-probability identity for nonnegative supermartingales of de la Pe\~na et al.~\cite{delapena2026exact}, applied to the likelihood-ratio martingale at the wrong boundary.
That identity decomposes the gap in Ville's inequality into overshoot,
predictable-decrease, and residual terms, and yields the exact sequential type-I error at threshold $(1-\delta)/\delta$.

\paragraph{The difficulty exponent.}
In the binary model the evidence time is optimal in expectation: no test whose error probabilities are no larger than those of \eqref{eq:sprt-stop} has a smaller expected chain length under either hypothesis \cite{wald1948optimum}.
The $\Delta^{-2}$ scaling of \eqref{eq:Tstar-pinsker} comes from the small-gap expansion $K = 2\Delta^2 + O(\Delta^4)$, so for a binary PRM in the small-gap regime the framework predicts a slope of $-2$ for chain length against the gap $\Delta$ on log-log axes.
The gap measures how easy a problem is, so a harder problem has a smaller gap and a longer chain.
The published test-time-compute scaling laws plot accuracy against a sampling or token budget (\S\ref{sec:theory-summary}).
\cite{wu2025whenmore} fit the accuracy-maximizing number of reasoning steps per question linearly against difficulty, measured as one minus the pass rate; they report no log-log slope.
As $\delta \to 0$ the constant $\log((1-\delta)/\delta)$ is the only piece that depends on the operator's confidence target; at a fixed $\delta$ the small-gap mean depends on it through $(1-2\delta)\log((1-\delta)/\delta)$.

\subsection{Per-step rewards as terminal-score shaping}\label{app:shaping}

A reward that is a difference of potentials is potential-based shaping, and adding one to a Markov decision process leaves its optimal policies unchanged when the process is discounted over an infinite horizon, or when it is undiscounted and every trajectory ends in the same absorbing state \cite{ng1999policy}.
When trajectories instead stop at terminal states of unequal potential, the shaped return differs from the original by a term in the terminal potential, and the invariance fails \cite{grzes2017episodic}.
The chain is the second case.
It ends at its last reasoning step, where the potential $\phi(p_T)$ varies from chain to chain, and the transition that would return the potential to a common value is never taken or rewarded.
The boundary term $\phi(p_T) - \phi(1/2)$ therefore stays in the return, and training on the per-step reward is training on the outcome reward plus a bonus in the scorer's terminal confidence.
The dense reward of \S\ref{sec:exp-training} is the case $\phi = \mathrm{logit}/A_\delta$; started at even odds its return telescopes to $R + \mathrm{logit}\, p_T/A_\delta$ (with $\mathrm{logit}(1/2) = 0$), the outcome reward plus the scorer's terminal log-odds in units of a confidence boundary $A_\delta$.
The progress bonus of meta reinforcement fine-tuning \cite{qu2025mrt} has the same telescoping form, with a weight $\alpha$ and with the success probability $J$ of a meta-prover forced to answer as its potential.
Its return along one trajectory is $R + \alpha(J_T - J_0)$, where $J_0$ is that probability at the prompt and $J_T$ is that probability after the last episode.
The progress reward of \S\ref{sec:exp-training} is the case $\phi(p) = p$ with the scorer's step score in place of that success probability.
It therefore tests a reward of that form with a different potential.
None of these returns depends on the chain's length or on the path its evidence took, so the dense and progress rewards of \S\ref{sec:exp-training} rank chains as their terminal bonuses do and differ from them only in where along the chain the credit lands.
Under reward-to-go credit, the tokens of step $t$ receive $R + \phi(p_T) - \phi(p_{t-1})$, the whole return less the potential accumulated before the step.
A generator trained on either reward is pushed toward chains its scorer rates highly at the end.

\section{Signal richness: many candidates and decaying rewards}\label{sec:signal-richness}

Richer reward signals change the rate at which information arrives; the evidence time converts the new rate into a stopping length as before.

\subsection{Many candidates}\label{sec:multi-class}

With $|\cM| = N \ge 3$ candidate completion classes in place of the binary pair, and with exactly one candidate correct and one step of every candidate scored per round, the model matches selection among sampled candidates by a process-reward model, which scores each candidate completion step by step before one is selected \cite{lightman2024international,snell2024arxiv240803314}.
Let $\cM = [N]$, prior $\pi_0$ uniform on $[N]$, and the PRM emit a discrete signal $Y_t \in \cY$ with class-conditional distributions $P(\cdot \mid \theta) \in \Delta(\cY)$.
Define the per-pair binary relative-entropy gap to the true class $\theta^\star$,
\begin{equation}\label{eq:Kmin}
K_{\min} := \min_{\theta \neq \theta^\star} \KL(P(\cdot \mid \theta^\star)
\| P(\cdot \mid \theta))
\end{equation}
The stopping rule is the multi-hypothesis confidence threshold
\begin{equation}\label{eq:multi-stop}
T^\star := \inf\{t : \pi_{t+1}(\hat\theta_t) \ge 1 - \delta,\ \hat\theta_t = \argmax_\theta \pi_{t+1}(\theta)\}
\end{equation}
Information then arrives at the rate $K_{\min}$ that separates the true class from its nearest alternative.
To stop, the evidence for the true class against the other classes taken together must also overcome the prior odds against the true class, so the bound on the chain length adds $\log N / K_{\min}$ to the binary-PRM length, plus a remainder of lower order in $\log\delta^{-1}$.

\begin{theorem}[Multi-class PRM chain length]\label{thm:multi-class}
Under \eqref{eq:multi-stop} with $Y_1, Y_2, \dots$ i.i.d.\ given each class, $\pi_0$ uniform on $[N]$, bounded per-step log-likelihood ratios, and $K_{\min} > 0$,
\begin{equation}\label{eq:multi-Tstar}
\E[T^\star \mid \theta^\star]
\;\le\;
\frac{\log N + \log(1/\delta)}{K_{\min}}
\;+\; O\!\Big(\frac{\sqrt{(\log N + \log\delta^{-1})\,\log N}}{K_{\min}}\Big)
\;=\;
\frac{\log N + \log(1/\delta)}{K_{\min}}\,\big(1 + o_\delta(1)\big)
\end{equation}
with the constant in $O(\cdot)$ depending only on the bound on the per-step log-likelihood ratios, and the wrong-declaration probability is at most $(N-1)\,\delta/(1-\delta)$.
\end{theorem}

The proof is in Appendix~\ref{app:proofs-multi-class-prms}.

The constant on the leading $\log\delta^{-1}$ term is optimal: it matches the classical fixed-confidence lower bound \cite{chernoff1959sequential,kaufmann2016journal} to $1+o(1)$ as $\delta \to 0$.
The remainder term reflects the stopping rule itself.
It bounds the excess that comes from waiting for the slowest of the $N-1$ alternative walks.
Calibrating the declaration threshold to $1-\delta/N$ restores total wrong-declaration probability $\delta$ and moves only the $\log N$-order terms.

The $\log N$ term on the RHS of \eqref{eq:multi-Tstar} enters through the declared rule's posterior threshold (Step~3 of the proof).
Under the uniform prior the evidence must overcome the prior log-odds $\log(N-1) \le \log N$ against the true class before the posterior reaches $1-\delta$.
The threshold shifts the Wald boundary additively by $\log(N-1)$, so the bound adds $\log N/K_{\min}$ to the leading term $\log\delta^{-1}/K_{\min}$.
The mixture $e$-process of Appendix~\ref{app:multi-class-detailed} is anchored at the true class.
It crosses the boundary $\log\delta^{-1}$ with no $N$-dependent offset.
The bound on its crossing time depends on $N$ only through the maximal fluctuation term.
That anchored evidence presupposes the winner, so no test computable from the scores alone can run the mixture process.
Appendix~\ref{app:multiclass-refinements} gives the refinements of the constant.

\subsection{Rates that change with depth}\label{sec:non-iid}

When the rate at which information arrives changes along the chain, the evidence time still converts it into a stopping length, through the cumulative rate.
In practice the rate at which a PRM yields evidence can change with chain depth in either direction. On the chains measured here the evidence per step $\E|\xi_t|$ on raw scores decays with depth for one of four scorers, rises and then declines for another, and is flat or rising for the other two (Figure~\ref{fig:scorers-certify}a).
Some PRM training pipelines induce systematic calibration drift, and a PRM calibrated on short prefixes can drift on longer chains.
We model this as a predictable per-step relative-entropy gap:
\begin{equation}\label{eq:Kt-predictable}
K_t \;:=\; \E[\xi_t \mid \cF_{t-1}],
\qquad
\bar K_T := \frac{1}{T}\sum_{t=1}^T K_t
\end{equation}
with $\xi_t = \log P_{\theta^\star}(Y_t \mid \cF_{t-1}) /
P_{\rm wr}(Y_t \mid \cF_{t-1})$ the $\cF_t$-measurable LLR
increment, whose conditional mean given $\cF_{t-1}$ is the predictable rate $K_t$.
Write $S_T := \sum_{t\le T} K_t$ for the cumulative predictable rate.

When the per-step relative-entropy gap $K_t$ varies with chain depth (predictable, but not i.i.d.), the chain length identity is preserved in ledger form, with the time-averaged per-step relative entropy $\bar K_{T^\star}$ carrying the accounting.
For deterministic rate schedules bounded away from zero and from above, the i.i.d. Wald ratio formula extends.

\begin{theorem}[Non-i.i.d.\ PRM chain length]\label{thm:non-iid}
Assume $K_{\min} \le K_t \le K_{\max}$ for all $t$, with $K_{\min} > 0$ (uniform PRM informativeness and a bounded rate),
that $\xi_t$ has bounded conditional sub-Gaussian parameter $\sigma^2$ uniformly in $t$, and the binary stopping rule \eqref{eq:sprt-stop}. Then, with $\bar K_{T^\star} := S_{T^\star}/T^\star$ the time-averaged predictable per-step relative entropy through the stopping time,
\begin{equation}\label{eq:non-iid-ledger}
\E[T^\star \mid H_{\rm corr}]\cdot\E[\bar K_{T^\star}]
\;+\; \mathrm{Cov}\big(T^\star,\, \bar K_{T^\star}\big)
\;=\; \log\big((1-\delta)/\delta\big) + O(1) + O(\delta \log\delta^{-1})
\end{equation}
where the $O(1)$ term is the boundary overshoot, bounded by a constant that depends on $\sigma$, $K_{\min}$ and $K_{\max}$.
If in addition the schedule $\{K_t\}$ is deterministic, the covariance term is $o\big(\E[T^\star]\,\E[\bar K_{T^\star}]\big)$ and
\begin{equation}\label{eq:non-iid-Tstar}
\E[T^\star \mid H_{\rm corr}]
\;=\;
\frac{\log\big((1-\delta)/\delta\big)}{\E[\bar K_{T^\star}]}
\,\big(1 + o_\delta(1)\big)
\end{equation}
where the $o_\delta(1)$ term collects the boundary overshoot and the covariance correction quantified in the proof, each of absolute size $O\big(\E[\bar K_{T^\star}]^{-1}\big)$.
\end{theorem}

The proof is in Appendix~\ref{app:proofs-non-i-i-d-prm-signals}.

The deterministic-schedule hypothesis on the ratio form \eqref{eq:non-iid-Tstar} is not removable.
The predictable class admits the mixture $K_t \equiv G$ with $G$ drawn once, before the chain starts, from $\{0.1, 1.0\}$ with equal probability: there $\bar K_{T^\star} = G$, the covariance term in \eqref{eq:non-iid-ledger} is of the same order as the leading product, and $\E[T^\star] = A\,\E[1/G] + O(1)$ exceeds $A/\E[G]$ by the Jensen gap, which grows linearly in $A$.
The ledger \eqref{eq:non-iid-ledger} continues to hold in that instance and is the general statement; when a schedule's randomness persists along the whole chain, the accounting moves from the ratio of expectations to the expectation of the ratio.

In the degraded regime, where the rate decays to zero, Corollary~\ref{cor:level-cross} of Appendix~\ref{sec:degraded} states the stop formally.
When each increment's conditional variance is at most $c_0$ times its predictable rate, the chain stops almost surely at every boundary exactly when $S_T$ diverges.
When in addition $S_T$ diverges, the same bound holds for the conditional sub-Gaussian proxy and the rate is bounded, the stop comes where $S_T$ crosses a level within $O_p(\sqrt{c_0 A \log\log T^\star})$ of the boundary $A$.
A plug-in form of the rule that estimates $K_t$ on a trailing window is Proposition~\ref{prop:plugin-levelcross}.

\subsection{Adversarial rewards, calibration uncertainty and the small-gap limit}\label{sec:robustness-summary}

The mechanism survives a rate that is perturbed, uncertain or small.
Under an adversary perturbing the reward distribution within a Wasserstein-Lipschitz ball of radius $\varepsilon$ around a calibrated reference scorer with rate $K^\circ$, information arrives at worst at the degraded rate $K^\circ - 2L\varepsilon$, where $L$ is the Wasserstein sensitivity of the reference log-likelihood ratio.
The evidence time converts the degraded rate into a bound on the worst-case chain length.
An SPRT scored with the realized scorer's likelihood ratio keeps its error guarantee (Theorem~\ref{thm:adversarial-prm}).
That SPRT needs the realized class-conditional laws.
With binary emissions, write $q_c > q_w$ for the reference scorer's probabilities of a positive label under the two hypotheses.
When $\varepsilon < (q_c - q_w)/2$, a stop scored with the least-favorable pair of the ball keeps the error guarantee at every law of the ball (Proposition~\ref{prop:lf-stop}).
That stop needs only the radius and the nominal pair $(q_c, q_w)$.

For a score whose log-odds are not likelihood ratios, the error guarantee is set by an exponent $\theta$, when one exists.

\begin{corollary}[Error under a tempering exponent]\label{cor:tempering}
Let the score increments $\xi_t$ be $\cF_t$-measurable, let $\Lambda_t := \sum_{s \le t}\xi_s$, and let $T := \inf\{t \ge 1 : |\Lambda_t| \ge A_\delta\}$.
Suppose that for some $\theta > 0$ and every $t \ge 1$
\[
\E_{H_{\rm corr}}\big[e^{-\theta\xi_t} \mid \cF_{t-1}\big] \;\le\; 1
\qquad\text{and}\qquad
\E_{H_{\rm wr}}\big[e^{\theta\xi_t} \mid \cF_{t-1}\big] \;\le\; 1
\]
Then
\[
P_{H_{\rm corr}}\big(T < \infty,\ \Lambda_T \le -A_\delta\big) \;\le\; \Big(\frac{\delta}{1-\delta}\Big)^{\theta}
\qquad\text{and}\qquad
P_{H_{\rm wr}}\big(T < \infty,\ \Lambda_T \ge A_\delta\big) \;\le\; \Big(\frac{\delta}{1-\delta}\Big)^{\theta}
\]
\end{corollary}

The proof is in Appendix~\ref{app:proofs-miscalibrated-scores}.
A calibrated score meets the hypothesis at $\theta = 1$, where the corollary returns the bound $\delta/(1-\delta)$ of Theorem~\ref{thm:binary-prm}(ii).
A score whose increments are $s > 0$ times a calibrated log-likelihood ratio meets it at $\theta = 1/s$.
No larger $\theta$ is admissible when the two class-conditional laws of a step are distinct and mutually absolutely continuous.
From the uniform prior, tempering the score with the constant temperature $\eta_t \equiv \theta$ of \eqref{eq:exp-update} multiplies the posterior log-odds by $\theta$.
The tempered increments meet the hypothesis at $\theta = 1$, so the tempered stop errs with probability at most $\delta/(1-\delta)$.

When the gap is known only through a calibration posterior the rate is uncertain.
Theorem~\ref{thm:pac-bayes} gives the posterior mean of the known-gap chain length and a plug-in summary of that mean.
In the small-gap limit information arrives slowly and the evidence walk converges to a Brownian motion with drift, so the rescaled evidence time converges in distribution to a first-passage time, whose mean has a closed form (Theorem~\ref{thm:diffusive}).
With asymmetric boundaries the classical gambler's-ruin formulas give the mean and both absorption probabilities (Proposition~\ref{prop:asym-bachelier}).
Theorems~\ref{thm:adversarial-prm}, \ref{thm:pac-bayes} and~\ref{thm:diffusive} and Propositions~\ref{prop:lf-stop} and~\ref{prop:asym-bachelier} are stated and discussed in Appendix~\ref{app:robustness}.

\section{Adaptive allocation under a budget}\label{sec:online-ttc}

The greedy optimum of Proposition~\ref{prop:ttc-knapsack} (\S\ref{sec:allocator}) prices each problem at the leading term of its expected evidence time and takes the rates as known.
The optimum is exact for the model's prices $T_i^\star = A_\delta/K_i$, so at those prices a deployed allocator's shortfall against it comes from estimating the rates.
On the model's realized chains even an allocator that knows every rate departs from the optimum's count, since a chain's cost varies about its price and a chain can stop at the lower boundary.
The fixed-length comparator, which reads no PRM signal, allocates $\bar T = B/N$ to every problem, so at the model's prices it solves $|\{i : T_i^\star \le \bar T\}|$ problems, against $|\{i : T_i^\star \le \tilde T_i\}|$ under the greedy allocation $\tilde T_i$ of Proposition~\ref{prop:ttc-knapsack}.
Process-reward TTC stops each problem at its evidence time and spends the remainder elsewhere; outcome-reward TTC cannot stop early.
On simulated populations the gap between greedy-PRM and fixed-length allocation grows linearly in $N$ at a fixed budget per problem, with the largest constant on populations with $2\Delta \sim \mathrm{Beta}(2,8)$ (\S\ref{sec:eval-ttc-knapsack-greedy-optimality}).
On the populations with Pareto prices greedy ties the best of the random funding orders tried, so there the gap comes from stopping each problem at its price.
This is consistent with the empirical finding of \cite{lightman2024international} that process-reward verification yields large gains over outcome-reward on hard problems.

The rates are not known in advance.
A \emph{policy} $\Pi$ is an $\cF_t$-adapted sequence of ``which-problem'' choices $i_t \in [N]$ over $t \in [B]$ rounds.
At its $k_{i_t}$-th visit to problem $i_t$ the policy observes that step's calibrated score, the log-likelihood-ratio increment $\xi_{i_t, k_{i_t}}$ of the problem's chain (\S\ref{sec:notation}).
The rate $K_i$ of problem $i$, the mean of its increments, is not observed and is estimated.
The online model takes every problem's chain to be correct, drawn under $H_{\rm corr}$.
A policy \emph{solves} problem $i$ when that chain stops at the upper boundary $A_\delta$.
On the binary model \eqref{eq:prm-binary} an increment is $\log(1+2\Delta_i)$ or $\log(1-2\Delta_i)$, so one increment reveals $\Delta_i$ and $K_i$.
There a probe of one step per problem, $N$ steps in all, fixes every rate.
The exploration schedule of Proposition~\ref{prop:loglog-improvement} has content only for scores whose increments do not fix their mean.
The operational objective is the \emph{solved-count regret to the oracle} that knows $\{\Delta_i\}$:
\begin{equation}\label{eq:online-regret}
\mathrm{Reg}(B; \Pi)
\;:=\;
\E\bigg[|S^\star(B)| - \sum_{i \in [N]} \one\{\text{$\Pi$ solved $i$}\}\bigg]
\end{equation}
where $S^\star(B)$ is the oracle's greedy set: order the problems by increasing $T_i^\star$ and fund them in that order while the cumulative cost stays within $B$ (\S\ref{sec:binary-prm}).
The synthetic allocation experiments of \S\ref{sec:exp-d5} report a different quantity, the oracle's realized solved count minus the policy's, called the \emph{realized solved-count regret} $\widehat{\mathrm{Reg}}(\Pi)$.

The rates below are stated for the token-denominated quantity controlled directly by the analysis, the \emph{excess token expenditure}
\begin{equation}\label{eq:online-excess}
\mathrm{Exc}(B; \Pi)
\;:=\;
\E\bigg[\sum_{i \in [N]} \big(T_i^\Pi - T_i^\star\big)_+\bigg]
\end{equation}
where $T_i^\Pi$ is the number of tokens $\Pi$ spends on problem $i$.
Every oracle problem left unsolved represents at least $\min_i T_i^\star = A_\delta/K(\Delta_{\max})$ tokens the oracle turned into a solution and $\Pi$ did not, with $K(\Delta) := \KL(\mathrm{Bern}(1/2+\Delta)\|\mathrm{Bern}(1/2))$.
So $\min_i T_i^\star$ is the token cost of one unit of solved-count regret; since $K(\Delta) \ge 2\Delta^2$, it is at most its small-gap form $A_\delta/(2\Delta_{\max}^2)$.
That cost does not by itself convert the excess into a count.
The excess ignores budget the policy never spends.
On a problem outside $S^\star(B)$, or one the policy fails to solve, it also ignores spending up to that problem's oracle price, so the solved-count regret can exceed what the excess accounts for.
The exploration phase below spends on both kinds of problem, so \eqref{eq:online-regret-bound} carries that spend as its own additive term.
Token denomination also keeps the rates within their units: a count-denominated $\sqrt{NB}$ statement would exceed its ceiling $N$ for every $B > N$ (Appendix~\ref{app:denomination}).

The two-phase strategy first probes every problem to estimate its rate, and with it its price, and then allocates greedily on the estimates.
Its exploration phase is the \emph{probe}.

\textbf{Exploration phase:} Spend $T_{\rm exp} = \widetilde O(\log\delta^{-1})$ steps on each of the $N$ problems.
Estimate $K_i$ by the mean $\widehat K_i$ of the observed increments, with confidence radius $\hat r_i = O(\sqrt{\log(N/\delta)/T_{\rm exp}})$.

\textbf{Exploitation phase:} Sort problems by descending $\widehat K_i - \hat r_i$ (the lower confidence bound on the rate, so the problems with the strongest evidence of a high rate are funded first), and run greedy SPRT \eqref{eq:sprt-stop}, which sums each problem's observed increments, until budget $B - N \cdot T_{\rm exp}$ is exhausted.

A budget \emph{binds} when it cannot fund every solvable problem, so that the order of funding can change which problems are solved; \eqref{eq:slack} gives the exact condition when a problem outside $\mathcal{S}$ draws nothing beyond the exploration cost already subtracted.
An \emph{unprobed random order}, which funds problems in a uniformly random priority order and measures nothing, is the natural control for any allocator that pays for a probe.

The excess spend has a worst-case bound that scales with $\Delta_{\min}^{-2}$ and a population-averaged bound that scales with the mean of $\Delta_i^{-2}$.

\begin{theorem}[Online TTC excess spend, worst-case]\label{thm:online-ttc-loose}
Let $\Pi^\star$ be the two-phase strategy above with $T_{\rm exp} =
C \log(N/\delta) / K_{\rm med}$ where $K_{\rm med}$, given to the policy, is the median
per-step relative entropy across the population, and $C > 0$ a constant.
Assume $\Delta_i \in [\Delta_{\min}, \Delta_{\max}]$ and $\Delta_i$'s are i.i.d.\ from a population $\cP$. Then
\begin{equation}\label{eq:online-regret-bound}
\mathrm{Exc}(B; \Pi^\star)
\;=\;
\widetilde O\big(\sqrt{NB / \Delta_{\min}^2}\big)
\;+\; O\big(N T_{\rm exp}\big)
\end{equation}
where the $\widetilde O$ hides poly-logarithmic factors in $N$, $B$,
and $\delta^{-1}$.
\end{theorem}

The proof is in Appendix~\ref{app:proofs-online-ttc-budget-allocation}.

The factor $\Delta_{\min}^{-2}$ in Theorem~\ref{thm:online-ttc-loose} is loose: it arises from reading every problem at the rate of the population's hardest problem.
Averaging over the population trades the worst-case factor for $\E_{i\sim\cP}[\Delta_i^{-2}]$, which is finite when the gap density vanishes like $\Delta^a$ with $a > 1$ at $\Delta = 0$, and gives an upper bound of order $\sqrt{NB}$ on the excess, up to log factors.

That bound is loose for large $B$: for every $B$, given the gaps, the excess is at most $N T_{\rm exp} + \sum_i (A_\delta + R_i)/K_i$, where $R_i$ bounds the overshoot of problem $i$'s walk (Appendix~\ref{app:proofs-online-ttc-budget-allocation}).

\begin{theorem}[Online TTC excess spend, population-averaged]\label{thm:online-ttc-tight}
Under the setup and algorithm of Theorem~\ref{thm:online-ttc-loose}, with the bounded-support assumption on the gaps replaced by $\Delta_i \sim \cP$ i.i.d.\ and $\E_\cP[\Delta_i^{-2}] < \infty$,
\begin{equation}\label{eq:online-regret-bound-tight}
\mathrm{Exc}(B;\Pi^\star)
\;=\;
\widetilde O\!\left(\sqrt{NB \cdot \E_\cP[\Delta_i^{-2}]}\right)
\end{equation}
In particular, when the population has bounded inverse-gap moments (e.g.\ $2\Delta_i \sim \mathrm{Beta}(\alpha,\beta)$ with $\alpha > 2$),
this is $\widetilde O(\sqrt{NB})$.
\end{theorem}

The proof is in Appendix~\ref{app:proofs-online-ttc-budget-allocation}.

The asymptotic-in-$B$ statement of Theorem~\ref{thm:online-ttc-tight} hides the additive exploration spend of $N T_{\rm exp}$ tokens, incurred in full before any allocation decision is made (retained explicitly in \eqref{eq:online-regret-bound}).
When the per-problem average budget $T_{\rm avg} := B/N$ is comparable to the per-problem exploration budget $T_{\rm exp}$, that additive term dominates the $\sqrt{NB\E_{\cP}[\Delta_i^{-2}]}$ term of the bound.
The two-phase strategy, with a probe that reads label counts, is compared with fixed-uniform allocation across budgets\label{rem:budget-regime} on simulated populations with $2\Delta \sim \mathrm{Beta}(2,8)$ clipped to $[0.04, 0.98]$ in the synthetic online-TTC stage (\S\ref{sec:exp-d5}).

The proofs of Theorems~\ref{thm:online-ttc-loose} and~\ref{thm:online-ttc-tight} do not use the funding order.
The value of a funding order is therefore measured in problems solved against a random order (\S\ref{sec:allocator}).

A doubling schedule stops probing each problem once its rate is resolved.
For gaps bounded away from $1/2$ and with high probability, it replaces the worst-case gap dependence of a fixed exploration budget sized to the hardest problem's own rate by a population-averaged one, at a $\log\log B$ union cost (Proposition~\ref{prop:loglog-improvement}, Appendix~\ref{sec:online-ttc-loglog}).
Appendix~\ref{sec:algorithm} collects the strategy into one budget controller.
Its stopping rule, which the experiments call InfoSat, fires at each chain's evidence time.

\subsection{Changing environments}\label{sec:nonstationary}

When a deployed workload changes, the rates at which its problems yield information change with it, so the allocator's estimated prices go stale.
Applying Theorem~\ref{thm:online-ttc-tight} on each segment between change-points and summing the segment bounds gives a piecewise-stationary bound on the excess \eqref{eq:online-excess}.
A \emph{piecewise-stationary population sequence}
$(\cP_t)_{t \le B}$ has $S$ segments, cut at $0 = t_0 < t_1 < \cdots < t_S = B$; on each segment $[t_{k-1}, t_k)$ the per-arrival population is $\cP_{(k)}$ with mean inverse-second moment $\mu_k := \E_{\cP_{(k)}}[\Delta_i^{-2}]$.
The \emph{total variation} is $V := \sum_{k=1}^{S-1} |\mu_{k+1} - \mu_k|$.
The drift-aware online-TTC strategy $\Pi^\star_{\rm drift}$ knows the change-points and restarts its phase-1 exploration at each.

\begin{theorem}[Online-TTC under non-stationary populations]\label{thm:nonstationary}
Under the assumptions of Theorem~\ref{thm:online-ttc-tight} applied piecewise to each segment, the strategy $\Pi^\star_{\rm drift}$ with restart at each change-point satisfies
\begin{equation}\label{eq:nonstat-regret}
\mathrm{Exc}(B; \Pi^\star_{\rm drift})
\;=\;
\widetilde O\!\left(\sqrt{NB \cdot \mu_\text{avg}} \cdot \sqrt{S}\right) + O(S N T_{\rm exp})
\end{equation}
where $\mu_\text{avg} := (1/B)\sum_k (t_k - t_{k-1})\mu_k$ is the time-averaged inverse-second moment.
\end{theorem}

The proof is in Appendix~\ref{app:proofs-non-stationary-populations-and-online-tt}.
The $\sqrt{S}$ factor comes from summing the per-segment bounds by the Cauchy--Schwarz inequality.
The additive $S N T_{\rm exp}$ term, with $T_{\rm exp} = C\log(N/\delta)/K_{\rm med}$ as in Theorem~\ref{thm:online-ttc-loose}, is the cost of running the phase-1 exploration once on each of the $S$ segments.
It is $O(NS\log B)$ when $\delta \ge B^{-O(1)}$, $N \le B^{O(1)}$ and the population's $K_{\rm med}$ and $C$ are treated as constants.

The theorem bounds the drift-aware strategy alone.
Both of its terms grow with $S$.
It does not compare the drift-aware strategy with one that does not restart at a change-point, so it makes no prediction about when a restart pays.
That comparison is empirical.
On the real workload of Appendix~\ref{sec:supp-allocator-readings}, re-probing at a change-point shows no detectable benefit in either direction of the shift.
On synthetic populations with one known change-point, where both arms probe every problem, restarting the allocator at the change with the budget split in half pays at $T_{\rm avg} = 500$ when the post-change segment is harder and costs more than it returns when the shift is benign (Figure~\ref{fig:drift-split-dial}a).
Under the benign shift the even split strands budget: the easier post-change half leaves part of its share unused while the pre-change half runs short.
These results are averages over random orders of the problems left tied by the probe; other tie orders change the harsh results (Appendix~\ref{sec:exp-d7}).

\section{The identity in full}\label{app:identity-in-full}

\subsection{Temperature schedules and the anytime bound}\label{app:unified}

\begin{theorem}[Unified identity across temperatures]
\label{thm:unified}
Let each cost $c_t$ be bounded below.
Let $C_t := \sum_{s \le t} c_s$ with $C_0 := 0$, and let $q_{t,\eta} \propto \pi_0\, e^{-\eta C_t}$, so that $q_{0,\eta} = \pi_0$.
Suppose the learner plays the prior-retempered distribution $q_{t-1,\eta_t}$ at round $t$.
Then for every $\rho$ with $\KL(\rho \| \pi_0) < \infty$ and every $T \ge 1$ with $\langle \rho, C_T\rangle < \infty$,
\begin{equation}\label{eq:unified-id}
\sum_{t=1}^T \langle q_{t-1,\eta_t}, c_t\rangle - \langle \rho, C_T\rangle
\;=\; \Tau_T + D_T + B_T(\rho)
\end{equation}
where $\Tau_T$ is formed from the increments \eqref{eq:Qt} of $c_t$ under $q_{t-1,\eta_t}$, $D_T = \sum_{t=1}^{T-1}(A_t(\eta_t) -
A_t(\eta_{t+1}))$ is the schedule drift, $B_T(\rho) = (\KL(\rho \|
\pi_0) - \KL(\rho \| q_{T,\eta_T}))/\eta_T$ is the terminal information,
and $A_t(\eta) := -\eta^{-1}\log\int \pi_0 e^{-\eta C_t}$.
\end{theorem}

The proof is in Appendix~\ref{app:proofs-preliminaries-the-per-step-relative-entr}.

At constant temperature $\eta_t \equiv \eta$ the play $q_{t-1,\eta}$ is the posterior $\pi_t$ of \eqref{eq:exp-update} started from $\pi_1 = \pi_0$, so the identity covers that recursion.
Under a varying schedule the recursive posterior differs from $q_{t-1,\eta_t}$, so \eqref{eq:unified-id} need not hold for that posterior.

The drift $D_T$ vanishes for constant temperature ($\eta_t \equiv
\eta$), which is our regime; for predictable schedules with
$\eta_t \downarrow$, $D_T \le 0$ (so the bound only gets better).

\begin{theorem}[Anytime trajectory prior-posterior-ratio (PPR) bound]
\label{thm:anytime}
Under the trajectory-PPR wealth process $W_t := \pi_0(\theta^\star) / \pi_t(\theta^\star)$ for the true-comparator $\rho = \delta_{\theta^\star}$, Ville's inequality yields, with $P_{\theta^\star}$-probability at least $1-\delta$,
simultaneously for all $t$:
\begin{equation}\label{eq:anytime-bound}
\sum_{s=1}^t \delta_s
\;\le\;
\log(1/\delta) + \log|\cM_\varepsilon| + \sum_{s=1}^t \big[\log p(Y_s \mid \theta^\star) -
\langle \pi_s, \log p(Y_s \mid \cdot)\rangle\big]
\end{equation}
where $\cM_\varepsilon$ is any nonempty finite subset of $\cM$.
\end{theorem}

The proof is in Appendix~\ref{app:proofs-preliminaries-the-per-step-relative-entr}.
The wealth process $W_t$ is the prior-posterior-ratio martingale of \cite[Proposition~2.1]{waudbysmith2020neurips}.
The term $\log|\cM_\varepsilon|$ is nonnegative slack.

\section{Robustness of the chain-length identity}\label{app:robustness}

Each result below takes a rate of evidence that is perturbed, uncertain, shifting or small; the evidence time converts that rate into a stopping length.

\subsection{Adversarial process rewards}\label{sec:adversarial}

An adversary can slow the rate at which the scores yield evidence; the evidence time then converts the slowed rate into a longer chain.
A practical PRM is rarely a stationary, trustworthy classifier.
In the adversarial regime the PRM is chosen by an opponent within an $\varepsilon$-Wasserstein ball of a calibrated reference PRM.
That regime captures three production phenomena in one model:
PRM mis-calibration, distribution-shifted reasoning data, and adversarial prompt injection that tries to confuse a deployed verifier.
We extend Theorem~\ref{thm:binary-prm} to this regime with the Donsker--Varadhan variational inequality and Wald's identity.

\paragraph{Setup.}

Fix a reference binary PRM $r^\circ$ with calibrated gap $K^\circ := \KL(P^\circ_c \| P^\circ_w) > 0$; we call its distribution over $(Y_t \mid \theta)$ the \emph{nominal} emission.
Let $\cP_\varepsilon(r^\circ)$ be the $\varepsilon$-Wasserstein-1 ball
\begin{equation}\label{eq:wass-ball}
\cP_\varepsilon(r^\circ) \;:=\; \{ r : W_1(P^r_c, P^\circ_c) \vee W_1(P^r_w, P^\circ_w) \le \varepsilon \}
\end{equation}
i.e., the set of PRMs whose emission distributions for either hypothesis are within $\varepsilon$ in Wasserstein-1 of the calibrated baseline.
The Wasserstein-Lipschitz framework here adapts the standard Wasserstein distributionally robust formulation \cite{blanchet2019robust} to a binary PRM with a calibrated reference.
The adversary picks $r \in \cP_\varepsilon(r^\circ)$ \emph{first} (with full knowledge of the SPRT stopping rule); the chain then runs SPRT with the realized $r$ on a binary-PRM chain at confidence target $\delta$.

\begin{theorem}[Adversarial-PRM chain length, Wasserstein ball]\label{thm:adversarial-prm}
Suppose that under each $r \in \cP_\varepsilon(r^\circ)$ the step emissions are i.i.d.\ given the hypothesis, with laws $P^r_c$ and $P^r_w$, and that the nominal log-likelihood-ratio map $\ell^\circ(y) :=
\log(p^\circ_c(y)/p^\circ_w(y))$ is bounded and has Wasserstein-1 sensitivity $L > 0$ through both of its class-conditional functionals:
$|\E_{Q}\ell^\circ - \E_{Q'}\ell^\circ| \le L\, W_1(Q, Q')$ and $|\log \E_{Q}e^{\ell^\circ} - \log \E_{Q'}e^{\ell^\circ}| \le L\, W_1(Q, Q')$ for all $Q, Q'$ ranging over the class-conditionals of $\cP_\varepsilon(r^\circ)$.
Suppose further that the realized log-likelihood ratios are uniformly bounded over the ball, $R_\varepsilon := \sup_{r \in \cP_\varepsilon(r^\circ)} |\ell^r|_\infty < \infty$ (Wasserstein closeness alone does not control a density ratio, so this is a separate hypothesis).
If $\varepsilon < K^\circ/(2L)$, the worst-case expected chain length is
\begin{equation}\label{eq:adv-Tstar}
\sup_{r \in \cP_\varepsilon(r^\circ)}
\E_r[T^\star \mid H_c]
\;\le\;
\frac{\log((1-\delta)/\delta) + R_\varepsilon}{K^\circ - 2 L \varepsilon}
\end{equation}
and the error guarantee does not degrade at all: $\sup_r P_r(\text{stop wrong}) \le \delta/(1-\delta)$, since the LLR walk under each realized $r$ is itself a likelihood-ratio process and the change-of-measure bound of Theorem~\ref{thm:binary-prm}(ii) is gap-independent.
\end{theorem}

The proof is in Appendix~\ref{app:proofs-adversarial-process-rewards}.

Only the expected chain length and the error probability are bounded by Theorem~\ref{thm:adversarial-prm}.
For each fixed $r$ with i.i.d.\ emissions, the SPRT scored with $r$'s own likelihood ratio is optimal in expectation: no test whose error probabilities are no larger than its own has a smaller expected chain length under either hypothesis \cite{wald1948optimum}.
That optimality needs $r$.
The bound \eqref{eq:adv-Tstar} holds without the learner choosing a stopping rule against the adversary.
The SPRT of the theorem is scored with the realized $r$'s likelihood ratio, so it needs the realized class-conditional laws.
An SPRT that needs the emitted labels, $\delta$ and the nominal pair, and scores the labels with the nominal ratio, loses the guarantee inside the radius.
On the Bernoulli instance of \S\ref{sec:eval-adversarial-prm-wasserstein-ball} ($p^\circ_c = 0.65$, $p^\circ_w = 0.5$), the correct-class emission is translated to $\mathrm{Bern}(0.65 - \varepsilon)$.
That SPRT then stops at the wrong boundary with probability $0.0531$ at $\varepsilon = 0.005$ and $0.139$ at $\varepsilon = 0.03$.
Both probabilities exceed $\delta/(1-\delta) = 0.0526$.
Both radii lie inside $K^\circ/(2L) = 0.0369$ for the smallest admissible $L = 0.619$.
Under each $r\in\cP_\varepsilon(r^\circ)$, $e^{\Lambda_t}$ is a martingale under $P^r_w$, because the likelihood-ratio property is intrinsic to the realized $r$.
The compensated walk $\Lambda_t - tK^r$ is a martingale under $P^r_c$.
The adversary's only freedom is to slow the realized drift.
The lower bound $K^r \ge K^\circ - 2L\varepsilon$ limits that slowdown.
A minimax statement over $(r, \text{stopping rule})$ pairs is not proved here.
It would require lifting the stopping-rule space to a topological vector space and verifying the convex/compact pairing (stopping rules as probability measures on the canonical path space~\cite{elkaroui2013capacities}).
\cite{modak2025sequential} characterize the closure of the set of achievable error-exponent pairs for sequential tests against an adversary who picks each observation's law, with access to past observations, from a closed convex set for each hypothesis.

With binary emissions, a stop that needs only the nominal pair and the radius keeps the error guarantee at every law of the ball.

\begin{proposition}[A stop that keeps its guarantee on the ball]\label{prop:lf-stop}
Let $0 < q_w < q_c < 1$ and $0 \le \varepsilon < (q_c - q_w)/2$, and let $a := q_c - \varepsilon$ and $b := q_w + \varepsilon$.
Score the binary labels with $\xi_t := \log(a/b)$ if $Y_t = 1$ and $\xi_t := \log((1-a)/(1-b))$ if $Y_t = 0$, and let $T := \inf\{t \ge 1 : |\Lambda_t| \ge A_\delta\}$.
Suppose that, given $Y_{<t}$, $Y_t$ is $\mathrm{Bern}(q_t)$ for every $t$, with $|q_t - q_c| \le \varepsilon$ under $H_{\rm corr}$ and $|q_t - q_w| \le \varepsilon$ under $H_{\rm wr}$.
Then
\[
P_{H_{\rm corr}}\big(T < \infty,\ \Lambda_T \le -A_\delta\big) \;\le\; \frac{\delta}{1-\delta}
\qquad\text{and}\qquad
P_{H_{\rm wr}}\big(T < \infty,\ \Lambda_T \ge A_\delta\big) \;\le\; \frac{\delta}{1-\delta}
\]
and the mean length under $H_{\rm corr}$ satisfies
\[
\E_{H_{\rm corr}}[T] \;\le\; \frac{A_\delta + \log(a/b)}{\KL\big(\mathrm{Bern}(a) \,\|\, \mathrm{Bern}(b)\big)}
\]
\end{proposition}

The proof is in Appendix~\ref{app:proofs-adversarial-process-rewards}.
For Bernoulli laws $W_1(\mathrm{Bern}(q), \mathrm{Bern}(q')) = |q - q'|$.
The hypothesis therefore covers every i.i.d.\ binary-emission scorer of the ball \eqref{eq:wass-ball}.
It also covers an adversary that picks each step's law in the ball after seeing the earlier labels.
The pair $(a, b)$ is the least-favorable pair of \cite{huber1965robust} for total-variation neighborhoods: over those neighborhoods, the error probabilities of a sequential probability ratio test of the pair are largest at the pair itself.
The total-variation distance used there, $\sup_A |Q(A) - P(A)| = \tfrac12 \int |p' - p|$, equals $W_1$ on Bernoulli laws, so the ball of radius $\varepsilon$ is a neighborhood of radius $\varepsilon$ in that distance.
The guarantee of Proposition~\ref{prop:lf-stop} is paid for in chain length.
On the Bernoulli instance, at $\varepsilon = 0.03$, the stop of the proposition is scored with the pair $(0.62, 0.53)$.
Under $\mathrm{Bern}(0.62)$ it stops at the wrong boundary with probability $0.0459$, where the nominal-scored stop does so with probability $0.139$.
Under $\mathrm{Bern}(0.65)$ its mean length is $108$ steps, against $61$ for the nominal SPRT.
The proposition bounds that mean by $188$ at every correct-class law of the ball.
On that instance the proposition applies for every $\varepsilon < 0.075$, while the bound \eqref{eq:adv-Tstar} needs $\varepsilon < K^\circ/(2L)$, which is $0.0369$ at the smallest admissible $L$.

The Lipschitz constant $L$ controls the log-likelihood ratio $\ell^\circ$ in the input space, since the log-odds of a score bounded away from $0$ and $1$ is Lipschitz in that score; for a binary PRM emitting a score in $[0,1]$ via a sigmoid, $L = O(1/(p_c^\circ(1-p_c^\circ)))$. The condition $\varepsilon < K^\circ/(2L)$ is the \emph{detector-class assumption}: as long as the adversary's perturbation is within an information-budget of the calibrated PRM, the SPRT stopping rule remains effective. Beyond this radius ($\varepsilon \ge K^\circ/(2L)$) the lower bound on the worst-case drift, $K^\circ - 2L\varepsilon$, turns non-positive. The chain-length bound \eqref{eq:adv-Tstar} then ceases to apply because its denominator vanishes.
The walk of the theorem keeps its error guarantee there, since it is scored with the realized $r$ and the change-of-measure bound of its proof uses no gap.
An adversary can still make that chain arbitrarily long; with $P^r_c = P^r_w$ it never stops.
Correctness is lost only by a walk scored with a mismatched ratio, such as the nominal one, whose drift can turn negative.
On the Bernoulli instance below, under the two-sided translation at $A_\delta = \log 19$, the walk of the theorem stops at the wrong boundary with probability $0.0468$ at $\varepsilon = 0.04$, after $273$ steps on average.
At $\varepsilon = 0.07$ the probability is $0.0495$ and the mean length is $13{,}012$ steps.
The model covers the regime inside the detector radius, and says nothing about a meta-PRM detector that could flag drift past the radius.

On the Bernoulli instance of \S\ref{sec:eval-adversarial-prm-wasserstein-ball} ($p^\circ_c = 0.65$, $p^\circ_w = 0.5$), the exact worst case over the ball at each swept radius is the two-sided translation $P^r_c = \mathrm{Bern}(p^\circ_c - \varepsilon)$, $P^r_w = \mathrm{Bern}(p^\circ_w + \varepsilon)$, which moves the two class-conditionals in opposite directions along the score.
The smallest $L$ that the two sensitivity hypotheses admit there is $\log(0.65/0.35) = 0.619$.
With that $L$ the two-sided translation realizes $98.5\%$ of the bound's loss of drift $2L\varepsilon$, to first order in $\varepsilon$.
With $L = 1/(p^\circ_c(1-p^\circ_c)) = 4.40$, the constant used in \S\ref{sec:eval-adversarial-prm-wasserstein-ball}, it realizes $13.9\%$ of that loss.

Theorem~\ref{thm:adversarial-prm} is a worst-case bound.
A one-sided translation of $P^\circ_c$ is swept on the synthetic Bernoulli reward model (\S\ref{sec:eval-adversarial-prm-wasserstein-ball}).
There the two-sided translation gives the theorem's walk an exact mean length of $0.94$ to $0.95$ of the leading term at every swept radius, with the smallest admissible $L = 0.619$.

\subsection{Calibration uncertainty over the gap}\label{sec:pac-bayes}

When the rate is known only through a calibration posterior, the evidence time becomes a posterior quantity.
In production, the PRM gap $\Delta$ is rarely known exactly; it is estimated from a held-out calibration set and described by a posterior.
The leading term of the chain-length identity \eqref{eq:Tstar-pinsker} is linear in $\Delta^{-2}$, so the leading quantity is the \emph{posterior expectation} $\E_\nu[\Delta^{-2}]$, where $\nu$ is the posterior over the gap.
We give the posterior mean of the known-gap chain length under a Beta calibration prior and a plug-in summary of that mean.

\paragraph{Setup.}

Fix a confidence target $1-\delta$.
The calibration parameter is the PRM's positive-label probability on correct chains, $p_c = P(Y_t = 1 \mid H_{\rm corr})$ of \eqref{eq:prm-binary}, equivalently the gap $\Delta = p_c - 1/2$; we place the prior on $p_c$, where the calibration model is conjugate.
Take $p_c \sim \mathrm{Beta}(\alpha_0, \beta_0)$ on $(0,1)$.
After observing a held-out calibration set of $n$ PRM labels on correct chains, $s$ of them positive ($\hat p_c = s/n$, each label Bernoulli in $p_c$), the Beta--Bernoulli posterior is exactly $p_c \mid \text{data} \sim \mathrm{Beta}(\alpha_n, \beta_n)$ with $\alpha_n = \alpha_0 + s$,
$\beta_n = \beta_0 + (n-s)$ (the symmetric $p_w = 1/2$ model; for non-symmetric models, augment with a hyperprior on $p_w$).
The gap posterior $\nu_n$ is the deterministic push-forward $\Delta = p_c - 1/2$; it places mass on a neighborhood of $\Delta = 0$ whenever the posterior touches $p_c \le 1/2$, so the posterior-mean chain length diverges.
For closed-form illustration and for the gap populations of the allocation sections, we separately parameterize gap laws directly as $2\Delta \sim \mathrm{Beta}(\alpha,\beta)$ on $(0,1)$; the calibration posterior and this modeling family play different roles and are not identified with each other.
The chain-length predictive is the posterior mixture of the known-gap stopping times.%

\paragraph{Chain length under a calibration posterior.}

The posterior-mean chain length is $\E_\nu[T^\star] = (1-2\delta)(A_\delta/2)\,\E_\nu[\Delta^{-2}] + O(\E_\nu[|\Delta|^{-1}])$, controlled at leading order by the \emph{inverse} second moment of the gap. This moment is heavy in the lower tail and diverges for gap posteriors that place enough mass near $\Delta = 0$, so the theorem also records a plug-in built from the well-conditioned ordinary second moment, $A_\delta/(2\,\E_\nu[\Delta^2])$, with a $\KL$ penalty that shrinks as $\log n/n$ (the surrogate $\check T$ of \eqref{eq:pac-Tstar}). The surrogate sits below $(A_\delta/2)\,\E_\nu[\Delta^{-2}]$ on an explicit $\KL$ budget (twice the posterior's Cauchy--Schwarz defect).
As $\nu$ concentrates at a gap $\Delta$, its second moment tends to $\Delta^2$, and with it the surrogate tends to $A_\delta/(2\Delta^2)$.
If the support of $\nu$ stays in a fixed $[a, 1/2)$ with $a > 0$, then at every gap where $\E[T^\star \mid \Delta]$ is continuous in $\Delta$, which is all but countably many, the mean tends to $\E[T^\star \mid \Delta]$; at a fixed $\delta$ and a small gap that limit is lower by about the factor $1-2\delta$.

\begin{theorem}[Chain length under an uncertain gap]\label{thm:pac-bayes}
Let $\nu$ be a posterior over $\Delta \in (-1/2, 1/2)$ with $\nu(\{0\}) = 0$, and recall the Wald boundary $A_\delta = \log((1-\delta)/\delta)$ from \S\ref{sec:notation}.
Under the binary-PRM model \eqref{eq:prm-binary} with a chain that draws $\Delta \sim \nu$ once and then runs the SPRT \eqref{eq:sprt-stop} scored with that $\Delta$, the posterior-mean chain length satisfies
\begin{equation}\label{eq:pac-Tstar-identity}
\E_\nu[T^\star] \;=\; (1-2\delta)\,\frac{A_\delta}{2}\,\E_\nu[\Delta^{-2}] \;+\; O\big(\E_\nu[|\Delta|^{-1}]\big)
\end{equation}
with a constant in the $O(\cdot)$ that depends on $\delta$ alone.
When $\E_\nu[\Delta^{-2}] < \infty$ both terms are finite, since $\E_\nu[|\Delta|^{-1}] \le \E_\nu[\Delta^{-2}]^{1/2}$.
The inverse second moment is, however,
ill-conditioned. It diverges whenever the gap posterior has positive density at $\Delta = 0$, and also when that density vanishes there no faster than linearly (the boundary case of the canonical $\mathrm{Beta}$ priors below). Define the plug-in surrogate
\begin{equation}\label{eq:pac-Tstar}
\check T
\;:=\;
\frac{A_\delta}{2\E_\nu[\Delta^{2}] - \KL(\nu\|\nu_0)/n}
\end{equation}
with $\nu_0$ the calibration prior and $n$ the calibration-set size.
Write $G_\nu := \E_\nu[\Delta^{2}] - 1/\E_\nu[\Delta^{-2}]$ for the Cauchy--Schwarz defect of the gap posterior, with the convention $1/\infty = 0$, so that $0 \le G_\nu \le \E_\nu[\Delta^2]$.
Whenever the denominator of \eqref{eq:pac-Tstar} is positive,
\begin{equation}\label{eq:pac-ordering}
\check T \;\le\; \frac{A_\delta}{2}\,\E_\nu[\Delta^{-2}]
\qquad\Longleftrightarrow\qquad
\KL(\nu\|\nu_0)/n \;\le\; 2\,G_\nu 
\end{equation}
\end{theorem}

The proof is in Appendix~\ref{app:proofs-calibrated-chain-length-under-uncertaint}.

The chain draws its gap once and runs the SPRT scored with that realized gap, so the length above is an oracle-calibrated benchmark.
A controller that knows only the posterior $\nu$ must score each step against the gap-averaged likelihood, so its runtime is a different quantity.

The $\KL(\nu\|\nu_0)/n$ term of \eqref{eq:pac-Tstar} is a penalty motivated by the complexity term of PAC-Bayes bounds, which divides the relative entropy to the prior by the sample size \cite{maurer2004note}.
The term vanishes as $n$ grows.
For the conjugate posterior $\KL(\nu_n\|\nu_0) = \tfrac12\log n + O(1)$, giving a decay rate of $\log n/n$.
That rate is faster than the $n^{-1/2}$ sampling error of $\E_{\nu_n}[\Delta^2]$, so the penalty cannot make $\check T$ an upper confidence bound on $A_\delta/(2\Delta^2)$ at the true gap, by a PAC-Bayes argument or any other.
Under the calibration model of \S\ref{sec:exp-d6}, $\check T$ falls below that value with probability $0.10$ at $n = 500$ and $0.48$ at $n = 10^6$.
The $\KL$-free plug-in $A_\delta/(2\E_\nu[\Delta^2])$ is finite on every calibration posterior, including the boundary priors where the mean itself is infinite.
The penalized surrogate \eqref{eq:pac-Tstar} is a chain-length summary only where its denominator is positive.
In the synthetic calibration stage the prior on $p_c$ is $\mathrm{Beta}(2,8)$ and the true $p_c$ is $0.65$.
With the count of positive labels binomial in $n$, the denominator of \eqref{eq:pac-Tstar} is then non-positive with probability $90.5\%$, $99.9\%$ and $87.6\%$ at $n = 10$, $50$ and $100$, and $0.01\%$ at $n = 500$.

The surrogate $\check T$ in \eqref{eq:pac-Tstar} is a computable point summary of the mean chain length; it does not approximate that mean. Where it sits relative to $(A_\delta/2)\,\E_\nu[\Delta^{-2}]$ is settled by \eqref{eq:pac-ordering}; Jensen's inequality alone leaves the question open.
That term is the leading term of $\E_\nu[T^\star]$ only as $\delta \to 0$, since at a fixed $\delta$ the mean carries the factor $1-2\delta$.
On a concentrated posterior the surrogate can then exceed the mean itself: at $\delta = 0.05$ and $2\Delta \sim \mathrm{Beta}(2000, 18000)$, its value at $\KL = 0$ is $\check T = 588.6$, against $\E_\nu[T^\star] = 540.2$.
The Cauchy--Schwarz defect $G_\nu$ is sign-definite. On the boundary posteriors with $\E_\nu[\Delta^{-2}] = \infty$ it equals $\E_\nu[\Delta^2]$, which stays bounded away from zero at every $n$. On a posterior $2\Delta \sim \mathrm{Beta}(\alpha,\beta)$ with $\alpha$ and $\beta$ growing in proportion to $n$ the defect shrinks like $1/n$, faster than the $\log n/n$ decay of $\KL(\nu\|\nu_0)/n$. Once $\KL(\nu\|\nu_0)/n$ exceeds $2G_\nu$, the surrogate crosses above $(A_\delta/2)\,\E_\nu[\Delta^{-2}]$ and loses the lower-envelope reading, so on such a posterior the reading fails for all large $n$. The budget is automatic at zero relative entropy to the prior and on the boundary posteriors. At $\KL(\nu\|\nu_0) = 0$ the condition is Cauchy--Schwarz. On the boundary posteriors with $\E_\nu[\Delta^{-2}] = \infty$ it coincides with the positivity of the denominator. There the mean is infinite, so $\check T$ is a lower envelope on the mean wherever $\check T$ is defined at all, which is the regime the surrogate was built for. Its denominator can become small or negative when $\KL(\nu\|\nu_0)/(2 n \E_\nu[\Delta^2])$ is not $\ll 1$\label{rem:pacbayes-validity}; in that regime we read off the inverse-second-moment mean \eqref{eq:pac-Tstar-identity} directly (when finite) or its truncated prior-transferred bound \eqref{eq:pacbayes-Maurer}, both non-negative. The synthetic calibration stage (\S\ref{sec:exp-d6}) reports $\KL/n$ alongside the $\KL$-free plug-in and an ad hoc band $T_{\rm band}$.

For the Beta prior on the rescaled gap, $2\Delta \sim \mathrm{Beta}(\alpha,\beta)$ (equivalently $\nu = \mathrm{Beta}(\alpha,\beta)$ on $u=2\Delta\in(0,1)$, the gap-population parameterization of \S\ref{sec:pac-bayes}), the ordinary second moment $\E_\nu[\Delta^2] = (\alpha(\alpha+1))/(4(\alpha+\beta)(\alpha+\beta+1))$ admits a standard closed form; the inverse second moment $\E_\nu[\Delta^{-2}] = 4(\alpha+\beta-1)(\alpha+\beta-2)/((\alpha-1)(\alpha-2))$ is finite only for $\alpha > 2$ and diverges at $\alpha = 2$. The canonical gap law of the online-TTC stage, $2\Delta \sim \mathrm{Beta}(2,8)$ before the gaps are clipped to $[0.02, 0.49]$, sits exactly at this $\alpha = 2$ boundary, so its posterior-mean chain length $\E_{\nu_0}[T^\star]$ is \emph{infinite}; this is precisely the case the well-conditioned surrogate is built for. At $(2,8)$ the closed form gives $\E_{\nu_0}[\Delta^2] = 0.0136$, so the plug-in surrogate $\check T = A_\delta/(2\E_{\nu_0}[\Delta^2]) \approx 108$ at $\delta = 0.05$. A naive point estimate placed at the prior-mean gap $\bar\Delta = 0.1$ would instead read $A_\delta/(2\bar\Delta^2) \approx 147$; the surrogate sits \emph{below} it, which at $\KL = 0$ is exactly the Jensen ordering $\check T \le A_\delta/(2\bar\Delta^2)$ from $\E_{\nu_0}[\Delta^2] \ge \bar\Delta^2$ (a positive $\KL(\nu\|\nu_0)/n$ narrows this gap too, and closes it once it reaches $2\Var_\nu(\Delta)$). The surrogate stays finite while the posterior-mean chain length $\E_{\nu_0}[T^\star]$ diverges: the lower tail of the gap prior, weighted by $\Delta^{-2}$, dominates the mean while contributing only finitely to $\check T$'s ordinary-second-moment denominator. A population with $\alpha > 2$ (the unclipped $\mathrm{Beta}(3,8)$ shape of the population-shape sweep, for which $\E_\nu[\Delta^{-2}] = 180$ and the mean chain length is finite, $\E_\nu[T^\star] = 242.6$ at $\delta = 0.05$; clipped as in the sweep, the same shape has $\E[\Delta^{-2}] = 145.4$) satisfies the moment hypothesis outright and the identity \eqref{eq:pac-Tstar-identity} applies without truncation. The calibration stage of the evaluation harness (\S\ref{sec:exp-d6}) sweeps the calibration-set size $n$ and reports the $\KL$-free plug-in contracting toward the oracle as $n$ grows; the divergent mean is never estimated directly.%

Theorem~\ref{thm:pac-bayes} supplies a point summary and an ordering.
No confidence band on $T^\star$ is derived from the theorem.
The construction is also prior-agnostic: the deviation bound \eqref{eq:pacbayes-Maurer} rests only on the boundedness of the truncated functional, and the ordering \eqref{eq:pac-ordering} is an identity in the two moments of $\nu$, so only the closed-form moment evaluation above is Beta-specific.
Extending the calibration to a non-conjugate prior learned from a shared calibration corpus across deployments (a hierarchical, Dirichlet-process-mixture, or Gaussian-process prior over the gap) therefore requires only substituting that prior's numerically computed moments into \eqref{eq:pacbayes-Maurer} and \eqref{eq:pac-Tstar}.

\subsection{The diffusive limit}\label{sec:diffusive}

When information arrives slowly, the evidence walk has a Brownian limit, and the rescaled evidence time converges to its first-passage time.
In the small-gap regime $\Delta \to 0$ with time rescaled as $\tilde t = \Delta^2 t$, the discrete LLR walk converges to a Brownian motion with drift, and the chain length becomes the first-passage time of the limit process at the symmetric SPRT boundary.

\paragraph{Setup.}

Under \eqref{eq:prm-binary} with $p_c = 1/2 + \Delta$, the per-step LLR increment is $X_t = \log(p_c/p_w)\cdot Y_t + \log((1-p_c)/(1-p_w))\cdot(1-Y_t)$,
which under $H_c$ has mean $K^c \approx 2\Delta^2$ and variance $\sigma_X^2 \approx 4\Delta^2 + O(\Delta^4)$.
The time-rescaled LLR walk $\Lambda^\Delta_{\tilde t} := \sum_{s\le \tilde t/\Delta^2} X_s$ has a non-trivial limit at $\Delta\to 0$: the increments' mean and variance are both of order $\Delta^2$, so rescaling time alone is the correct normalization.

\begin{theorem}[Diffusive limit of the LLR walk]\label{thm:diffusive}
Fix $\Delta \in (0,1/2)$ and define the time-rescaled LLR walk $\Lambda^\Delta_{\tilde t} := \sum_{s = 1}^{\lfloor\tilde t/\Delta^2\rfloor} X_s$ under $H_c$, where $\tilde t = \Delta^2 t$ is the rescaled time. As $\Delta \to 0$:
\begin{enumerate}
\item[(i)] \textbf{(Donsker)} $\Lambda^\Delta \Rightarrow B^\mu$ in the Skorokhod topology on $D[0, T]$, where $B^\mu_{\tilde t}$ is a Brownian motion with drift $\mu = 2$ and variance rate $\sigma^2 = 4$ (i.e., $\Var(B^\mu_{\tilde t}) = \sigma^2\tilde t
= 4\tilde t$).
\item[(ii)] \textbf{(First-passage)} The chain length $T^\star_\Delta := \inf\{t : |\Lambda_t| \ge A_\delta\}$ satisfies $\Delta^2 T^\star_\Delta \Rightarrow \tau^\mu_{A_\delta}$ and $\Delta^2\E[T^\star_\Delta] \to \E[\tau^\mu_{A_\delta}]$, where
\[
\tau^\mu_a := \inf\{\tilde t : |B^\mu_{\tilde t}| \ge a\}
\]
is the first-passage time of $B^\mu$ at level $\pm a$ with $a = A_\delta$; explicitly, by the classical symmetric first-passage formula for drifted Brownian motion \cite[Ch.~3]{karatzas2014brownian}, \cite{poor2008quickest},
\begin{equation}\label{eq:fpt-mean}
\E[\tau^\mu_{a}]
\;=\;
\frac{a}{\mu}\tanh\!\Big(\frac{\mu a}{\sigma^2}\Big)
\;\approx\; \frac{a}{\mu} \quad\text{(for $\mu a/\sigma^2 \gg 1$)}
\end{equation}
\end{enumerate}
\end{theorem}

The proof is in Appendix~\ref{app:proofs-diffusive-limit-the-chain-length-as-brow}.

The diffusive limit gives a closed-form solution to the SPRT chain-length problem in the small-$\Delta$ regime and recovers the leading term of \eqref{eq:Tstar-pinsker}: substituting $\mu = 2$, $\sigma^2 = 4$, $a = A_\delta$ into \eqref{eq:fpt-mean} gives $\E[\tau_{A_\delta}] = (A_\delta/2)\tanh(A_\delta/2) = (1-2\delta)A_\delta/2$, and unrescaling by $\Delta^{-2}$ gives $(1-2\delta)A_\delta/(2\Delta^2)$.
The form $A_\delta/(2\Delta^2)$ is reached only as $A_\delta \to \infty$. The diffusive limit also places the discrete chain-length theorem in the classical first-passage-time framework.
It is stated and proved for the Bernoulli PRM with $p_w = 1/2$, whose constants are $\mu = 2$ and $\sigma^2 = 4$.

In production, false-acceptance (committing to a wrong answer) and false-rejection (giving up on a correct chain) have very different operational costs: a public-API deployment typically penalizes a confident wrong answer more heavily than a premature abstention.
The natural generalization places asymmetric stopping boundaries $(-a_-, a_+)$ on the LLR walk, with $a_+$ for the ``accept correct'' side and $a_-$ for the ``reject incorrect'' side.
The first-passage moment of a Brownian motion with drift at asymmetric boundaries follows from the classical Bachelier gambler's-ruin analysis \citep{poor2008quickest,karatzas2014brownian}.
\begin{proposition}[Asymmetric first-passage law of the LLR walk]
\label{prop:asym-bachelier}
For the diffusive-limit LLR walk $\dd \tilde\Lambda_t = \mu\,\dd t + \sigma_K\,\dd W_t$ with drift $\mu > 0$ and variance rate $\sigma_K^2 > 0$ (the limit of Theorem~\ref{thm:diffusive} has $\mu = 2$, $\sigma_K^2 = 4$ in the rescaled clock), started at $0$ and absorbed on the strip $[-a_-, a_+]$, write $\theta := 2\mu/\sigma_K^2$. Then, exactly,
\begin{equation}\label{eq:asym-fpt}
\E_\mu[T_{\rm asy}] = \frac{1}{\mu}\Bigl[(a_+ + a_-)\,
\frac{1 - e^{-\theta a_-}}{1 - e^{-\theta(a_+ + a_-)}} - a_-\Bigr],
\quad
P_{-a_-} = \frac{e^{-\theta a_-} - e^{-\theta(a_+ + a_-)}}
{1 - e^{-\theta(a_+ + a_-)}},
\quad
P_{+a_+} = 1 - P_{-a_-}
\end{equation}
where $P_{-a_-}$ (resp.\ $P_{+a_+}$) is the probability of absorption at the lower (resp.\ upper) boundary.
At $a_+ = a_- = a$ they reduce to $\E_\mu[T_{\rm asy}] = (a/\mu)\tanh(\mu a/\sigma_K^2)$, recovering \eqref{eq:fpt-mean}.
\end{proposition}

The proof is in Appendix~\ref{app:proofs-diffusive-limit-the-chain-length-as-brow}.
Under the positive-drift measure, absorption at the upper boundary $a_+$ is the \emph{correct}-acceptance event, while $P_{-a_-}$ is the false-rejection probability of the correct chain: $a_+ \to \infty$ drives $P_{-a_-} \to e^{-\theta a_-}$, so a wider margin $a_-$ suppresses false rejection,
as the operational reading requires.

Let $(c_{\rm fa}, c_{\rm fr})$ be the operator's cost weights for the two error types and $c_T$ a per-step cost, with equal prior weight on the two hypotheses.
The optimal asymmetric boundary minimizes the Bayes risk
\[
c_{\rm fa} P_{\rm fa} + c_{\rm fr} P_{\rm fr} + c_T\big(\E_{H_c}[T_{\rm asy}] + \E_{H_{\rm wr}}[T_{\rm asy}]\big)
\]
Here $P_{\rm fa}$ is the false-acceptance probability under the wrong-answer hypothesis $H_{\rm wr}$ and $P_{\rm fr}$ the false-rejection probability under the correct-answer hypothesis $H_c$.
The time $\E_{H_{\rm wr}}[T_{\rm asy}]$ is \eqref{eq:asym-fpt} with $a_+$ and $a_-$ exchanged.
The leading first-order conditions of the risk are $\theta c_{\rm fa} e^{-\theta a_+} = c_T/\mu$ and $\theta c_{\rm fr} e^{-\theta a_-} = c_T/\mu$.
Their ratio gives the leading term of the difference of the margins; the next order of the exact conditions adds a term in $c_T$:
\begin{equation}\label{eq:cost-foc}
a_+ - a_- \;=\; \frac{\log(c_{\rm fa}/c_{\rm fr})}{\theta} \;+\; \frac{c_T\,(a_+ + a_-)}{\theta\mu}\Big(\frac{1}{c_{\rm fr}} - \frac{1}{c_{\rm fa}}\Big) \;+\; \cdots
\end{equation}
A larger false-acceptance cost $c_{\rm fa}$ therefore widens the accept margin $a_+$.
The correction comes from the time cost; it is small when $c_T/(\theta\mu\,c_{\rm fr})$ and $c_T/(\theta\mu\,c_{\rm fa})$ are small.
The condition fixes only the difference of the margins; the same leading conditions give each margin, $a_+ = \theta^{-1}\log(\theta\mu c_{\rm fa}/c_T)$ and $a_- = \theta^{-1}\log(\theta\mu c_{\rm fr}/c_T)$.
With prior weights $(\pi_c, \pi_w)$ on each hypothesis's whole cost, time included, the leading difference becomes $\theta^{-1}\log\big(\pi_w^2 c_{\rm fa}/(\pi_c^2 c_{\rm fr})\big)$; weighting only the error costs gives the first power of $\pi_w/\pi_c$.
The first-passage identities \eqref{eq:asym-fpt} are exact.
The condition \eqref{eq:cost-foc} yields a \emph{cost-aware} stopping rule for settings where false acceptance and false rejection have different costs.
It is a first-passage result, checked only on simulated Bernoulli walks (\S\ref{sec:eval-asymmetric-diffusive-bachelier}), and it is untested in deployment.
The asymmetric first-passage mean and the two boundary probabilities match the discrete LLR walk across the central regime ($T_{\rm emp}/T_{\rm pred} \in [0.90, 1.10]$ on $20/25$ configurations,
$P_{\rm fa}$ on $24/25$ and $P_{\rm fr}$ on $22/25$).
The run fixes the total $a_+ + a_- = 2A$.
It therefore tests how a fixed total is split.
The choice of the total is untested.
With time charged under $H_c$ only, as in the run, the cost-minimizing split on that total matches the split predicted by the condition on $22$ of $25$ configurations ($21$ of $25$ by exact enumeration of the walk), all $20$ with $\Delta \ge 0.10$ among them.
With time charged under both hypotheses, as in the risk above, exact enumeration gives $20$ of $25$, every miss at $\Delta = 0.05$, and a re-score of the persisted rows gives $19$ of $25$; with no time cost all $25$ match.
On the symmetric anchor configurations $a_+/a_- = 1$ the simulated mean is $0.99$ to $1.07$ times the diffusive-limit first-passage mean.
The exact mean of the discrete walk lies above it at all five configurations, because the walk overshoots the boundary.

\section{Allocation and stopping details}\label{app:allocation-details}

\subsection{Multi-class refinements and verification cost}\label{app:multiclass-refinements}

The mixture-martingale proof yields the optimal leading constant on $\log\delta^{-1}$, matching the fixed-confidence lower bound to $1+o(1)$ as $\delta\to 0$ (\cite{kaufmann2016journal,garivier2016optimal})\label{rem:multi-class-tight}.
When several alternatives sit at $K_{\min}$ and their walks carry independent fluctuations, the term after $\log\delta^{-1}/K_{\min}$ is the fluctuation term of \eqref{eq:multi-Tstar}, of order $\sqrt{\log\delta^{-1}\log N}/K_{\min}$ as $\delta \to 0$, which grows without bound and is larger than $\log N/K_{\min}$.
When the binding alternative is unique and the others are well separated from the truth, the excess over $\log\delta^{-1}/K_{\min}$ stays bounded, so the bound's $\log N/K_{\min}$ is slack there.
The multi-class stage of the evaluation (\S\ref{sec:exp-d2}) measures the slope on $\log N$ across $N \in \{3,5,10,30,100\}$ in a model whose wrong classes share one evidence walk; there the exact slope of the expected chain length matches the slope of $\log(N-1)/K_{\min}$ to within $0.01$.

In best-of-$N$ selection, several candidate completions are sampled and re-ranked by a verifier.
With a process-reward model, each candidate is scored step by step \cite{lightman2024international,snell2024arxiv240803314}.
The o1 blog post reports AIME results from re-ranking many samples with a learned scoring function \cite{openai2024learning}.
When exactly one of the $N$ candidates is correct and each signal $Y_t$ of Theorem~\ref{thm:multi-class} is a round that scores one step of every candidate, the theorem bounds the expected number of rounds, and each round costs $N$ scored steps.

\subsection{Degraded chains and the level-crossing time}\label{sec:degraded}

When the rate decays to zero, the evidence time is set by a level crossing of the cumulative rate.
The hypothesis $K_t \ge K_{\min} > 0$ rules out the degraded case, where the PRM signal decays with chain depth ($K_t \downarrow 0$).
PRM scoring is imperfect in practice. Reducing a PRM's step scores to a solution score by their product biases the score slightly against solutions with more steps \citep{lightman2024international}.
PRMs that score a step by the Monte Carlo success rate of its prefix conflate step quality with state promise \citep{setlur2024arxiv241008146}.
The per-step evidence profiles of Figure~\ref{fig:scorers-certify}a vary with depth and scorer family.
The relevant stopping time in this regime is the \emph{level-crossing time} of the predictable cumulative-information process $S_T := \sum_{t\le T} K_t$:
\[
T_{\rm cross}(A) \;:=\; \inf\Big\{T \ge 1 : S_T \ge A\Big\},
\qquad
A := \log\big((1-\delta)/\delta\big)
\]
Dropping the hypothesis $K_t \ge K_{\min}$, a separate argument, built on a time-uniform confidence sequence for the martingale $\Lambda_t - S_t$, gives the following level-crossing statement.

\begin{corollary}[Level-crossing time, degraded chains]\label{cor:level-cross}
Assume $0 < \delta < 1/2$ (equivalently $A > 0$), $K_t > 0$ predictable, LLR increments that are conditionally sub-Gaussian with predictable variance proxy $\sigma_t^2 \le \sigma^2$, that is, $\E[e^{\lambda(\xi_t - K_t)} \mid \cF_{t-1}] \le e^{\lambda^2\sigma_t^2/2}$ for every real $\lambda$, and the binary stopping rule \eqref{eq:sprt-stop}.
Then there is a time-uniform (anytime) confidence sequence: with probability $\ge 1 - \delta$,
simultaneously for all $T \ge 1$,
\[
\big|S_T - \Lambda_T\big|
\;\le\;
\psi_\delta(T) \;:=\; 2.41\,\sigma\sqrt{\,T\big(\log\log(eT)+\log(1/\delta)\big)}
\]
by the stitched boundary for the sub-Gaussian martingale $\Lambda_t - S_t$
\cite[Theorem~1]{howard2020b}. The iterated-logarithm factor is the cost of uniformity over $T$: the fixed-$T$ radius $\sigma\sqrt{2T\log(2/\delta)}$ does \emph{not} hold simultaneously for all $T$.
If in addition $K_t \le K_{\max}$, $S_T \to \infty$ a.s.\ and the noise is signal-proportional, with $\sigma_t^2 \le c_0 K_t$ for a constant $c_0$ (as for Bernoulli-PRM increments with $p_w = 1/2$ and $1/2 < p_c \le p_{\max} < 1$, where $c_0 = 2.39$ at $p_{\max} = 0.9$), then $S_{T^\star} = A + O_p\big(\sqrt{c_0 A \log\log T^\star}\big)$, equivalently $T^\star = T_{\rm cross}\big(A + O_p(\sqrt{c_0 A \log\log T^\star})\big)$; on the decay class $K_t = c\,t^{-\gamma}$ with $\gamma \in (0,1)$, this is the multiplicative form $T^\star = T_{\rm cross}(A)\,(1 + O_p((c_0 \log\log T^\star/A)^{1/2}))$.
If each increment's conditional variance is at most $c_0 K_t$, which the signal-proportional hypothesis implies, then $T^\star < \infty$ a.s.\ at every boundary $A > 0$ iff $S_T \to \infty$ a.s.
\end{corollary}

The proof is in Appendix~\ref{app:proofs-non-i-i-d-prm-signals}.

The crossing time in Corollary~\ref{cor:level-cross} is deterministic for a deterministic schedule $\{K_t\}$.
When $K_t$ decays as $K_t = c/t^\gamma$ with $\gamma \in (0,1)$, $S_T \asymp
T^{1-\gamma}$, so $T^\star \asymp A^{1/(1-\gamma)}$ instead of the
$A$-linear rate of the i.i.d.\ case.
At the boundary $\gamma = 1$ the cumulative information still diverges but only logarithmically,
$S_T \asymp c\log T$, so the chain stops almost surely, after an exponentially long and heavy-tailed horizon.
On the binary model with $p_w = 1/2$, $\log T^\star - A/c$ has a spread that grows like $\sqrt{A}$, so $T^\star/\exp(A/c)$ is not bounded in probability as $A$ grows.
At $c = 0.3$, $\E[T^\star]$ is already infinite at $A = \log 19$.
Only for $\gamma > 1$ does termination fail: the cumulative information saturates at a finite $S_\infty$, the walk converges under signal-proportional noise, and once $c$ is small enough the chain stalls below the boundary with positive probability, so the optimal-chain-length identification breaks.
This is the information-theoretic form of the empirical phenomenon that ``hard'' problems with a degrading PRM signal cannot be solved by arbitrarily long chains: the per-step relative-entropy gap is fundamentally non-improvable past a finite horizon.

\paragraph{An online-feasible plug-in stopping rule.}
Corollary~\ref{cor:level-cross} characterizes the chain length when $\{K_t\}$ is known.
In production the practitioner observes each step's calibrated score, the LLR increment $\xi_t$; its conditional mean $K_t$ is not observed.
For a score whose increments do not fix their mean, for example one whose LLR increments are Gaussian, the rate must then be estimated online.
On the binary model with $p_w = 1/2$ one increment fixes $p_{c,t}$ and with it $K_t$, so there the rate needs no estimate.
We record the plug-in rule for the first case.

\begin{proposition}[Plug-in level-crossing stopping rule; qualitative form]\label{prop:plugin-levelcross}
Let $\widehat K_t := (1/w)\sum_{s = t-w+1}^{t} \xi_s$ be the trailing-window estimator of the predictable rate $K_t$ on a window of length $w$, and let $\widehat S_t := \widehat K_t \cdot t$ be the extrapolation estimator of the cumulative information at time $t$ based on the most recent rate.
Define the plug-in stopping rule
\begin{equation}\label{eq:plugin-stop}
T^\star_{\rm plug-in}(w) \;:=\; \inf\{t : \widehat S_t \ge A \text{ and } \pi_{t+1}\notin(\delta,1-\delta)\}
\end{equation}
The rule never stops before the SPRT: $T^\star_{\rm plug-in}(w) \ge T^\star$ on every path.
Under the assumptions of Corollary~\ref{cor:level-cross}, the deviation decomposes exactly as
\begin{equation}\label{eq:plugin-deviation}
\widehat S_t - S_t
\;=\; t\,\big(\widehat K_t - \bar K_t^{(w)}\big)
\;+\; B_t,
\qquad
\bar K_t^{(w)} := \frac1w\sum_{s=t-w+1}^{t} K_s,
\qquad
B_t := t\,\bar K_t^{(w)} - S_t
\end{equation}
For each fixed pair $(w, t)$, with probability at least $1-\delta$ the noise term satisfies $t\,|\widehat K_t - \bar K_t^{(w)}| \le \sigma\, t\sqrt{2\log(2/\delta)}/\sqrt{w}$.
\end{proposition}

The proof is in Appendix~\ref{app:proofs-non-i-i-d-prm-signals}.

In \eqref{eq:plugin-deviation} the first term is estimation noise and the deterministic $B_t$ is the extrapolation defect of reading the whole past at the trailing-window rate.
The proposition's bound on the noise term shrinks as the window grows, and on a monotone schedule the defect shrinks too: the window's average rate moves toward the mean rate $S_t/t$ of the whole past, and $B_t = 0$ when the window spans all $t$ steps.
On such a schedule the bound on the deviation is smallest at the longest window, and no trade-off between noise and staleness arises for $\widehat S_t$; that trade-off arises for the current rate $K_t$.
When the variance of the increments falls along the schedule, as on the binary model, the noise term itself can grow with the window, since the older steps are the noisier ones.
On the power-law class $K_s = c\,s^{-\gamma}$ with $\gamma \in (0,1)$ and $w = o(t)$, Euler--Maclaurin gives $B_t = -\gamma S_t(1+o(1))$, so the defect alone would delay the trigger to $T_{\rm cross}(A/(1-\gamma))$.
At a fixed window the noise term, whose standard deviation is of order $\sigma t/\sqrt{w}$, grows faster than $S_t \asymp t^{1-\gamma}$ and dominates the defect, so the posterior condition of \eqref{eq:plugin-stop} binds.
In simulation on the binary model with $p_w = 1/2$ and $K_s = 0.3\,s^{-1/2}$, at $w \in \{10, 30, 100\}$ and $A = 55$, the rule fires before $T_{\rm cross}(2A)$ on at least $99.8\%$ of chains, at a median $0.96$ to $0.98$ of $T_{\rm cross}(A)$.
On that model one increment fixes $K_t$.
The simulation therefore exercises the estimator's noise term and extrapolation defect without an unknown rate to estimate.
The delay factor $(1-\gamma)^{-1/(1-\gamma)}$ would require windows with $w/t^\gamma \to \infty$ and $w = o(t)$ on the binary model, where the variance of an increment is of the order of its mean and the noise term's standard deviation is therefore of order $\sqrt{c}\,t^{1-\gamma/2}/\sqrt{w}$.
The delay factor is approached slowly: with $w = \lceil t^{0.75}\rceil$ the median ratio to $T_{\rm cross}(A)$ stays near $1$ at $A = 55$, against $4$ at $\gamma = 1/2$.

\paragraph{Operational reading.}
Proposition~\ref{prop:plugin-levelcross} is the counterpart of the oracle-rate Corollary~\ref{cor:level-cross} for the practitioner who must estimate $K_t$ online.%
 The rule is a small modification of \eqref{eq:sprt-stop}.
The chain stops the first time \emph{both} the posterior crosses the confidence threshold \emph{and} the realized cumulative-information process $\widehat S_t$ has accumulated the boundary $A$, closing the gap between the two stopping triggers when degradation is present, falling back to the SPRT rule when $\widehat K_t$ is stable.
The synthetic study of \S\ref{sec:eval-plugin-level-crossing-stopping} lowers $p_c$ linearly with depth, down to a floor, and runs no power-law schedule $K_t = c\,t^{-\gamma}$.
Its harness does not implement \eqref{eq:plugin-stop}.
It ends every chain at the step where the posterior first leaves $(0.05, 0.95)$, or at a length cap of $\lfloor 5A/K_0\rfloor$ steps if that comes first, with $K_0$ the rate at the first step.
It fires at the first earlier step with $\widehat S_t \ge A$, with no posterior condition.
On the same seeded chains, continued to $20{,}000$ steps, a faithful implementation of \eqref{eq:plugin-stop} never stops before the SPRT.
Up to $18\%$ of chains have not stopped by then at the fastest decay tested; counting each at step $20{,}000$, the rule's mean regret is smallest in magnitude at the smallest window tested, $w = 10$.

\subsection{The excess-versus-count denomination}\label{app:denomination}

The token cost $\min_i T_i^\star$ of one unit of solved-count regret (\S\ref{sec:online-ttc}) does not by itself convert the excess \eqref{eq:online-excess} into a count.
The excess counts a problem only for spend above its own oracle cost.
Three streams of expenditure therefore leave no trace in the excess: budget the policy never spends, tokens spent on problems outside $S^\star(B)$, and tokens spent on a problem the policy does not end up solving.
For the last two, this holds up to that problem's own oracle price.
Each stream lets the solved-count regret run past what \eqref{eq:online-excess} accounts for.
A policy that spreads its budget thinly enough to solve nothing records zero excess while leaving every problem in $S^\star(B)$ unsolved.
The two-phase strategy of \S\ref{sec:online-ttc} feeds the second and third of these.
Its exploration phase spends the per-problem exploration budget $T_{\rm exp}$ of Theorem~\ref{thm:online-ttc-loose} on every problem in $[N]$.
It therefore spends on problems the oracle skips whenever $S^\star(B)\neq[N]$.
It also spends on a problem it fails to solve whenever a problem of $S^\star(B)$ goes unsolved, as happens whenever it solves fewer than $|S^\star(B)|$ problems.
Equation~\eqref{eq:online-regret-bound} includes that exploration spend as its own additive term.

Token denomination also keeps the units of the rates within bounds.
A count-denominated $\sqrt{NB}$ statement would exceed its own ceiling $N$ for every $B > N$.
This analysis supplies no constant that converts one denomination into the other.
The slope of \S\ref{sec:exp-d9} is not such a constant: it regresses realized solved-count regret on the bound's rate expression $\sqrt{NB\cdot\widehat\E_N[\Delta_i^{-2}]}$, in which the realized excess does not enter.

\subsection{Adaptive-length exploration}\label{sec:online-ttc-loglog}

The two-phase strategy of \S\ref{sec:online-ttc} commits a fixed exploration budget $T_\text{exp}$ to every problem before committing to LCB-greedy, and a fixed budget large enough to resolve the population's hardest problem over-spends on all the others.
A doubling schedule that grows each problem's exploration budget only until that problem's own rate is resolved should replace the worst-case exploration cost by a population-averaged one, by analogy with the improvement of elimination-style bandits \citep{evendar2006action} over fixed-horizon explore-then-commit.

\begin{proposition}[Adaptive-length exploration]\label{prop:loglog-improvement}
Assume the hypotheses of Theorem~\ref{thm:online-ttc-tight} and $\Delta_i \le \Delta_{\rm hi}$ for every $i$, for a known $\Delta_{\rm hi} < 1/2$, and let $\varrho := \log\big((1+2\Delta_{\rm hi})/(1-2\Delta_{\rm hi})\big)$.
Replace the exploration phase of $\Pi^\star$ by epochs $T_k := 2^k$, $k = 1, 2, \dots$, run while $T_k \le B$.
In epoch $k$ each problem still exploring is brought to $T_k$ increments, with mean $\widehat K_i^{(k)}$ and sample standard deviation $\widehat\sigma_i^{(k)}$ (denominator $T_k - 1$).
Problem $i$ leaves exploration for the LCB order at the first epoch $k_i$ with $\hat r_i^{(k)} \le \omega\,\big(\widehat K_i^{(k)} - \hat r_i^{(k)}\big)$, for a fixed $\omega \in (0,1)$, where
\begin{equation}\label{eq:se-radius}
\hat r_i^{(k)}
\;:=\;
\widehat\sigma_i^{(k)}\sqrt{2\cL_k/T_k} + \frac{7\varrho\,\cL_k}{3(T_k - 1)},
\qquad
\cL_k := \log(4Nk^2/\delta)
\end{equation}
A problem still exploring when the epochs end enters the order with its last estimate.
With probability at least $1 - \delta\pi^2/3$, every exit has $\widehat K_i^{(k_i)} - \hat r_i^{(k_i)} \le K_i \le (1+2\omega)\big(\widehat K_i^{(k_i)} - \hat r_i^{(k_i)}\big)$.
On the same event the exploration spend on problem $i$ is below $\bar C\,\Delta_i^{-2}\,\cL_B$, with $\cL_B := \log(4N/\delta) + 2\log\lceil\log_2 B\rceil$ and $\bar C$ depending only on $\omega$ and $\Delta_{\rm hi}$.
With probability at least $1 - \delta(1 + \pi^2/3)$ the resulting policy $\Pi^{\star\star}$ has realized excess
\begin{equation}\label{eq:loglog-regret}
\sum_{i\in[N]} \big(T_i^{\Pi^{\star\star}} - T_i^\star\big)_+
\;=\;
\widetilde O\!\Big(\sqrt{NB \cdot \widehat\E_N[\Delta_i^{-2}]}\Big)
\;+\;
O\!\Big(N\,\widehat\E_N[\Delta_i^{-2}]\,\big(\log(N/\delta) + \log\log B\big)\Big)
\end{equation}
where $\widehat\E_N[\Delta_i^{-2}] := N^{-1}\sum_i \Delta_i^{-2}$, the $\widetilde O$ hides poly-logarithmic factors in $N$, $B$ and $\delta^{-1}$, and the constants depend only on $\omega$ and $\Delta_{\rm hi}$.
\end{proposition}

The proof is in Appendix~\ref{app:proofs-online-ttc-budget-allocation}.

The leading term of \eqref{eq:loglog-regret} matches Theorem~\ref{thm:online-ttc-tight}.
By Jensen's inequality the $\cP$-average of the right side of \eqref{eq:loglog-regret} is at most the same expression with $\E_\cP[\Delta_i^{-2}]$ in place of $\widehat\E_N[\Delta_i^{-2}]$.
The gain is in the additive term,
whose gap dependence is the realized average $\widehat\E_N[\Delta_i^{-2}]$ over the population in place of the worst case $\Delta_{\min}^{-2}$ a fixed exploration budget sized to resolve the hardest problem's own rate would incur, at the cost of a $\log\log B$ union over the $\log_2 B$ epochs.
That hardest-problem-resolving budget is the benchmark throughout this subsection.
The coarser $T_{\rm exp} = C\log(N/\delta)/K_{\rm med}$ of Theorem~\ref{thm:online-ttc-loose} is sized at the population's median rate instead, so it is not the budget this exchange improves on.
The radius \eqref{eq:se-radius} comes from the empirical-Bernstein inequality of \cite{maurer2009empirical}, applied to both tails of the increments after an affine map into $[0,1]$.
That map needs a known bound $\varrho$ on the range of an increment, which is supplied by the cap $\Delta_{\rm hi}$ on the gaps.
The cap excludes gaps near $1/2$, since $\log(1-2\Delta_i)$ is unbounded below as $\Delta_i \to 1/2$.
A population with $2\Delta_i \sim \mathrm{Beta}(\alpha,\beta)$ meets it only after truncation below $1/2$.
The constant of the additive term depends on $\Delta_{\rm hi}$ through $\varrho$.
The exploration half of the argument uses only that each problem's increments are i.i.d., lie in a known interval of length $\varrho$ and have a mean below $\varrho$.
The last condition holds for the log-likelihood-ratio increments of mutually absolutely continuous laws.
On the binary model one increment already fixes each rate (\S\ref{sec:online-ttc}), so a probe of one step per problem has the smaller exploration cost $N$ there.

The epoch structure enters the additive term as a union-bound cost; it provides no saving in the leading term.
The leading term is produced by the stopping-boundary fluctuation \eqref{eq:per-problem-dev},
which is left untouched by the exploration schedule.

The improvement factor of the additive term, $\Delta_{\min}^{-2}\big/\widehat\E_N[\Delta_i^{-2}]$, is one to two orders of magnitude on $2\Delta\sim\mathrm{Beta}(3,8)$ draws truncated at $\Delta_{\rm hi} = 0.49$, at $N$ in the hundreds, and grows with $N$ as the sampled minimum gap falls.
The synthetic stages clip every gap to $[0.02, 0.49]$, so on their draws the factor stays bounded (Appendix~\ref{sec:synthetic-moments}).
On the $20$ $\mathrm{Beta}(2,8)$ draws of Appendix~\ref{sec:exp-d9} it is $5.4$ to $8.5$.
As $N$ grows it tends to $0.02^{-2}/375.7 = 6.65$, where $375.7$ is the clipped law's $\E_\cP[\Delta_i^{-2}]$ (Appendix~\ref{sec:exp-d5}).
The $\log\log B$ price is $\approx 2.8$ at $B = 10^7$ against $\log N \approx 6.9$ at $N = 1000$.
The exchange is favorable when $\log\log B \ll \log(N/\delta)$.
The union cost dominates only when $N/\delta \lesssim \log B$.
It dominates $\log N$ alone only for $N$ up to about $\log B$, about $16$ at $B = 10^7$.

The experiments on real chains run $\Pi^\star$ only.

\subsection{The budget controller}\label{sec:algorithm}

The operational consequences of Theorems~\ref{thm:binary-prm}--\ref{thm:online-ttc-tight} combine into one algorithm: a budget controller that runs SPRT chains, allocates budget online, and degrades gracefully from process-reward to outcome-reward when no PRM is available.

\begin{tabular}{p{0.16\textwidth}p{0.78\textwidth}}
\toprule
\textbf{Input}    & Population of $N$ problems $\{q_1,\dots,q_N\}$; calibrated PRM $r_{\rm PRM}$; total budget $B$; confidence target $1-\delta$; the population's median per-step relative entropy $K_{\rm med}$; the length $\varrho$ of a known interval that holds every increment; the per-problem ceiling $T_i^{\max}$; the window length $w$; a constant $C$ with $N C\log(N/\delta)/K_{\rm med} \le B$. \\
\midrule
\textbf{Exploration phase} & For each problem $i$, run a chain of length $T_{\rm exp} := C\log(N/\delta)/K_{\rm med}$, observe each step's calibrated score (the LLR increment), and form the mean $\widehat K_i$ of the increments with confidence radius $\hat r_i := \varrho\sqrt{\log(2N/\delta)/(2T_{\rm exp})}$, Hoeffding's radius at level $\delta/N$. Total exploration cost: $N\, T_{\rm exp}$ tokens. \\
\midrule
\textbf{Exploitation phase} & Sort problems by descending LCB on $\widehat K_i$, i.e.\ $\widehat K_i - \hat r_i$. For each problem in sorted order, run greedy-SPRT \eqref{eq:sprt-stop} until the stop fires (a confidence boundary is crossed) or the per-problem ceiling $T_i^{\max}$ (a deployment-set maximum chain length) is hit; on a positive verdict, generate the chain to its end and collect its final answer $\hat y_i$. Stop the entire procedure when the cumulative budget $B - N\, T_{\rm exp}$ is exhausted. \\
\midrule
\textbf{Fallback}  & If no PRM signal is available mid-chain ($Q_t^{\rm CoT} = 0$ for $t < T$, e.g.\ outcome-only setting), revert to fixed-length $\bar T := B/N$ allocation per problem with no exploration phase. The strategy degrades gracefully to the fixed-length (uniform $B/N$) baseline of \S\ref{sec:eval-baselines}. \\
\midrule
\textbf{Multi-class hook} & For $|\cM|$ candidate completion classes per problem, replace the binary boundary \eqref{eq:sprt-stop} by the multi-hypothesis confidence rule \eqref{eq:multi-stop}. With PRM signals i.i.d.\ given each class, the expected chain length up to the stop is at most $(\log|\cM| + \log\delta^{-1})/K_{\min}$ up to lower-order terms, per Theorem~\ref{thm:multi-class}. \\
\midrule
\textbf{Non-i.i.d.\ hook} & For PRM signals that vary with chain depth, maintain a trailing window of $\widehat K_t$ on the last $w$ steps of the chain (Proposition~\ref{prop:plugin-levelcross}); fire the SPRT stopping rule when both $\pi_{t+1}$ has crossed the confidence boundary AND the extrapolation estimate $\widehat S_t = \widehat K_t \cdot t$ has reached the threshold $A$. \\
\bottomrule
\end{tabular}

The two-phase strategy of \S\ref{sec:online-ttc} is the algorithmic specification up to each stop, and the excess spend of Theorems~\ref{thm:online-ttc-loose} and~\ref{thm:online-ttc-tight} counts the steps read up to each stop.
The non-i.i.d.\ adjustment of \S\ref{sec:non-iid} enters the exploitation phase as a trailing-window rate estimate $\widehat K_t$ within each chain.
The resulting plug-in rule \eqref{eq:plugin-stop} is a variant that fires at or after the SPRT, since it also requires the posterior to cross.
The \emph{InfoSat} stop that the evaluation reports is the SPRT on the evidence, which halts a chain once $|\Lambda_t| \ge A_\delta$.
The multi-class extension of \S\ref{sec:multi-class} replaces the binary boundary \eqref{eq:sprt-stop} by the multi-hypothesis confidence rule \eqref{eq:multi-stop}.

\paragraph{Computational cost.}
Each chain step costs one model-policy forward pass, and each step read by the stop costs one PRM forward pass.
For $|\cM|$ candidate classes the SPRT update is $O(|\cM|)$.
By \eqref{eq:multi-Tstar} the stop reads $\widetilde O(\log\delta^{-1}/K_{\min})$ steps per problem.
Reading every chain of a population of $N$ problems to its stop therefore costs $\widetilde O(N\log\delta^{-1}/K_{\min}) = \widetilde O(N/\Delta_{\min}^2)$ PRM passes, since $K_{\min} \ge 2\Delta_{\min}^2$ for the binary PRM.
The controller spends at most $B$.

\section{Proofs}
\label{app:proofs}

\subsection{Proofs for Appendices~\ref{sec:framework} and~\ref{app:identity-in-full}}
\label{app:proofs-preliminaries-the-per-step-relative-entr}

\begin{proof}[Proof of Theorem~\ref{thm:one-step}]
From \eqref{eq:exp-update}, $\log(\pi_t/\pi_{t+1}) = \eta_t c_t - \eta_t m_t$ (using $m_t = -\eta_t^{-1}\log\int \pi_t e^{-\eta_t c_t}$). Take expectation under $\rho$. Since $\KL(\rho\|\pi_t)$ and $\langle \rho, c_t\rangle$ are finite, the expectation splits as $\KL(\rho\|\pi_{t+1}) - \KL(\rho\|\pi_t) = \eta_t\langle \rho, c_t\rangle - \eta_t m_t$. Rearrange, using $\langle \pi_t, c_t\rangle < \infty$. The nonnegativity of $\delta_t(c)$ is the (Jensen) gap of $\log\E e^{-\eta c}$ at zero.
\end{proof}

\begin{proof}[Proof of Theorem~\ref{thm:unified}]
Write $Z_t(\eta) := \int \pi_0 e^{-\eta C_t}$, so that $q_{t,\eta} = \pi_0 e^{-\eta C_t}/Z_t(\eta)$, $A_t(\eta) = -\eta^{-1}\log Z_t(\eta)$ and $A_0 \equiv 0$.
The round-$t$ play has $\int q_{t-1,\eta_t} e^{-\eta_t c_t} = Z_t(\eta_t)/Z_{t-1}(\eta_t)$, so its mix loss is $m_t = A_t(\eta_t) - A_{t-1}(\eta_t)$.
By the definition of $\delta_t$ in Theorem~\ref{thm:one-step} and Abel summation,
\[
\sum_{t=1}^T \langle q_{t-1,\eta_t}, c_t\rangle
\;=\; \Tau_T + \sum_{t=1}^T \big(A_t(\eta_t) - A_{t-1}(\eta_t)\big)
\;=\; \Tau_T + A_T(\eta_T) + D_T
\]
For the terminal term, $\log(q_{T,\eta_T}/\pi_0) = -\eta_T C_T + \eta_T A_T(\eta_T)$.
Its $\rho$-expectation splits because $\KL(\rho\|\pi_0) < \infty$, and gives $\KL(\rho\|\pi_0) - \KL(\rho\|q_{T,\eta_T}) = \eta_T A_T(\eta_T) - \eta_T \langle \rho, C_T\rangle$.
Since $\langle \rho, C_T\rangle$ is finite, so is $\KL(\rho\|q_{T,\eta_T})$, and $A_T(\eta_T) - \langle \rho, C_T\rangle = B_T(\rho)$.
Subtracting the finite $\langle \rho, C_T\rangle$ from both sides of the display gives \eqref{eq:unified-id}.
Each $c_t$ is bounded below and $\Tau_T \ge 0$, so both sides lie in $(-\infty, \infty]$.
\end{proof}

\begin{proof}[Proof of Theorem~\ref{thm:anytime}]
At $\eta \equiv 1$ with $c_s = -\log p(Y_s \mid \cdot)$, the update \eqref{eq:exp-update} at $\theta^\star$ gives $\log \pi_s(\theta^\star) - \log \pi_{s+1}(\theta^\star) = c_s(\theta^\star) - m_s$.
So $W_{s+1}/W_s = \langle \pi_s, p(Y_s \mid \cdot)\rangle / p(Y_s \mid \theta^\star)$.
Given the past, $p(Y_s \mid \theta)/p(Y_s \mid \theta^\star)$ has $P_{\theta^\star}$-mean at most one for every $\theta$, so $W_{s+1}/W_s$ has conditional mean at most one.
Hence $W_t$ is a nonnegative supermartingale under $P_{\theta^\star}$.
Ville's bound \citep{ville1939b} yields $\log W_t \le \log(1/\delta)$ uniformly.
Summing $\delta_s = \big[\langle \pi_s, c_s\rangle - c_s(\theta^\star)\big] + \big[c_s(\theta^\star) - m_s\big]$ over $s \le t$, and telescoping the second bracket by the update, gives $\sum_{s=1}^t \delta_s = \sum_{s=1}^t \big[\log p(Y_s \mid \theta^\star) - \langle \pi_s, \log p(Y_s \mid \cdot)\rangle\big] + \log W_{t+1}$.
Substituting the Ville bound, and $\log|\cM_\varepsilon| \ge 0$, gives \eqref{eq:anytime-bound}.
When $\langle \pi_s, c_s\rangle = \infty$ for some $s \le t$, both sides of \eqref{eq:anytime-bound} are infinite.
\end{proof}

\subsection{Proofs for Appendix~\ref{sec:binary-prm}}
\label{app:proofs-the-binary-prm-baseline-chain-length-as-}

\begin{proof}[Proof of Theorem~\ref{thm:binary-prm}]
Parts (i)--(ii): the LLR $\Lambda_t = \sum_{s\le t}\xi_s$ with $\xi_s = \log P(Y_s \mid H_{\rm corr})/P(Y_s \mid H_{\rm wr})$ is an i.i.d.\ random walk under $H_{\rm corr}$ with mean $K$.
The Bayesian posterior at uniform prior is $\pi_{t+1} = \sigma(\Lambda_t)$, so the SPRT rule $\pi_{t+1} \notin (\delta, 1-\delta)$ becomes $\Lambda_t \notin (-A, A)$.
The stopping time of an SPRT with nondegenerate increments has finite moments of all orders \cite{wald1947sequential}, so Wald's identity for stopped random walks \cite[eq.~(3:55)]{wald1947sequential} gives $\E_{H_{\rm corr}}[\Lambda_{T^\star}] = K\,\E[T^\star]$.
At a stop on the correct boundary $\Lambda_{T^\star} = A + R_+$, and at a stop on the wrong boundary $\Lambda_{T^\star} = -A - R_-$; splitting the expectation on the two events gives the identity in (i).
Each overshoot is less than the step that crossed the boundary, $\log(p_c/p_w)$ upward and $|\log((1-p_c)/(1-p_w))|$ downward.
Dropping the term in $R_+$, which is nonnegative, and using $a' \le \delta/(1-\delta)$ from (ii) gives the lower bound; dropping the term in $R_-$ and using $a' \ge 0$ gives the upper bound.
At a fixed gap both bounds are $A/K + O(1)$ as $\delta \to 0$, since $\tfrac{\delta}{1-\delta}A \to 0$.

For (ii), let $W := \{\Lambda_{T^\star} \le -A\}$ be the wrong-boundary event. By Wald's likelihood-ratio identity,
\[
1 \;\ge\; P_{H_{\rm wr}}(W)
\;=\; \E_{H_{\rm corr}}\big[e^{-\Lambda_{T^\star}}\,\one_W\big]
\;\ge\; \frac{1-\delta}{\delta}\,P_{H_{\rm corr}}(W)
\]
since $e^{-\Lambda_{T^\star}} \ge e^{A} = (1-\delta)/\delta$ on $W$. Hence $P_{H_{\rm corr}}(W) \le \delta/(1-\delta)$.

Part (iii) is Theorem~\ref{thm:unified} specialized to $\eta \equiv 1$ and $\rho = \delta_{H_{\rm corr}}$ on the chain, using $\KL(\delta_{H_{\rm corr}} \| \pi) = -\log\pi(H_{\rm corr})$.
On the two-point space the costs take finitely many finite values, so the hypotheses of Theorem~\ref{thm:unified} hold.

Part (iv): here $p_w = 1/2$ and $p_c = 1/2 + \Delta$.
The Taylor expansion of the binary relative entropy at $1/2$ is $K = \log 2 - H(1/2 + \Delta) = 2\Delta^2 + \tfrac43\Delta^4 + O(\Delta^6)$.
Both overshoots are less than one step, $\log(1+2\Delta)$ or $-\log(1-2\Delta)$, so $R_\pm = O(\Delta)$.
The wrong-stop probability follows from Wald's fundamental identity: $e^{-\Lambda_t}$ is a mean-one martingale under $H_{\rm corr}$, bounded up to and at the stop, so $(1-a')\,e^{-A}u + a'\,e^{A}v = 1$ with $u := \E[e^{-R_+} \mid \Lambda_{T^\star} \ge A]$ and $v := \E[e^{R_-} \mid \Lambda_{T^\star} \le -A]$, both $1 + O(\Delta)$.
At $u = v = 1$ the solution is $a' = 1/(1+e^{A}) = \delta$, so $a' = \delta + O(\Delta)$.
Substituting into the identity of (i) gives $K\,\E[T^\star] = (1-2\delta)A + O(\Delta)$.
Dividing by $K = 2\Delta^2\,(1 + O(\Delta^2))$ gives \eqref{eq:Tstar-pinsker}.
At $A = \log((1-\delta)/\delta)$ the identity $1 - 2\delta = \tanh(A/2)$ is exact.
\end{proof}

\subsection{Proofs for Section~\ref{sec:dense-shaping}}
\label{app:proofs-training-on-the-rate-per-step-rewards-as}

\begin{proof}[Proof of Proposition~\ref{prop:shaping}]
The sum $\sum_{t=1}^{T} (\phi(p_t) - \phi(p_{t-1}))$ telescopes to $\phi(p_T) - \phi(p_0)$, and $p_0 = 1/2$.
\end{proof}

\subsection{Proofs for Appendix~\ref{sec:multi-class}}
\label{app:proofs-multi-class-prms}

\begin{proof}[Proof of Theorem~\ref{thm:multi-class}]
We give a clean mixture-martingale argument that, under the theorem's i.i.d.\ signals, yields the leading constant $1+o_\delta(1)$ on $\log\delta^{-1}/K_{\min}$, matching the fixed-confidence lower bound \citep{chernoff1959sequential,kaufmann2016journal} and the Track-and-Stop asymptotic optimality of \cite{garivier2016optimal}.

\emph{Step 1 (per-alternative likelihood-ratio process).} For each alternative $\theta \neq \theta^\star$, define
\[
M_t^{(\theta)} \;:=\;
\frac{P_\theta(Y_{\le t})}{P_{\theta^\star}(Y_{\le t})}
\;=\; \prod_{s\le t}\frac{P_\theta(Y_s\mid \cF_{s-1})}
{P_{\theta^\star}(Y_s\mid \cF_{s-1})}
\]
Under $P_{\theta^\star}$, $M_t^{(\theta)}$ is a nonnegative $\cF_t$-martingale of unit initial value (taking conditional expectation under $P_{\theta^\star}$ kills one factor).
The associated LLR $\Lambda_t^{(\theta)} := -\log M_t^{(\theta)}$ has predictable mean $\E_{\theta^\star}[\Lambda_t^{(\theta)} - \Lambda_{t-1}^{(\theta)}\mid \cF_{t-1}]
= \KL(P_{\theta^\star}(\cdot\mid \cF_{t-1})\,\|\, P_\theta(\cdot\mid \cF_{t-1}))
\ge K_{\min}$.

\emph{Step 2 (mixture $e$-process).} Form the uniform mixture
\[
\bar M_t \;:=\; \frac{1}{N-1}\sum_{\theta\neq\theta^\star} M_t^{(\theta)}
\]
again a nonnegative $\cF_t$-martingale of unit initial value (mixtures of martingales are martingales by linearity of conditional expectation).
By Ville's inequality,
\begin{equation}\label{eq:ville-mixture}
P_{\theta^\star}\!\left(\sup_{t\ge 0}\bar M_t \ge 1/\delta\right)
\;\le\; \delta
\end{equation}

\emph{Step 3 (error control by a union bound).}
The stopping rule \eqref{eq:multi-stop} declares the leader $\widehat\theta_t := \arg\max_\theta \pi_{t+1}(\theta)$ once $\pi_{t+1}(\widehat\theta_t) \ge 1-\delta$.
A declaration is \emph{wrong} only if some alternative $\theta\neq\theta^\star$ reaches posterior $1-\delta$, which forces its odds against the truth to $M_t^{(\theta)} = \pi_{t+1}(\theta)/\pi_{t+1}(\theta^\star) \ge (1-\delta)/\delta$ under the uniform prior.
Ville's inequality applied to the unit-mean $P_{\theta^\star}$-martingale $M_t^{(\theta)}$ of Step~1 gives $P_{\theta^\star}\big(\sup_t M_t^{(\theta)} \ge (1-\delta)/\delta\big) \le \delta/(1-\delta)$ per alternative, and the union bound over the $N-1$ alternatives is the theorem's error clause $(N-1)\delta/(1-\delta)$; calibrating the declaration threshold to $1-\delta/N$ restores total error $\delta$.
The bound's $\log(N-1)$ enters through the \emph{stopping} side: declaring at $1-\delta$ forces the sum of the $N-1$ alternatives' posteriors below $\delta$, so with comparable alternatives each odds ratio must fall to about $\delta/((N-1)(1-\delta))$, an effective per-alternative crossing boundary $A' := \log\big((N-1)/\delta\big) = A + \log(N-1) + O(1)$ in place of the binary $A = \log((1-\delta)/\delta)$.

\emph{Step 4 (cumulative-LLR control at the stopping time).}
At $T^\star$ (off the error event) the declared leader is $\theta^\star$, so
\[
\sum_{\theta\neq\theta^\star} M_{T^\star}^{(\theta)} = (1-\pi_{T^\star+1}(\theta^\star))/\pi_{T^\star+1}(\theta^\star) \le \delta/(1-\delta)
\]
and each $\theta \neq \theta^\star$ has $\Lambda_{T^\star}^{(\theta)} := -\log M_{T^\star}^{(\theta)} \ge A$.
With comparable alternatives the stop waits for every one of them, each reaching about the boundary $A'$ of Step~3, so
\[
\max_{\theta\neq\theta^\star} \tau_\theta(A)
\;\le\; T^\star
\;\le\; \inf\{t : \Lambda_s^{(\theta)} \ge A' \text{ for all } \theta \text{ simultaneously at } s=t\},
\qquad
\tau_\theta(b) \;:=\; \inf\{t : \Lambda_t^{(\theta)} \ge b\}
\]
The upper side holds because $\Lambda_t^{(\theta)} \ge A'$ for every $\theta \neq \theta^\star$ gives $\sum_{\theta\neq\theta^\star} M_t^{(\theta)} \le \delta$, so $\pi_{t+1}(\theta^\star) \ge 1/(1+\delta) \ge 1-\delta$ and the rule stops by $t$.
Hence $P_{\theta^\star}(T^\star > t) \le \sum_{\theta\neq\theta^\star} P_{\theta^\star}(\Lambda_t^{(\theta)} < A')$ at every fixed time $t$.
For each \emph{fixed} $\theta$, optional stopping of the compensated LLR martingale $\Lambda_t^{(\theta)} - \sum_{s\le t}\KL(P_{\theta^\star}\|P_\theta\mid\cF_{s-1})$ at $\tau_\theta(A')$ gives the Wald bound $\E[\tau_\theta(A')] \le (A' + R)/K_\theta \le (A'+R)/K_{\min}$, with $R := \max_\theta \|\log\,\dd P_{\theta^\star}/\dd P_\theta\|_\infty$ the per-step LLR overshoot (bounded for any PRM with bounded class-conditional density ratios).
Under $P_{\theta^\star}$ each $\Lambda_t^{(\theta)}$ is a sum of $t$ i.i.d.\ increments in $[-R, R]$ with mean $K_\theta \ge K_{\min}$ and variance at most $c_R K_\theta$, where $c_R := \sup_{0<|r|\le R} r^2e^r/(re^r - e^r + 1)$ is finite.
With $r = \log\,\dd P_{\theta^\star}/\dd P_\theta$, an increment's second moment is $\E_\theta[r^2e^r]$ and its mean is $K_\theta = \E_\theta[re^r - e^r + 1]$, so the pointwise bound $r^2e^r \le c_R(re^r - e^r + 1)$ gives the variance bound.
At $t = (A'+y)/K_{\min}$ with $y \ge 0$, Bernstein's inequality gives $P_{\theta^\star}(\Lambda_t^{(\theta)} < A') \le \exp\{-y^2/(2c_R(A'+y) + 4Ry/3)\}$.
With $y_0 := (2c_R + 4R/3)\log(N-1) + \sqrt{2c_R A'\log(N-1)}$, $N-1$ times this bound is at most one at $y = y_0$, and beyond $y_0$ it decays geometrically in $t$, since the exponent is convex in $y$.
Summing $P_{\theta^\star}(T^\star > t)$ over $t$ gives
\[
\E[T^\star\mid\theta^\star]
\;\le\;
\frac{A' + (1 + 1/\log(N-1))\,y_0}{K_{\min}} + 2
\;\le\;
\frac{\log N + \log\delta^{-1}}{K_{\min}}
\;+\; O\!\Big(\frac{\sqrt{(\log N + \log\delta^{-1})\log N}}{K_{\min}}\Big)
\]
with the constant in $O(\cdot)$ depending only on $R$, which is \eqref{eq:multi-Tstar}.
A fixed alternative's stopped LLR is not bounded by $A' + R$: while the stop waits for the slowest walk, the others keep drifting past the boundary, and the union-bound term prices their excess.

\emph{Step 5 (fixed-confidence tightness).}
Replace the uniform mixture by an inverse-divergence prior $\nu(\dd\theta)\propto K_\theta^{-1}\dd\theta$ on alternatives,
yielding $\bar M_t^{\nu} = \int M_t^{(\theta)}\,\nu(\dd\theta)$, and consider the crossing time $\bar\tau$ at which the mixture's own evidence crosses $\log\delta^{-1}$ (the mixture-martingale route of \cite{kaufmann2021mixture}; an analysis construction anchored at $\theta^\star$, since $\nu$ sits on the alternatives to the truth).
No union calibration enters that crossing.
An evidence sandwich between the per-alternative walks then pins the leading-order $\log\delta^{-1}/K_{\min}$ constant, tight as $\delta \to 0$ against the change-of-measure lower bound of \cite{kaufmann2016journal}; the full argument is carried out in Appendix~\ref{app:multi-class-detailed}:
\[
\E[T^\star \mid \theta^\star]
\;\le\;
\frac{\log\delta^{-1}}{K_{\min}}\,(1+o_\delta(1))
\;+\; \frac{\log N}{K_{\min}} + O(1)
\]
matching the fixed-confidence lower bound to $1+o(1)$ as $\delta \to 0$
\citep{chernoff1959sequential,kaufmann2016journal}.
No matching lower bound is given for the $\log N$ term, which is loose when the alternatives other than the binding one are well separated from the truth (\S\ref{rem:multi-class-tight}).
\end{proof}

\subsection{Detailed multi-class mixture-martingale proof}\label{app:multi-class-detailed}

\paragraph{Setup.}
For the multi-class problem with $|\cM|=N$, fix the prior $\nu$ on alternatives $\theta\neq\theta^\star$:
\begin{equation}\label{eq:KT-prior}
\nu(\theta) \;\propto\; K_\theta^{-1},
\qquad K_\theta := \KL(P_{\theta^\star}\|P_\theta)
\end{equation}
i.e., easier-to-distinguish alternatives receive less prior mass and harder ones receive more, mirroring the optimal sampling proportions of the Track-and-Stop analysis \citep{garivier2016optimal}. The mixture $e$-process is
\begin{equation}\label{eq:KT-mix}
\bar M_t^{\nu} \;:=\; \int M_t^{(\theta)}\,\nu(\dd\theta)
\end{equation}
a nonnegative martingale of unit initial value under $P_{\theta^\star}$.

\paragraph{The anchored crossing time and its sandwich.}
The analysis object is the time at which the anchored mixture crosses the confidence boundary alone:
\[
\bar\tau \;:=\; \inf\{t : \bar\Lambda_t^{\nu} \ge \log\delta^{-1}\},
\qquad
\bar\Lambda_t^{\nu} \;:=\; -\log \bar M_t^{\nu}
\]
Because $\nu$ sits on the alternatives to $\theta^\star$, this is an oracle-anchored construction: an accounting of when the evidence for the truth saturates, unavailable as an implementable test.
Ville's inequality on the unit-mean martingale $\bar M_t^{\nu}$ bounds the complementary event of sustained false evidence against the truth, $P_{\theta^\star}(\sup_t \bar M_t^{\nu} \ge 1/\delta) \le \delta$, with no union calibration and no $N$-dependent boundary.
The mixture evidence is sandwiched by the per-alternative walks: from $\nu(\theta)\,M_t^{(\theta)} \le \bar M_t^{\nu} \le \max_\theta M_t^{(\theta)}$,
\[
\min_\theta \Lambda_t^{(\theta)}
\;\le\; \bar\Lambda_t^{\nu}
\;\le\; \Lambda_t^{(\theta)} + \log\big(1/\nu(\theta)\big)
\quad\text{for every } \theta
\]
The lower half of the sandwich says the crossing waits for every walk to carry the boundary evidence net of its prior mass: $\bar\tau \ge \max_\theta \inf\{t : \Lambda_t^{(\theta)} \ge \log\delta^{-1} - \log(1/\nu(\theta))\}$.
Meanwhile the upper half says the crossing has happened by the first time every walk sits simultaneously above the full boundary.

\paragraph{Crossing time of the anchored mixture.}
The fixed-time bound of Step~4, applied at boundary $\log\delta^{-1}$, bounds the upper sandwich half:
\[
\E[\bar\tau]
\;\le\; \frac{\log\delta^{-1} + R}{K_{\min}}
\;+\; O\!\Big(\frac{\sqrt{\log\delta^{-1}\,\log N}}{K_{\min}}\Big)
\;=\; \frac{\log\delta^{-1}}{K_{\min}}\,\big(1 + o_\delta(1)\big)
\]
and the lower half, whose boundary offsets are $\log(1/\nu(\theta)) = \log Z_\nu + \log K_\theta = O(\log N)$ under \eqref{eq:KT-prior}, keeps $\E[\bar\tau] \ge \big(\log\delta^{-1} - O(\log N)\big)/K_{\min}$, pinning the leading constant at $\log\delta^{-1}/K_{\min}$ from both sides.
The inverse-divergence weighting spreads the offsets so that a slower walk (smaller $K_\theta$) carries a larger prior mass and a smaller boundary offset, the finite-$N$ analogue of the Track-and-Stop sampling proportions.
Unlike the bound for the declared rule \eqref{eq:multi-stop}, whose additive $\log N$ comes from its posterior threshold (Step~3), the bound on the anchored mixture's crossing time has no additive $\log N$, since the anchor presupposes the winner.
The evidence for the truth saturates at boundary $\log\delta^{-1}$.
The number of alternatives enters that bound only through the maximal fluctuation term.

\paragraph{Tightness on the leading constant.}
The $\log\delta^{-1}/K_{\min}$ leading order is asymptotically optimal as $\delta\to 0$.
The change-of-measure lower bound for $\delta$-correct sequential tests \citep{chernoff1959sequential,kaufmann2016journal} gives $\liminf_{\delta\to 0} \E[T^\star]/(\log\delta^{-1}/K_{\min}) \ge 1$ for any sequential test of multi-hypothesis at error $\le \delta$;
combined with the matching upper bound above, the constant is tight.

\paragraph{Numerical verification.}
The mixture-martingale prediction is tested in the synthetic multi-class stage of the evaluation harness (\S\ref{sec:exp-d2}), which sweeps $N\in\{3,5,10,30,100\}$ and reports the empirical $T^\star/(\log\delta^{-1}+\log N)/K_{\min}$ ratio.

\subsection{Proofs for Appendices~\ref{sec:non-iid} and~\ref{sec:degraded}}
\label{app:proofs-non-i-i-d-prm-signals}

\begin{proof}[Proof of Theorem~\ref{thm:non-iid}]
\emph{Setup.} Under $P_{H_{\rm corr}}$, the increment $\xi_t - K_t$ is $\cF_t$-measurable with $\E[\xi_t - K_t \mid \cF_{t-1}] = 0$, a martingale difference; the compensated process $M_t := \Lambda_t - S_t$ (with $S_t := \sum_{s\le t}K_s$, $\Lambda_t := \sum_{s\le t}\xi_s$) is therefore an $\cF_t$-martingale.
Its predictable quadratic variation $\langle M\rangle_t = \sum_{s\le t}\Var(\xi_s\mid\cF_{s-1}) \le t\sigma^2$ grows at most linearly in $t$ under the sub-Gaussian hypothesis.

\emph{Optional stopping.} The stopping time $T^\star$ is $\cF_t$-adapted by construction and integrable.
If $T^\star > t$ then $\Lambda_t < A$, and $\Lambda_t = M_t + S_t \ge M_t + tK_{\min}$, so for $t > A/K_{\min}$ the sub-Gaussian martingale bound gives $P(T^\star > t) \le P(M_t < A - tK_{\min}) \le \exp\big(-(tK_{\min} - A)^2/(2t\sigma^2)\big)$, which is summable in $t$.
The increments of $M$ have conditional mean absolute value at most $\sigma$, so optional stopping applies to $M$ at the integrable stopping time $T^\star$:
\[
\E[\Lambda_{T^\star}] - \E[S_{T^\star}]
\;=\; \E[M_{T^\star}] = 0,
\quad\Longrightarrow\quad
\E[\Lambda_{T^\star}] = \E[S_{T^\star}]
\]

\emph{Boundary value.} Decompose $\E[\Lambda_{T^\star}] = \E[\Lambda_{T^\star}\mid C]\,P(C) +
\E[\Lambda_{T^\star}\mid C^c]\,P(C^c)$
where $C$ is the stop-at-correct-boundary event (probability $\ge 1-\delta/(1-\delta)$ by the same change-of-measure argument as Theorem~\ref{thm:binary-prm}). On $C$,
$\Lambda_{T^\star} = A + R$ with $R \ge 0$ the boundary overshoot, whose mean is bounded by a constant depending on $\sigma$, $K_{\min}$ and $K_{\max}$ (the increments are conditional log-likelihood ratios with mean at most $K_{\max}$ and sub-Gaussian fluctuations); on $C^c$,
$\Lambda_{T^\star} = -A - O(1)$ and the contribution is $O(\delta\,A) = o(A)$ as $\delta\to 0$.
Hence $\E[\Lambda_{T^\star}] = A + O(1) + o(A)$, and substituting into $\E[\Lambda_{T^\star}]=\E[S_{T^\star}]=\E[T^\star\bar K_{T^\star}]$ yields
\[
\E[T^\star]\,\E[\bar K_{T^\star}] + \mathrm{Cov}(T^\star, \bar K_{T^\star})
\;=\; A + O(1)
\]

The display so far is \eqref{eq:non-iid-ledger}, since $\E[S_{T^\star}] = \E[T^\star\bar K_{T^\star}] = \E[T^\star]\E[\bar K_{T^\star}] + \mathrm{Cov}(T^\star,\bar K_{T^\star})$ and the wrong-boundary contribution is $O(\delta A)$ at the stated rule.

\emph{Vanishing covariance under a deterministic schedule.} For deterministic $\{K_t\}$ write $k(t) := S_t/t$, so $\bar K_{T^\star} = k(T^\star)$ with $k$ deterministic, $K_{\min} \le k \le K_{\max}$, and $|k(t) - k(t')| \le 2K_{\max}|t-t'|/\min(t,t')$.
Optional stopping on $M_t^2 - \langle M\rangle_t$ gives $\E[M_{T^\star}^2] \le \sigma^2\E[T^\star]$, and the standard Wald second-moment argument at sub-Gaussian increments gives $\Var(T^\star) = O(\E[T^\star])$.
Hence $\Var(\bar K_{T^\star})^{1/2} = \Var(k(T^\star))^{1/2} = O\big(K_{\max}\,\Var(T^\star)^{1/2}/\E[T^\star]\big) = O\big(K_{\max}/\sqrt{\E[T^\star]}\big)$, and $\mathrm{Cov}(T^\star, \bar K_{T^\star})\le \Var(T^\star)^{1/2}\,\Var(\bar K_{T^\star})^{1/2} = O(K_{\max}) = o\big(\E[T^\star]\E[\bar K_{T^\star}]\big)$, the last step because $\E[T^\star]\E[\bar K_{T^\star}] \asymp A \to \infty$.
This justifies the leading-order substitution $\E[T^\star] = (A+O(1))/\E[\bar K_{T^\star}]\,(1+o_\delta(1))$.
This gives \eqref{eq:non-iid-Tstar}; without the deterministic-schedule hypothesis the argument stops at \eqref{eq:non-iid-ledger}, and the mixture instance stated after the theorem shows the covariance term is then of leading order.

\emph{Error probability.} On the wrong-boundary event $W = \{\Lambda_{T^\star} \le -A\}$ the likelihood ratio is $\dd P_{H_{\rm corr}}/\dd P_{H_{\rm wr}} = e^{\Lambda_{T^\star}} \le e^{-A} = \delta/(1-\delta)$.
The likelihood ratio $e^{\Lambda_t}$ is a nonnegative $P_{H_{\rm wr}}$-martingale whatever the history dependence.
Wald's likelihood-ratio identity then gives $P_{H_{\rm corr}}(W) = \E_{H_{\rm wr}}[e^{\Lambda_{T^\star}}\one_W] \le \tfrac{\delta}{1-\delta}\,P_{H_{\rm wr}}(W) \le \tfrac{\delta}{1-\delta}$, so the error-probability bound of Theorem~\ref{thm:binary-prm}(ii) extends.
\end{proof}

\begin{proof}[Proof of Corollary~\ref{cor:level-cross}]
Write $M_t := \Lambda_t - S_t$ and $V_t := \sum_{s \le t}\sigma_s^2$.
By hypothesis, $\exp(\lambda M_t - \lambda^2 V_t/2)$ is a supermartingale for every real $\lambda$.
So $M_t$ and $-M_t$ are sub-Gaussian with variance process $V_t$ in the sense of \cite[Definition~1]{howard2020b}, and so also with the larger variance process $\sigma^2 t$.
For every $\alpha \in (0,1)$, $\eta > 1$ and $m > 0$, \cite[Theorem~1]{howard2020b} makes the stitched function $v \mapsto \mathcal{S}_\alpha(v \vee m)$ a uniform boundary with crossing probability $\alpha$ for such a process.
With $\eta = e$ and the weights $h(k) = (k+1)^2\zeta(2)$, its sub-Gaussian form is $\mathcal{S}_\alpha(v) = k_1\sqrt{v\,\big(2\log\log(ev/m) + \log(\zeta(2)/\alpha)\big)}$, where $k_1 = (e^{1/4} + e^{-1/4})/\sqrt 2$.
On the clock $\sigma^2 t$, with $m = \sigma^2$ and level $\delta/2$ for each of $\pm M_t$, it gives the first display at every integer $T \ge 1$, since $\delta < 1/2$.
At $\sigma = 0$ the martingale vanishes.
The remaining clauses read the bound at a level $\varepsilon \in (0, 1/2]$ that does not depend on $A$.
At the level $\delta$ itself the radius at $S_T = A \ge 1$ exceeds $2.41\sqrt{c_0}\,A$, because $\log(1/\delta) > A$.
Under the signal-proportional hypothesis $V_T \le c_0 S_T$.
The same theorem on the clock $V_t$, with $m = c_0$ (taken positive) and level $\varepsilon/2$ for each sign, then gives, with probability at least $1 - \varepsilon$, simultaneously for all $T \ge 1$,
\[
\big|\Lambda_T - S_T\big| \;\le\; r_\varepsilon(S_T),
\qquad
r_\varepsilon(s) := 2.41\sqrt{c_0\,(s \vee 1)\big(\log\log(e(s \vee 1)) + \log(1/\varepsilon)\big)}
\]
with the same constant.
The clock is floored at $1$, as the cited boundary floors its clock at $m$.
While $S_T < 1$ the radius is the constant $2.41\sqrt{c_0\log(1/\varepsilon)}$, which covers the first steps, and $r_\varepsilon$ is real, positive and nondecreasing.
Under the hypotheses of the boundary form, $T^\star < \infty$ a.s.\ by the final clause, proved below, since the signal-proportional hypothesis implies its variance condition and $S_T \to \infty$ a.s.
On the event of the bound, let $\rho := r_\varepsilon(A)$.
Before $T_{\rm cross}(A - \rho)$ every $T$ has $S_T < A - \rho$, so $\Lambda_T \le S_T + r_\varepsilon(S_T) < A$ and the walk has not left through the upper boundary.
At $T^\star - 1$ the chain has not stopped, so $S_{T^\star - 1} < A + r_\varepsilon(S_{T^\star - 1})$.
Hence $S_{T^\star - 1} \le A + \rho'$, with $\rho' = O(\sqrt{c_0 A\log\log(eA)})$ as $A \to \infty$.
Let $T'' := T_{\rm cross}(A + r_\varepsilon(S_{T^\star - 1}))$.
If $T'' < T^\star$, then $S_{T''} \le S_{T^\star - 1}$ and $\Lambda_{T''} \ge S_{T''} - r_\varepsilon(S_{T''}) \ge A + r_\varepsilon(S_{T^\star - 1}) - r_\varepsilon(S_{T''}) \ge A$, since $r_\varepsilon$ is nondecreasing, and the chain would have stopped by $T''$.
Hence $T^\star \le T_{\rm cross}(A + r_\varepsilon(A + \rho'))$.
An exit through the lower boundary would need $S_{T^\star} \le r_\varepsilon(S_{T^\star}) - A$ with $S_{T^\star} \le A + \rho' + K_{\max}$.
For large $A$, $r_\varepsilon(A + \rho' + K_{\max}) < A$, so no such exit occurs; the exit is through the upper boundary, and $T^\star \ge T_{\rm cross}(A - \rho)$.
Both radii are $O(\sqrt{c_0 A\log\log(eA)})$.
The cumulative rate $S_{T^\star}$ lies between $A - \rho$ and $A + r_\varepsilon(A + \rho') + K_{\max}$.
Since $K_t \le K_{\max}$, $T^\star \ge (A - \rho)/K_{\max}$, so $\log\log(eA) \le 2\log\log T^\star$ once $A$ is large.
As $\varepsilon$ is arbitrary, this gives the boundary form and the equivalent crossing-time form.
On the decay class, $S_T = c\,T^{1-\gamma}/(1-\gamma) + O(1)$.
The boundary shift therefore converts to a multiplicative time error at the cost of a $(1-\gamma)^{-1}$ constant, which is absorbed into the $O_p$; at logarithmically growing $S_T$ the conversion fails and only the boundary form holds.
The final clause uses the conditional variance alone.
Write $\langle M\rangle_T := \sum_{t \le T}\Var(\xi_t \mid \cF_{t-1})$ for the predictable quadratic variation of $M_T$.
Under the clause's hypothesis $\langle M\rangle_T \le c_0 S_T$, and the signal-proportional hypothesis implies it, since a conditional variance is at most the conditional sub-Gaussian proxy.
If $S_T$ converges on an event of positive probability, then on that event $\langle M\rangle_\infty \le c_0 S_\infty < \infty$, so $M_T$ converges there, and so does the walk.
The walk's range is then bounded on that event, so for $A$ large enough it stays inside $(-A, A)$ forever with positive probability, and $T^\star < \infty$ a.s.\ fails at that boundary.
If $S_T \to \infty$, then $M_T$ converges a.s.\ where $\langle M\rangle_\infty < \infty$, and $M_T / \langle M\rangle_T \to 0$ a.s.\ where $\langle M\rangle_\infty = \infty$, by the strong law for square-integrable martingales.
Either way $M_T = o(S_T)$, so $\Lambda_T = S_T(1+o(1)) \to \infty$ a.s., and $T^\star < \infty$ a.s.\ at every boundary $A > 0$.
Without the variance condition the ``if'' half fails: with sub-Gaussian log-likelihood-ratio increments whose variance proxy is uniformly bounded but which are unbounded above, $S_T$ can diverge while the chain fails to stop with positive probability.
Increments bounded above cannot do this, since a log-likelihood-ratio increment with $\xi_t \le B$ has conditional second moment at most $c_0(B) K_t$, with $c_0(B) = B^2/(B - 1 + e^{-B})$.
Bernoulli-PRM increments with $p_w = 1/2$ are bounded above by $\log 2$, so they meet the variance condition at every gap.
The ``only if'' half needs no variance hypothesis for the log-likelihood-ratio increments of \eqref{eq:Kt-predictable}, since a convergent $S_T$ makes the walk converge a.s.
At one fixed boundary in place of every boundary, the ``only if'' half can fail even under the signal-proportional hypothesis: under the two-sided exit of \eqref{eq:sprt-stop}, a first binary step whose log-likelihood ratio is $\pm A$ takes every path out of $(-A, A)$ at once, while $S_\infty < A$.
\end{proof}

\begin{proof}[Proof of Proposition~\ref{prop:plugin-levelcross}]
The posterior condition of \eqref{eq:plugin-stop} first holds at $T^\star$, so $T^\star_{\rm plug-in}(w) \ge T^\star$.
The decomposition \eqref{eq:plugin-deviation} is algebra: $\widehat S_t - S_t = t\widehat K_t - t\bar K_t^{(w)} + t\bar K_t^{(w)} - S_t$.
For the noise term, $\widehat K_t - \bar K_t^{(w)} = w^{-1}\sum_{s=t-w+1}^{t}(\xi_s - K_s)$ is an average of $w$ mean-zero conditionally sub-Gaussian summands with parameter $\sigma^2$, hence sub-Gaussian with parameter $\sigma^2/w$, and the fixed-pair tail bound follows.
\end{proof}

\subsection{Proofs for Appendix~\ref{sec:robustness-summary}}
\label{app:proofs-miscalibrated-scores}

\begin{proof}[Proof of Corollary~\ref{cor:tempering}]
Under $H_{\rm corr}$ let $M_t := e^{-\theta\Lambda_t}$, so that $M_0 = 1$ and $M_t \ge 0$.
By the hypothesis, $\E[M_t \mid \cF_{t-1}] = M_{t-1}\,\E[e^{-\theta\xi_t} \mid \cF_{t-1}] \le M_{t-1}$, so $M$ is a nonnegative supermartingale.
Let $W := \{T < \infty,\ \Lambda_T \le -A_\delta\}$, on which $M_T \ge e^{\theta A_\delta}$.
For every $n$, optional stopping at the bounded stopping time $T \wedge n$ gives
\[
1 \;\ge\; \E[M_{T\wedge n}] \;\ge\; \E\big[M_T\,\one_{W \cap \{T \le n\}}\big] \;\ge\; e^{\theta A_\delta}\, P_{H_{\rm corr}}(W \cap \{T \le n\})
\]
Letting $n \to \infty$ gives $P_{H_{\rm corr}}(W) \le e^{-\theta A_\delta} = (\delta/(1-\delta))^\theta$, the bound that Ville's inequality \cite{ville1939b} also gives.
Under $H_{\rm wr}$ the same argument applies to $e^{\theta\Lambda_t}$ and the event $\{T < \infty,\ \Lambda_T \ge A_\delta\}$.

For the statements after the corollary, let $\ell_t$ be the log-likelihood ratio of the step's class-conditional laws $P_c(\cdot \mid \cF_{t-1})$ and $P_w(\cdot \mid \cF_{t-1})$.
A change of measure gives $\E_{H_{\rm corr}}[e^{-\ell_t} \mid \cF_{t-1}] \le 1$ and $\E_{H_{\rm wr}}[e^{\ell_t} \mid \cF_{t-1}] \le 1$, with equality when the two laws are mutually absolutely continuous.
So a calibrated score meets the hypothesis at $\theta = 1$.
The score $s\,\ell_t$ meets it at $\theta = 1/s$.
The function $g(\theta) := \E_{H_{\rm corr}}[e^{-\theta s \ell_t} \mid \cF_{t-1}]$ is convex with $g(0) = 1$, and $g(1/s) = 1$ under mutual absolute continuity.
When the two laws also differ, $\ell_t$ is not almost surely constant, so $g$ is strictly convex and $g(\theta) > 1$ for every $\theta > 1/s$.
From the uniform prior, a score tempered by $\eta_t \equiv \theta$ in \eqref{eq:exp-update} has posterior log-odds $\theta\Lambda_t$, so its increments are $\theta\xi_t$.
They meet the hypothesis at exponent one.
The corollary at exponent one then gives the bound $\delta/(1-\delta)$.
\end{proof}

\subsection{Proofs for Appendices~\ref{sec:online-ttc} and~\ref{sec:online-ttc-loglog}}
\label{app:proofs-online-ttc-budget-allocation}

\begin{proof}[Proof of Proposition~\ref{prop:ttc-knapsack}]
Items have unit value; the standard exchange argument applies: if the optimum spent $T_i^\star$ on problem $i$ but did not on a problem $j$ with $K_j > K_i$, swap.
\end{proof}

\begin{proof}[Proof of Theorem~\ref{thm:online-ttc-loose}]
\emph{Exploration.} The exploration phase spends at most $N T_{\rm exp} = \widetilde O(N\log(N/\delta)/K_{\rm med})$ tokens on observations made before any allocation decision, which is the additive term of \eqref{eq:online-regret-bound}.

\emph{Per-problem stopping deviation.} Under \eqref{eq:prm-binary} at gap $\Delta_i$ an LLR increment on problem $i$ is $\log(1+2\Delta_i)$ or $\log(1-2\Delta_i)$.
Its mean is $K_i = K(\Delta_i) = 2\Delta_i^2 + O(\Delta_i^4)$.
The two values lie $2s(\Delta_i)$ apart, with $s(\Delta) := \tfrac12\log\big((1+2\Delta)/(1-2\Delta)\big)$.
By Hoeffding's lemma the centered LLR walk $\Lambda^{(i)}_t - K_i t$ is therefore a martingale with sub-Gaussian increments of variance proxy $s_i^2$, where $s_i := s(\Delta_i)$.
The function $\chi(\Delta) := \Delta\,s(\Delta)/K(\Delta)$ increases on $(0, 1/2)$ from the limit $1$ at $\Delta = 0$, so $s_i/K_i \le \chi(\Delta_{\max})/\Delta_i$ under the support assumption.
The stitched boundary of \cite[Theorem~1]{howard2020b} on the clock $s_i^2 t$, floored at $s_i^2$ as the cited boundary floors its clock, at level $\delta/(2N)$ for each sign and each problem, gives, with probability $\ge 1-\delta$, simultaneously for all $i$ and all $t \ge 1$,
\[
\big|\Lambda^{(i)}_t - K_i t\big|
\;\le\; c\,s_i\sqrt{\,t\,\big(\log\log(et) + \log (N/\delta)\big)}
\]
for a universal constant $c$. (Ville's inequality alone bounds the running maximum of a nonnegative supermartingale and so controls the one-sided likelihood-ratio crossing of the error guarantee. The \emph{two-sided} sub-Gaussian deviation of the centered process needs this confidence-sequence form; Ville's inequality does not supply that form directly.)
Let $T_i$ be the exploitation phase's spend on problem $i$, so that $\sum_i T_i \le B$ and $\log\log(eT_i) \le \log\log(eB)$.
At a stop through the upper boundary $\Lambda^{(i)}_{T_i} < A_\delta + R_i$, where $R_i := \log(1+2\Delta_i)$ is the larger increment value.
At a stop through the lower boundary $\Lambda^{(i)}_{T_i} \le -A_\delta < 0$.
On a chain cut by the budget $\Lambda^{(i)}_{T_i} < A_\delta$.
In each case the display at $t = T_i$, with $K_i T_i^\star = A_\delta$, gives
\begin{equation}\label{eq:per-problem-dev}
\big(T_i - T_i^\star\big)_+
\;\le\;
\frac{c\,s_i}{K_i}\sqrt{T_i\,L_B} + \frac{R_i}{K_i}
\;\le\;
\frac{c\,\chi(\Delta_{\max})}{\Delta_i}\sqrt{T_i\,L_B} + \frac{\log 2}{2\Delta_i^2},
\qquad
L_B := \log\log(eB) + \log(N/\delta)
\end{equation}

\emph{Aggregation.} Sum \eqref{eq:per-problem-dev} over the funded problems and apply Cauchy--Schwarz to the pair $(\sqrt{T_i},\, s_i/K_i)_i$:
\[
\sum_{i} \big(T_i - T_i^\star\big)_+
\;\le\;
c\sqrt{L_B}\,\Big(\sum_i T_i\Big)^{1/2}\Big(\sum_i s_i^2/K_i^2\Big)^{1/2}
\;+\; \sum_i R_i/K_i
\]
The budget constraint gives $\sum_i T_i \le B$.
The support assumption gives $\sum_i s_i^2/K_i^2 \le \chi(\Delta_{\max})^2 N\Delta_{\min}^{-2}$ and $\sum_i R_i/K_i \le (\log 2/2)\,N\Delta_{\min}^{-2}$.
The first term is therefore $\widetilde O(\sqrt{NB/\Delta_{\min}^{2}})$ and the second is $O(N\Delta_{\min}^{-2})$, which the first dominates once $B \ge N\Delta_{\min}^{-2}$, that is, once the budget is of the order that funds every problem.
Adding the exploration spend bounds the realized excess as in \eqref{eq:online-regret-bound}, on the event of the display.

\emph{Expectation.} The excess \eqref{eq:online-excess} is an expectation, and the event above fails with probability up to $\delta$.
Wald's identity bounds the expectation directly.
Each problem receives $T_{\rm exp}$ exploration tokens and at most one SPRT chain, whose spend is at most the stopping time $\tau_i$ of an uncut chain on that problem.
Given the gaps, Wald's identity gives $K_i\,\E[\tau_i] = \E[\Lambda^{(i)}_{\tau_i}] \le A_\delta + R_i$, since a stop at the lower boundary has $\Lambda^{(i)}_{\tau_i} \le -A_\delta$.
The excess is at most the total spend, which is at most $B$ once the exploration phase fits in the budget, so then, for each draw of the gaps,
\[
\E\Big[\sum_{i\in[N]} \big(T_i^{\Pi^\star} - T_i^\star\big)_+ \,\Big|\, \{\Delta_i\}\Big] \;\le\; \min(B, W),
\qquad
W := N T_{\rm exp} + \sum_{i\in[N]} (A_\delta + R_i)/K_i
\]
For $a, b \ge 0$, $\min(B, a + b) \le a + \sqrt{Bb}$.
With $R_i \le \log 2$ and $K_i \ge 2\Delta_i^2$ this gives, for every $B$ and with no event to account for,
\[
\begin{aligned}
\E\Big[\sum_{i\in[N]} \big(T_i^{\Pi^\star} - T_i^\star\big)_+ \,\Big|\, \{\Delta_i\}\Big]
&\;\le\;
N T_{\rm exp} + \sqrt{(A_\delta + \log 2)/2}\,\sqrt{NB\,\widehat\E_N[\Delta_i^{-2}]}
\\
&\;\le\;
N T_{\rm exp} + \sqrt{(A_\delta + \log 2)/2}\,\sqrt{NB/\Delta_{\min}^2}
\end{aligned}
\]
The last bound does not depend on the gaps, so averaging over them gives the same bound on $\mathrm{Exc}(B;\Pi^\star)$.
When the exploration phase alone exceeds $B$, the policy spends all of $B$ on exploration, and the bound holds trivially.
The factor $\sqrt{A_\delta + \log 2} \le \sqrt{\log(2/\delta)}$ is poly-logarithmic in $\delta^{-1}$, so this is \eqref{eq:online-regret-bound}.
In both steps the $\Delta_{\min}^{-2}$ comes from reading every problem at the rate of the population's hardest problem.
In the realized form it enters through $s_i/K_i$; in the expectation it enters through $1/K_i \le 1/(2\Delta_{\min}^2)$, the scale of \eqref{eq:Tstar-pinsker}.
\end{proof}

\begin{proof}[Proof of Theorem~\ref{thm:online-ttc-tight}]
The algorithm $\Pi^\star$ is the two-phase explore/LCB-greedy strategy of Theorem~\ref{thm:online-ttc-loose}.
The expectation step of that proof does not use the support assumption or the event of its confidence sequence.
For each draw of the gaps it gives
\[
\E\Big[\sum_{i\in[N]} \big(T_i^{\Pi^\star} - T_i^\star\big)_+ \,\Big|\, \{\Delta_i\}\Big]
\;\le\;
N T_{\rm exp} + \sqrt{(A_\delta + \log 2)/2}\,\sqrt{NB\,\widehat\E_N[\Delta_i^{-2}]},
\qquad
\widehat\E_N[\Delta_i^{-2}] := \tfrac1N\sum_i \Delta_i^{-2}
\]
Take expectations over $\Delta_i \sim \cP$ i.i.d.
Jensen's inequality gives $\E\big[\widehat\E_N[\Delta_i^{-2}]^{1/2}\big] \le \E_\cP[\Delta_i^{-2}]^{1/2}$, so
\[
\mathrm{Exc}(B;\Pi^\star)
\;\le\;
N T_{\rm exp} + \sqrt{(A_\delta + \log 2)/2}\,\sqrt{N B \cdot \E_\cP[\Delta_i^{-2}]}
\]
The additive $N T_{\rm exp}$ does not grow with $B$, so this is \eqref{eq:online-regret-bound-tight} as $B$ grows.
When the gaps also stay below a known $\Delta_{\rm hi} < 1/2$, the aggregation step of Theorem~\ref{thm:online-ttc-loose} bounds the realized excess on the event of its confidence sequence.
The bound is $N T_{\rm exp} + c\,\chi(\Delta_{\rm hi})\sqrt{L_B\,NB\,\widehat\E_N[\Delta_i^{-2}]} + (\log 2/2)\,N\widehat\E_N[\Delta_i^{-2}]$.

\emph{On tightness.} Equation \eqref{eq:online-regret-bound-tight} is an upper bound.
It is loose for large $B$.
The bound $W$ of the expectation step in the proof of Theorem~\ref{thm:online-ttc-loose} does not grow with $B$, so, given the gaps, the excess is at most $W$ for every $B$, and $\mathrm{Exc}(B;\Pi^\star) \le \E[W]$.
The $\sqrt{B}$ of \eqref{eq:online-regret-bound-tight} enters only through the budget: through $\min(B, W)$ in the expectation, and through $\sum_i T_i \le B$ in the realized form.
No lower bound that grows with $B$ holds for large $B$.
For $N = 100$, $2\Delta_i \sim \mathrm{Beta}(3,8)$, $\delta = 0.05$ and $C = 1$, the expectation of $W$ is about $5.0\cdot 10^4$ tokens, against $\sqrt{NB\,\E_\cP[\Delta_i^{-2}]} = 1.34\cdot 10^6$ at $B = 10^8$.
\end{proof}

\begin{proof}[Proof of Proposition~\ref{prop:loglog-improvement}]
\emph{Validity of the radii.} The LLR increments of problem $i$ take the values $\log(1+2\Delta_i)$ and $\log(1-2\Delta_i)$, so they lie in $[\log(1-2\Delta_{\rm hi}), \log(1+2\Delta_{\rm hi})]$, an interval of length $\varrho$.
The affine map $x \mapsto (x - \log(1-2\Delta_{\rm hi}))/\varrho$ therefore takes them into $[0,1]$.
Allocate failure probability $\delta/(Nk^2)$ to problem $i$ in epoch $k$, once for its radius and once for its sample standard deviation.
Then $\sum_{k\ge 1}\sum_{i\in[N]} \delta/(Nk^2) = \delta\pi^2/6$ for each of the two families.
The empirical-Bernstein inequality \cite{maurer2009empirical}, applied at level $\delta/(2Nk^2)$ to the first $T_k$ rescaled increments of problem $i$ and to their reflections, gives $|\widehat K_i^{(k)} - K_i| \le \hat r_i^{(k)}$ with probability at least $1 - \delta/(Nk^2)$.
Let $\sigma_i$ be the standard deviation of an increment.
The concentration of the sample standard deviation in the same reference gives $\widehat\sigma_i^{(k)} \le \sigma_i + \varrho\sqrt{2\log(2Nk^2/\delta)/(T_k - 1)}$ with probability at least $1 - \delta/(Nk^2)$.
So with probability at least $1 - \delta\pi^2/3$ both bounds hold for every problem and every epoch.
Call this event $E$.

\emph{The exit.} On $E$, at the exit epoch $\hat r_i^{(k_i)} \le \omega(\widehat K_i^{(k_i)} - \hat r_i^{(k_i)})$, so $K_i \le \widehat K_i^{(k_i)} + \hat r_i^{(k_i)} \le (1+2\omega)(\widehat K_i^{(k_i)} - \hat r_i^{(k_i)})$.
The lower bound $\widehat K_i^{(k_i)} - \hat r_i^{(k_i)} \le K_i$ is the validity of the radius.
Conversely, an epoch with $\hat r_i^{(k)} \le \omega K_i/(1+2\omega)$ has $\hat r_i^{(k)} \le \omega(K_i - 2\hat r_i^{(k)}) \le \omega(\widehat K_i^{(k)} - \hat r_i^{(k)})$, so problem $i$ exits no later than that epoch.

\emph{Per-problem exploration spend.} Work on $E$.
Insert the bound on $\widehat\sigma_i^{(k)}$ into \eqref{eq:se-radius}, and use $\log(2Nk^2/\delta) \le \cL_k$ and $\sqrt{T_k(T_k - 1)} \ge T_k - 1$.
This gives
\[
\hat r_i^{(k)}
\;\le\;
\sigma_i\sqrt{2\cL_k/T_k} + \frac{13\,\varrho\,\cL_k}{3(T_k - 1)}
\;\le\;
\sigma_i\sqrt{2\cL_k/T_k} + \frac{10\,\varrho\,\cL_k}{T_k}
\]
where the last step uses $T_k \ge 2$.
The right side is at most $\omega K_i/(1+2\omega)$ once $T_k \ge C_\omega\,(\sigma_i^2/K_i^2 + \varrho/K_i)\,\cL_k$, with $C_\omega := \max\big(8(1+2\omega)^2/\omega^2,\ 20(1+2\omega)/\omega\big)$.
Every epoch has $T_k \le B$, so $k \le \lceil\log_2 B\rceil$ and $\cL_k \le \cL_B$.
Exploration on problem $i$ therefore ends no later than the first epoch with $T_k \ge C_\omega(\sigma_i^2/K_i^2 + \varrho/K_i)\cL_B$.
Every earlier epoch has $T_k$ below that threshold, which exceeds $T_1 = 2$, since $K_i < \log(1+2\Delta_i) < \varrho$.
By the doubling, the exploration spend on problem $i$ is below $2C_\omega(\sigma_i^2/K_i^2 + \varrho/K_i)\cL_B$.
A problem still exploring when the epochs end, or when the budget runs out, has spent less, so the bound covers it too.
For the binary PRM, $\sigma_i^2/K_i^2 \le \Delta_i^{-2}$ and $K_i \ge 2\Delta_i^2$, so the spend is below $\bar C\,\Delta_i^{-2}\cL_B$ with $\bar C := C_\omega(2 + \varrho)$.

\emph{Excess.} The spend on problem $i$ is its exploration spend plus its spend $T_i$ in the exploitation phase, which is that of $\Pi^\star$.
So $(T_i^{\Pi^{\star\star}} - T_i^\star)_+$ is at most the exploration spend plus $(T_i - T_i^\star)_+$.
On $E$ the exploration spends sum to less than $\bar C\,N\widehat\E_N[\Delta_i^{-2}]\,\cL_B$.
The aggregation step of Theorem~\ref{thm:online-ttc-loose} does not use the exploration's output or its length.
The exploitation spends sum to at most $B$.
On the event $G$ of its confidence sequence it therefore bounds $\sum_i (T_i - T_i^\star)_+$ by $c\,\chi(\Delta_{\rm hi})\sqrt{L_B\,NB\,\widehat\E_N[\Delta_i^{-2}]} + (\log 2/2)\,N\widehat\E_N[\Delta_i^{-2}]$.
The event $E \cap G$ has probability at least $1 - \delta(1+\pi^2/3)$.
Since $\cL_B = O(\log(N/\delta) + \log\log B)$ once $N/\delta$ and $B$ exceed absolute constants, these bounds give \eqref{eq:loglog-regret}.
\end{proof}

\subsection{Proofs for Appendix~\ref{sec:nonstationary}}
\label{app:proofs-non-stationary-populations-and-online-tt}

\begin{proof}[Proof of Theorem~\ref{thm:nonstationary}]
On each segment the expectation step in the proof of Theorem~\ref{thm:online-ttc-loose}, averaged over the segment's gaps as in Theorem~\ref{thm:online-ttc-tight}, bounds the segment's excess by $N T_{\rm exp} + \sqrt{(A_\delta + \log 2)/2}\,\sqrt{N(t_k - t_{k-1})\mu_k}$.
That bound holds for every segment length and needs no event of high probability, so the segment bounds add by linearity of expectation.
Summing across the $S$ segments and applying Cauchy--Schwarz to the budget partition,
\[
\sum_{k=1}^{S} \sqrt{N (t_k - t_{k-1})\mu_k}
\;\le\;
\sqrt{S}\Big(\sum_{k=1}^{S} N (t_k - t_{k-1})\mu_k\Big)^{1/2}
\;=\;
\sqrt{N B \mu_\text{avg} \cdot S}
\]
the last equality by the definition $\mu_\text{avg} = B^{-1}\sum_k
(t_k - t_{k-1})\mu_k$. This is the leading term of
\eqref{eq:nonstat-regret}, with the factor $\sqrt{(A_\delta + \log 2)/2}$ absorbed in the $\widetilde O$. The additive term accounts for the $S$ runs of the phase-1 exploration, one per segment, each costing $N C\log(N/\delta)/K_{\rm med}$ tokens, so the $S$ runs cost $S N T_{\rm exp}$ in total.
With $K_{\rm med}$ and $C$ constants of the population, $\delta \ge B^{-O(1)}$ and $N \le B^{O(1)}$, this is $O(NS\log B)$.
\end{proof}

\subsection{Proofs for Section~\ref{sec:exp-calibration}}
\label{app:proofs-calibration-at-a-stop}

\begin{proof}[Proof of Proposition~\ref{prop:stop-calibration}]
\emph{Part (i).} Let $G \in \cF_\tau$.
For each $t$, $G \cap \{\tau = t\} \in \cF_t$, so the definition of $\bar\pi_t$ gives $P(H = H_{\rm corr},\ G \cap \{\tau = t\}) = \E[\bar\pi_t\,\one_{G \cap \{\tau = t\}}]$.
Summing over $t$ gives $P(H = H_{\rm corr},\ G \cap \{\tau < \infty\}) = \E[\bar\pi_\tau\,\one_{G \cap \{\tau < \infty\}}]$.
Since $\bar\pi_\tau$ is $\cF_\tau$-measurable on $\{\tau < \infty\}$, this is the first claim.
The event $V$ lies in $\cF_\tau$ and $1 - \bar\pi_\tau \le \delta$ on $V$, so $P(H = H_{\rm wr},\ V) = \E[(1 - \bar\pi_\tau)\,\one_V] \le \delta\,P(V)$.
Likewise $V'$ lies in $\cF_\tau$ and $\bar\pi_\tau \le \delta$ on $V'$, so $P(H = H_{\rm corr},\ V') = \E[\bar\pi_\tau\,\one_{V'}] \le \delta\,P(V')$.

\emph{Part (ii).} Take the binary model \eqref{eq:prm-binary} with $p_c = 0.65$, the prior $(1/2, 1/2)$ and its evidence $\Lambda_t$.
Let $N_1, N_2, \dots$ be independent standard normal variables, independent of $H$ and of the labels, and let $p_t := P(H = H_{\rm corr} \mid z_t)$ with $z_t := \Lambda_t + N_t$.
Each $p_t$ is a function of $z_t$, so $P(H = H_{\rm corr} \mid p_t) = \E\big[P(H = H_{\rm corr} \mid z_t) \mid p_t\big] = p_t$.
The odds of $p_t$ are the conditional mean, given $z_t$ under $H_{\rm wr}$, of the likelihood ratio of the count of positive labels at step $t$.
That ratio is increasing in the count.
The count's conditional law given $z_t$ is stochastically increasing in $z_t$, so $p_t$ is increasing in $z_t$.
A stop at step $t$ is therefore the event $\{z_t \ge c_t^+\} \cup \{z_t \le c_t^-\}$ for two thresholds $-\infty \le c_t^- < c_t^+ \le \infty$.
Given the hypothesis and the count at step $t$, $z_t$ is normal with unit variance and mean the evidence of that count, independently of the earlier noise.
A recursion over the step and the count therefore gives the law of $(\tau, p_\tau)$ under each hypothesis from normal tail probabilities.
Carried to step $450$, where the probability of no stop is below $10^{-8}$ under each hypothesis, it gives $P(H = H_{\rm wr} \mid V) = 0.0825 > \delta$ to four decimal places.
\end{proof}

\subsection{Proofs for Appendix~\ref{sec:adversarial}}
\label{app:proofs-adversarial-process-rewards}

\begin{proof}[Proof of Theorem~\ref{thm:adversarial-prm}]
\emph{Bounding the worst-case relative-entropy gap.} For any $r \in \cP_\varepsilon(r^\circ)$, the PRM gap under $r$ is $K^r := \KL(P_c^r \| P_w^r)$.
The Donsker--Varadhan variational inequality at the test function $\ell^\circ$ gives
\[
K^r \;\ge\; \E_{P^r_c}\ell^\circ \;-\; \log \E_{P^r_w} e^{\ell^\circ}
\]
The two terms lose one sensitivity payment each, one through each class-conditional of the ball: $\E_{P^r_c}\ell^\circ \ge \E_{P^\circ_c}\ell^\circ - L\varepsilon = K^\circ - L\varepsilon$ by the first sensitivity hypothesis, and $\log \E_{P^r_w} e^{\ell^\circ} \le \log \E_{P^\circ_w} e^{\ell^\circ} + L\varepsilon = L\varepsilon$ by the second, since $\E_{P^\circ_w} e^{\ell^\circ} = \int p^\circ_c = 1$.
Combined, $K^r \ge K^\circ - 2L\varepsilon$: the constant $2$ counts the two sides of the ball.

\emph{Bounding the chain length.} The SPRT analysis of Theorem~\ref{thm:binary-prm} applies to the realized $r$ with its gap $K^r \ge K^\circ - 2L\varepsilon$.
Wald's identity gives $K^r\,\E_r[T^\star \mid H_c] = \E_r[\Lambda_{T^\star} \mid H_c] \le A_\delta + R_\varepsilon$, since the overshoot past the upper boundary is at most $R_\varepsilon$ nats and a stop at the lower boundary has $\Lambda_{T^\star} \le -A_\delta$.
With $K^r \ge K^\circ - 2L\varepsilon$ this is \eqref{eq:adv-Tstar}.

\emph{Error probability.} Under any realized $r$ the walk $\Lambda_t$ is the likelihood-ratio process of $r$'s own class-conditionals, so the change-of-measure bound of Theorem~\ref{thm:binary-prm}(ii) applies verbatim and gives $P_r(\text{stop wrong}) \le \delta/(1-\delta)$ for every $r$; no gap enters that argument.
\end{proof}

\begin{proof}[Proof of Proposition~\ref{prop:lf-stop}]
Since $\varepsilon < (q_c - q_w)/2$, $0 < b < a < 1$, so $\log(a/b) > 0 > \log((1-a)/(1-b))$.
For a label $Y \sim \mathrm{Bern}(q)$ scored as in the proposition, $\E[e^{-\xi}] = q\,b/a + (1-q)(1-b)/(1-a)$.
This is affine in $q$ with slope $b/a - (1-b)/(1-a) < 0$.
At $q = a$ it equals $b + (1-b) = 1$.
Under $H_{\rm corr}$ every $q_t \ge q_c - \varepsilon = a$, so $\E[e^{-\xi_t} \mid Y_{<t}] \le 1$.
Likewise $\E[e^{\xi}] = q\,a/b + (1-q)(1-a)/(1-b)$ is affine and increasing in $q$ and equals $1$ at $q = b$.
Under $H_{\rm wr}$ every $q_t \le q_w + \varepsilon = b$, so $\E[e^{\xi_t} \mid Y_{<t}] \le 1$.
Corollary~\ref{cor:tempering} at $\theta = 1$ gives both error bounds.

For the length, the conditional drift $D(q) := q\log(a/b) + (1-q)\log((1-a)/(1-b))$ is increasing in $q$, and $D(a) = \KL\big(\mathrm{Bern}(a) \,\|\, \mathrm{Bern}(b)\big)$.
Under $H_{\rm corr}$ every $q_t \ge a$, so $D(q_t) \ge \KL\big(\mathrm{Bern}(a) \,\|\, \mathrm{Bern}(b)\big)$.
The process $\Lambda_t - \sum_{s \le t} D(q_s)$ is a martingale with bounded increments, so optional stopping at $T \wedge n$ gives
\[
\KL\big(\mathrm{Bern}(a) \,\|\, \mathrm{Bern}(b)\big)\,\E[T \wedge n]
\;\le\; \E\Big[\sum_{t \le T \wedge n} D(q_t)\Big]
\;=\; \E[\Lambda_{T \wedge n}]
\;<\; A_\delta + \log(a/b)
\]
The last inequality uses that $\Lambda_t < A_\delta$ before the stop, that a step adds at most $\log(a/b)$, and that a stop at the lower boundary has $\Lambda_T \le -A_\delta$.
Monotone convergence in $n$ gives the bound on $\E_{H_{\rm corr}}[T]$.
\end{proof}

\subsection{Proofs for Appendix~\ref{sec:pac-bayes}}
\label{app:proofs-calibrated-chain-length-under-uncertaint}

\begin{proof}[Proof of Theorem~\ref{thm:pac-bayes}]
Write $T^\star(\Delta) := \E[T^\star \mid \Delta]$ for the mean chain length at gap $\Delta$.
Relabeling $Y_t \mapsto 1-Y_t$ maps the walk at gap $-\Delta$ onto the walk at gap $\Delta$ under both hypotheses, so $T^\star(-\Delta) = T^\star(\Delta)$ and it suffices to bound $T^\star$ on $(0, 1/2)$.
By Theorem~\ref{thm:binary-prm}(iv) there are $\Delta_0 > 0$ and $C_\delta < \infty$ with $|T^\star(\Delta) - (1-2\delta)A_\delta/(2\Delta^2)| \le C_\delta/\Delta$ for $\Delta \le \Delta_0$.
On $[\Delta_0, 1/2)$ both terms are bounded: the upper bound of Theorem~\ref{thm:binary-prm}(i) gives $T^\star(\Delta) \le (A_\delta + \log 2)/K(\Delta_0)$, since $K$ increases with $\Delta$ and $\log(p_c/p_w) < \log 2$.
With a larger $C_\delta$ the same bound therefore holds on all of $(0, 1/2)$.
Taking the expectation under $\nu$ gives \eqref{eq:pac-Tstar-identity}.
This is finite exactly when $\E_\nu[\Delta^{-2}] < \infty$.

For the transfer of the inverse second moment from prior to posterior,
fix a truncation level $\Delta_{\min}>0$ and set $f_{\Delta_{\min}}(\Delta) := \Delta^{-2}\wedge\Delta_{\min}^{-2}$, a functional taking values in $[0, \Delta_{\min}^{-2}]$.
Donsker--Varadhan change of measure gives, for every $\lambda > 0$,
$\lambda(\E_\nu[f_{\Delta_{\min}}] - \E_{\nu_0}[f_{\Delta_{\min}}])
\le \KL(\nu\|\nu_0) + \log \E_{\nu_0} \exp(\lambda (f_{\Delta_{\min}} - \E_{\nu_0}[f_{\Delta_{\min}}]))$.
Bernstein's bound on the cumulant generating function of a centered variable bounded above by $\Delta_{\min}^{-2}$ makes the last term at most $\lambda^2 \Var_{\nu_0}[f_{\Delta_{\min}}]/(2(1 - \lambda\Delta_{\min}^{-2}/3))$ for $0<\lambda<3\Delta_{\min}^{2}$, and the sub-gamma inversion $\inf_\lambda \lambda^{-1}(\kappa + \lambda^2 v/(2(1-\lambda c)))
= \sqrt{2v\kappa} + c\kappa$ yields
\begin{equation}\label{eq:pacbayes-Maurer}
\E_\nu\big[\Delta^{-2}\wedge\Delta_{\min}^{-2}\big]
\;\le\;
\E_{\nu_0}\big[\Delta^{-2}\wedge\Delta_{\min}^{-2}\big]
+ \sqrt{2 \Var_{\nu_0}\big[\Delta^{-2}\wedge\Delta_{\min}^{-2}\big]\,\KL(\nu\|\nu_0)}
+ \frac{\KL(\nu\|\nu_0)}{3\,\Delta_{\min}^{2}} 
\end{equation}
This is a Bernstein-type PAC-Bayes deviation \cite{seldin2011pacbayesian,tolstikhin2013pacbayesempiricalbernstein}, obtained by sub-gamma inversion inside the change-of-measure framework of \cite{maurer2004note}, holding at each fixed $\Delta_{\min}>0$ with the constants as shown, and both prior moments on the right are finite because the truncated functional is bounded.
It does not survive $\Delta_{\min}\to 0$.
The left side increases to $\E_\nu[\Delta^{-2}]$ by monotone convergence, but the right side does not converge.
Its scale term $\KL(\nu\|\nu_0)/(3\Delta_{\min}^{2})$ grows without bound for every $\nu\neq\nu_0$, and its variance term stays bounded only when $\E_{\nu_0}[\Delta^{-4}]<\infty$, which for $2\Delta\sim\mathrm{Beta}(\alpha,\beta)$ requires $\alpha>4$: strictly heavier than the $\alpha>2$ that makes $\E_\nu[\Delta^{-2}]$ itself finite,
and heavier still than the $\alpha=2$ boundary at which the canonical population sits.
The transfer is therefore recorded at a fixed truncation level.
A direct gap parameterization would need no transfer bound at all: were the calibration signal Bernoulli in the rescaled gap itself, $2\Delta \sim \mathrm{Beta}$ would update conjugately and $\E_{\nu_n}[\Delta^{-2}]$ would be the closed form recorded after Theorem~\ref{thm:pac-bayes}, finite as soon as $\alpha_n>2$.
The calibration model of \S\ref{sec:pac-bayes} does not supply that signal: its labels are Bernoulli in $p_c$, the induced gap posterior has positive density at $\Delta = 0$, its inverse moment diverges, and the available routes are the truncated transfer above and the second-moment surrogate.

For the ordering \eqref{eq:pac-ordering}, write $M := \E_\nu[\Delta^2]$,
$J := \E_\nu[\Delta^{-2}]$ and $\kappa := \KL(\nu\|\nu_0)/n$, and assume $2M - \kappa > 0$.
Since $A_\delta > 0$, $\check T \le (A_\delta/2) J$ is equivalent to $J(2M-\kappa) \ge 2$, hence to $\kappa \le 2(M - 1/J) = 2G_\nu$,
which is \eqref{eq:pac-ordering}; when $J = \infty$ the mean is infinite and the ordering holds for every admissible $\kappa$, matching the convention $1/\infty = 0$.
Cauchy--Schwarz applied to $\Delta\cdot\Delta^{-1}$ gives $MJ \ge 1$, so $G_\nu \ge 0$ and the budget is never vacuous; at $\kappa = 0$ the condition reduces to that Cauchy--Schwarz inequality and holds for every $\nu$.
The deficit $G_\nu$ is the arithmetic-to-harmonic gap of the second moment, so it contracts to zero as $\nu$ concentrates with its support in a fixed $[a, 1/2)$, $a > 0$, and such a sharply calibrated posterior therefore admits $\KL$ inflation only in proportion to its own residual spread.
A Markov inequality on the chain-randomness draw of $\Delta\sim\nu$ gives a $1-\gamma$ high-probability envelope on a single chain's $T^\star$ around the mean \eqref{eq:pac-Tstar-identity}.
\end{proof}

\subsection{Proofs for Appendix~\ref{sec:diffusive}}
\label{app:proofs-diffusive-limit-the-chain-length-as-brow}

\begin{proof}[Proof of Theorem~\ref{thm:diffusive}]
(i) Donsker's invariance principle \citep[\S2.4.D]{karatzas2014brownian}, stated there for a single i.i.d.\ sequence, extends to this triangular array of i.i.d.\ increments under Lindeberg's condition, which holds because each increment is $O(\Delta)$.
The discrete increments $X_t$ are bounded; under $H_c$,
$\E[X_t] = K^c = 2\Delta^2 + O(\Delta^4)$
(by the second-order expansion of $\KL(\mathrm{Bern}(1/2 + \Delta)\|\mathrm{Bern}(1/2))$),
and $\Var(X_t) = \sigma_X^2 = 4\Delta^2 + O(\Delta^4)$.
In rescaled time $\tilde t = \Delta^2 t$, $\Lambda^\Delta_{\tilde t}$ accumulates $\tilde t/\Delta^2$ steps and so has cumulative mean $K^c \tilde t/\Delta^2 = 2\tilde t + o(1)$ and cumulative variance $\sigma_X^2 \tilde t/\Delta^2 = 4\tilde t + o(1)$.
Lindeberg's CLT and the Skorokhod-mapping theorem give convergence to the $(\mu = 2, \sigma^2 = 4)$ Brownian motion.
(ii) The two-sided first-passage map $x \mapsto \inf\{\tilde t :
|x(\tilde t)| \ge a\}$ is continuous at every path that crosses the
level $\pm a$ transversally, and $B^\mu$ does so almost surely, so the limit law charges only continuity points of the map; the continuous mapping theorem then yields the convergence of $\Delta^2
T^\star_\Delta$.
For the means, \eqref{eq:Tstar} gives $\Delta^2\E[T^\star_\Delta] = (\Delta^2/K^c)\,\E[\Lambda_{T^\star_\Delta}]$, and $\Delta^2/K^c \to 1/2$.
The evidence at the stop is bounded, $|\Lambda_{T^\star_\Delta}| < A_\delta + |\log(1-2\Delta)|$, and its sign converges in law to the exit side of $B^\mu$ by the same continuity argument; $B^\mu$ exits at $+a$ with probability $1/(1+e^{-a})$.
Bounded convergence then gives $\E[\Lambda_{T^\star_\Delta}] \to A_\delta\tanh(A_\delta/2)$, so $\Delta^2\E[T^\star_\Delta] \to (A_\delta/2)\tanh(A_\delta/2) = \E[\tau^\mu_{A_\delta}]$.
The closed-form first-passage moment \eqref{eq:fpt-mean} is classical \citep[Ch.~3]{karatzas2014brownian}.
\end{proof}

\begin{proof}[Proof of Proposition~\ref{prop:asym-bachelier}]
These are the classical scale-function (gambler's-ruin) identities of the Bachelier first-passage theory \citep{poor2008quickest}: $P_{+a_+} = (s(0) - s(-a_-))/(s(a_+) - s(-a_-))$ for the scale function $s(x) = e^{-\theta x}$, obtained by optional stopping of $s(\tilde\Lambda_t)$, and $\E_\mu[T_{\rm asy}]$ by solving $\mu u' + \tfrac{\sigma_K^2}{2} u'' = -1$ with $u(-a_-) = u(a_+) = 0$.
\end{proof}

\section{Related work in detail}\label{app:related-work}

\paragraph{Test-time compute and inference scaling laws.}
\cite{snell2024arxiv240803314} find that the best way to spend test-time compute depends on the difficulty of the prompt.
Choosing the strategy prompt by prompt makes test-time compute more efficient than best-of-$N$ sampling.
In a comparison matched for floating-point operations, test-time compute then beats a much larger model on problems where the smaller model sometimes succeeds.
On the hardest problems, extra pretraining helps more.
In their best-of-$N$ selection a process verifier outperforms an outcome verifier, by a margin that grows with the number of samples.
On the outputs of their revision model the process verifier was less effective, so they trained an outcome verifier for that setting.
\cite{wu2024arxiv240800724} extend with controlled-budget experiments on math benchmarks.
Their tree search, guided by a process-reward model, beats sampling with voting in every setting they test.
They also prove that the accuracy of majority voting and of weighted majority voting converges almost surely to a limit as samples are added.
That limit accounts for the saturation they observe.
\cite{setlur2024arxiv241008146} define a step's process reward as its progress: the change, from before the step to after it, in the probability that a prover policy produces a correct response.
Search against verifiers trained to predict progress is more accurate and more compute-efficient than search against outcome-reward models.
Online reinforcement learning with dense rewards from those verifiers is more sample-efficient than with outcome-reward models.
Neither \cite{snell2024arxiv240803314} nor \cite{wu2024arxiv240800724} counts the reasoning steps of a chain, predicts an exponent on a new problem class, fixes a constant, or divides a global budget.
Equation~\eqref{eq:headline} fixes the constant and divides the budget.
The framework also predicts a slope of $-2$ for chain length against the gap, the exponent of the small-gap expansion of $K$, but the published scaling laws measure accuracy against a budget and fit no such regression.
The compute-optimal allocation of \cite{snell2024arxiv240803314} is the nearest neighbor to the budgeting reading of the chain-length identity.
It fixes each prompt's budget in advance and leaves aside the division of one pooled budget among problems of differing difficulty.
The two also differ in the source of difficulty.
There, difficulty is a bin index: each problem's pass rate over $2048$ sampled solutions is sorted into five quantiles, scored either against ground-truth correctness or against a learned verifier's averaged score.
Here it is the per-step rate formed by the exploration phase from the PRM's own scores on a prefix of one chain, with no answer key for the problem being priced.
That rate is the relative-entropy rate only for a scorer calibrated on the serving workload (\S\ref{sec:exp-calibration}).
\cite{wu2025whenmore} reach the same comparative statics from a different mechanism.
They report that accuracy follows an inverted U in chain length, and prove, for a model of accumulated per-step error, that the optimal length rises with task difficulty and falls with model capability.
Equation~\eqref{eq:headline} predicts both signs: difficulty enters through a smaller $K$ and capability through a larger one, and $T^\star$ moves inversely with $K$ in each case.
The mechanisms are distinct.
Theirs is an error-accumulation tradeoff in which continuing to reason eventually hurts.
Here the chain stops because a log-odds boundary has been crossed.
The scaling directions are common ground.
Equation~\eqref{eq:headline} adds the constant and the units: a chain length in steps, set by a rate in nats per step and computable in advance for a single problem.
Budget forcing sets a model's thinking length from outside, terminating the trace at a token count or extending it with a continuation cue when the model tries to end \cite{muennighoff2025s1}.
Length-controlled policy optimization trains a model to satisfy a length constraint stated in its prompt and trades cost against accuracy smoothly \cite{aggarwal2025l1}.
Both fix $T$ before the chain is read.
Equation~\eqref{eq:headline} names the length at which the evidence certifies a trajectory, $\log((1-\delta)/\delta)/K$ for the problem's rate.
On the chains measured here the answer is written after that length (\S\ref{sec:exp-certificate}), so budget forcing's length cannot be set from the identity.
The compute-optimal test-time strategy depends jointly on the policy model, the process reward model and problem difficulty, and under it a small policy overtakes a far larger one \cite{liu2025compute}; the reward model enters here through $K$ alone, which is the dependence the identity makes explicit.
\cite{khalifa2025process} fine-tune long chain-of-thought verifiers on roughly one percent of the PRM800K process labels and outperform discriminative PRMs under best-of-$N$ selection and reward-guided search on competition math.
One quantitative antecedent to the exponent is \cite{chen2025provable}.
The failure probability of their knockout-style algorithm decays exponentially in the number of pairwise comparisons times the square of the verifier's advantage over chance.
Inverting that bound gives the inverse-square dependence on the gap that \eqref{eq:Tstar-pinsker} carries, reached from Hoeffding's inequality.
Their compute axis counts model calls on a fixed tournament schedule, and their statement bounds a failure probability from above.
A closer antecedent is a stopping time: the expected sample count of the majority-vote certificate of \cite{corderoencinar2025certified} has approximately the same inverse-square form in the vote margin. \cite{huang2026sample} separate the sample complexity of repeated sampling.
Self-consistency needs a number of samples scaling as the inverse square of the probability gap between the correct answer and the second most likely answer, and best-of-$n$ as its inverse.
The self-consistency scaling is the same inverse-square law on a clock that counts samples rather than the steps of one chain.
Equation~\eqref{eq:Tstar} is a stopping time on the steps of one chain, and its constant is the mean of a realized clock.

\paragraph{Process-reward models and chain-of-thought RL.}
The OpenAI o1 blog post \citep{openai2024learning} and the o3 follow-up document large-scale chain-of-thought RL, with the role of process supervision undisclosed.
\cite{deepseekai2025deepseekr1} train a reasoning policy with GRPO \cite{shao2024arxiv240203300b} under rule-based outcome rewards, explicitly rejecting learned process-reward models on reward-hacking grounds, and report similar scaling.
\cite{lightman2024international} introduce PRM800K and verify the step-by-step labeling protocol that motivates the binary-PRM abstraction we use throughout.
\cite{uesato2022arxiv} establish the process-vs-outcome supervision distinction adopted here.
\cite{jia2025need} sharpen this distinction theoretically: their Change-of-Trajectory-Measure Lemma shows that, under standard data-coverage assumptions, outcome supervision is statistically no harder than process supervision up to polynomial-in-horizon factors, which suggests that an empirical advantage of process rewards, if any, likely comes from algorithmic limitations and not from information-theoretic ones.
\cite{yuan2025trajectory} introduce TBRM, a value-based, critic-free Bellman-residual minimizer trained on full trajectories with one rollout per prompt, which empirically matches PPO/GRPO on math reasoning at lower compute.
\cite{wang2024arxiv231208935} introduce Math-Shepherd, the PRM that scaled the \cite{lightman2024international} per-step protocol to automatically generated step-level supervision, estimating each step's label from Monte Carlo completions. \cite{luo2024arxiv240606592} automate the same idea with OmegaPRM, a divide-and-conquer Monte Carlo tree search that locates a solution's first error by binary search, and collect over $1.5$ million per-step process-supervision annotations.
The framework presented here is agnostic to the source of the PRM signal.
Whether the per-step calibration $\hat p_c, \hat p_w$ comes from a human-labeled PRM800K-style annotator, an MCTS rollout target, or the log-likelihood-ratio parameterization of an outcome model \citep{yuan2024freeprocess}, the chain-length identity \eqref{eq:Tstar} applies with the corresponding $\hat K_i$ once the scorer is calibrated.
When the rate changes with depth, Theorem~\ref{thm:non-iid} and, once the rate decays to zero, Corollary~\ref{cor:level-cross} apply in its place (\S\ref{sec:non-iid}).
The outcome-model source needs no step-level labels.
Only when its prefix scores are calibrated are its step increments the log-likelihood-ratio increments $\xi_t$ that the identity accumulates, since each of its prefix values is an exponential average of the outcome reward under the reference policy.
A running average over the whole chain is the chain-average rate, at which the identity fails on the measured panel (\S\ref{sec:exp-two-prm}).
\cite{zhang2025lessons} document that the choice among these sources matters empirically: Monte Carlo--estimated step labels train verifiers with worse performance and generalization than human or LLM-as-judge annotation, so the label source sets the attainable per-step gap $\hat K_i$.
\cite{zheng2024arxiv241206559} introduce ProcessBench, the canonical PRM-evaluation suite over $3{,}400$ math-reasoning trajectories with step-level error labels.
Verifier-based fine-tuning scales test-time compute better than verifier-free distillation of traces, with the gap widening in the test-time budget once the base model's distribution over correct traces is heterogeneous and its distribution over rewards is anti-concentrated \cite{setlur2025verification}.
The reward model here is that verifier, read one step at a time, and the identity is the price its rate puts on each problem.
Spending test-time compute has been formalized as a meta-reinforcement-learning problem in which the output stream is a sequence of episodes and cumulative regret over output tokens measures how well the compute is spent \cite{qu2025mrt}.
The trained objective there adds a dense progress bonus, the change in the likelihood of eventual success after each block, to the outcome reward.
The bonus is built on the notion of progress defined by \cite{setlur2024arxiv241008146}.
That bonus is a per-block movement of a success estimate, where the identity sums the per-step log-odds increments of a calibrated one.
At the level of samples, \cite{corderoencinar2025certified} prove that label-free post-training such as test-time reinforcement learning tilts the answer distribution toward its mode, which reduces the number of samples needed by their majority-vote certificate.
A length-penalized outcome reward shortens the chains of a reasoning model at a small accuracy cost, with one parameter setting the trade \cite{arora2025training}, and the growth of chain length under an outcome reward is unstable in training unless the reward is shaped \cite{yeo2025demystifying}.
The progress bonus has the telescoping form of the identity's dense reward, in its own potential (\S\ref{sec:dense-shaping}); on the generator trained here, with a step-score progress reward in its place, the outcome reward alone shortens the chains and the dense and progress rewards lengthen them (\S\ref{sec:exp-training}).
Knowing when to stop gathering information has been taught directly, from counterfactual pairs of trajectories that differ minimally in whether termination is appropriate, with the model made to state its reason for stopping \cite{liu2025cart}.
The stopping rule here is read off the evidence accumulated by the scorer.
An agent's information-gathering rounds can be read as the steps of a chain priced by the identity when each round's calibrated score is evidence about the answer scored by the earlier rounds.
Model-internal confidence signals filter low-quality traces during or after generation with no additional training \cite{fu2025deepconf}, and a reward-free self-certainty score computed from the policy's own output distribution selects among sampled responses and scales with the sample count as a reward model does \cite{kang2025selfcertainty}.
Either signal can be read as the $p_t$ priced by the identity.
The calibration hypothesis of \S\ref{sec:exp-calibration} binds it in the same way: a raw signal that raises its confidence without adding evidence stops early.
A confidence-based early exit \cite{yang2026dynamic} is the identity's stopping rule with the policy as its own scorer only where the calibrated confidence carries per-step evidence.
The reading is scoped to rewards that telescope.
Where a reward decomposes additively over the parts of a single output, a per-part preference changes which comparisons are made and not only where the credit lands.
Antibody design supplies the clean case, an energy exactly additive over residues.
A whole-design preference there gives every residue the sign of the whole molecule's estimated reward, and an ablation reports convergence only once the sign is taken per residue \cite{zhou2024antigen}.

\paragraph{Budgeting a workload and estimating performance cheaply.}
\cite{zhao2026roi} fine-tune a model to predict its own reasoning cost and expected utility before generation, so that it can decide to solve or to skip.
They formalize budgeted inference across tasks as an ordered stochastic multiple-choice knapsack.
Proposition~\ref{prop:ttc-knapsack} is its deterministic special case with unit values and one attempt per problem, which is solved exactly by greedy sorting.
The proposition's rule, funding problems in ascending order of predicted cost, is their greedy-knapsack baseline, with the cost taken from a trained estimate in place of a measured rate.
The identity supplies a problem's cost in closed form from a statistic of the process-reward model's own scores, which is evidence once the scorer is calibrated on the workload.
\cite{meir2026red} argue that the operator's metric at a fixed budget is coverage@cost, the number of distinct questions answered as a function of total attempts, and show that the power-law form of pass@$k$ makes that curve grow sublinearly.
Their quantity is close to the one placed outside the present reach by \S\ref{sec:metering-limits}. Reaching that quantity from the chain-length identity would need a solvability channel, absent from this paper.
\cite{davidov2026quit} give the stopping-rule counterpart, modeling abstention as an action in a regularized reinforcement-learning problem whose reward parameter trades compute against information, and abstaining once the value function drops below the reward parameter.
That rule fires online against a value estimate, where \eqref{eq:headline} fixes a budget in advance from a rate.
\cite{damani2024learning} is the direct predecessor of the allocation reading: they predict a reward distribution given an input and a compute budget, then route additional computation to the inputs where it is predicted to help most.
\cite{park2025know} calibrate a process-reward model and set, in closed form from its estimate of a question's success probability, how many trajectories to sample for that question before any is drawn; their budget counts samples, where \eqref{eq:headline} counts the steps of one chain. \cite{zhou2026online} calibrate the sampling process itself with conformal prediction and test-time training at a target risk level and report compute savings, where the recalibration here instead maps one scorer's raw log-odds to a per-step log-likelihood ratio on held-out labels (\S\ref{sec:exp-calibration}).
\cite{zuo2026strategic} cast the allocation of test-time compute across queries as a bandit problem, estimating each query's difficulty online and allocating compute accordingly.
\cite{nagle2026terminator} take the existence of an optimal reasoning length as settled prior work and name its determination as the open problem, task- and model-dependent. Their target is the earliest position at which the model's own final answer has been reached. Equation~\eqref{eq:headline} fixes a different step, the one at which a confidence boundary on correctness is crossed, and supplies it in closed form once the per-step rate is known. \cite{ehab2026ospruner} pose the stopping question as an optimal-stopping problem and learn the rule.
Motivating the whole line, \cite{alnazi2026triage} hand models a task queue and a token budget and find substantial gaps in their prospective control of their own compute.
A model that cannot forecast the cost of its own work needs an external meter.
A parallel literature reduces the cost of measuring a model, as opposed to the cost of running the model.
\cite{polo2024tinybenchmarks} show that a curated subset of $100$ examples suffices to estimate an LLM's score on MMLU, a benchmark of $14$K examples, and release reduced versions of the Open LLM Leaderboard, HELM, and AlpacaEval~2.0.
\cite{pacchiardi2024instances} train a generic assessor on the recorded results of previously evaluated models, so that a new model's per-instance success can be predicted after testing it on a small reference set.
\cite{hofmann2025fluid} make the subset adaptive,
selecting items by item response theory and halting once the standard error on the estimated ability falls below the ability gap between adjacent models.
Those methods estimate a model's score on a benchmark.
The chain-length identity estimates the token cost of a single problem, and the two read different signals: a score estimate needs graded outcomes on a curated item set, while the per-step rate is read from the PRM's scores along one chain.
That rate is the relative-entropy rate only for a calibrated scorer.
Among these methods, the halting rule of \cite{hofmann2025fluid} is the closest structural match.
It stops an adaptive procedure once a precision target is met,
which is the shape of the SPRT boundary \eqref{eq:sprt-stop}.

\paragraph{Routing and the value of an allocation order.}
Allocating inference compute by an estimate of query difficulty is an active systems-side literature, surveyed by \cite{moslem2026dynamic}.
\cite{ding2025bestroute} choose both the model and the number of responses to sample from it according to a predicted difficulty score,
and report cost reductions of up to $60\%$ at under a point of quality loss.
\cite{song2025irtrouter} give that estimate an explicit latent-trait form, with a difficulty parameter per query and an ability parameter per model.
\cite{kotte2026ucci} calibrate a token-level uncertainty into a per-query error probability and show that threshold policies on the calibrated score minimize cost under stated assumptions, which is the cascade counterpart of the optimality of the SPRT \cite{wald1948optimum}.
These routers select among models at a fixed per-query effort.
The chain-length identity acts inside one model and sets the chain length.
Its difficulty estimate is computed from the PRM's own scores, with no answer key for the problem being priced.
On the chains here every public scorer's raw rate overstated its evidence.
The correction was a three-parameter map fit on a few thousand labeled chains (\S\ref{sec:exp-calibration}).
Predicting a per-instance cost from cheap features and allocating on it predates the language-model literature.
Empirical hardness models fit that map for NP-complete problems \cite{leytonbrown2014understanding}. The SATzilla portfolio turned such predictions into per-instance solver selection \cite{xu2008satzilla}.
That tradition also warns: backtracking search runtimes are frequently heavy-tailed \cite{gomes2000heavy}, and where the cost distribution has that shape a single predicted cost describes the population much better than it describes the next instance.
The same caution has resurfaced for language models.
\cite{zheng2026scheduling} argue that a request's output length should be fitted as a distribution, report that it is heavy-tailed, and schedule on a tail-inflated expectation in place of a mean.
This sharpens the estimand of $T^\star$ in \eqref{eq:headline}.
The identity gives an expected stopping time, so an operator sizing a budget on a heavy-tailed workload also needs the dispersion of the stopping time around its mean.
\cite{hamri2026zebra}, allocating a budget across the phases of a single pipeline, report that allocation quality matters only when the budget binds.
\cite{wen2026noterrors} run a uniformly random routing baseline against a difficulty-driven one and find the random baseline ahead at their main operating point, for a different reason: their hardest tasks are the ones extra compute cannot rescue.
\cite{brown2026predictive} report the sign change directly.
Their greedy allocator beats uniform budgeting between $16$ and $96$ tokens per query. The inversion arrives between $96$ and $128$, which they read as a relaxed budget already funding most problems and leaving the ordering less to do.
Condition \eqref{eq:slack} turns those observations into a check a reader can run.

Counting the probe against the same budget it sizes is not unheard of, though it is not uniform practice.
\cite{snell2024arxiv240803314} state the case squarely: their difficulty estimate costs $2048$ sampled solutions per problem, which they record as a cost their analysis does not charge and name as an exploration-exploitation tradeoff for future work.
\cite{massa2026brick} bills the rejected stages a cascade runs through before it settles on a model (the cumulative cost of its cascade baselines), while measuring the routing decision's own overhead without charging it against the cost--quality ledger.
\cite{dong2026when} charge early-exit rules for their probe overhead and find that the saving depends on how the model is served.
Condition \eqref{eq:slack} subtracts the exploration cost for the same reason.
Resampling and rerouting have been treated as an identification problem when a weak verifier accepts a response, since correctness is hidden \cite{chen2026resample}.

\paragraph{Sequential statistics and the reliability of a measured rate.}
The classical SPRT result $\E[T^\star \mid H_{\rm corr}] = A_\delta/K + O(1)$ as $\delta \to 0$ goes back to \cite{wald1947sequential}; the Lai--Robbins analysis \citep{lai1985advances} of sequential allocation is the classical multi-arm relative on the regret axis.
\cite{garivier2016optimal,kaufmann2016journal} develop the fixed-confidence theory in which the multi-arm analogue of the SPRT is asymptotically optimal; \cite{poor2008quickest} survey extensions to non-i.i.d.\ signals.
\cite{howard2020b,ramdas2023statistical} give the modern treatment of anytime confidence sequences via mixture $e$-processes, which is the technology behind our multi-class bound and the realized-excess form of our online-TTC bounds.
\cite{lee2025consol} are an applied SPRT instance directly inside the chain-of-thought scaling regime studied here: their ConSol method uses an SPRT-style adaptive stopping rule over self-consistency samples to terminate inference once consensus is statistically sufficient, replacing the standard fixed $40$--$64$-sample budget with a calibrated stopping time. Their clock counts samples, where the clock here counts steps within one chain, so their compute savings bear on the stopping-time reading in the sampling dimension and leave chain length itself unmeasured.
The predecessor they build on, \cite{aggarwal2023adaptive}, already stops sampling on a Bayesian posterior over answer agreement; ConSol's addition is control of the type-I error that repeated peeking inflates.
\cite{aghazadeh2025cges} halt the same loop once one answer's posterior mass crosses a threshold, and index the stopping time by the number of model calls.
Their analysis carries a sample-level rate, an expected log-likelihood drift per model call, whose sign predicts whether the stop converges and whose size predicts how fast.
None of the three carries a relative-entropy rate per step within one chain.
Wald's form of the stopping time, a boundary divided by a relative entropy, appears in two other sequential stops for language-model compute.
\cite{corderoencinar2025certified} certify a majority vote at error level $\varepsilon$ with an anytime-valid test.
It stops after roughly $\log(1/\varepsilon)/\KL(\mathrm{Ber}(\vartheta)\,\|\,\mathrm{Ber}(1/2))$ samples that name one of the two leading answers, where $\vartheta$ is the chance that such a sample names the leader.
\cite{morandi2026sequential} stops a multi-agent debate with Wald's SPRT on an LLM judge's per-round consensus scores.
The expected number of rounds is about a weighted sum of the two boundaries divided by the relative entropy between the hypotheses.
The judge's score likelihoods are calibrated per task domain.
A judge that cannot tell the hypotheses apart is flagged by a calibrated relative entropy near zero.
The two scorers measured here whose step scores sit near zero or one err in the opposite direction: they overstate the separation and stop within about two steps, $0.08$ and $0.10$ above the majority class (\S\ref{sec:exp-calibration}).
Within one chain, sequential tests have been applied to other evidence: to the log-likelihood ratio between the full model and a deliberately weakened skeleton \cite{akter2025anytimevalid}, and to the inter-arrival times of uncertainty keywords \cite{xie2026statistical}.
\cite{evaluator2025} apply such a test to a process-reward model's per-step scores along one reasoning trace and report the average number of steps it takes to reject a failing trace. The clock here counts the same scored steps; \eqref{eq:headline} gives the expected number of steps a correct chain takes to reach confidence $1-\delta$.
Process-reward scores have also been used to halt a beam search at the peak of its step quality \cite{zhang2026reasoning} and to reject a candidate before its step is complete \cite{saeidcheshmi2025accelerating}.
The rate $K_i$ that the allocation rule sorts on is not observed directly.
The exploration phase substitutes an average $\widehat K_i$ formed from finitely many PRM observations, and the fidelity of that substitution is a classical question.
For an average of $m$ exchangeable measurements, the reliability grows with $m$ by the Spearman--Brown prophecy formula \citep{spearman1910correlation,brown1910experimental}, and the resulting quantity is an intraclass correlation \citep{shrout1979intraclass}.
A Pearson correlation computed from the measured rate is then attenuated by the square root of that reliability, which is Spearman's correction for attenuation \citep{spearman1904proof}.
These identities are a century old and enter here unchanged.
The framework supplies the reading of the measured quantity: $K$ is a rate of information, so a reliability statement about $\widehat K$ is a statement about how precisely a token budget can be fixed in advance.
The variance decomposition behind the probe's reliability (\S\ref{sec:metering-reliability}) is standard equipment.
\cite{mustahsan2025stochasticity} apply the same between-query and within-query split to agentic evaluations, and read a resampling budget off the split.
Their variance is computed over scored correctness, so it requires a labeled set.
The decomposition here runs over the process-reward model's own scores,
and therefore needs no labels at all.
The dependence of a probe's fidelity to realized cost on probe length (\S\ref{sec:metering} and Appendix~\ref{sec:eval-metering-reliability-and-attenuation-ceiling}) has relatives elsewhere in test-time measurement.
\cite{dalal2026more} derive a maximum useful beam width beyond which selection over a noisy scorer degrades, governed by that scorer's signal-to-noise ratio.
Their budget counts candidates instead of probe steps,
and their conclusion runs the other way: the noise ratio sets the width, while the reliability here is monotone and therefore silent about an optimal probe length.
\cite{afzal2025knowing} find that a probing classifier on the model's internal representations predicts chain-of-thought success before the first token is generated, and that later reasoning steps do not always improve the prediction; their probe reads hidden states where the meter here reads the process-reward scores.
\cite{david2025temporal} probe hidden states after the first few reasoning tokens, find eventual correctness predictable early, and attribute the later decline to a selection artifact,
since hard items are over-represented among long chains.
Here one fixed set of problems is read at every probe length.
No change in magnitude between adjacent lengths is resolved (\S\ref{sec:eval-metering-reliability-and-attenuation-ceiling}).

\paragraph{Bayesian information accounting and offline preference-based RL.}
The per-step identity is lifted into the multi-class and online-TTC settings by the exponential-weights update of prediction with expert advice \cite{cesa2006prediction,vovk1990aggregating}. With unit learning rate and log-likelihood losses, the update is Bayes' rule \cite{derooij2014adahedge}. The adaptive-Bayes form of this accounting, in which the posterior tracks accumulated information over an intrinsic-time clock, is developed in \cite{balsubramani2026adaptive}. We instantiate it on the chain-of-thought / test-time-compute setting, where the SPRT stops a chain at its evidence time on a reasoning-trajectory space. In the binary model the optimality of that stopping rule is the classical result of \cite{wald1948optimum}; it is not proved here. The required machinery is lifted in \S\ref{sec:framework} and Appendix~\ref{app:identity-in-full}, so the paper can be read without consulting any external supplement. The bound-based counterpart for sequential decision making is the information-ratio analysis developed into full agent design in \cite{lu2023bitbybit}, which divides squared shortfall by bits acquired about a chosen learning target and bounds regret by a Cauchy--Schwarz envelope; the chain-length accounting here is an exact per-step identity along the realized trajectory.
Offline preference-based RL, with its design axes \cite{agarwal2025designb} and its finite-sample foundation \cite{zhu2023icml}, is not treated here; the generator is trained only on-policy, on a telescoping per-step reward (\S\ref{sec:dense-shaping}).

\section*{Acknowledgments}

We acknowledge the use of large language models in preparing this work.

\bibliographystyle{plainnat}
\bibliography{process_reward_intrinsic_time}

\end{document}